\documentclass{article}

\usepackage{arxiv}

\usepackage[utf8]{inputenc} % allow utf-8 input
\usepackage[T1]{fontenc}    % use 8-bit T1 fonts
\usepackage{hyperref}       % hyperlinks
\usepackage{url}            % simple URL typesetting
\usepackage{booktabs}       % professional-quality tables
\usepackage{array}          % ragged-right paragraph columns
\usepackage{amsfonts}       % blackboard math symbols
\usepackage{amssymb}        % \checkmark, \lesssim
\usepackage{nicefrac}       % compact symbols for 1/2, etc.
\usepackage{microtype}      % microtypography
\usepackage{graphicx}
\usepackage{natbib}
\usepackage{doi}
\usepackage{amsmath}
\usepackage{tikz}           % all figures are drawn in TikZ
\usepackage{pgfplots}       % data figures
\pgfplotsset{compat=1.17}
\usetikzlibrary{arrows.meta,calc,patterns}
\definecolor{cDii}{HTML}{0072B2}     % D2
\definecolor{cConly}{HTML}{56B4E9}   % C-only
\definecolor{cDi}{HTML}{009E73}      % D1
\definecolor{cCorr}{HTML}{E69F00}    % D2-corr
\definecolor{cCdrop}{HTML}{A6761D}   % D2-cdrop
\definecolor{cAnchor}{HTML}{D55E00}  % D3-anchor
\definecolor{cNophys}{HTML}{CC79A7}  % D3-anchor without terminal-state physics terms
\definecolor{cDzero}{HTML}{3A3A3A}   % D0
\definecolor{cClim}{HTML}{9A9A9A}    % climatological ensemble
\tikzset{
    pjfield/.style={draw=black!55, line width=0.3pt, top color=blue!40, bottom color=blue!40, middle color=red!40},
    pics/pjfields/.style n args={3}{code={
        \foreach \j in {#1,...,0} {
            \draw[pjfield] ($(\j*0.8,\j*0.8)+(-#2/2,-#3/2)$) rectangle ++(#2,#3);
        }
    }},
    pics/pjtile/.style n args={2}{code={
        \fill[#2!22, draw=#2!60!black, line width=0.25pt] (-#1,-#1) rectangle (#1,#1);
        \draw[#2!60!black, line width=0.12pt, step=#1/4] (-#1,-#1) grid (#1,#1);
    }},
}
\pgfplotsset{
    pjplot/.style={
        scale only axis,
        tick label style={font=\scriptsize},
        label style={font=\scriptsize},
        title style={font=\scriptsize\bfseries, yshift=-1.2ex},
        axis line style={black!55, line width=0.4pt},
        tick style={black!55, line width=0.4pt},
        major tick length=1.6pt,
        ymajorgrids, grid style={black!10, line width=0.3pt},
        axis lines*=left,
        legend style={font=\scriptsize, draw=none, fill=none, inner sep=1pt, /tikz/every even column/.append style={column sep=2.2mm}},
        legend cell align=left,
        every axis plot/.append style={line width=0.8pt},
        mark size=1.6pt,
        clip=false,
    },
}

\newcommand{\sg}{\operatorname{sg}}       % stop-gradient
\newcolumntype{L}[1]{>{\raggedright\arraybackslash}p{#1}}
\newcommand{\pmsd}[2]{#1\,{\scriptsize$\pm$\,#2}}
\newcommand{\Mens}{50}
\title{PINT-JEPA: Spatiotemporal Physics-Informed Joint-Embedding Predictive Architectures for Scientific Forecasting}

\author{
    Keonvin Park \\
    Interdisciplinary Program in Artificial Intelligence \\
    Seoul National University \\
    Seoul, Republic of Korea \\
    \texttt{kbpark16@snu.ac.kr} \\
    \And
    Yeonseok Lee\thanks{Corresponding author.} \\
    \href{https://sling.ai.kr/\#team}{SLING AI Inc.} \\
    Incheon, Republic of Korea \\
    \texttt{ylee@sling.ai.kr} \\
}
\renewcommand{\shorttitle}{PINT-JEPA}

\hypersetup{
pdftitle={PINT-JEPA: Spatiotemporal Physics-Informed Joint-Embedding Predictive Architectures for Scientific Forecasting},
pdfsubject={Physics-informed machine learning; spatiotemporal forecasting},
pdfauthor={Keonvin Park, Yeonseok Lee},
pdfkeywords={Physics-Informed Learning, JEPA, Spatiotemporal Forecasting, Flow Matching, Probabilistic Forecasting, Scientific Machine Learning, World Models},
}

\begin{document}
\maketitle

\begin{abstract}
PINT-JEPA extends Physics-Informed Neural Time Series Models (PINT) to spatial fields through Joint-Embedding Predictive Architectures (JEPA): a recursive latent predictor is trained with latent prediction, physical-state decoding, and temporal, spatial and coupled physics terms.
This version adds Block-Flow decoders, which generate ensembles from the frozen latent rollout by conditional flow matching over five-day blocks, and reports a completed three-seed experiment on daily ERA5 2-m temperature (1979--2022, $5.625^{\circ}$). Training length and checkpoints were selected on validation years, the test years were scored under the frozen configuration, and their earlier uses are disclosed.
The best decoder is D2, a direct block flow with independent noise, not D3-anchor, a residual flow on a deterministic anchor. Against a climatological ensemble its CRPS is 34\% lower at days 1--5 (0.62 vs.\ 0.94~K), 6\% lower at days 6--15 ($-0.053$~K, 95\% interval $[-0.059,-0.046]$), and at parity at days 16--30 ($-0.009$~K $[-0.016,-0.002]$). A spherical correlated prior hurts at every lead and gives smooth, under-dispersed members; the anchor and context dropout add nothing. The dip of ensemble spread at the training-time sampler is confirmed and caused by the terminal-state physics terms, which improve days 1--5 and block seams but need 16 Heun steps. With 50 members the D2 ensemble mean matches the deterministic decoder in RMSE and exceeds it in long-window ACC. The latent forecast carries a small year-specific signal, but a decoder without latent input is within $0.008$~K of D2 in CRPS. The coupled prior explains $-0.91$ of the ERA5 tendency variance, and a 90-day rollout has no skill. No neural baseline is implemented. For reproducibility, code, training logs and checkpoints are public: \url{https://github.com/ylee-sling/PINT-JEPA}, \url{https://huggingface.co/ylee-sling/PINT-JEPA-checkpoints}.
\end{abstract}

% keywords can be removed

\section{Introduction}
\label{sec:introduction}

Accurate forecasting of complex dynamical systems is a
fundamental challenge across numerous scientific disciplines,
including atmospheric science, climate modeling, fluid dynamics,
and environmental engineering.
Traditional numerical approaches rely on mathematical models
derived from physical principles, often requiring substantial
computational resources to simulate high-dimensional systems.
Recent advances in scientific machine learning have introduced
data-driven alternatives that approximate complex physical
processes through neural networks
\citep{karniadakis2021physics,raissi2019physics,
pathak2022fourcastnet,bi2023accurate,lam2023learning}.

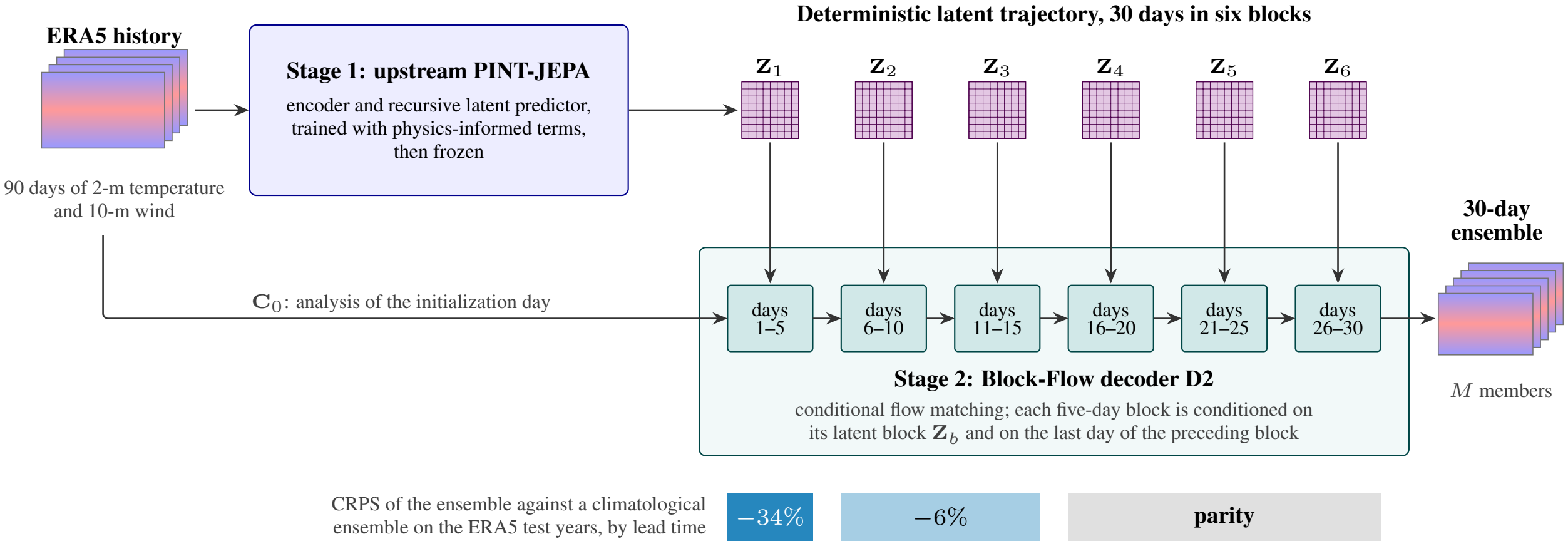
\begin{figure}[t]
    \centering
    \begin{tikzpicture}[
        x=1mm, y=1mm, font=\scriptsize,
        >={Stealth[length=1.6mm,width=1.3mm]},
        every node/.style={inner sep=1.2pt},
        arr/.style={->, draw=black!80, line width=0.5pt},
        stage/.style={draw, rounded corners=2pt, align=center, inner sep=2pt},
        blk/.style={draw=teal!55!black, fill=teal!18, rounded corners=1pt, minimum width=9mm, minimum height=7mm, inner sep=0pt, font=\tiny, align=center},
        note/.style={font=\tiny, text=black!75, align=center, inner sep=0.5pt},
    ]
    % ---------------------------------------------------------------- history
    \pic at (8.5,-12) {pjfields={3}{13}{8}};
    \node[font=\scriptsize\bfseries] at (9.7,-4.3) {ERA5 history};
    \node[note] at (9.7,-21.4) {90 days of 2-m temperature\\and 10-m wind};
    % ---------------------------------------------------------------- stage 1
    \node[stage, fill=blue!7, draw=blue!55!black, minimum width=40mm, minimum height=18mm] (S1) at (44,-12)
        {\textbf{Stage 1: upstream PINT-JEPA}\\[2pt]
         {\tiny encoder and recursive latent predictor,}\\[-1pt]
         {\tiny trained with physics-informed terms,}\\[-1pt]
         {\tiny then frozen}};
    \draw[arr] (18.2,-12) -- (S1.west);
    % ---------------------------------------------------------------- frame of stage 2 (drawn first, below the arrows)
    \draw[draw=teal!55!black, fill=teal!5, rounded corners=2pt] (71.5,-26.5) rectangle (146.5,-48.5);
    % ---------------------------------------------------------------- latent trajectory
    \foreach \x/\b in {79/1, 91/2, 103/3, 115/4, 127/5, 139/6} {
        \pic at (\x,-12) {pjtile={3}{violet}};
        \node[font=\tiny, anchor=south, inner sep=0.8pt] at (\x,-8.8) {$\mathbf{Z}_{\b}$};
        \draw[arr] (\x,-15.4) -- (\x,-30.3);
    }
    \draw[arr] (S1.east) -- (75.6,-12);
    \node[font=\scriptsize\bfseries, anchor=south] at (109,-3.6) {Deterministic latent trajectory, 30 days in six blocks};
    % ---------------------------------------------------------------- stage 2
    \foreach \x/\d in {79/{1--5}, 91/{6--10}, 103/{11--15}, 115/{16--20}, 127/{21--25}, 139/{26--30}} {
        \node[blk] at (\x,-34) {days\\[-1.5pt]\d};
    }
    \foreach \x in {83.5, 95.5, 107.5, 119.5, 131.5} { \draw[arr] (\x,-34) -- ++(3,0); }
    \node[font=\scriptsize\bfseries, anchor=north] at (109,-39) {Stage 2: Block-Flow decoder D2};
    \node[note, anchor=north] at (109,-42.6) {conditional flow matching; each five-day block is conditioned on\\its latent block $\mathbf{Z}_b$ and on the last day of the preceding block};
    % initial state
    \draw[arr, rounded corners=1.5pt] (8.5,-25.2) -- (8.5,-34) -- (74.5,-34);
    \node[note, anchor=south] at (40,-33.6) {$\mathbf{C}_0$: analysis of the initialization day};
    % ---------------------------------------------------------------- output
    \pic at (154.6,-34.6) {pjfields={4}{10}{6.5}};
    \draw[arr] (143.5,-34) -- (149.3,-34);
    \node[font=\scriptsize\bfseries, align=center] at (155.8,-23.6) {30-day\\[-1pt]ensemble};
    \node[note] at (156.2,-41.6) {$M$ members};
    % ---------------------------------------------------------------- skill by lead time
    \fill[cDii!85] (74.5,-57.5) rectangle (83.5,-52.5);
    \fill[cDii!35] (86.5,-57.5) rectangle (107.5,-52.5);
    \fill[black!12] (110.5,-57.5) rectangle (143.5,-52.5);
    \node[font=\scriptsize\bfseries, text=white] at (79,-55) {$-34\%$};
    \node[font=\scriptsize\bfseries] at (97,-55) {$-6\%$};
    \node[font=\scriptsize\bfseries] at (127,-55) {parity};
    \node[note, anchor=east, align=right] at (72.5,-55) {CRPS of the ensemble against a climatological\\ensemble on the ERA5 test years, by lead time};
    \end{tikzpicture}
    \caption{
    Overview of PINT-JEPA as implemented. \emph{Stage~1}: the upstream model
    encodes the past 90 days and rolls a deterministic latent state forward
    for 30 days; it is trained with the physics-informed objective of
    Section~\ref{sec:methodology} and then frozen
    (Figure~\ref{fig:pint_jepa}). \emph{Stage~2}: the Block-Flow decoder D2
    generates the forecast in six five-day blocks by conditional flow
    matching. Every block is conditioned on its part $\mathbf{Z}_b$ of the
    latent trajectory and on the last day of the preceding block, starting
    from the analysis of the initialization day, and independent noise in
    every block and member gives the ensemble
    (Figures~\ref{fig:blockflow} and~\ref{fig:variants}). Bottom: the CRPS
    of D2 relative to a climatological ensemble in the three ranges of lead
    time (Section~\ref{subsec:production}).
    }
    \label{fig:overview}
\end{figure}

Despite their predictive capabilities, purely data-driven models
do not necessarily satisfy the physical relationships governing
the underlying scientific phenomena.
This limitation becomes particularly important in long-horizon
forecasting, where small prediction errors may accumulate
through autoregressive rollouts, resulting in physically
implausible trajectories.
Moreover, scientific observations frequently exhibit complex
spatial dependencies, temporal periodicity, multiscale
interactions, and heterogeneous environmental conditions.
Developing predictive models that jointly capture these
properties while maintaining computational efficiency remains
an important research challenge.

\paragraph{Physics-Informed Scientific Learning.}

Physics-informed machine learning provides a promising
approach to addressing these limitations by incorporating
domain-specific physical knowledge into neural learning
objectives.
Physics-Informed Neural Networks (PINNs)
\citep{raissi2019physics} integrate governing differential
equations into neural optimization, encouraging predictions
that satisfy known physical relationships.
Related approaches incorporate Hamiltonian mechanics
\citep{greydanus2019hamiltonian}, Lagrangian dynamics
\citep{lutter2019deep}, and graph-based physical interactions
\citep{sanchez2020learning,pfaff2021learning} into
data-driven predictive models.

Neural operators, including DeepONet
\citep{lu2021learning} and Fourier Neural Operators
\citep{li2021fourier}, further extend scientific machine
learning toward learning mappings between functional spaces.
These approaches have demonstrated the potential of neural
architectures for approximating solutions to partial
differential equations and modeling high-dimensional
physical systems.

However, integrating physical knowledge into scalable
predictive representations remains challenging,
particularly when observations are incomplete, governing
equations are only partially known, or the underlying
dynamics exhibit complex spatiotemporal dependencies.

\paragraph{From Temporal Physics to Spatiotemporal Learning.}

Physics-Informed Neural Time Series Models (PINT)
\citep{park2025pint} were introduced to incorporate
physical priors into neural time-series forecasting.
By integrating differential-equation-based regularization
into recurrent neural architectures, PINT provides a
framework for combining statistical learning with
domain-specific temporal dynamics.

In its original application to WeatherBench
\citep{rasp2020weatherbench}, PINT incorporates
harmonic physical priors to model the periodic behavior
of near-surface temperature.
The framework investigates how physical regularization
can support long-term forecasting beyond conventional
data-driven temporal prediction.

Nevertheless, the original formulation primarily
operates on spatially aggregated time-series observations.
Consequently, explicit spatial interactions among
neighboring geographic regions are not directly modeled.

For a general scientific system, the observed physical
quantity is more naturally represented as a
spatiotemporal field,

\begin{equation}
    u = u(\mathbf{x},t),
\end{equation}

where $\mathbf{x}\in\Omega\subseteq\mathbb{R}^{d}$
denotes a spatial coordinate and $t$ represents time.

The evolution of such a field may depend not only on
local temporal dynamics but also on spatial gradients,
transport processes, diffusion, external forcing,
and interactions across multiple spatial scales.

Extending PINT from temporal trajectories to
spatiotemporal physical fields therefore requires
a predictive architecture capable of jointly learning
spatial representations, temporal evolution, and
physical relationships.

\paragraph{Latent Predictive Learning and JEPA.}

Recent developments in self-supervised learning have
introduced alternative approaches to modeling complex
observations through predictive representations.

Joint-Embedding Predictive Architectures (JEPA)
\citep{lecun2022path,assran2023ijepa} learn to predict
representations of unobserved information directly
in a latent space rather than reconstructing every
detail of the original observations.

Subsequent developments, including V-JEPA
\citep{bardes2024vjepa} and V-JEPA 2
\citep{assran2025vjepa2}, investigate latent predictive
learning for video understanding, temporal reasoning,
and action-conditioned planning.

These architectures are closely related to the broader
development of latent world models, including PlaNet
\citep{hafner2019learning} and Dreamer
\citep{hafner2025dreamer}, which learn compact
representations of environmental dynamics for
prediction and decision-making.

The JEPA paradigm is particularly attractive for
scientific forecasting because high-dimensional
physical observations may contain redundant,
noisy, or task-irrelevant information.

Instead of requiring the predictive model to
reconstruct every observed variable at every
intermediate step, latent predictive learning
provides an opportunity to model the underlying
structure and evolution of scientific phenomena
through compact representations.

Nevertheless, accurate latent prediction does not
necessarily imply that the corresponding physical
fields satisfy known governing equations,
conservation principles, or spatial relationships.

This observation motivates the integration of
explicit physical knowledge into joint-embedding
predictive architectures.

\paragraph{Spatiotemporal Scientific Forecasting.}

Weather and climate forecasting provide representative
applications in which spatial and temporal physical
relationships are fundamentally interconnected.

Recent data-driven forecasting systems, including
FourCastNet \citep{pathak2022fourcastnet},
Pangu-Weather \citep{bi2023accurate}, and
GraphCast \citep{lam2023learning}, demonstrate
the potential of neural architectures for
high-dimensional atmospheric prediction.

WeatherBench and WeatherBench 2
\citep{rasp2020weatherbench,rasp2024weatherbench2}
provide standardized datasets and evaluation
frameworks for investigating data-driven weather
forecasting.

However, predictive accuracy alone does not fully
characterize the scientific reliability of a
forecasting system.

For long-horizon prediction, additional considerations
include the preservation of spatial coherence,
seasonal variability, physically meaningful
gradients, and statistical properties of the
underlying atmospheric fields.

Furthermore, developing computationally accessible
scientific forecasting architectures remains
important for research environments with limited
hardware resources.

These considerations motivate the investigation of
lightweight latent predictive models that explicitly
incorporate scientific domain knowledge.

\paragraph{Probabilistic Decoding of Deterministic Latent Forecasts.}

A deterministic decoder that is trained with a squared-error objective
approaches the conditional mean of the future state, so its fields lose
variance and extreme values as the lead time grows. Ensemble forecasts instead
describe the range of states that are compatible with the available
information, and generative models have been shown to produce skillful
machine-learning ensembles for medium-range weather
\citep{price2025gencast}. Flow matching \citep{lipman2023flow,liu2023flow}
trains a vector field that transports noise to data along simple paths, so
that samples can be generated with a small number of steps of an ordinary
differential equation (ODE) solver; in the Vision-Predictor-Action framework
\citep{lee2026vpa} such a solver is conditioned on JEPA latent predictions to
generate chunks of continuous robot actions. Block diffusion language models
\citep{arriola2025block} combine autoregressive conditioning across blocks
with parallel denoising within a block.

Because latent rollout and physical-state reconstruction are decoupled in
PINT-JEPA, these ideas can be studied by exchanging the decoder alone: short
spatiotemporal blocks of temperature anomalies and winds are generated
jointly, and each block is conditioned on the terminal state of the preceding
one. Whether such a decoder yields calibrated and temporally coherent
ensembles without discarding the long-range signal of the latent forecast is
an empirical question, which this version examines with a completed
three-seed experiment on ERA5.

\paragraph{Proposed Framework: PINT-JEPA.}

To address these challenges, we propose
\textbf{PINT-JEPA}, a spatiotemporal physics-informed
learning framework that extends PINT through
Joint-Embedding Predictive Architectures.

The proposed framework combines four complementary
components:

\begin{enumerate}
    \item A spatial encoder that transforms
    high-dimensional scientific observations into
    compact latent representations.

    \item A JEPA-based temporal predictor that
    models the evolution of latent physical
    representations.

    \item A physics-informed learning objective
    that incorporates temporal, spatial, and
    coupled spatiotemporal physical constraints.

    \item A family of Block-Flow physical-state
    decoders, added after the preprint, that operate on
    the frozen latent rollout and generate ensembles
    of temperature and wind fields by conditional
    flow matching over short blocks of days.
\end{enumerate}

Figure~\ref{fig:overview} gives an overview of the resulting two-stage
pipeline.

Unlike the original PINT formulation, which
primarily regularizes temporal prediction,
PINT-JEPA explicitly considers spatially
distributed physical quantities and their
interactions.

The proposed framework introduces lightweight
physical-state decoding to connect abstract
latent representations with interpretable
scientific variables.

This mechanism enables physical residuals to
be evaluated in the physical domain rather
than assuming that arbitrary latent dimensions
directly correspond to physical quantities.

Specifically, we investigate temporal constraints
derived from periodic dynamics, spatial constraints
associated with physical-field structure, and
coupled spatiotemporal constraints motivated
by differential equations.

The central hypothesis of this research is that
physics-informed latent predictive learning can
improve long-horizon forecasting and spatial
generalization while retaining the computational
advantages of compact predictive architectures.

\paragraph{Research Questions.}

This study is organized around the following
research questions:

\begin{itemize}
    \item \textbf{RQ1:} Can JEPA-based latent
    predictive learning effectively extend
    temporal physics-informed forecasting to
    high-dimensional spatiotemporal physical fields?

    \item \textbf{RQ2:} Does the joint incorporation
    of spatial and temporal physical constraints
    improve predictive accuracy and physical
    consistency compared with unconstrained
    latent predictive models?

    \item \textbf{RQ3:} Can physics-informed latent
    representations improve long-horizon prediction
    and generalization under limited observations
    or geographic distribution shifts?

    \item \textbf{RQ4:} What trade-offs arise
    among predictive performance, physical
    consistency, model complexity, and
    computational efficiency?
    \item \textbf{RQ5:} Can a decoder-only generative
    extension produce calibrated and temporally
    coherent ensembles from a shared deterministic
    latent rollout without discarding the long-range
    signal of the latent forecast?
\end{itemize}

\paragraph{Research Contributions.}

This version of the paper makes the following
contributions:

\begin{itemize}
    \item \textbf{Spatiotemporal extension of PINT.}
    We propose a generalization of temporal
    physics-informed neural forecasting toward
    spatially distributed scientific systems,
    incorporating both ordinary and partial
    differential-equation-based physical priors.

    \item \textbf{Physics-informed JEPA.}
    We develop a latent predictive learning
    framework that connects joint-embedding
    representations with interpretable physical
    variables through lightweight decoding
    and explicit physical regularization, and we
    document its implementation
    (Section~\ref{sec:methodology}).

    \item \textbf{Block-Flow probabilistic decoding.}
    We introduce decoders that generate ensembles from
    the frozen deterministic latent rollout: independent
    and conditioned block flow matching, a variant with
    block-level context dropout, and a residual flow
    anchored on a frozen deterministic decoder, together
    with a spherical spatially correlated noise prior, a
    second-order sampler with a convergence check, and a
    mixed-precision policy (Section~\ref{sec:blockflow}).

    \item \textbf{Evaluation protocol.}
    We implement an evaluation pipeline on WeatherBench~2
    ERA5 data with validated data ingestion, selection of
    the training budget and of all checkpoints on the
    validation years, a complete evaluation on the
    validation years before the test years are scored,
    deterministic and probabilistic scores,
    block-boundary and structure diagnostics, a
    cross-year latent swap, paired block-bootstrap
    intervals, and aggregation over training seeds
    (Sections~\ref{sec:data} and~\ref{sec:experiments}).

    \item \textbf{A completed three-seed experiment.}
    On daily ERA5 2-m temperature at $5.625^{\circ}$ the
    best decoder is the conditioned block flow with
    independent noise, D2. Relative to a climatological
    ensemble its CRPS is 34\% lower at days 1--5 and 6\%
    lower at days 6--15, and it is at parity at days
    16--30. Its ensembles are close to calibrated, and
    their members have realistic small-scale structure.
    With 50 members its ensemble mean matches the
    deterministic decoder in RMSE at days 16--30 and
    exceeds it in the ACC of the mean over days 15--30
    (Section~\ref{subsec:production}).

    \item \textbf{Negative results and their causes.}
    The spherical prior makes the scores worse in every
    range of lead time, and the residual anchor and
    context dropout have no measurable benefit. The
    terminal-state physics terms improve the first days
    and the block boundaries, and they cause the dip of
    the ensemble spread at the training-time sampler, so
    that a converged sampler needs sixteen Heun steps
    instead of four. The latent forecast carries
    year-specific information beyond a warming offset that
    all test years share, but a decoder that reads only
    the preceding state is within $0.008$~K of the decoder
    that reads it in CRPS. The coupled
    prior does not describe the ERA5 tendencies, and a
    rollout that is extrapolated to 90~days stays bounded
    without skill
    (Sections~\ref{subsubsec:prod_ablations}--\ref{subsubsec:prod_horizons}).

    \item \textbf{Measured cost.}
    One training seed of the complete experiment,
    including the evaluations on the validation and test
    years, takes about $5.5$~hours on one NVIDIA L4 GPU
    (Section~\ref{subsec:setup}).
\end{itemize}

Through these investigations, PINT-JEPA seeks
to establish a scalable and physically grounded
predictive learning framework for complex
scientific systems, bridging physics-informed
machine learning and joint-embedding predictive
architectures.

\paragraph{Scope and Status of This Version.}

Four stages of this work must be distinguished. The \emph{preprint}, i.e.,
the first version of this paper (December 21, 2026), proposed the model and
an evaluation protocol and contained no completed experiment.
\emph{Implementation~v1} realized the upstream model of the preprint together
with the decoders of a subsequent Block-Flow design note---D0, D1, D2,
C-only, Plan-B and a variant of D2 with a correlated prior defined in index
space---with a two-step Euler sampler. It was examined only in a CPU sandbox
on synthetic data. \emph{Implementation~v2} added the decoders D2-corr,
D2-cdrop and D3-anchor, the spherical prior, the Heun sampler with a
convergence check, chain diagnostics, validated ERA5 ingestion, the extended
rollout evaluation and multi-seed tooling, and it removed Plan-B from the
default run. \emph{Implementation~v3}, with which the experiment of this
version was run, changes the protocol and no model component: the training
budget of the upstream model and all checkpoints are selected on the
validation years, every experiment can be scored on the validation years
without scoring a forecast against the test years, the error of the latent
forecast is
reported separately for training, validation and test years, and the
sampler sweep covers every decoder, including a control without
terminal-state physics terms.

The ERA5 source, grid, variables, chronological split, 90-day context,
30-day training horizon and evaluation horizons are the protocol of the
preprint. The implementation is the first execution of that protocol, not a
change to it. The one deviation is that daily means are formed from four
six-hourly analyses instead of 24 hourly fields. The decoders D0, D1, D2 and
their variants are not part of the preprint.

\emph{Status.} The experiment is complete. Three training seeds were run on
ERA5. The upstream budget of 4{,}000 steps, the checkpoints of the upstream
model and of the decoders, and the sampler with sixteen Heun steps were
fixed on the validation years 2016--2018, and the test years 2019--2022 were
then scored under this frozen configuration, first with ten and then with 50
ensemble members. The test years are
nevertheless not untouched: they had been scored in earlier runs of this
work, which Section~\ref{subsubsec:prod_protocol} discloses together with
what followed from them.

Every empirical statement of this version has one of five levels of
evidence. \textbf{Code}: the component is implemented and has passed an
automated smoke test and a shape and device-placement audit of the full-size
models; this says nothing about skill. \textbf{Sandbox}: measured on
synthetic data with small models on a CPU. \textbf{L4-1k}: measured in one
run on ERA5 on an NVIDIA L4 GPU with one seed and 1{,}000 optimization steps
per model at a sampler that did not pass the convergence check; this run is
superseded and is kept as a record in Appendix~\ref{app:l4record}.
\textbf{Production}: measured in the three-seed run of implementation~v3 on
ERA5; these are the results of this paper
(Section~\ref{subsec:production}). \textbf{Open}: not settled by the
production run or not implemented. The neural baselines, the ablations of
the upstream physics terms, the loss-weight sensitivity study, the
limited-observation experiments and the spatial holdout experiment of the
preprint belong to the last level (Section~\ref{subsec:planned_components}),
as do the questions of Section~\ref{subsec:open_issues}. No claim of
superiority over existing forecasting systems is made.
Appendix~\ref{app:changes} summarizes the lineage and the changes.

\paragraph{Reproducibility.}
To make the results reproducible, the code, the training logs and the model
checkpoints of the experiment are public. The code is available at
\url{https://github.com/ylee-sling/PINT-JEPA}. The checkpoints of the
upstream models and of all decoders for the three seeds, the training logs
and the result files are available at
\url{https://huggingface.co/ylee-sling/PINT-JEPA-checkpoints}.
Section~\ref{subsec:setup} states which revision of the code and which
files belong to the reported run.

\section{Methodology}
\label{sec:methodology}

% ==================================================
% Overall architecture
% ==================================================

\begin{figure}[tp]
    \centering
    \begin{tikzpicture}[
        x=1mm, y=1mm,
        font=\scriptsize,
        >={Stealth[length=1.5mm,width=1.2mm]},
        every node/.style={inner sep=1.2pt},
        box/.style={draw, rounded corners=1.5pt, align=center, minimum height=10mm, inner sep=1pt},
        enc/.style={box, fill=blue!8, draw=blue!55!black},
        tmp/.style={box, fill=violet!8, draw=violet!55!black},
        pred/.style={box, fill=violet!16, draw=violet!60!black},
        tgt/.style={box, fill=green!10, draw=green!40!black},
        flw/.style={box, fill=teal!10, draw=teal!55!black},
        lss/.style={draw=orange!65!black, fill=orange!8, rounded corners=1.5pt, align=center, inner sep=1.5pt},
        store/.style={draw=black!60, fill=white, rounded corners=1pt, align=center, inner sep=1.2pt},
        sbox/.style={draw, rounded corners=1pt, align=center, minimum height=5mm, inner sep=0.6pt, fill=white},
        region/.style={draw=black!45, dashed, rounded corners=3pt},
        rtitle/.style={anchor=north west, font=\scriptsize\bfseries, inner sep=0pt, align=left},
        ptitle/.style={anchor=north west, font=\footnotesize\bfseries, inner sep=0pt},
        note/.style={font=\tiny, text=black!75, align=center, inner sep=0.5pt},
        plus/.style={draw, circle, fill=white, inner sep=0pt, minimum size=3.2mm},
        arr/.style={->, draw=black!80},
        field/.style={draw=black!55, line width=0.3pt, top color=blue!40, bottom color=blue!40, middle color=red!40},
        pics/fieldstack/.style n args={3}{code={
            \foreach \j in {#1,...,0} {
                \draw[field] ($(\j*0.8,\j*0.8)+(-#2/2,-#3/2)$) rectangle ++(#2,#3);
            }
        }},
        pics/tokens/.style n args={2}{code={
            \foreach \j in {#1,...,0} {
                \begin{scope}[shift={(\j*0.7,\j*0.7)}]
                    \fill[#2!22, draw=#2!60!black, line width=0.25pt] (-3,-3) rectangle (3,3);
                    \draw[#2!60!black, line width=0.12pt, step=0.75] (-3,-3) grid (3,3);
                \end{scope}
            }
        }},
    ]
    % ===================================================================================== (a) two-stage pipeline
    \node[ptitle] at (0,0) {(a) Upstream model};
    \draw[region, fill=black!2] (16,-4) rectangle (112.5,-62);
    \node[rtitle] at (17.5,-5.2) {Trained in Stages I--III (panel d), then frozen at the selected checkpoint (panel e)};
    \draw[region, fill=teal!3] (115.5,-4) rectangle (164.8,-62);
    \node[rtitle] at (117,-5.2) {Export to the decoders};

    % ---- inference path of the upstream model
    \pic at (7,-19) {fieldstack={3}{12}{7}};
    \node at (7.8,-11.2) {History $\mathcal{X}_t$};
    \node[note] at (6.6,-26.4) {$L=90$ days\\$4{\times}32{\times}64$};
    \node[enc, minimum width=13mm, minimum height=12mm] (E) at (26,-19) {Context\\encoder $E_{\theta}$\\[-1pt]{\tiny $4{\times}8$ patches}};
    \pic at (39,-19.3) {tokens={2}{violet}};
    \node[note] at (39.7,-26.2) {$\mathcal{Z}_t$, tokens\\$64{\times}192$};
    \node[plus] (p1) at (47,-19) {$+$};
    \node (et) at (47,-11.3) {$\mathbf{e}^{\mathrm{time}}$};
    \node[tmp, minimum width=13mm, minimum height=12mm] (T) at (56.5,-19) {Temporal\\context $T_{\eta}$\\[-1pt]{\tiny GRU per token}};
    \node[pred, minimum width=14mm, minimum height=12mm] (P) at (74.8,-19) {Latent\\predictor $P_{\phi}$};
    \node (ck) at (74.8,-10.7) {$\mathbf{c}_{t+k}$};
    \pic at (87.5,-19.3) {tokens={2}{violet}};
    \node[font=\scriptsize, anchor=west, inner sep=0.8pt] at (89.3,-26.6) {$\widehat{\mathcal{Z}}_t$};
    \node[enc, minimum width=14mm, minimum height=12mm] (D) at (102.5,-19) {Lightweight\\decoder $D_{\psi}$\\[1pt]$D^{Y}_{\psi}\,\big|\,D^{S}_{\psi}$};
    \draw[arr] (13.2,-19) -- (E.west);
    \draw[arr] (E.east) -- (35.2,-19);
    \draw[arr] (43.5,-19) -- (p1.west);
    \draw[arr] (et) -- (p1.north);
    \draw[arr] (p1.east) -- (T.west);
    \draw[arr] (T.east) -- node[above, inner sep=1pt] {$\mathbf{H}_t$} (P.west);
    \draw[arr] (ck) -- (P.north);
    \draw[arr] (P.east) -- (83.7,-19);
    \draw[arr] (92,-19) -- (D.west);
    \draw[arr, rounded corners=1.5pt] ($(P.south east)+(-2.5,0)$) -- ++(0,-3)
        -| node[pos=0.25, below, inner sep=0.8pt, font=\tiny] {recursive, $k=1,\dots,K$} ($(P.south west)+(2.5,0)$);

    % ---- training branch
    \pic at (7,-40) {fieldstack={3}{12}{7}};
    \node at (7.8,-32.2) {Future $\mathcal{Y}_t$};
    \node[note] at (7,-47.2) {training only};
    \node[tgt, minimum width=13mm] (Et) at (26,-40) {Target\\encoder $E_{\bar{\theta}}$};
    \draw[arr, densely dashed, green!40!black] (E.south) -- node[right, inner sep=1pt, font=\tiny] {EMA of $\theta$} (Et.north);
    \pic at (39,-40.3) {tokens={2}{green}};
    \node[note] at (39.7,-46.6) {$\mathbf{Z}^{*}_{t+1:t+K}$};
    \draw[arr] (13.2,-40) -- (Et.west);
    \draw[arr] (Et.east) -- (35.2,-40);
    \node[lss, minimum width=17mm] (LJ) at (85.5,-40) {$\mathcal{L}_{\mathrm{JEPA}}$, $\mathcal{L}_{\mathrm{MH}}$};
    \draw[arr, densely dashed] (43.5,-40) -- node[above, inner sep=1pt] {stop-gradient} (LJ.west);
    \draw[arr] (88.2,-23.4) -- (88.2,-40 |- LJ.north);
    \node[lss, minimum width=16mm] (LP) at (103.5,-40) {$\mathcal{L}_{\mathrm{data}}$, $\mathcal{L}_{\mathrm{season}}$\\$\mathcal{L}_{\mathrm{temp}}$, $\mathcal{L}_{\mathrm{spat}}$\\$\mathcal{L}_{\mathrm{couple}}$};
    \draw[arr] (D.south) -- node[right, inner sep=1pt, font=\tiny] {$\widehat{\mathbf{U}}$, $\widehat{S}$} (D.south |- LP.north);
    \node[lss, minimum width=92mm] (LT) at (64.25,-55.6) {%
        $\mathcal{L}_{\mathrm{total}}
        =\mathcal{L}_{\mathrm{JEPA}}
        +\lambda_d\bigl(\mathcal{L}_{\mathrm{data}}+\lambda_{\mathrm{season}}\mathcal{L}_{\mathrm{season}}\bigr)
        +\lambda_t\mathcal{L}_{\mathrm{temp}}
        +\lambda_s\mathcal{L}_{\mathrm{spat}}$\\
        $+\lambda_{st}\mathcal{L}_{\mathrm{couple}}
        +\lambda_{\mathrm{MH}}\mathcal{L}_{\mathrm{MH}}$\\[1pt]
        {\tiny latent terms against the EMA targets; data and physics terms on the decoded fields (panel c)}};
    \draw[arr] (LJ.south) -- (LJ.south |- LT.north);
    \draw[arr] (LP.south) -- (LP.south |- LT.north);

    % ---- what the frozen model exports
    \node[store, font=\tiny] (st) at (125.5,-19) {stored once\\per forecast\\[1pt]$\widetilde{\mathbf{Z}}_{t+1:t+30}$\\[1pt]$\widehat{\mathbf{S}}_{t+1:t+30}$};
    \draw[arr, rounded corners=1.5pt] (88.2,-14.6) -- (88.2,-10.4) -- (114,-10.4) |- ($(st.west)+(0,2.5)$);
    \draw[arr, rounded corners=1pt] (D.east) -- (112.8,-19) |- ($(st.west)+(0,-2.5)$);
    \node[font=\tiny, text=black!75, anchor=south] at (101,-10.3) {latent rollout};
    \node[font=\tiny, text=black!75, anchor=north] at (114.4,-21.7) {$\widehat{S}$};
    \node[flw, minimum width=21mm, minimum height=13mm] (F) at (150.5,-19) {Decoders:\\D0 and Block-Flow\\[-1pt]{\tiny Figures~\ref{fig:blockflow} and~\ref{fig:variants}}};
    \draw[arr] (st.east) -- (F.west);
    \node[note, align=left, anchor=north west] at (117.3,-30.5) {%
        The 30-day latent rollout and the seasonal fields\\
        are computed once per forecast with the frozen\\
        model. Every decoder is trained and evaluated on\\
        these stored quantities, so that differences between\\
        decoders cannot come from the latent forecast.\\[2pt]
        Each decoder: 10{,}000 steps, validated every 500\\
        steps; the best EMA checkpoint is kept.\\[2pt]
        Every decoder outputs $\widehat{A}/\sigma_A$, $\widehat{u}'$ and $\widehat{v}'$;\\
        $\widehat{T}=\mu+\widehat{S}+\widehat{A}$.};

    % ===================================================================================== (b) latent predictor
    % Spacing: every arrow between two nodes is at least 3.2 mm long (arrow tip 1.5 mm); the two segments that
    % carry the start of a residual connection are 5.6 mm long.
    \begin{scope}[shift={(0,-66)}, pb/.style={draw, rounded corners=1pt, align=center, fill=white,
        inner xsep=0.85mm, inner ysep=0.8mm, minimum height=6mm}, pplus/.style={plus, minimum size=3.4mm}]
    \node[ptitle] at (0,0) {(b) Latent predictor $P_{\phi}$};
    \pic at (3,-17) {tokens={0}{violet}};
    \node[note, anchor=north west] at (0,-21.2) {$\widehat{\mathbf{Z}}_{t+k-1}$};
    \node[pplus] (q0) at (11.1,-17) {$+$};
    \node (cq) at (11.1,-8.8) {$\mathbf{c}_{t+k}$};
    \draw[arr] (6.2,-17) -- (q0.west);
    \draw[arr] (cq) -- (q0.north);
    \draw[draw=violet!60!black, fill=violet!5, rounded corners=2pt] (14.2,-10.2) rectangle (71.0,-24.6);
    \node[anchor=south east, font=\tiny, inner sep=0.6pt] at (70.7,-24.3) {$\times N_b=4$};
    \node[pb, minimum width=5mm] (n1) at (20.9,-17) {LN};
    \node[pb, minimum width=8.8mm, fill=violet!14] (a1) at (31.0,-17) {MHSA};
    \node[pplus] (r1) at (40.3,-17) {$+$};
    \node[pb, minimum width=5mm] (n2) at (50.1,-17) {LN};
    \node[pb, minimum width=6.8mm, fill=violet!14] (m1) at (59.4,-17) {MLP};
    \node[pplus] (r2) at (67.7,-17) {$+$};
    \node[pb, minimum width=5mm] (n3) at (77.0,-17) {LN};
    \draw[arr] (q0.east) -- (n1.west);
    \draw[arr] (n1.east) -- (a1.west);
    \draw[arr] (a1.east) -- (r1.west);
    \draw[arr] (r1.east) -- (n2.west);
    \draw[arr] (n2.east) -- (m1.west);
    \draw[arr] (m1.east) -- (r2.west);
    \draw[arr] (r2.east) -- (n3.west);
    \fill[black!80] (15.5,-17) circle (0.3);
    \fill[black!80] (44.7,-17) circle (0.3);
    \draw[arr, rounded corners=1pt] (15.5,-17) -- (15.5,-12.3) -| (r1.north);
    \draw[arr, rounded corners=1pt] (44.7,-17) -- (44.7,-12.3) -| (r2.north);
    \pic at (85.9,-17) {tokens={0}{violet}};
    \node[note] at (85.9,-22.4) {$\widehat{\mathbf{Z}}_{t+k}$};
    \draw[arr] (n3.east) -- (82.7,-17);
    \draw[arr, densely dashed, rounded corners=1.5pt] (85.9,-24.4) -- (85.9,-28.2)
        -| node[pos=0.25, below, inner sep=0.8pt, font=\tiny] {next day, $k\leftarrow k+1$} (3,-24.7);
    \node[note, anchor=north west, align=left] at (0,-32.0) {%
        Pre-norm Transformer blocks over the $N=64$ tokens; six heads,\\
        feed-forward expansion two. The calendar embedding $\mathbf{c}_{t+k}$ of the\\
        target day is added to all tokens; no future observation enters.};
    \end{scope}

    % ===================================================================================== (c) physics-informed terms
    % Long residuals take two lines, so that the panel fits to the right of the wider panel (b).
    \begin{scope}[shift={(91.5,-66)}]
    \node[ptitle] at (0,0) {(c) Physics-informed terms in physical units};
    \node[anchor=north west, inner sep=0pt] (ctab) at (0,-4.4) {%
        \renewcommand{\arraystretch}{1.12}\setlength{\tabcolsep}{1.5pt}%
        \def\pjtwo#1#2{{\renewcommand{\arraystretch}{1.22}\begin{tabular}[c]{@{}l@{}}#1\\#2\end{tabular}}}%
        \begin{tabular}{@{}l l c c c@{}}
            & & \multicolumn{3}{c}{weight in the objective of} \\[-1pt]
            & Residual or loss & upstream & D0 & flow$^{*}$ \\
            \hline
            \colorbox{violet!12}{\strut Temporal}
                & \pjtwo{$\mathcal{R}_t=\partial_t^{2}\widehat{S}+\omega^{2}\widehat{S}$,}{$\omega=2\pi/P$}
                & $\lambda_t=0.01$ & -- & -- \\[1pt]
            \colorbox{blue!10}{\strut Spatial}
                & \pjtwo{$\|\nabla_h\widehat{\mathbf{U}}-\nabla_h\mathbf{U}\|_A^2$}{$\enspace+\beta_{\mathrm{lap}}\|\Delta_{\mathbb{S}^2}\widehat{\mathbf{U}}-\Delta_{\mathbb{S}^2}\mathbf{U}\|_A^2$}
                & $\lambda_s=0.1$ & $0.1$ & $0.02$ \\[1pt]
            \colorbox{green!12}{\strut Coupled}
                & \pjtwo{$\mathcal{R}_{st}=\partial_t\widehat{T}+\widehat{\mathbf{v}}\cdot\nabla_h\widehat{T}$}{$\enspace-\kappa\Delta_{\mathbb{S}^2}\widehat{T}-Q$}
                & $\lambda_{st}=0.05$ & $0.05$ & $0.02$ \\[1pt]
            \hline
        \end{tabular}};
    \node[note, anchor=north west, align=left] at ($(ctab.south west)+(0,-1.6)$) {%
        The temporal term acts on the seasonal branch $\widehat{S}$, which every decoder reuses frozen.\\
        Upstream weights are the maxima reached by the schedule of panel (d). $^{*}$At $\rho=1$.\\
        $Q=q_0+q_1\sin\omega t+q_2\cos\omega t-A/\tau_r$ is fitted on the training years.\\
        On ERA5 the fitted prior explains $\mathrm{EV}=-0.91$ of the variance of the\\
        de-seasonalized tendency, so $\mathcal{L}_{\mathrm{couple}}$ acts as a regularizer there (Section~\ref{subsubsec:coupled_fit}).};
    \end{scope}

    % ===================================================================================== (d) training schedule
    \begin{scope}[shift={(0,-115.5)}]
    \node[ptitle] at (0,0) {(d) Progressive training and checkpoint selection};
    % weights, each normalized to its maximum
    \node[font=\tiny, anchor=west, text=black!75, inner sep=0pt] at (4,-5.4) {loss weights, each relative to its maximum};
    \draw[violet!60!black, line width=0.6pt, densely dotted] (4,-8.6) -- (34,-8.6);
    \draw[violet!60!black, line width=0.6pt] (34,-8.6) -- (49,-5.2) -- (104,-5.2);
    \draw[green!40!black, line width=0.6pt, densely dotted] (4,-9.2) -- (69,-9.2);
    \draw[green!40!black, line width=0.6pt] (69,-9.2) -- (84,-6.4) -- (104,-6.4);
    \node[font=\tiny, anchor=west, text=violet!60!black] at (104.4,-5.0) {$\lambda_t,\lambda_s$};
    \node[font=\tiny, anchor=west, text=green!40!black] at (104.4,-7.2) {$\lambda_{st}$};
    % stages
    \draw[fill=blue!8,    draw=blue!55!black]   (4,-10.4) rectangle (34,-22.4);
    \draw[fill=orange!10, draw=orange!65!black] (34,-10.4) rectangle (69,-22.4);
    \draw[fill=green!10,  draw=green!40!black]  (69,-10.4) rectangle (104,-22.4);
    \node[align=center] at (19,-16.4)  {\textbf{Stage I}\\$\mathcal{L}_{\mathrm{JEPA}}+\lambda_d\mathcal{L}_{\mathrm{data}}$\\$K=15$ days};
    \node[align=center] at (51.5,-16.4) {\textbf{Stage II}\\$+\lambda_t\mathcal{L}_{\mathrm{temp}}+\lambda_s\mathcal{L}_{\mathrm{spat}}$\\$K=30$ days};
    \node[align=center] at (86.5,-16.4) {\textbf{Stage III}\\$+\lambda_{st}\mathcal{L}_{\mathrm{couple}}+\lambda_{\mathrm{MH}}\mathcal{L}_{\mathrm{MH}}$\\$K=30$ days};
    % step axis with the validation checks
    \draw[black!70] (4,-23.8) -- (104,-23.8);
    \foreach \s in {300,600,...,3900} { \draw[black!60] ({4+\s/40},-23.8) -- ++(0,-0.9); }
    \foreach \s in {2700,3000,...,3900} { \draw[fill=white, draw=green!40!black] ({4+\s/40},-23.8) circle (0.65); }
    \draw[fill=white, draw=green!40!black] (104,-23.8) circle (0.65);
    \foreach \s/\t in {0/0, 1200/{1{,}200}, 2600/{2{,}600}, 4000/{4{,}000}} { \node[font=\tiny, anchor=north] at ({4+\s/40},-24.8) {\t}; }
    \node[note, anchor=north west, align=left] at (4,-27.6) {%
        Optimization steps. Ticks: validation data loss every 300 steps (977 windows, 30 lead days); circles: candidates.\\
        The Stage~III check or final step with the lowest value is kept; the budget of 4{,}000 steps was chosen by the same loss.\\
        $K$: rollout length. $\mathcal{L}_{\mathrm{MH}}$ supervises the latent state at leads of 1, 7, 15 and 30 days.};
    % ===================================================================================== (e) validation loss
    \node[ptitle] at (112,0) {(e) Selection on the validation years};
    \begin{axis}[pjplot, at={(122mm,-27mm)}, anchor=south west, width=41mm, height=20mm,
        xmin=500, xmax=4100, xtick={1200,2600,4000}, xticklabels={1{,}200, 2{,}600, 4{,}000},
        ymin=0.897, ymax=0.957, ytick={0.90,0.92,0.94},
        yticklabel style={/pgf/number format/fixed, /pgf/number format/precision=2, /pgf/number format/fixed zerofill},
        tick label style={font=\tiny}, every axis plot/.append style={line width=0.6pt}]
        \fill[green!40!black, fill opacity=0.07] (axis cs:2600,0.897) rectangle (axis cs:4100,0.957);
        \addplot[black!45, densely dashed] coordinates {(600,0.9523) (900,0.9311) (1200,0.9286) (1500,0.9217) (1800,0.9212) (2100,0.9195) (2400,0.9142) (2700,0.9111) (3000,0.9084) (3300,0.9059) (3600,0.9041) (3900,0.9020) (3999,0.9012)};
        \addplot[cDii] coordinates {(600,0.9463) (900,0.9258) (1200,0.9294) (1500,0.9171) (1800,0.9089) (2100,0.9158) (2400,0.9053) (2700,0.9058) (3000,0.9056) (3300,0.9060) (3600,0.9022) (3900,0.9029) (3999,0.9040)};
        \addplot[cDii!60] coordinates {(600,0.9487) (900,0.9203) (1200,0.9151) (1500,0.9134) (1800,0.9101) (2100,0.9074) (2400,0.9084) (2700,0.9040) (3000,0.9037) (3300,0.9018) (3600,0.9019) (3900,0.9035) (3999,0.9023)};
        \addplot[cConly] coordinates {(600,0.9331) (900,0.9302) (1200,0.9333) (1500,0.9085) (1800,0.9116) (2100,0.9156) (2400,0.9035) (2700,0.9092) (3000,0.9054) (3300,0.9020) (3600,0.9026) (3900,0.9015) (3999,0.9017)};
        \addplot[only marks, mark=*, mark size=1.5pt, green!40!black] coordinates {(3600,0.9022) (3300,0.9018) (3900,0.9015)};
        \node[font=\tiny, text=cDii, anchor=west, inner sep=0.5pt] at (axis cs:1500,0.9515) {validation, three seeds};
        \node[font=\tiny, text=black!55, anchor=west, inner sep=0.5pt] at (axis cs:1500,0.9435) {training windows};
        \node[font=\tiny, text=green!40!black, anchor=west, inner sep=0.5pt] at (axis cs:1500,0.9355) {$\bullet$ selected};
    \end{axis}
    \node[note, anchor=north west, align=left] at (112,-29.6) {%
        Data loss $\mathcal{L}_{\mathrm{data}}$ against the optimization step;\\
        shaded: Stage~III, from which checkpoints are taken.};
    \end{scope}
    \end{tikzpicture}
    \caption{
    The upstream model of PINT-JEPA and its training as implemented
    (Stage~1 of Figure~\ref{fig:overview}).
    (a) The model encodes each of the $L$ past
    days into $N$ latent tokens, adds a calendar embedding, aggregates the
    history with the temporal context module, and rolls the latent state
    forward with the predictor. The EMA target encoder provides the targets of
    the latent losses (lower branch, training only), and the lightweight
    decoder, whose seasonal branch $D^{S}_{\psi}$ outputs $\widehat{S}$,
    provides the physical fields for the data and physics terms. After
    training, the model is frozen, and its latent rollout and $\widehat{S}$
    are stored for the decoders of Section~\ref{sec:blockflow}.
    (b) One step of the recursive latent predictor.
    (c) Temporal, spatial and coupled physics-informed terms, with the
    weights with which they enter the objectives of the upstream model, of
    D0 and of the flow decoders, where they act on generated samples at
    flow time $\rho=1$ (Section~\ref{subsec:bf_physics}).
    (d) The progressive training schedule, in which
    the weights of the physics terms are ramped linearly over 600 steps, and
    the validation checks from which the checkpoint is selected
    (Section~\ref{subsec:training_strategy}).
    (e) The data loss at these checks on the 977 validation windows for the
    three seeds and on 512 training windows (mean over the seeds). The dots
    mark the selected checkpoints, at steps 3{,}600, 3{,}300 and 3{,}900.
    The training budget and all checkpoints were chosen on the validation
    years 2016--2018, and the test years 2019--2022 were scored with the
    same settings (Section~\ref{subsubsec:prod_protocol}).
    }
    \label{fig:pint_jepa}
\end{figure}

\subsection{Overview of PINT-JEPA}
\label{subsec:overview}

We propose \textbf{PINT-JEPA}, a spatiotemporal
physics-informed predictive learning framework that
extends Physics-Informed Neural Time Series Models
(PINT) \citep{park2025pint} through Joint-Embedding
Predictive Architectures (JEPA)
\citep{lecun2022path,assran2023ijepa,bardes2024vjepa}.

The central objective of PINT-JEPA is to generalize
physics-informed temporal forecasting from
one-dimensional time series to spatially distributed
physical fields while maintaining the computational
advantages of latent predictive learning.

As illustrated in Figure~\ref{fig:pint_jepa}(a),
the proposed framework consists of five principal
components:

\begin{enumerate}
    \item A spatial context encoder that transforms
    high-dimensional physical observations into
    spatially structured latent representations.

    \item A temporal context module that captures
    historical dependencies and seasonal information.

    \item A JEPA-based latent predictor that models
    the future evolution of physical representations.

    \item An EMA target encoder that provides
    supervisory representations of future observations.

    \item A lightweight physical-state decoder that
    maps latent predictions into interpretable
    physical variables.
\end{enumerate}

Unlike conventional observation-space forecasting,
PINT-JEPA performs predictive dynamics primarily
within a latent representation space.

Physical-state decoding provides a bridge between
abstract latent representations and scientifically
interpretable physical quantities, enabling explicit
physical regularization without imposing potentially
unjustified governing equations directly on arbitrary
latent dimensions.

The framework further incorporates three complementary
forms of physics-informed learning, as illustrated in
Figure~\ref{fig:pint_jepa}(c): temporal periodicity,
spatial structural consistency, and coupled
spatiotemporal dynamics.

These components are integrated through a progressive
training strategy illustrated in
Figure~\ref{fig:pint_jepa}(d).

\paragraph{Two-Stage Pipeline.}
The implementation separates the framework into two stages, which are
shown in the overview of Figure~\ref{fig:overview}. The
\emph{upstream} model, which consists of the five components above, is trained
with the objective of Section~\ref{subsec:optimization} and then frozen. Its
recursive latent rollout and the output of its seasonal decoder branch are
exported once, and all decoders of Section~\ref{sec:blockflow}---a
capacity-matched deterministic decoder and the Block-Flow ensemble
decoders---are trained and evaluated on these frozen quantities. Differences
between decoders can therefore not be caused by differences in the latent
forecast. Paragraphs headed ``Implemented Configuration'' state how a
component is realized in the code of this version; the values refer to the
configuration used for the ERA5 experiments, which is summarized in
Table~\ref{tab:implementation} of Appendix~\ref{app:implementation}.

% ==================================================
\subsection{Problem Formulation}
\label{subsec:problem_formulation}

Let $\Omega$ denote a spatial domain and let

\begin{equation}
    \mathbf{u}(\mathbf{x},t)
    =
    \left[
        u_1(\mathbf{x},t),
        \ldots,
        u_C(\mathbf{x},t)
    \right]^{\top}
\end{equation}

represent a multivariate physical field, where
$\mathbf{x}\in\Omega$ denotes a spatial coordinate,
$t$ denotes time, and $C$ represents the number
of physical variables.

For discretized observations on a two-dimensional
spatial grid, the physical field at time $t$ is
represented as

\begin{equation}
    \mathbf{U}_t
    \in
    \mathbb{R}^{C \times H \times W},
\end{equation}

where $H$ and $W$ denote the spatial dimensions.

Given a historical observation sequence of length $L$,

\begin{equation}
    \mathcal{X}_t
    =
    \left\{
        \mathbf{U}_{t-L+1},
        \ldots,
        \mathbf{U}_t
    \right\},
\end{equation}

the objective is to estimate future physical fields
over a forecasting horizon $K$:

\begin{equation}
    \widehat{\mathcal{Y}}_t
    =
    \left\{
        \widehat{\mathbf{U}}_{t+1},
        \ldots,
        \widehat{\mathbf{U}}_{t+K}
    \right\}.
\end{equation}

The corresponding ground-truth sequence is

\begin{equation}
    \mathcal{Y}_t
    =
    \left\{
        \mathbf{U}_{t+1},
        \ldots,
        \mathbf{U}_{t+K}
    \right\}.
\end{equation}

Conventional forecasting architectures directly
approximate the mapping

\begin{equation}
    f_{\Theta}:
    \mathbb{R}^{L \times C \times H \times W}
    \rightarrow
    \mathbb{R}^{K \times C \times H \times W}.
\end{equation}

In contrast, PINT-JEPA decomposes this mapping
into spatial representation learning, temporal
context modeling, latent prediction, and
physical-state decoding:

\begin{equation}
\label{eq:pint_jepa_pipeline}
    \mathcal{X}_t
    \xrightarrow{E_{\theta}}
    \mathcal{Z}_t
    \xrightarrow{T_{\eta}}
    \mathbf{H}_t
    \xrightarrow{P_{\phi}}
    \widehat{\mathcal{Z}}_t
    \xrightarrow{D_{\psi}}
    \widehat{\mathcal{Y}}_t,
\end{equation}

where $E_{\theta}$, $T_{\eta}$, $P_{\phi}$,
and $D_{\psi}$ denote the spatial encoder,
temporal context module, latent predictor,
and physical-state decoder, respectively.

The learning objective is to minimize forecasting
errors while encouraging the predicted physical
fields to preserve scientifically meaningful
spatial and temporal relationships.

In the implemented two-stage pipeline the decoder $D_{\psi}$ of
Equation~\eqref{eq:pint_jepa_pipeline} is the lightweight decoder that is
trained jointly with the upstream model. After training, the upstream model is
frozen, and a second family of decoders maps the frozen latent rollout
$\widehat{\mathcal{Z}}_t$ and the frozen seasonal fields
$\widehat{\mathcal{S}}_t$ to an ensemble of $M$ forecasts,

\begin{equation}
\label{eq:two_stage}
    \left(
        \widehat{\mathcal{Z}}_t,
        \widehat{\mathcal{S}}_t
    \right)
    \xrightarrow{G_{\vartheta}}
    \left\{
        \widehat{\mathcal{Y}}_t^{(m)}
    \right\}_{m=1}^{M},
\end{equation}

where $G_{\vartheta}$ denotes one of the decoders of
Section~\ref{sec:blockflow}, with $M=1$ for the deterministic decoder.

% ==================================================
\subsection{Spatiotemporal Representation Learning}
\label{subsec:representation_learning}

\subsubsection{Spatial Context Encoder}

Scientific observations frequently exhibit spatial
redundancy, heterogeneous local structures, and
interactions across multiple spatial scales.

As illustrated in Figure~\ref{fig:pint_jepa}(a),
the spatial context encoder transforms each
historical physical field into a structured
latent representation:

\begin{equation}
    \mathbf{Z}_t
    =
    E_{\theta}(\mathbf{U}_t),
\end{equation}

where

\begin{equation}
    \mathbf{Z}_t
    \in
    \mathbb{R}^{N \times D}.
\end{equation}

Here, $N$ denotes the number of spatial latent
tokens and $D$ denotes the latent dimensionality.

For a patch-based implementation, each physical
field is partitioned into non-overlapping patches:

\begin{equation}
    \mathbf{U}_t
    =
    \left\{
        \mathbf{p}_{t,1},
        \ldots,
        \mathbf{p}_{t,N}
    \right\}.
\end{equation}

Given a patch size of $p_h\times p_w$,

\begin{equation}
    N
    =
    \frac{H}{p_h}
    \frac{W}{p_w},
\end{equation}

assuming that the spatial dimensions are divisible
by the corresponding patch sizes.

Each patch is projected into the latent space:

\begin{equation}
    \mathbf{z}_{t,i}
    =
    W_e
    \operatorname{vec}(\mathbf{p}_{t,i})
    +
    \mathbf{e}_{i}^{\mathrm{space}},
\end{equation}

where $W_e$ denotes a learnable projection matrix
and $\mathbf{e}_{i}^{\mathrm{space}}$ represents
a spatial positional embedding.

For geographically distributed observations,
the positional embedding may incorporate
latitude and longitude information:

\begin{equation}
    \mathbf{e}_{i}^{\mathrm{space}}
    =
    W_s
    \begin{bmatrix}
        \sin\varphi_i \\
        \cos\varphi_i \\
        \sin\ell_i \\
        \cos\ell_i
    \end{bmatrix},
\end{equation}

where $\varphi_i$ and $\ell_i$ denote the
latitude and longitude of spatial token $i$.

The resulting representation preserves spatial
organization rather than compressing the entire
physical field into a single global vector.

This design enables the latent predictor to
model both localized interactions and
long-range spatial dependencies.

\paragraph{Implemented Configuration.}
Each input frame has four standardized channels: the temperature
$(T-\mu_T)/\sigma_T$, the non-seasonal temperature anomaly $A/\sigma_A$, and
the two wind anomalies $u'$ and $v'$
(Section~\ref{subsec:data_normalization}). Patches cover
$p_h\times p_w=4\times 8$ grid cells, i.e., $22.5^{\circ}$ of latitude by
$45^{\circ}$ of longitude, which gives $N=8\times 8=64$ tokens of dimension
$D=192$. The projection $W_e$ is a strided convolution, the positional
embedding uses the latitude and longitude of the patch centers, and the
embedded tokens pass through one residual multilayer perceptron and a layer
normalization.

\subsubsection{Temporal Context Modeling}

Given a historical sequence of spatial
representations,

\begin{equation}
    \mathcal{Z}_t
    =
    \left\{
        \mathbf{Z}_{t-L+1},
        \ldots,
        \mathbf{Z}_t
    \right\},
\end{equation}

the temporal context module aggregates historical
information into a predictive context:

\begin{equation}
    \mathbf{H}_t
    =
    T_{\eta}(\mathcal{Z}_t).
\end{equation}

To incorporate seasonal information, we introduce
a periodic temporal embedding:

\begin{equation}
    \mathbf{e}_{t}^{\mathrm{time}}
    =
    W_t
    \begin{bmatrix}
        \sin(2\pi t/P) \\
        \cos(2\pi t/P)
    \end{bmatrix},
\end{equation}

where $P$ denotes a characteristic physical period.

For annual temperature variability, $P$ is
approximately 365.25 days.

The spatial latent representation is augmented
with temporal information:

\begin{equation}
    \widetilde{\mathbf{Z}}_t
    =
    \mathbf{Z}_t
    +
    \mathbf{e}_{t}^{\mathrm{time}},
\end{equation}

where the temporal embedding is broadcast
across spatial tokens.

Accordingly, the temporal context becomes

\begin{equation}
    \mathbf{H}_t
    =
    T_{\eta}
    \left(
        \widetilde{\mathbf{Z}}_{t-L+1},
        \ldots,
        \widetilde{\mathbf{Z}}_t
    \right).
\end{equation}

The temporal module can be implemented using
a lightweight recurrent network or a temporal
attention mechanism.

Calendar information provides an explicit
representation of seasonal phase without
requiring access to future physical observations.

\paragraph{Implemented Configuration.}
The temporal module is a gated recurrent unit (GRU) \citep{cho2014gru} that is
applied along the $L$ context days separately for every spatial token, with
weights shared across tokens. Let $\mathbf{g}_{t,i}$ denote the final hidden
state of the GRU for token $i$ and
$\overline{\mathbf{z}}_{t,i}=\frac{1}{L}\sum_{j=0}^{L-1}\widetilde{\mathbf{z}}_{t-j,i}$
the temporal mean of the augmented tokens. The context token is

\begin{equation}
\label{eq:context_token}
    \mathbf{h}_{t,i}
    =
    \mathbf{z}_{t,i}
    +
    W_m
    \begin{bmatrix}
        \mathbf{g}_{t,i} \\
        \overline{\mathbf{z}}_{t,i}
    \end{bmatrix},
\end{equation}

and $\mathbf{H}_t$ is obtained by applying one Transformer block of the form
used in the latent predictor (Section~\ref{subsec:jepa}), followed by a layer
normalization, to the tokens $\{\mathbf{h}_{t,i}\}_{i=1}^{N}$. The day index
$t$ of the periodic embedding counts days from the start of the record, and
the phase $2\pi t/P$ with $P=365.25$~days is evaluated in double precision.

% ==================================================
\subsection{Joint-Embedding Predictive Architecture}
\label{subsec:jepa}

\subsubsection{Latent Future-State Prediction}

Following the JEPA paradigm
\citep{lecun2022path,assran2023ijepa,bardes2024vjepa},
PINT-JEPA predicts future physical representations
directly in the latent space.

The initial latent state is obtained from the
historical context:

\begin{equation}
    \widehat{\mathbf{Z}}_t
    =
    \mathbf{H}_t.
\end{equation}

Future latent states are recursively predicted as

\begin{equation}
\label{eq:latent_prediction}
    \widehat{\mathbf{Z}}_{t+k}
    =
    P_{\phi}
    \left(
        \widehat{\mathbf{Z}}_{t+k-1},
        \mathbf{c}_{t+k}
    \right),
\end{equation}

where $\mathbf{c}_{t+k}$ denotes known temporal
conditioning information, such as calendar
embeddings or prescribed external forcing.

The recursive formulation enables extended
forecasting without repeatedly reconstructing
and re-encoding intermediate physical fields.

The complete predicted latent sequence is

\begin{equation}
    \widehat{\mathcal{Z}}_t
    =
    \left\{
        \widehat{\mathbf{Z}}_{t+1},
        \ldots,
        \widehat{\mathbf{Z}}_{t+K}
    \right\}.
\end{equation}

\subsubsection{Attention-Based Latent Predictor}

As illustrated in Figure~\ref{fig:pint_jepa}(b),
the latent predictor is formulated using
lightweight Transformer blocks.

Given a latent input $\mathbf{V}^{(0)}$, the
$l$-th predictor block is defined as

\begin{equation}
    \mathbf{A}^{(l)}
    =
    \mathbf{V}^{(l-1)}
    +
    \operatorname{MHSA}
    \left(
        \operatorname{LN}
        (\mathbf{V}^{(l-1)})
    \right),
\end{equation}

followed by a feed-forward transformation:

\begin{equation}
    \mathbf{V}^{(l)}
    =
    \mathbf{A}^{(l)}
    +
    \operatorname{MLP}
    \left(
        \operatorname{LN}
        (\mathbf{A}^{(l)})
    \right),
\end{equation}

where $\operatorname{MHSA}$ denotes multi-head
self-attention, $\operatorname{LN}$ denotes
layer normalization, and $\operatorname{MLP}$
denotes a multilayer perceptron.

For a single attention head, the attention
operation is expressed as

\begin{equation}
    \operatorname{Attention}
    (\mathbf{Q},\mathbf{K},\mathbf{V})
    =
    \operatorname{softmax}
    \left(
        \frac{\mathbf{Q}\mathbf{K}^{\top}}
        {\sqrt{d_h}}
    \right)
    \mathbf{V},
\end{equation}

where $d_h$ denotes the dimensionality of
an individual attention head.

The predictor consists of $N_b$ stacked
attention blocks:

\begin{equation}
    P_{\phi}
    =
    B_{N_b}
    \circ
    \cdots
    \circ
    B_2
    \circ
    B_1.
\end{equation}

By performing attention over spatial latent
tokens, the predictor can represent interactions
among geographically separated regions.

The use of compact spatial representations
is intended to reduce the computational
requirements associated with attention over
high-resolution physical observations.

\paragraph{Implemented Configuration.}
The conditioning $\mathbf{c}_{t+k}$ is the periodic calendar embedding of the
target day $t+k$, which is added to all tokens before the first block; no
future observation enters the rollout. The predictor has $N_b=4$ pre-norm
blocks with six attention heads, a feed-forward expansion factor of two, and
a final layer normalization, and it attends over the $N=64$ spatial tokens.

\subsubsection{EMA Target Encoder}

A target encoder provides supervisory
representations of future physical observations,
as illustrated by the lower training branch
in Figure~\ref{fig:pint_jepa}(a).

The target representation is defined as

\begin{equation}
    \mathbf{Z}_{t+k}^{*}
    =
    \operatorname{sg}
    \left(
        E_{\bar{\theta}}
        (\mathbf{U}_{t+k})
    \right),
\end{equation}

where $\operatorname{sg}(\cdot)$ denotes
the stop-gradient operation.

The target encoder parameters are updated
using an exponential moving average of
the context encoder parameters:

\begin{equation}
    \bar{\theta}
    \leftarrow
    \tau\bar{\theta}
    +
    (1-\tau)\theta,
\end{equation}

where $\tau\in[0,1)$ denotes the momentum
coefficient.

The target encoder is initialized using
the context encoder parameters:

\begin{equation}
    \bar{\theta}_0
    =
    \theta_0.
\end{equation}

The target encoder is used exclusively
during training and does not require
future observations during inference.

In the implementation the momentum increases linearly from $\tau=0.99$ at the
first optimization step to $\tau=0.999$ at the last one.

\subsubsection{Joint-Embedding Prediction Loss}

The JEPA objective minimizes the discrepancy
between predicted and target representations:

\begin{equation}
\label{eq:jepa_loss}
    \mathcal{L}_{\mathrm{JEPA}}
    =
    \frac{1}{KND}
    \sum_{k=1}^{K}
    \sum_{i=1}^{N}
    \left\|
        \widehat{\mathbf{z}}_{t+k,i}
        -
        \mathbf{z}_{t+k,i}^{*}
    \right\|_2^2.
\end{equation}

This objective encourages the predictor to
learn future physical representations without
requiring observation-space reconstruction
within the recurrent predictive process.

However, latent prediction alone does not
guarantee physically meaningful forecasts.

PINT-JEPA therefore introduces physical-state
supervision and explicit physics-informed
regularization.

% ==================================================
\subsection{Physical-State Decoding}
\label{subsec:physical_decoding}

Although latent representations provide a
compact description of scientific observations,
individual latent dimensions do not necessarily
correspond to physically interpretable variables.

Consequently, directly imposing differential
equations on arbitrary latent coordinates may
introduce physically unjustified constraints.

To address this limitation, PINT-JEPA
introduces a lightweight physical-state decoder:

\begin{equation}
    \widehat{\mathbf{U}}_{t+k}
    =
    D_{\psi}
    \left(
        \widehat{\mathbf{Z}}_{t+k}
    \right).
\end{equation}

The decoder maps latent predictions into
physical variables required for forecasting
and physics-informed residual evaluation.

\paragraph{Implemented Decoder.}
The lightweight decoder is frame-wise and linear in the tokens. Every token
emits its own patch together with a halo of half a patch on each side, and the
overlapping patches are blended with a triangular partition-of-unity window
that is periodic in longitude. Decoded fields are therefore continuous across
patch edges, which the derivative-based losses of
Section~\ref{subsec:physics_informed} require. The decoder has two branches.
The main branch outputs the standardized non-seasonal temperature anomaly and
the standardized wind anomalies, and a separate seasonal branch
$D^{S}_{\psi}$, a location-specific linear read-out, outputs the seasonal
temperature component:

\begin{equation}
\label{eq:lite_decoder}
    \left(
        \frac{\widehat{A}_{t+k}}{\sigma_A},\;
        \widehat{u}'_{t+k},\;
        \widehat{v}'_{t+k}
    \right)
    =
    D^{Y}_{\psi}
    \left(
        \widehat{\mathbf{Z}}_{t+k}
    \right),
    \qquad
    \widehat{S}_{t+k}
    =
    D^{S}_{\psi}
    \left(
        \widehat{\mathbf{Z}}_{t+k}
    \right).
\end{equation}

Physical fields are reconstructed as

\begin{equation}
\label{eq:reconstruction}
    \widehat{T}_{t+k}
    =
    \mu+\widehat{S}_{t+k}+\widehat{A}_{t+k},
    \qquad
    \widehat{u}_{t+k}
    =
    u^{\mathrm{clim}}_{t+k}+\sigma_u\widehat{u}'_{t+k},
    \qquad
    \widehat{v}_{t+k}
    =
    v^{\mathrm{clim}}_{t+k}+\sigma_v\widehat{v}'_{t+k},
\end{equation}

where $\mu$, $\sigma_A$, $\sigma_u$, $\sigma_v$ and the wind climatology
$(u^{\mathrm{clim}},v^{\mathrm{clim}})$ are estimated from the training period
(Section~\ref{subsec:data_normalization}). This decoder is evaluated in
single precision and has no lead-time input, so it is defined at any lead.

For globally distributed atmospheric
observations, we define area-weighted
spatial coefficients as

\begin{equation}
    a_i
    =
    \frac{\cos(\varphi_i)}
    {\sum_{j=1}^{HW}\cos(\varphi_j)},
\end{equation}

where $\varphi_i$ denotes the latitude
associated with grid cell $i$.

The corresponding weighted squared norm is

\begin{equation}
    \|\mathbf{V}\|_A^2
    =
    \frac{1}{C}
    \sum_{c=1}^{C}
    \sum_{i=1}^{HW}
    a_i V_{c,i}^2.
\end{equation}

The physical-state prediction loss is
defined as

\begin{equation}
\label{eq:data_loss}
    \mathcal{L}_{\mathrm{data}}
    =
    \frac{1}{K}
    \sum_{k=1}^{K}
    \left\|
        \widehat{\mathbf{U}}_{t+k}
        -
        \mathbf{U}_{t+k}
    \right\|_A^2.
\end{equation}

For multivariate observations, each physical
variable is standardized using statistics
estimated exclusively from the training set.

Physical residuals are subsequently evaluated
after transforming predictions back into
their corresponding physical units.

In the implementation $\mathcal{L}_{\mathrm{data}}$ is evaluated on the
standardized variables of Equation~\eqref{eq:lite_decoder}; the temperature
error $(\widehat{T}-T)/\sigma_A$ is thus measured in units of the anomaly
scale $\sigma_A$.

The physical-state objective also discourages
trivial constant latent representations by
requiring predicted embeddings to retain
information about varying physical fields.

Unlike observation-space autoregressive models,
the physical decoder does not participate
in the recursive latent transition itself.

Consequently, decoding can be restricted
to requested forecasting horizons during
inference.

% ==================================================
\subsection{Spatiotemporal Physics-Informed Learning}
\label{subsec:physics_informed}

The central methodological contribution of
PINT-JEPA is the extension of temporal
physics-informed learning to spatially
distributed physical systems.

As illustrated in Figure~\ref{fig:pint_jepa}(c),
the proposed framework incorporates three
complementary regularization objectives:

\begin{equation}
\label{eq:physics_loss}
\begin{aligned}
    \mathcal{L}_{\mathrm{physics}}
    ={}&
    \lambda_t
    \mathcal{L}_{\mathrm{temp}}
    +
    \lambda_s
    \mathcal{L}_{\mathrm{spat}}
    \\
    &+
    \lambda_{st}
    \mathcal{L}_{\mathrm{couple}},
\end{aligned}
\end{equation}

where $\lambda_t$, $\lambda_s$, and
$\lambda_{st}$ control the contributions
of temporal, spatial, and coupled
spatiotemporal regularization, respectively.

\subsubsection{Temporal Physics-Informed Learning}

The original PINT framework
\citep{park2025pint} incorporates a harmonic
oscillator prior to regularize periodic
temporal dynamics:

\begin{equation}
\label{eq:original_pint}
    \frac{d^2u(t)}{dt^2}
    +
    \omega^2u(t)
    =
    0,
\end{equation}

where

\begin{equation}
    \omega
    =
    \frac{2\pi}{P}
\end{equation}

denotes the characteristic angular frequency.

PINT-JEPA generalizes this temporal
formulation to spatially distributed
physical fields:

\begin{equation}
    u(t)
    \longrightarrow
    u(\mathbf{x},t).
\end{equation}

For near-surface temperature, the physical
field is decomposed into three components:

\begin{equation}
    T(\mathbf{x},t)
    =
    \mu(\mathbf{x})
    +
    S(\mathbf{x},t)
    +
    A(\mathbf{x},t),
\end{equation}

where $\mu(\mathbf{x})$ denotes the
long-term mean, $S(\mathbf{x},t)$ denotes
the seasonal component, and $A(\mathbf{x},t)$
represents non-seasonal variability.

The seasonal component is encouraged
to satisfy

\begin{equation}
    \frac{\partial^2 S(\mathbf{x},t)}
    {\partial t^2}
    +
    \omega^2S(\mathbf{x},t)
    \approx
    0.
\end{equation}

To prevent the seasonal component from
becoming an unconstrained auxiliary variable,
a reference seasonal field is estimated
from training observations using harmonic
regression.

The physical decoder predicts seasonal
and non-seasonal components, with the
seasonal output additionally supervised
by the reference seasonal field.

The temporal residual is defined as

\begin{equation}
    \mathcal{R}_{t}(\mathbf{x},t)
    =
    \frac{\partial^2
    \widehat{S}(\mathbf{x},t)}
    {\partial t^2}
    +
    \omega^2
    \widehat{S}(\mathbf{x},t).
\end{equation}

For discretized observations, the
second-order temporal derivative is
approximated using central finite
differences:

\begin{equation}
    \frac{\partial^2\widehat{S}_t}
    {\partial t^2}
    \approx
    \frac{
        \widehat{S}_{t+1}
        -
        2\widehat{S}_t
        +
        \widehat{S}_{t-1}
    }{\Delta t^2}.
\end{equation}

The temporal physics loss is

\begin{equation}
\label{eq:temporal_loss}
    \mathcal{L}_{\mathrm{temp}}
    =
    \frac{1}{K-2}
    \sum_{k=2}^{K-1}
    \left\|
        \mathcal{R}_{t}
        (\mathbf{x},t+k)
    \right\|_A^2,
\end{equation}

where $K\geq 3$.

The harmonic oscillator is interpreted
as an approximate seasonal prior rather
than an exact governing equation for
atmospheric temperature.

Restricting the harmonic constraint to
the seasonal component is intended to
preserve periodic behavior without
suppressing non-seasonal variability.

\paragraph{Implemented Configuration.}
The residual is evaluated on the output $\widehat{S}$ of the seasonal decoder
branch in kelvin with $\Delta t=1$~day, and it is divided by the scale
$\sigma_{\mathrm{temp}}=\omega^{2}\sigma_{S}$, where $\sigma_S$ is the
area-weighted root-mean-square value of the reference seasonal field over the
training period. Because this scale is of the order of
$10^{-3}$~K\,day$^{-2}$, the second time difference is sensitive to rounding
errors, which motivates the precision policy of
Section~\ref{subsec:precision}.

\subsubsection{Spatial Structural Consistency}

The original PINT formulation primarily
operates on temporally evolving observations
and does not explicitly account for
interactions among neighboring spatial
locations.

To extend PINT along the spatial dimension,
we introduce geometry-aware structural
regularization based on first-order and
second-order spatial derivatives.

The first-order spatial residual is

\begin{equation}
    \mathcal{R}_{s}^{(1)}
    =
    \nabla_h\widehat{\mathbf{U}}
    -
    \nabla_h\mathbf{U},
\end{equation}

where $\nabla_h$ denotes the horizontal
gradient operator.

For observations defined on a spherical
latitude--longitude grid,

\begin{equation}
    \nabla_h u
    =
    \begin{bmatrix}
        \displaystyle
        \frac{1}{R\cos\varphi}
        \frac{\partial u}{\partial\ell}
        \\[6pt]
        \displaystyle
        \frac{1}{R}
        \frac{\partial u}{\partial\varphi}
    \end{bmatrix},
\end{equation}

where $R$ denotes the radius of the Earth,
$\varphi$ denotes latitude, and $\ell$
denotes longitude.

The first-order gradient consistency
loss is

\begin{equation}
    \mathcal{L}_{\mathrm{grad}}
    =
    \frac{1}{K}
    \sum_{k=1}^{K}
    \left\|
        \nabla_h\widehat{\mathbf{U}}_{t+k}
        -
        \nabla_h\mathbf{U}_{t+k}
    \right\|_A^2.
\end{equation}

Second-order spatial structure is
represented using the Laplace--Beltrami
operator:

\begin{equation}
\begin{aligned}
    \Delta_{\mathbb{S}^2}u
    ={}&
    \frac{1}{R^2\cos\varphi}
    \frac{\partial}{\partial\varphi}
    \left(
        \cos\varphi
        \frac{\partial u}{\partial\varphi}
    \right)
    \\
    &+
    \frac{1}{R^2\cos^2\varphi}
    \frac{\partial^2u}{\partial\ell^2}.
\end{aligned}
\end{equation}

The second-order consistency loss is

\begin{equation}
    \mathcal{L}_{\mathrm{lap}}
    =
    \frac{1}{K}
    \sum_{k=1}^{K}
    \left\|
        \Delta_{\mathbb{S}^2}
        \widehat{\mathbf{U}}_{t+k}
        -
        \Delta_{\mathbb{S}^2}
        \mathbf{U}_{t+k}
    \right\|_A^2.
\end{equation}

The combined spatial objective is

\begin{equation}
\label{eq:spatial_loss}
    \mathcal{L}_{\mathrm{spat}}
    =
    \mathcal{L}_{\mathrm{grad}}
    +
    \beta_{\mathrm{lap}}
    \mathcal{L}_{\mathrm{lap}},
\end{equation}

where $\beta_{\mathrm{lap}}$ controls
the contribution of second-order
spatial structure.

Spatial derivatives are evaluated using
geometry-aware numerical discretization
with periodic longitude boundaries and
appropriate treatment of polar grid cells.

Unlike conventional smoothness penalties,
the proposed objective does not directly
penalize large spatial gradients.

Instead, it encourages predicted fields
to preserve the spatial structures
observed in reference physical fields.

These objectives are interpreted as
geometry-aware structural supervision
rather than exact governing-equation
constraints.

\paragraph{Implemented Configuration.}
Zonal derivatives use centered differences with periodic boundaries.
Meridional derivatives use centered differences with a cross-pole stencil at
the two polar rows, and the meridional part of the Laplace--Beltrami operator
is written in flux form on half latitudes, where the vanishing of
$\cos\varphi$ at the poles closes the operator without ghost cells. Both
losses are evaluated for temperature and the two wind components in physical
units. Each variable is divided by a characteristic scale of the gradient and
of the Laplacian of its anomalies, estimated from the training period, and
$\beta_{\mathrm{lap}}=0.5$. In derivative-based losses and diagnostics the
area weights are multiplied by a smooth taper that equals one equatorward of
$62^{\circ}$ and zero poleward of $80^{\circ}$, because the zonal grid spacing
shrinks to about 30~km in the polar rows and zonal derivatives there are
dominated by grid-scale noise.

\subsubsection{Coupled Spatiotemporal Dynamics}

While temporal and spatial regularization
individually constrain physical-field
properties, scientific phenomena frequently
exhibit coupled spatiotemporal dynamics.

A general physical evolution equation
can be expressed as

\begin{equation}
\label{eq:general_pde}
    \frac{\partial u}{\partial t}
    =
    \mathcal{F}
    \left(
        u,
        \nabla_{\mathbf{x}}u,
        \nabla_{\mathbf{x}}^2u,
        \mathbf{q};
        \boldsymbol{\alpha}
    \right),
\end{equation}

where $\mathcal{F}$ denotes a
domain-specific differential operator,
$\mathbf{q}$ represents external
physical variables or forcing, and
$\boldsymbol{\alpha}$ denotes physical
coefficients.

For temperature-related forecasting,
we investigate a simplified effective
advection--diffusion model:

\begin{equation}
\label{eq:advection_diffusion}
    \frac{\partial T}{\partial t}
    +
    \mathbf{v}\cdot\nabla_hT
    -
    \kappa\Delta_{\mathbb{S}^2}T
    =
    Q,
\end{equation}

where $T$ denotes temperature,
$\mathbf{v}$ denotes the horizontal
velocity field, $\kappa\geq0$ denotes
an effective diffusivity coefficient,
and $Q$ denotes external or unresolved
thermal forcing.

The corresponding spatiotemporal
residual is

\begin{equation}
\label{eq:coupled_residual}
\begin{aligned}
    \mathcal{R}_{st}
    ={}&
    \frac{\partial\widehat{T}}{\partial t}
    +
    \widehat{\mathbf{v}}
    \cdot\nabla_h\widehat{T}
    \\
    &-
    \kappa
    \Delta_{\mathbb{S}^2}\widehat{T}
    -
    Q.
\end{aligned}
\end{equation}

The first-order temporal derivative
can be approximated as

\begin{equation}
    \frac{\partial\widehat{T}_t}
    {\partial t}
    \approx
    \frac{
        \widehat{T}_{t+1}
        -
        \widehat{T}_t
    }{\Delta t}.
\end{equation}

The coupled physics-informed objective
is defined as

\begin{equation}
\label{eq:coupled_loss}
    \mathcal{L}_{\mathrm{couple}}
    =
    \frac{1}{K-1}
    \sum_{k=1}^{K-1}
    \left\|
        \mathcal{R}_{st}
        (\mathbf{x},t+k)
    \right\|_A^2.
\end{equation}

The horizontal velocity field can be
jointly predicted by the physical decoder.

Alternatively, prescribed velocity fields
may be used in controlled experiments
when such information is genuinely
available at inference time.

For near-surface atmospheric temperature,
Equation~\eqref{eq:advection_diffusion}
represents a simplified effective
transport model rather than a complete
governing equation.

Radiative forcing, vertical transport,
surface energy exchange, and other
unresolved processes may contribute
substantially to temperature evolution.

Therefore, the coupled residual is
treated as a soft physical prior
whose applicability must be evaluated
empirically.

The forcing term $Q$ is required to be
externally specified or estimated through
a restricted parameterization fitted
using training observations.

An unrestricted forcing network is
avoided because it could trivially
cancel the physical residual.

The effective diffusivity coefficient
is similarly constrained to physically
admissible values.

\paragraph{Implemented Configuration.}
The decoder predicts the wind components jointly with temperature, so
$\widehat{\mathbf{v}}$ in Equation~\eqref{eq:coupled_residual} is the
predicted near-surface wind. The forcing is restricted to an annual harmonic
and a linear relaxation of the non-seasonal anomaly,

\begin{equation}
\label{eq:forcing}
    Q(\mathbf{x},t)
    =
    q_0(\mathbf{x})
    +q_1(\mathbf{x})\sin(\omega t)
    +q_2(\mathbf{x})\cos(\omega t)
    -\frac{A(\mathbf{x},t)}{\tau_r},
\end{equation}

with $A=T-\mu-S^{\mathrm{ref}}$. The scalars $\kappa\geq 0$ and
$1/\tau_r\geq 0$ are estimated jointly by least squares from the training
period after the annual harmonic has been removed at every location, and
negative estimates are set to zero; the coefficient fields $q_0$, $q_1$ and
$q_2$ are then fitted to the remaining tendency. Between two consecutive days
$d$ and $d+1$ the residual is discretized with the trapezoidal rule,

\begin{equation}
\label{eq:coupled_discrete}
\begin{aligned}
    \mathcal{R}_{st}
    ={}&
    \frac{\widehat{T}_{d+1}-\widehat{T}_{d}}{\Delta t}
    -\frac{1}{2}
    \left(
        \widehat{G}_{d+1}+\widehat{G}_{d}
    \right)
    -Q^{h}_{d+1/2},
    \\
    \widehat{G}
    ={}&
    -\widehat{\mathbf{v}}\cdot\nabla_h\widehat{T}
    +\kappa\Delta_{\mathbb{S}^2}\widehat{T}
    -\frac{\widehat{T}-\mu-S^{\mathrm{ref}}}{\tau_r},
\end{aligned}
\end{equation}

where $Q^{h}_{d+1/2}$ is the harmonic part of Equation~\eqref{eq:forcing} at
the midpoint of the two days. Tendencies are expressed in kelvin per day, the
residual is divided by its root-mean-square value on the training analyses,
and the polar taper of the spatial losses is applied.

\paragraph{Fit on ERA5.}
\label{subsubsec:coupled_fit}
The quality of the prior is measured on the training analyses by the fraction
of the variance of the de-seasonalized daily temperature tendency that it
explains,

\begin{equation}
\label{eq:prior_ev}
    \mathrm{EV}
    =
    1-\frac{\sigma_{st}^{2}}{\sigma_{\partial T}^{2}},
\end{equation}

where $\sigma_{st}$ is the root-mean-square value of the residual of
Equation~\eqref{eq:coupled_discrete} and $\sigma_{\partial T}$ that of the
daily tendency after the annual harmonic has been removed at every location,
both with the polar-tapered area weights. In the synthetic sandbox, whose
data were generated from an equation of this form,
$\mathrm{EV}=+0.86$. On the ERA5 training years the fit gives
$\kappa=3.8\times 10^{4}$~m$^{2}$\,s$^{-1}$ and $\tau_r=2.8$~days, and
$\mathrm{EV}=-0.91$: the residual of the prior ($1.89$~K\,day$^{-1}$) is
larger than the de-seasonalized tendency itself ($1.37$~K\,day$^{-1}$). These
values are properties of the data and of the prior and do not depend on the
training budget.

The advection term enters the fit with a fixed coefficient of one and is the
likely source: the product of the 10-m wind and the gradient of the 2-m
temperature on the $5.625^{\circ}$ grid adds more variance than diffusion and
relaxation remove. This cause has not been isolated. The consequence does not
depend on it: on ERA5, $\mathcal{L}_{\mathrm{couple}}$ penalizes a residual
that the analysis itself does not keep small. On synthetic data this could
not be seen. In its present form the coupled term therefore acts on ERA5 as a
regularizer and does not support a claim of physical consistency. Whether to
fit an advection coefficient, to remove the term on ERA5, or to keep it as a
regularizer is open (Section~\ref{subsec:open_issues}). The ablation of the
decoder-level physics terms in Section~\ref{subsubsec:prod_ablations} removes
the coupled term together with the spatial term and therefore does not
isolate it.

% ==================================================
\subsection{Unified Learning Objective}
\label{subsec:optimization}

As illustrated in Figure~\ref{fig:pint_jepa}(a),
PINT-JEPA jointly optimizes latent
predictive learning, physical-state
supervision, and spatiotemporal
regularization.

The unified training objective is

\begin{equation}
\label{eq:total_loss}
\begin{aligned}
    \mathcal{L}_{\mathrm{total}}
    ={}&
    \mathcal{L}_{\mathrm{JEPA}}
    +
    \lambda_d\mathcal{L}_{\mathrm{data}}
    \\
    &+
    \lambda_t\mathcal{L}_{\mathrm{temp}}
    +
    \lambda_s\mathcal{L}_{\mathrm{spat}}
    \\
    &+
    \lambda_{st}
    \mathcal{L}_{\mathrm{couple}}.
\end{aligned}
\end{equation}

Here, $\lambda_d$, $\lambda_t$,
$\lambda_s$, and $\lambda_{st}$
are non-negative coefficients.

For temperature forecasting with an
explicit seasonal decomposition,
the physical-state supervision term
additionally incorporates

\begin{equation}
    \mathcal{L}_{\mathrm{season}}
    =
    \frac{1}{K}
    \sum_{k=1}^{K}
    \left\|
        \widehat{S}_{t+k}
        -
        S_{t+k}^{\mathrm{ref}}
    \right\|_A^2,
\end{equation}

where $S^{\mathrm{ref}}$ denotes the
reference seasonal component estimated
from training data.

The augmented data objective becomes

\begin{equation}
    \mathcal{L}_{\mathrm{data}}
    \leftarrow
    \mathcal{L}_{\mathrm{data}}
    +
    \lambda_{\mathrm{season}}
    \mathcal{L}_{\mathrm{season}}.
\end{equation}

Because the individual residuals may
have different physical units and
numerical scales, residual normalization
is performed before combining the
learning objectives.

For a residual component $\mathcal{R}_j$,

\begin{equation}
    \widetilde{\mathcal{R}}_j
    =
    \frac{
        \mathcal{R}_j
    }{
        \sigma_j+\epsilon
    },
\end{equation}

where $\sigma_j$ denotes a characteristic
residual scale estimated exclusively
from training observations and
$\epsilon>0$ prevents numerical instability.

Each physical loss is evaluated using
the corresponding normalized residual.

The model parameters are optimized as

\begin{equation}
    \Theta^{*}
    =
    \arg\min_{\Theta}
    \mathbb{E}_{(\mathcal{X}_t,\mathcal{Y}_t)}
    \left[
        \mathcal{L}_{\mathrm{total}}
    \right],
\end{equation}

where

\begin{equation}
    \Theta
    =
    \{\theta,\eta,\phi,\psi\}.
\end{equation}

The target encoder parameters
$\bar{\theta}$ are updated through
EMA rather than gradient-based
optimization.

\paragraph{Implemented Configuration.}
With the seasonal term and the multi-horizon term of
Section~\ref{subsec:multi_horizon}, the implemented objective reads

\begin{equation}
\label{eq:implemented_loss}
\begin{aligned}
    \mathcal{L}_{\mathrm{total}}
    ={}&
    \mathcal{L}_{\mathrm{JEPA}}
    +\lambda_d
    \left(
        \mathcal{L}_{\mathrm{data}}
        +\lambda_{\mathrm{season}}\mathcal{L}_{\mathrm{season}}
    \right)
    \\
    &+\lambda_t\mathcal{L}_{\mathrm{temp}}
    +\lambda_s\mathcal{L}_{\mathrm{spat}}
    +\lambda_{st}\mathcal{L}_{\mathrm{couple}}
    +\lambda_{\mathrm{MH}}\mathcal{L}_{\mathrm{MH}},
\end{aligned}
\end{equation}

with $\lambda_d=\lambda_{\mathrm{season}}=1$ and maximum weights
$\lambda_t^{\max}=0.01$, $\lambda_s^{\max}=0.1$, $\lambda_{st}^{\max}=0.05$ and
$\lambda_{\mathrm{MH}}=0.5$, which are reached according to the schedule of
Section~\ref{subsec:training_strategy}. These values were fixed in advance and
have not been tuned. The three physics terms are evaluated on up to 32
samples per batch, which is the whole batch in the ERA5 configuration.

% ==================================================
\subsection{Multi-Horizon Predictive Learning}
\label{subsec:multi_horizon}

Long-horizon scientific forecasting
is challenging because prediction
errors may accumulate during
recursive inference.

To improve robustness across forecasting
horizons, PINT-JEPA incorporates
multi-horizon predictive supervision.

Let

\begin{equation}
    \mathcal{K}
    =
    \{k_1,k_2,\ldots,k_M\}
\end{equation}

denote a set of selected forecasting
horizons.

The multi-horizon latent prediction
objective is defined as

\begin{equation}
\label{eq:multi_horizon}
    \mathcal{L}_{\mathrm{MH}}
    =
    \sum_{k\in\mathcal{K}}
    \frac{w_k}{ND}
    \left\|
        \widehat{\mathbf{Z}}_{t+k}
        -
        \mathbf{Z}_{t+k}^{*}
    \right\|_F^2,
\end{equation}

where the horizon-dependent weights
satisfy

\begin{equation}
    w_k\geq0,
    \qquad
    \sum_{k\in\mathcal{K}}w_k=1.
\end{equation}

For long-horizon temperature forecasting,
we consider the following evaluation
horizons:

\begin{equation}
    \mathcal{K}_{\mathrm{eval}}
    =
    \{1,7,30,90,365\}
    \quad \text{days}.
\end{equation}

Training horizons are selected independently
according to computational resources.

Physical residuals are evaluated over
contiguous predicted sequences even
when latent supervision is applied
only at selected horizons.

For extended forecasting horizons,
the objective is not necessarily to
reproduce exact daily atmospheric
trajectories.

Instead, long-horizon evaluation also
considers seasonal variability,
climatological statistics, spatial
coherence, and the preservation of
physically meaningful structures.

\paragraph{Implemented Configuration.}
Latent supervision is applied at $\mathcal{K}=\{1,7,15,30\}$~days with uniform
weights $w_k=1/4$. The extended rollout evaluation uses the horizons 1, 7, 30
and 90~days by default; the 365-day horizon is optional and has not yet been
evaluated on ERA5 (Section~\ref{subsubsec:prod_horizons}).

% ==================================================
\subsection{Progressive Training Strategy}
\label{subsec:training_strategy}

As illustrated in Figure~\ref{fig:pint_jepa}(d),
PINT-JEPA adopts a three-stage progressive
training strategy.

The motivation is to establish predictive
representations before introducing
increasingly restrictive physical
constraints and extended forecasting
horizons.

\paragraph{Stage I: Representation Learning.}

The first stage focuses on learning
informative and predictive latent
representations.

The optimization objective is

\begin{equation}
    \mathcal{L}^{(1)}
    =
    \mathcal{L}_{\mathrm{JEPA}}
    +
    \lambda_d
    \mathcal{L}_{\mathrm{data}}.
\end{equation}

The context encoder, temporal module,
latent predictor, and physical decoder
are jointly optimized, while the target
encoder is updated through EMA.

This stage establishes the relationship
between latent predictions and
interpretable physical observations.

\paragraph{Stage II: Spatiotemporal Physics Integration.}

After establishing the initial predictive
representations, temporal and spatial
regularization are progressively
introduced:

\begin{equation}
\begin{aligned}
    \mathcal{L}^{(2)}
    ={}&
    \mathcal{L}^{(1)}
    +
    \lambda_t(e)
    \mathcal{L}_{\mathrm{temp}}
    \\
    &+
    \lambda_s(e)
    \mathcal{L}_{\mathrm{spat}},
\end{aligned}
\end{equation}

where $e$ denotes the number of epochs
elapsed since the beginning of the
current training stage.

A linear warm-up schedule is defined as

\begin{equation}
    \lambda_j(e)
    =
    \lambda_j^{\max}
    \min
    \left(
        1,
        \frac{e}{E_{\mathrm{warm}}}
    \right),
\end{equation}

where $E_{\mathrm{warm}}$ denotes
the number of warm-up epochs.

This stage is intended to preserve
seasonal dynamics and spatial
structures while reducing potential
optimization conflicts between
predictive learning and physical
regularization.

\paragraph{Stage III: Coupled Dynamics and Multi-Horizon Learning.}

The final stage introduces coupled
spatiotemporal dynamics and extended
latent rollouts.

The optimization objective becomes

\begin{equation}
\label{eq:stage_three}
\begin{aligned}
    \mathcal{L}^{(3)}
    ={}&
    \mathcal{L}^{(2)}
    +
    \lambda_{st}
    \mathcal{L}_{\mathrm{couple}}
    \\
    &+
    \lambda_{\mathrm{MH}}
    \mathcal{L}_{\mathrm{MH}}.
\end{aligned}
\end{equation}

During this stage, the model is
fine-tuned using progressively extended
forecasting horizons.

The proposed curriculum is intended
to improve long-horizon stability
and reduce the discrepancy between
short-horizon training and recursive
inference.

The effectiveness of the progressive
training strategy remains to be evaluated against
joint optimization from initialization;
this comparison has not yet been run.

\paragraph{Implemented Schedule.}
The schedule is expressed in optimization steps rather than epochs. With $n$
the total number of steps, Stage~I covers the first $0.30\,n$ steps and uses
rollouts of $K=15$~days; Stage~II covers the steps from $0.30\,n$ to
$0.65\,n$, uses $K=30$~days, and increases $\lambda_t$ and $\lambda_s$
linearly over $0.15\,n$ steps; Stage~III covers the remaining steps,
increases $\lambda_{st}$ over $0.15\,n$ steps, and applies
$\lambda_{\mathrm{MH}}$. The ERA5 configuration trains for $n=4{,}000$ steps
with a batch of 32 forecast windows using AdamW \citep{loshchilov2019adamw}
with a peak learning rate of $5\times10^{-4}$, a weight decay of $0.01$, 500
linear warm-up steps, cosine decay to one tenth of the peak, and
gradient-norm clipping at one. Stage~II thus begins at step 1{,}200 and
Stage~III at step 2{,}600. The stage boundaries scale with $n$; the number
of warm-up steps of the learning rate is fixed and does not scale.

\paragraph{Budget and Checkpoint Selection.}
The number of steps and the checkpoint are chosen on the validation years
and not fixed in advance. Every 300 steps the data loss
$\mathcal{L}_{\mathrm{data}}$ is evaluated for all 30 lead days on all 977
validation windows, and the same protocol is applied to 512 training windows,
so that the gap between training and validation years is visible during
training. The checkpoint that is kept is the one with the lowest validation
data loss among the checks of Stage~III, in which every loss term is active,
and the final step; ties keep the earlier check. The budget of 4{,}000 steps
was chosen by the same loss among runs of different length, and the test
years play no part in either choice
(Section~\ref{subsubsec:prod_protocol}).

% ==================================================
\subsection{Inference and Computational Efficiency}
\label{subsec:inference}

During inference, historical physical
observations are encoded into spatial
latent representations:

\begin{equation}
    \mathbf{Z}_{t-j}
    =
    E_{\theta}
    (\mathbf{U}_{t-j}),
    \qquad
    j=0,\ldots,L-1.
\end{equation}

The temporal context module aggregates
the historical information:

\begin{equation}
    \mathbf{H}_t
    =
    T_{\eta}
    (\mathcal{Z}_t).
\end{equation}

Future representations are recursively
estimated in the latent space:

\begin{equation}
    \widehat{\mathbf{Z}}_{t+k}
    =
    P_{\phi}
    \left(
        \widehat{\mathbf{Z}}_{t+k-1},
        \mathbf{c}_{t+k}
    \right).
\end{equation}

Physical predictions are obtained by
decoding the corresponding latent
states:

\begin{equation}
    \widehat{\mathbf{U}}_{t+k}
    =
    D_{\psi}
    (\widehat{\mathbf{Z}}_{t+k}).
\end{equation}

Unlike observation-space autoregressive
forecasting, PINT-JEPA does not require
intermediate physical predictions to
be decoded and re-encoded before
subsequent latent transitions.

Consequently, physical decoding can
be restricted to requested forecasting
horizons.

For a forecasting horizon $K$,
the approximate computational cost is

\begin{equation}
\label{eq:computational_cost}
\begin{aligned}
    \mathcal{C}_{\mathrm{PINT-JEPA}}
    ={}&
    L\mathcal{C}_{E}
    +
    \mathcal{C}_{T}
    \\
    &+
    K\mathcal{C}_{P}
    +
    M\mathcal{C}_{D},
\end{aligned}
\end{equation}

where $\mathcal{C}_{E}$,
$\mathcal{C}_{T}$,
$\mathcal{C}_{P}$, and
$\mathcal{C}_{D}$ denote the
computational costs of the encoder,
temporal module, latent predictor,
and decoder, respectively.

Here, $M\leq K$ denotes the number
of requested physical forecast outputs.

For a standard attention-based latent
predictor, the computational complexity
of each attention block is approximately

\begin{equation}
    \mathcal{O}
    \left(
        N^2D+ND^2
    \right).
\end{equation}

Spatial compression reduces the number
of tokens relative to full-resolution
physical observations, potentially
improving computational efficiency.

Furthermore, the target encoder and
physics-informed residual computations
are primarily required during training
and do not introduce mandatory
computations during standard inference.

Nevertheless, computational efficiency
depends on the latent dimensionality,
predictor depth, spatial resolution,
and number of decoded outputs.

Therefore, inference latency, memory
consumption, model complexity, and
training cost are treated as empirical
evaluation criteria rather than
assumed advantages.

Overall, PINT-JEPA aims to establish
a practical balance among predictive
accuracy, physical consistency,
long-horizon stability, and
computational accessibility for
scientific forecasting.

For the ensemble decoders of Section~\ref{sec:blockflow} the decoding term of
Equation~\eqref{eq:computational_cost} is replaced by the cost of the ODE
sampler. With $B$ blocks, $J$ solver steps and $e\in\{1,2\}$ network
evaluations per step (Euler or Heun), one ensemble member requires $BJe$
evaluations of the block network, and the anchored decoder additionally
requires $K$ evaluations of the deterministic decoder, which are shared by
all members. With $B=6$ and the evaluation sampler, Heun with $J=16$, this
amounts to 192 evaluations of the block network per member.

\section{Block-Flow Physical-State Decoding}
\label{sec:blockflow}

The decoder of Section~\ref{subsec:physical_decoding} is deterministic: every
latent rollout is mapped to a single physical trajectory. This section
describes decoders that map the same frozen latent rollout to an ensemble of
trajectories. All of them leave the upstream model untouched, read the same
frozen inputs, and share one network backbone, so that they can be compared
under controlled conditions. Table~\ref{tab:decoders} lists the variants.
Figure~\ref{fig:blockflow} illustrates D2, the best of them in the completed
experiment, marks how the anchored variant differs from it, and shows the
training objective and the sampler that all flow decoders share.
Figure~\ref{fig:variants} arranges the variants as an ablation matrix and
shows what each change does to the forecasts of the production run.

None of these decoders is part of the preprint. D0, D1, D2, C-only and Plan-B
follow a design note that was written after the preprint; with an independent
noise prior and a two-step Euler sampler they are the decoders of
implementation~v1 (Sections~\ref{subsec:bf_inputs}--\ref{subsec:bf_problems}
and~\ref{subsec:bf_planb}). D2-corr, D2-cdrop and D3-anchor, the spherical
prior, and the Heun sampler with its convergence check were added in
implementation~v2 (Sections~\ref{subsec:bf_cdrop}, \ref{subsec:bf_anchor},
\ref{subsec:bf_prior} and~\ref{subsec:bf_sampler}) in response to problems
that a synthetic sandbox had shown. Implementation~v3 adds no decoder.

The subsections below describe every component as it was designed and then
state what the completed experiment of Section~\ref{subsec:production}
found. In short, the additions of implementation~v2 did not improve on the
original design. The best decoder is D2, the conditioned block flow with
independent noise. The spherical prior makes the scores worse, the anchor
and context dropout have no measurable benefit, and the terminal-state
physics terms improve the first days and the block boundaries at the price
of a sampler that needs sixteen Heun steps.

\begin{table}[htbp]
    \centering
    \caption{
    Decoders that operate on the frozen latent rollout. All share one network
    backbone and the frozen seasonal branch. ``Bottleneck'' denotes a single
    additive injection of the projected latent tokens at the coarsest
    resolution, and ``modulation'' the additional feature-wise modulation of
    every residual block. Parameter counts are in millions. The last column
    gives the implementation in which a decoder was introduced. The control
    without terminal-state physics terms
    (Section~\ref{subsec:bf_physics}) exists since v2 and is part of the
    default run since v3. The two decoders below the second rule are not
    part of the default run: Plan-B is trained only on request, and D2-cn is
    the correlated-prior variant of v1, which is kept for reproducibility.
    In the completed experiment D2 has the lowest CRPS
    (Section~\ref{subsec:production}).
    }
    \label{tab:decoders}
    \small
    \setlength{\tabcolsep}{4.5pt}
    \begin{tabular}{@{}L{21mm}lL{27mm}L{36mm}L{18mm}cc@{}}
        \toprule
        Decoder & Code tag & Latent conditioning & Boundary context & Prior & Params. & Impl. \\
        \midrule
        D0 & \texttt{d0} & bottleneck & none (deterministic, frame-wise) & -- & 3.73 & v1 \\
        D1 & \texttt{d1} & bottleneck & observed state, first block only & i.i.d. & 4.04 & v1 \\
        D2 & \texttt{d2} & bottleneck & preceding state, every block & i.i.d. & 4.04 & v1 \\
        C-only & \texttt{conly} & none (masked) & preceding state, every block & i.i.d. & 4.04 & v1 \\
        D2-corr & \texttt{d2\_corr} & bottleneck & preceding state, every block & spherical & 4.04 & v2 \\
        D2-cdrop & \texttt{d2\_cdrop} & bottleneck and modulation & preceding state, dropped with $p=0.30$ & spherical & 4.51 & v2 \\
        D3-anchor & \texttt{d3\_anchor} & bottleneck and modulation; D0 forecast as input & preceding residual, dropped with $p=0.20$ & spherical & 4.58 & v2 \\
        D3-anchor, no physics & \texttt{d3\_anchor\_nophys} & as D3-anchor & as D3-anchor; trained without the terminal-state terms & spherical & 4.58 & v2 \\
        \midrule
        Plan-B & \texttt{planb} & bottleneck & preceding state, every block; cross-year difference loss & i.i.d. & 4.04 & v1 \\
        D2-cn & \texttt{d2cn} & bottleneck & preceding state, every block & index-space kernel & 4.04 & v1 \\
        \bottomrule
    \end{tabular}
\end{table}

\begin{figure}[t]
    \centering
    \begin{tikzpicture}[
        x=1mm, y=1mm,
        font=\scriptsize,
        >={Stealth[length=1.5mm,width=1.2mm]},
        every node/.style={inner sep=1.2pt},
        box/.style={draw, rounded corners=1.5pt, align=center, minimum height=10mm, inner sep=1pt},
        flw/.style={box, fill=teal!10, draw=teal!55!black},
        dzero/.style={box, fill=blue!6, draw=blue!55!black, densely dashed, minimum height=6mm},
        op/.style={box, fill=white, draw=black!60, minimum height=8mm},
        lss/.style={draw=orange!65!black, fill=orange!8, rounded corners=1.5pt, align=center, inner sep=1.5pt},
        ptitle/.style={anchor=north west, font=\footnotesize\bfseries, inner sep=0pt},
        note/.style={font=\tiny, text=black!75, align=center, inner sep=0.5pt},
        plus/.style={draw, circle, fill=white, inner sep=0pt, minimum size=3.2mm},
        arr/.style={->, draw=black!80},
        cond/.style={->, draw=black!65, densely dashed},
        opt/.style={->, draw=blue!55!black, densely dashed},
        field/.style={draw=black!55, line width=0.3pt, top color=blue!40, bottom color=blue!40, middle color=red!40},
        pics/fieldstack/.style n args={3}{code={
            \foreach \j in {#1,...,0} {
                \draw[field] ($(\j*0.8,\j*0.8)+(-#2/2,-#3/2)$) rectangle ++(#2,#3);
            }
        }},
    ]
    % ===================================================================================== (a) sampling with D2
    \node[ptitle] at (0,0) {(a) D2: one ensemble member is generated block by block};
    % observed context
    \pic at (7,-18) {fieldstack={0}{9}{5.5}};
    \node[note] at (7.5,-13) {analysis, day $t$};
    \node at (7,-22.8) {$\mathbf{C}_0$};
    % blocks 1, 2 and 6
    \foreach \i/\xc/\xs/\b/\d in {1/30/49.5/1/{1--5}, 2/78/99.5/2/{6--10}, 6/138/156.5/6/{26--30}} {
        \node[flw, minimum width=20mm] (f\i) at (\xc,-18) {flow network $f_{\vartheta}$\\[-1pt]{\tiny 16 Heun steps in $\rho$}};
        \node (x\i) at (\xc,-8) {$\boldsymbol{\xi}_{\b}\sim p_0$};
        \draw[arr] (x\i) -- (f\i.north);
        \pic at (\xs,-18.6) {fieldstack={4}{9}{5.5}};
        \node at ({\xs+1.6},-25.4) {$\widehat{\mathbf{Y}}_{\b}$};
        \node[note] at (\xs,-10.4) {lead days \d};
        \draw[cond] (\xc,-40) -- node[left, inner sep=1.2pt, pos=0.4] {$\mathbf{Z}_{\b},\,\widehat{\mathbf{S}}_{\b}$} (f\i.south);
    }
    \draw[arr] (f1.east) -- (44.6,-18);
    \draw[arr] (f2.east) -- (94.6,-18);
    \draw[arr] (f6.east) -- (151.6,-18);
    % chain of boundary contexts
    \draw[arr] (12,-18) -- (f1.west);
    \draw[arr] (57.8,-18) -- node[above, inner sep=1.2pt] {$\mathbf{C}_1$} node[below, inner sep=1.5pt, font=\tiny, text=black!75] {last day} (f2.west);
    \draw[arr] (107.8,-18) -- node[above, inner sep=1.2pt] {$\mathbf{C}_2$} (115,-18);
    \node at (118.2,-18) {$\cdots$};
    \draw[arr] (121.4,-18) -- node[above, inner sep=1.2pt] {$\mathbf{C}_5$} (f6.west);
    % frozen inputs
    \draw[draw=blue!55!black, fill=blue!6, rounded corners=1.5pt] (18,-40) rectangle (164.8,-46.5);
    \node[align=center] at (91.4,-43.25) {frozen upstream rollout, stored once:
        $\mathbf{Z}_b=(\widetilde{\mathbf{Z}}_{t+k})_{k\in I_b}$ and
        $\widehat{\mathbf{S}}_b=(\widehat{S}_{t+k})_{k\in I_b}$ for the blocks $b=1,\dots,6$ of five days};
    % option: D0 anchor (drawn for block 2)
    \node[dzero, minimum width=13mm] (a2) at (91.4,-33) {frozen D0};
    \draw[opt] (91.4,-40) -- (a2.south);
    \node[plus, draw=blue!55!black, densely dashed] (s2) at (91.4,-18) {$+$};
    \draw[opt] (a2.north) -- (s2.south);
    \draw[opt, rounded corners=1pt] (a2.west) -| ($(f2.south)+(6,0)$);
    \node[note, text=blue!55!black, anchor=west] at (99,-33) {D3-anchor only};

    % ===================================================================================== (b) training objective
    \begin{scope}[shift={(0,-52)}]
    \node[ptitle] at (0,0) {(b) Training objective of a flow decoder};
    % flow matching
    \node[op, minimum width=13mm, minimum height=4.6mm] (yb) at (7,-7.4) {$\mathbf{Y}_b$ {\tiny (analysis)}};
    \node[op, minimum width=13mm, minimum height=4.6mm] (xi) at (7,-12.8) {$\boldsymbol{\xi}\sim p_0$};
    \node[op, minimum width=27mm, minimum height=10mm] (ip) at (32,-10) {$\mathbf{X}_{\rho}=\rho\,\mathbf{Y}_b+(1-\rho)\,\boldsymbol{\xi}$\\[-1pt]{\tiny $\rho\sim\mathcal{U}[0,1]$}};
    \node[flw, minimum width=10mm] (fb) at (53,-10) {$f_{\vartheta}$};
    \node[lss, minimum height=10mm, minimum width=23mm] (lfm) at (72.5,-10) {$\mathcal{L}_{\mathrm{FM}}$: distance\\to $\mathbf{Y}_b-\boldsymbol{\xi}$};
    \draw[arr] (yb.east) -- (yb.east -| ip.west);
    \draw[arr] (xi.east) -- (xi.east -| ip.west);
    \draw[arr] (ip.east) -- (fb.west);
    \draw[arr] (fb.east) -- (lfm.west);
    % terminal state
    \node[op, minimum width=13mm, minimum height=4.6mm] (xj) at (7,-24.6) {$\boldsymbol{\xi}'\sim p_0$};
    \node[op, minimum width=27mm, minimum height=10mm] (hs) at (32,-24.6) {Heun, $J_{\mathrm{train}}=4$\\[-1pt]{\tiny sample with gradients}};
    \node[op, minimum width=10mm, minimum height=10mm] (x1) at (53,-24.6) {$\mathbf{X}_1$};
    \node[lss, minimum height=10mm, minimum width=23mm] (lph) at (72.5,-24.6) {$\mathcal{L}_{\mathrm{spat}}(\mathbf{X}_1)$\\$\mathcal{L}_{\mathrm{couple}}(\mathbf{C}_{b-1},\mathbf{X}_1)$};
    \draw[arr] (xj.east) -- (hs.west);
    \draw[arr] (hs.east) -- (x1.west);
    \draw[arr] (x1.east) -- (lph.west);
    \draw[cond, rounded corners=1pt] (fb.south) -- ++(0,-2.1) -| ($(hs.north)+(9,0)$);
    \node[font=\tiny, text=black!75, anchor=east, inner sep=1pt] at (40.4,-17.2) {same network};
    \node[lss, minimum width=83mm] (ld) at (42,-34.4) {$\mathcal{L}_{\mathrm{dec}}=\mathcal{L}_{\mathrm{FM}}
        +0.02\,\mathcal{L}_{\mathrm{spat}}(\mathbf{X}_1)
        +0.02\,\mathcal{L}_{\mathrm{couple}}(\mathbf{C}_{b-1},\mathbf{X}_1)$};
    \node[note, anchor=north west, align=left] at (0,-38.4) {%
        Every call of $f_{\vartheta}$ is conditioned on $\mathbf{Z}_b$, $\widehat{\mathbf{S}}_b$ and $\mathbf{C}_{b-1}$. The physics terms act at\\
        $\rho=1$ only, in kelvin and meters per second, on 16 blocks per step, and are the\\
        only terms that are back-propagated through the sampler. Training contexts come\\
        from the analysis with added noise; for $b>1$ they are replaced by the model's own\\
        sample with a probability that rises to one half (scheduled sampling).};
    \end{scope}

    % ===================================================================================== (c) sampler
    \begin{scope}[shift={(87.2,-52)}]
    \node[ptitle] at (0,0) {(c) Heun sampler in flow time $\rho$};
    % axes
    \draw[arr] (3,-31) -- (43.5,-31) node[below, inner sep=2pt] {$\rho$};
    \draw[arr] (3,-31) -- (3,-5.5);
    \draw (7,-31) -- ++(0,-0.9) node[below, font=\tiny, inner sep=1pt] {$0$};
    \draw (40,-31) -- ++(0,-0.9) node[below, font=\tiny, inner sep=1pt] {$1$};
    % exact trajectory
    \draw[black!55, line width=0.5pt] plot[smooth, tension=0.6] coordinates {(7,-27.5) (16,-25) (28,-17.5) (40,-8)};
    \fill (7,-27.5) circle (0.55);
    \node[anchor=south west, inner sep=1.2pt, font=\tiny] at (4.2,-26.6) {$\mathbf{X}_0=\boldsymbol{\xi}$};
    \fill (40,-8) circle (0.55);
    \node[anchor=south east, inner sep=1.5pt, font=\tiny] at (40,-7.6) {$\mathbf{X}_1=\widehat{\mathbf{Y}}_b$};
    % one step
    \draw[black!35, densely dotted] (16,-31) -- (16,-25);
    \draw[black!35, densely dotted] (28,-31) -- (28,-17.7);
    \node[font=\tiny, below, inner sep=1.6pt] at (16,-31) {$\rho_j$};
    \node[font=\tiny, below, inner sep=1.6pt] at (28,-31) {$\rho_j+h$};
    \fill[teal!55!black] (16,-25) circle (0.6);
    \draw[->, teal!55!black, densely dashed] (16,-25) -- node[below right, inner sep=0.6pt, font=\tiny, pos=0.6] {$h\,\mathbf{k}_1$} (27.5,-20.2);
    \draw[teal!55!black, fill=white] (28,-20) circle (0.6);
    \draw[->, teal!55!black, densely dashed] (28.5,-19.6) -- node[below right, inner sep=0.6pt, font=\tiny, pos=0.6] {$\mathbf{k}_2$} (33.5,-15.6);
    \draw[->, teal!55!black, line width=0.7pt] (16,-25) -- (27.5,-18);
    \fill[teal!55!black] (28,-17.7) circle (0.6);
    % formulas and settings
    \node[anchor=north west, align=left, inner sep=0pt] at (46.5,-5.4) {%
        $\mathbf{k}_1=f_{\vartheta}(\mathbf{X},\rho)$\\[1.5pt]
        $\mathbf{k}_2=f_{\vartheta}(\mathbf{X}+h\,\mathbf{k}_1,\rho+h)$\\[1.5pt]
        $\mathbf{X}\leftarrow\mathbf{X}+\tfrac{h}{2}\left(\mathbf{k}_1+\mathbf{k}_2\right)$\\[1.5pt]
        $h=1/J$};
    \node[note, anchor=north west, align=left] at (46.5,-22.4) {%
        Evaluation: $J=16$, i.e., 32\\
        network evaluations per block\\
        and 192 per member. Samples\\
        drawn in training: $J_{\mathrm{train}}=4$.};
    \node[note, anchor=north west, align=left] at (0,-38.4) {%
        Convergence check: the scores at days 16--30 are compared with those of $J=32$;\\
        a decoder is flagged if the spread--skill ratios differ by more than $0.05$ or the\\
        CRPS by more than $2\%$. No decoder is flagged in the production run.};
    \end{scope}
    \end{tikzpicture}
    \caption{
    Block-Flow decoding.
    (a) Sampling with D2, the best decoder of the completed experiment
    (Section~\ref{subsec:production}). The 30-day horizon is divided into six
    blocks of five days. For every block $b$ the flow network maps prior noise
    $\boldsymbol{\xi}_b$, which for D2 is independent standard normal noise,
    to the block $\widehat{\mathbf{Y}}_b$ of standardized
    temperature and wind anomalies, conditioned on the frozen latents
    $\mathbf{Z}_b$ and seasonal fields $\widehat{\mathbf{S}}_b$ (dashed) and on
    the boundary context $\mathbf{C}_{b-1}$, the state of the preceding day;
    the temperature follows as $\widehat{T}=\mu+\widehat{S}+\widehat{A}$
    (Equation~\eqref{eq:reconstruction}).
    $\mathbf{C}_0$ is the analysis of the initialization day; for $b\geq 2$
    the context is the last day of the block that the same ensemble member has
    just generated, so that every member carries its own chain. The other
    decoders differ from D2 as listed in Table~\ref{tab:decoders}: D1 receives
    the context for the first block only, C-only receives zeros in place of
    the latents, D2-corr uses the spherical prior, D2-cdrop adds context
    dropout and latent modulation to D2-corr, and D3-anchor (dashed, blue)
    additionally
    receives the frozen D0 forecast and generates the residual to it, with the
    context expressed as the departure $\Delta\mathbf{C}_{b-1}$ from that
    forecast.
    (b) Training. The vector field is trained by conditional flow matching on
    a linear path between noise and the verifying block, and the spatial and
    coupled physics terms are evaluated on samples at the terminal flow time
    (Section~\ref{subsec:bf_physics}).
    (c) One step of Heun's method for one coordinate of the state (solid:
    update; dashed: the two slopes; gray: exact trajectory), with the
    settings of the production run (Section~\ref{subsec:bf_sampler}).
    }
    \label{fig:blockflow}
\end{figure}
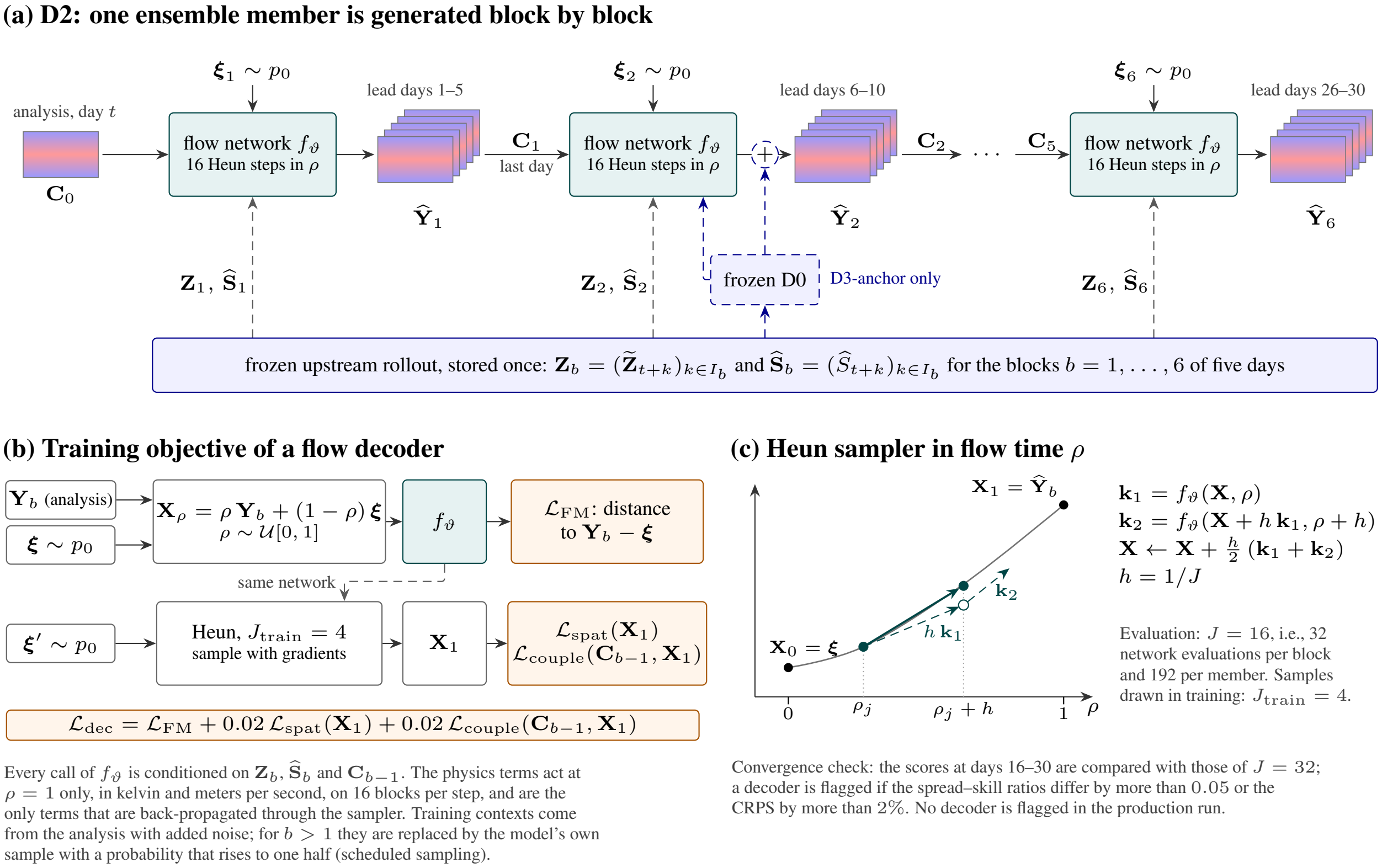

\begin{figure}[t]
    \centering
    \begin{tikzpicture}[
        x=1mm, y=1mm, font=\scriptsize,
        every node/.style={inner sep=0.8pt},
        hd/.style={font=\tiny\bfseries, align=center, anchor=south, text=black!85},
        hs/.style={font=\tiny, align=center, anchor=south, text=black!65},
        nm/.style={font=\scriptsize\bfseries, anchor=west},
        rel/.style={font=\tiny, text=black!70},
        ref/.style={font=\tiny, align=center, text=black},
        inh/.style={font=\tiny, align=center, text=black!45},
        chg/.style={font=\tiny\bfseries, align=center, text=black},
        vval/.style={font=\tiny, inner sep=0.5pt},
        pjv0/.style={color=cDii}, pjv1/.style={color=cDi}, pjv2/.style={color=cConly}, pjv3/.style={color=cCorr},
        pjv4/.style={color=cCdrop}, pjv5/.style={color=cAnchor}, pjv6/.style={color=cNophys},
    ]
    % row y = -14 - 7 i (i = 0..6); design columns centered at 44.75 + 13.5 c (c = 0..4)
    % a changed cell: #1 column, #2 row, #3 text
    \def\pjchg#1#2#3{%
        \fill[pjv#2, fill opacity=0.22, rounded corners=1pt] ({44.75+13.5*#1-6.4},{-14-7*#2-2.9}) rectangle ({44.75+13.5*#1+6.4},{-14-7*#2+2.9});
        \node[chg] at ({44.75+13.5*#1},{-14-7*#2}) {#3};}
    \def\pjinh#1#2#3{\node[inh] at ({44.75+13.5*#1},{-14-7*#2}) {#3};}
    \def\pjref#1#2#3{\node[ref] at ({44.75+13.5*#1},{-14-7*#2}) {#3};}
    \def\pjsame#1#2{\fill[black!30] ({44.75+13.5*#1},{-14-7*#2}) circle[radius=0.45];}
    % outcome of a row: #1 row, #2 seam excess, #3 small-scale power, #4 spread--skill ratio (reference value 1 in each panel)
    \def\pjvrow#1#2#3#4{%
        \draw[pjv#1, line width=0.9pt] (108.5,{-14-7*#1}) -- ({108.5+10*(#2-1)},{-14-7*#1});
        \fill[pjv#1] ({108.5+10*(#2-1)},{-14-7*#1}) circle[radius=0.8];
        \node[vval, anchor=west] at ({108.5+10*(#2-1)+1.1},{-14-7*#1}) {#2};
        \draw[pjv#1, line width=0.9pt] (139,{-14-7*#1}) -- ({139+22*(#3-1)},{-14-7*#1});
        \fill[pjv#1] ({139+22*(#3-1)},{-14-7*#1}) circle[radius=0.8];
        \node[vval, anchor=west] at (140.1,{-14-7*#1}) {#3};
        \draw[pjv#1, line width=0.9pt] (159.5,{-14-7*#1}) -- ({159.5+40*(#4-1)},{-14-7*#1});
        \fill[pjv#1] ({159.5+40*(#4-1)},{-14-7*#1}) circle[radius=0.8];
        \node[vval, anchor=west] at (160.6,{-14-7*#1}) {#4};}
    % ---------------------------------------------------------------- frame and headers
    \fill[black!4] (0,-10.4) rectangle (165,-17.6);
    \foreach \i in {1,...,6} { \draw[black!12, line width=0.3pt] (0,{-10.5-7*\i}) -- (165,{-10.5-7*\i}); }
    \draw[black!55, line width=0.5pt] (0,-10.4) -- (165,-10.4);
    \draw[black!55, line width=0.5pt] (0,-59.5) -- (165,-59.5);
    \node[hd, anchor=south west] at (0.5,-9.6) {Decoder};
    \node[hd] at (30.5,-9.6) {derived\\from};
    \node[hd] at (44.75,-9.6) {Latent\\$\mathbf{Z}_b$};
    \node[hd] at (58.25,-9.6) {Context\\$\mathbf{C}_{b-1}$};
    \node[hd] at (71.75,-9.6) {Prior\\$p_0$};
    \node[hd] at (85.25,-9.6) {Anchor};
    \node[hd] at (98.75,-9.6) {Physics\\terms};
    \node[hd] at (115.5,-9.6) {Seam\\excess};
    \node[hd] at (137,-9.6) {Small-scale\\power};
    \node[hd] at (156.5,-9.6) {Spread--skill\\ratio};
    \node[hs, anchor=south] at (71.75,-3.2) {\textbf{What the decoder is made of}};
    \node[hs, anchor=south] at (136,-3.2) {\textbf{What it does to the forecasts} (test years, 50 members)};
    \draw[black!40, line width=0.3pt] (38.2,-3.4) -- (105.3,-3.4);
    \draw[black!40, line width=0.3pt] (107.5,-3.4) -- (165,-3.4);
    % reference lines of the outcome panels (value 1)
    \foreach \x in {108.5,139,159.5} { \draw[black!45, line width=0.4pt, densely dotted] (\x,-10.6) -- (\x,-59.3); \node[vval, text=black!60, anchor=north] at (\x,-59.7) {1}; }
    % ---------------------------------------------------------------- rows: names and what each is derived from
    \node[nm, pjv0] at (0.5,-14) {D2};                        \node[rel] at (30.5,-14) {(reference)};
    \node[nm, pjv1] at (0.5,-21) {D1};                        \node[rel] at (30.5,-21) {D2};
    \node[nm, pjv2] at (0.5,-28) {C-only};                    \node[rel] at (30.5,-28) {D2};
    \node[nm, pjv3] at (0.5,-35) {D2-corr};                   \node[rel] at (30.5,-35) {D2};
    \node[nm, pjv4] at (0.5,-42) {D2-cdrop};                  \node[rel] at (30.5,-42) {D2-corr};
    \node[nm, pjv5] at (0.5,-49) {D3-anchor};                 \node[rel] at (30.5,-49) {D2-cdrop};
    \node[nm, pjv6, align=left] at (0.5,-56) {D3-anchor,\\[-2pt]no physics}; \node[rel] at (30.5,-56) {D3-anchor};
    % ---------------------------------------------------------------- design matrix
    \pjref{0}{0}{bottleneck}   \pjref{1}{0}{every block}       \pjref{2}{0}{independent} \pjref{3}{0}{none}       \pjref{4}{0}{on}
    \pjsame{0}{1}              \pjchg{1}{1}{first block\\[-1.5pt]only} \pjsame{2}{1}     \pjsame{3}{1}            \pjsame{4}{1}
    \pjchg{0}{2}{none}         \pjsame{1}{2}                   \pjsame{2}{2}             \pjsame{3}{2}            \pjsame{4}{2}
    \pjsame{0}{3}              \pjsame{1}{3}                   \pjchg{2}{3}{spherical}   \pjsame{3}{3}            \pjsame{4}{3}
    \pjchg{0}{4}{with\\[-1.5pt]modulation} \pjchg{1}{4}{dropout $0.3$}     \pjinh{2}{4}{spherical}   \pjsame{3}{4}            \pjsame{4}{4}
    \pjinh{0}{5}{with\\[-1.5pt]modulation} \pjchg{1}{5}{residual,\\[-1.5pt]dropout $0.2$} \pjinh{2}{5}{spherical} \pjchg{3}{5}{frozen D0} \pjsame{4}{5}
    \pjinh{0}{6}{with\\[-1.5pt]modulation} \pjinh{1}{6}{residual,\\[-1.5pt]dropout $0.2$} \pjinh{2}{6}{spherical} \pjinh{3}{6}{frozen D0} \pjchg{4}{6}{off}
    % ---------------------------------------------------------------- measured outcome (generated from the result files)
    \pjvrow{0}{1.11}{0.99}{0.89}
    \pjvrow{1}{2.00}{0.97}{0.85}
    \pjvrow{2}{1.11}{0.99}{0.92}
    \pjvrow{3}{1.15}{0.57}{0.77}
    \pjvrow{4}{1.20}{0.63}{0.76}
    \pjvrow{5}{1.17}{0.66}{0.76}
    \pjvrow{6}{1.53}{0.71}{0.78}
    % ---------------------------------------------------------------- legend
    \fill[black!45, fill opacity=0.35, rounded corners=1pt] (38.4,-65.4) rectangle (43.4,-62.6);
    \node[vval, anchor=west, text=black!75] at (44.2,-64) {changed in this variant};
    \node[inh, anchor=west] at (72,-64) {gray: inherited from the variant it is derived from};
    \fill[black!30] (128.5,-64) circle[radius=0.45];
    \node[vval, anchor=west, text=black!75] at (129.8,-64) {as in D2};
    \end{tikzpicture}
    \caption{
    The decoder variants of the production run as an ablation matrix. Each
    row is a decoder and differs from the decoder in the second column only
    in the highlighted components (Table~\ref{tab:decoders} gives the
    complete definitions). D2, the best decoder, is the reference. D1 and
    C-only each take away one of its two conditioning pathways; D2-corr,
    D2-cdrop and D3-anchor add the components of implementation~v2 one
    after the other; and the last row removes the terminal-state physics
    terms from D3-anchor. Right: what each change does to the forecasts on
    the test years (means over the three seeds, ensembles of 50 members; % [M50]
    Tables~\ref{tab:production} and~\ref{tab:v3_structure}): the seam excess
    of Equation~\eqref{eq:seam}, the power of the members at zonal
    wavenumbers of ten and above relative to the analysis, and the
    spread--skill ratio at days 16--30; a value of one is the target in all
    three. Without the boundary context in every block the seam excess
    rises from $1.11$ to $2.00$ (D1). Removing the latent input changes
    neither the seams nor the small-scale power (C-only). The spherical
    prior removes small-scale power and spread (D2-corr and the rows below
    it), the anchor changes little (D3-anchor against D2-cdrop), and without
    the terminal-state terms the seam excess rises from $1.17$ to $1.53$.
    }
    \label{fig:variants}
\end{figure}

% ==================================================
\subsection{Frozen Inputs and Block Partition}
\label{subsec:bf_inputs}

After upstream training, the latent rollout
$\widehat{\mathbf{Z}}_{t+1:t+K}$ and the seasonal branch output
$\widehat{S}_{t+1:t+K}$ of Equation~\eqref{eq:lite_decoder} are computed once
for every forecast initialization and stored. The latents are standardized
with a single scale, as in \citet{lee2026vpa}:

\begin{equation}
\label{eq:latent_norm}
    \widetilde{\mathbf{Z}}_{t+k}
    =
    \frac{\widehat{\mathbf{Z}}_{t+k}-\mathbf{m}_Z}{\gamma^{*}},
    \qquad
    \gamma^{*}
    =
    \sqrt{
        \frac{1}{D}\sum_{j=1}^{D}
        \operatorname{Var}\!\left(\widehat{Z}_j\right)
        +\epsilon
    },
\end{equation}

where the mean $\mathbf{m}_Z\in\mathbb{R}^{D}$ and the variances of the latent
dimensions are computed from training rollouts only. The effective rank
\citep{roy2007effective} of the token covariance is recorded for the encoder
and for the rollout at several leads as a check against dimensional collapse.

The forecast horizon of $K=30$~days is divided into $B=K/\ell=6$ consecutive
blocks of $\ell=5$~days, $I_b=\{(b-1)\ell+1,\ldots,b\ell\}$ for
$b=1,\ldots,B$. For block $b$ we write
$\mathbf{Z}_b=(\widetilde{\mathbf{Z}}_{t+k})_{k\in I_b}$ and
$\widehat{\mathbf{S}}_b=(\widehat{S}_{t+k})_{k\in I_b}$. The generative target
is the block of standardized non-seasonal temperature anomalies and wind
anomalies,

\begin{equation}
\label{eq:block_target}
    \mathbf{Y}_b
    =
    \left(
        \frac{T_{t+k}-\mu-\widehat{S}_{t+k}}{\sigma_A},\;
        u'_{t+k},\;
        v'_{t+k}
    \right)_{k\in I_b}
    \in
    \mathbb{R}^{\ell\times 3\times H\times W}.
\end{equation}

The temperature anomaly is defined relative to the \emph{frozen seasonal
branch} $\widehat{S}$ rather than to the reference $S^{\mathrm{ref}}$. The
reconstruction $\widehat{T}=\mu+\widehat{S}+\widehat{A}$ of
Equation~\eqref{eq:reconstruction} is then exact for every decoder, and the
seasonal component remains deterministic and subject to
$\mathcal{L}_{\mathrm{temp}}$ only.

The boundary context of block $b$ is the state of the day that precedes it,
in the same units,

\begin{equation}
\label{eq:context}
    \mathbf{C}_{b-1}
    =
    \left(
        \frac{T_{t+(b-1)\ell}-\mu-\widehat{S}_{t+(b-1)\ell}}{\sigma_A},\;
        u'_{t+(b-1)\ell},\;
        v'_{t+(b-1)\ell}
    \right)
    \in
    \mathbb{R}^{3\times H\times W}.
\end{equation}

For $b=1$ this day is the initialization day $t$, the fields are the observed
ones, and $S^{\mathrm{ref}}_t$ takes the place of the seasonal branch. During
sampling every ensemble member carries its own context: for $b>1$,
$\mathbf{C}_{b-1}$ is the last day of the block that the member has just
generated.

% ==================================================
\subsection{Shared Backbone and Deterministic Decoder D0}
\label{subsec:bf_backbone}

All decoders use the same convolutional encoder--decoder network with a skip
connection \citep{ronneberger2015unet}. Full-resolution inputs are rearranged
to $16\times 32$ by a space-to-depth operation, processed by residual blocks
with group normalization at $16\times 32$ (128 channels) and at $8\times 16$
(256 channels), and returned to $32\times 64$, where a thin output stage that
also receives the full-resolution inputs produces the result. Convolutions
are padded periodically in longitude and by replication in latitude. Every
residual block receives a scalar embedding of the flow time, the lead time of
the block, the calendar date, and two flags that indicate whether latent and
boundary conditioning are present. Six static fields are provided as input
channels: the sines and cosines of latitude and longitude, the standardized
mean temperature $\mu$, and the standardized seasonal amplitude. The latent
tokens of the days that are handled in one call are projected to a spatial
feature map and added at the $8\times 16$ bottleneck. The last layer is
initialized to zero.

The deterministic decoder \textbf{D0} applies this network frame by frame,

\begin{equation}
\label{eq:d0}
    \widehat{\mathbf{Y}}^{\mathrm{det}}_{t+k}
    =
    D_0
    \left(
        \widetilde{\mathbf{Z}}_{t+k},
        \widehat{S}_{t+k},
        k,
        t+k
    \right),
\end{equation}

and is trained with the area-weighted squared error in standardized units and
with the spatial and coupled terms of Section~\ref{subsec:physics_informed},
weighted by $0.1$ and $0.05$. D0 has no stochastic input and no boundary
context. It serves two purposes. It is a capacity-matched deterministic
reference for the flow decoders, which the lightweight decoder of
Section~\ref{subsec:physical_decoding} is not, and it is the frozen anchor of
the residual decoder of Section~\ref{subsec:bf_anchor}. Its lead-time
embedding is defined for $k\leq K$ only.

% ==================================================
\subsection{Block Conditional Flow Matching: D1, D2 and C-only}
\label{subsec:bf_cfm}

The first ensemble decoders follow the Block-Flow design directly. A block is
generated by integrating an ODE in a flow time $\rho\in[0,1]$,

\begin{equation}
\label{eq:block_ode}
    \mathbf{X}_0=\boldsymbol{\xi}\sim p_0,
    \qquad
    \frac{d\mathbf{X}_{\rho}}{d\rho}
    =
    f_{\vartheta}
    \left(
        \mathbf{X}_{\rho},\rho
        \,\middle|\,
        \mathbf{Z}_b,\widehat{\mathbf{S}}_b,m_b\mathbf{C}_{b-1},m_b
    \right),
    \qquad
    \widehat{\mathbf{Y}}_b=\mathbf{X}_1,
\end{equation}

where $p_0$ is the noise prior of Section~\ref{subsec:bf_prior} and
$m_b\in\{0,1\}$ indicates whether the boundary context is given. The
indicator is passed to the network both as an input channel and through the
scalar embedding. The vector field is trained by conditional flow matching
with a linear path \citep{lipman2023flow,liu2023flow}. With
$\rho\sim\mathcal{U}[0,1]$ and
$\mathbf{X}_{\rho}=\rho\mathbf{Y}_b+(1-\rho)\boldsymbol{\xi}$,

\begin{equation}
\label{eq:fm_loss}
    \mathcal{L}_{\mathrm{FM}}
    =
    \mathbb{E}_{\rho,\boldsymbol{\xi},b}
    \left\|
        f_{\vartheta}
        \left(
            \mathbf{X}_{\rho},\rho
            \,\middle|\,
            \mathbf{Z}_b,\widehat{\mathbf{S}}_b,m_b\mathbf{C}_{b-1},m_b
        \right)
        -
        \left(
            \mathbf{Y}_b-\boldsymbol{\xi}
        \right)
    \right\|_{w}^{2},
\end{equation}

where $\|\cdot\|_w^2$ denotes a mean over variables, days and grid cells with
latitude weights proportional to $\cos\varphi+0.2$. The flow time $\rho$ and
the physical day are separate axes: the network sees $\rho$ only through the
scalar embedding, and no temporal or spatial derivative is ever applied to an
intermediate state $\mathbf{X}_{\rho}$ with $\rho<1$.

Three variants differ in their conditioning. \textbf{D1} (independent block
flow) receives the latent block and the seasonal fields for every block and
the observed context $\mathbf{C}_0$ for the first block only; later blocks
are generated from fresh noise without knowledge of the preceding block.
During training, half of its first-block samples are presented without
$\mathbf{C}_0$, so that the same network can be evaluated with the latent
pathway alone (``Z-only''). \textbf{D2} (conditioned block flow) receives
$\mathbf{C}_{b-1}$ for every block. \textbf{C-only} is D2 with the latent
tokens replaced by zeros, i.e., a decoder that propagates the preceding
weather without access to the latent forecast. D1 and D2 are the two
generative decoders of the original Block-Flow design; Z-only, C-only and D2
form the controlled comparison of the latent pathway and the
observation-space pathway.

\paragraph{Exposure to Generated Contexts.}
During training the context of a conditioned decoder is taken from the
verifying analysis, whereas during sampling it is generated by the model. Two
measures reduce this mismatch. Gaussian noise with a standard deviation of
$0.05$ in standardized units is added to every training context. In addition,
scheduled sampling \citep{bengio2015scheduled} replaces the context of a block
$b>1$ by the last day of the model's own sample of block $b-1$ with
probability

\begin{equation}
\label{eq:scheduled_sampling}
    p_{\mathrm{gen}}(s)
    =
    \frac{1}{2}
    \min\left\{
        1,
        \max\left\{
            0,
            \frac{s/n-0.3}{0.4}
        \right\}
    \right\},
\end{equation}

where $s$ is the current optimization step and $n$ the total number of steps.
That sample is generated without gradients, from the true context of block
$b-1$, with the training-time sampler of Section~\ref{subsec:bf_sampler}.

% ==================================================
\subsection{Terminal-State Physics}
\label{subsec:bf_physics}

Physics-informed terms are applied to generated samples at $\rho=1$ only. On
a sub-batch of 16 blocks per step, a sample $\mathbf{X}_1$ is generated with
gradients by the training-time sampler, the full state is reconstructed and
mapped to kelvin and meters per second with
Equation~\eqref{eq:reconstruction}, and the spatial loss
$\mathcal{L}_{\mathrm{spat}}$ and the coupled loss
$\mathcal{L}_{\mathrm{couple}}$ are evaluated. The coupled residual is
computed over the context day followed by the $\ell$ generated days, so that
it includes the pair of days that straddles the block boundary; this pair is
counted only when the model received the context. The decoder objective is

\begin{equation}
\label{eq:decoder_loss}
    \mathcal{L}_{\mathrm{dec}}
    =
    \mathcal{L}_{\mathrm{FM}}
    +\lambda_s^{\mathrm{dec}}
    \mathcal{L}_{\mathrm{spat}}
    \left(\mathbf{X}_1\right)
    +\lambda_{st}^{\mathrm{dec}}
    \mathcal{L}_{\mathrm{couple}}
    \left(\mathbf{C}_{b-1},\mathbf{X}_1\right),
    \qquad
    \lambda_s^{\mathrm{dec}}=\lambda_{st}^{\mathrm{dec}}=0.02.
\end{equation}

The temporal loss remains on the deterministic seasonal branch of the
upstream model. Four properties of these terms should be noted. First,
$\mathcal{L}_{\mathrm{spat}}$ compares the derivatives of a sample with those
of the verifying analysis and therefore pulls individual samples weakly
toward the truth, which may reduce the ensemble spread. Second, in the
synthetic sandbox of Section~\ref{subsec:sandbox} the coupled residual of an
ensemble member was unrelated to its error within a forecast (mean Spearman
rank correlations between $-0.03$ and $+0.04$ for the flow decoders), so that
selecting members by their residual is not used. Third, apart from the
optional Plan-B term, the two terms are the only part of the decoder
objective that is back-propagated through the sampler, so that the trained
vector field depends on the training-time sampler. Fourth, on ERA5 the
coupled prior does not describe the analyzed tendencies
(Section~\ref{subsubsec:coupled_fit}), so that the coupled term penalizes a
residual that the analysis itself does not keep small.

\paragraph{Measured Effect.}
A control decoder, D3-anchor trained without the two terms (suffix
\texttt{\_nophys}), measures their effect in the production run
(Sections~\ref{subsubsec:prod_ablations} and~\ref{subsubsec:prod_sampler}).
The terms lower the CRPS at days 1--5 by $0.020$~K and reduce the seam excess
from $1.53$ to $1.17$. They raise the CRPS at days 16--30 by $0.009$~K, and
they cause the slow convergence of the sampler: with them the ensemble
spread collapses at two to four Heun steps and sixteen steps are needed
before every decoder passes the convergence check, whereas without them the
CRPS at four steps is within 1\% of its converged value and eight steps are
converged. A converged ensemble therefore costs four times as many network
evaluations with the terms as without them. The
spatial and the coupled term were removed together, so the experiment does
not say which of the two is responsible, and the control exists for
D3-anchor only.

% ==================================================
\subsection{Two Problems of Direct Conditioned Decoding}
\label{subsec:bf_problems}

Sandbox experiments with the decoders of implementation~v1
(Section~\ref{subsec:sandbox}) confirmed that conditioning on the preceding
state removes the discontinuities that independent blocks show at block
boundaries, and that the conditioned decoder has short-range probabilistic
skill. They also exposed two problems, which motivate the remaining
components of this section.

\emph{Latent bypass and long-range drift.} A decoder that always receives the
preceding state can generate plausible blocks from that state alone. In the
sandbox, replacing the latent rollout of D2 by the rollout of another year
left its forecast almost unchanged, whereas the same exchange removed the
long-range skill of D0, and the anomaly correlation of D2 at days 16--30 was
close to zero. The information of the latent forecast was thus largely
unused, and errors of the observation-space chain accumulated over the
blocks.

\emph{Sampler and prior.} With the two-step Euler sampler of v1 the ensembles
were far too narrow. With independent noise in every grid cell, a
better-resolved sampler produced members with too much power at small scales
(3.3 times that of the verifying fields at zonal wavenumbers of ten and above
for D2 with three Heun steps).

\paragraph{Status on ERA5.}
Both observations were made on synthetic data, with small models that were
trained briefly and sampled with unconverged samplers, and neither carried
over to the production run in this form. D2 does not bypass the latent
forecast on ERA5: exchanging its latent rollout for that of another year
lowers its ACC at days 16--30 about as much as that of the anchored decoder,
and the swapped forecast follows the other year
(Section~\ref{subsubsec:prod_swap}). The members of the decoders with
independent noise have realistic power at small scales at the evaluation
sampler ($0.97$--$0.99$ of that of the verifying analysis at zonal
wavenumbers of ten and above) and too little, not too much, with two to
eight Heun steps. The excess that was seen in the sandbox with three Heun
steps did not recur with the fully trained models and is therefore not a
property of the prior (Section~\ref{subsubsec:prod_ablations}). The components that were designed
against the two problems are described next as they were built. None of
them improved on D2.

% ==================================================
\subsection{Context Dropout and Latent Modulation: D2-cdrop}
\label{subsec:bf_cdrop}

\textbf{D2-cdrop} keeps the direct formulation of D2 and changes how the two
pathways enter the network. During training the boundary context of a block
is removed with probability $p_{\mathrm{drop}}=0.30$: the context channels
are set to zero, and the indicator $m_b$ is set to zero in the input channel
and in the embedding. The vector field must then be able to generate a block
from $(\mathbf{Z}_b,\widehat{\mathbf{S}}_b)$ alone, in the same way in which
conditioning dropout is used to train conditional and unconditional
generative models jointly \citep{ho2022classifier}. Because the indicator is
explicit, the trained model can also be sampled without any boundary
context, which provides a latent-only reference for the same weights.

The second change concerns the latent conditioning. In D1 and D2 the
projected latent tokens are added once at the bottleneck. In D2-cdrop the
projected tokens pass through one further point-wise layer, are upsampled to
both working resolutions, and in addition modulate every residual block by
feature-wise linear modulation \citep{perez2018film},

\begin{equation}
\label{eq:film}
    \mathbf{h}
    \leftarrow
    \operatorname{GN}(\mathbf{x})
    \odot
    \left(
        1+\boldsymbol{\gamma}(\mathbf{Z}_b)
    \right)
    +\boldsymbol{\beta}(\mathbf{Z}_b),
\end{equation}

where $\operatorname{GN}$ denotes group normalization and the maps
$\boldsymbol{\gamma}$ and $\boldsymbol{\beta}$ are initialized to zero, so
that training starts from the behavior of the D2 backbone. D2-cdrop uses the
spherical prior of Section~\ref{subsec:bf_prior}.

\paragraph{Outcome.}
In the production run D2-cdrop differs from D2-corr, i.e., from D2 with the
same prior and without context dropout and modulation, by at most $0.014$~K
in CRPS, with opposite signs at short and long leads: context dropout and
latent modulation have no material effect
(Section~\ref{subsubsec:prod_ablations}). The boundary context itself is
needed. Sampling the trained model without it raises the CRPS at days 1--5
from $0.67$ to $0.78$~K and the seam excess from $1.20$ to $2.10$.

% ==================================================
\subsection{D0-Anchored Residual Flow: D3-anchor}
\label{subsec:bf_anchor}

\textbf{D3-anchor}, which was designed as the primary decoder of
implementation~v2, separates the part of the forecast that is determined by the latent rollout from the part that
must be sampled. The block is written as the frozen deterministic forecast
plus a stochastic residual,

\begin{equation}
\label{eq:anchor_decomposition}
    \mathbf{Y}_b
    =
    \sg
    \left(
        \widehat{\mathbf{Y}}^{\mathrm{det}}_b
    \right)
    +\mathbf{R}_b,
    \qquad
    \widehat{\mathbf{Y}}^{\mathrm{det}}_b
    =
    \left(
        D_0
        \left(
            \widetilde{\mathbf{Z}}_{t+k},\widehat{S}_{t+k},k,t+k
        \right)
    \right)_{k\in I_b},
\end{equation}

where D0 is the trained decoder of Equation~\eqref{eq:d0} with frozen weights
and $\sg(\cdot)$ indicates that no gradient reaches it. The flow generates the
residual block,

\begin{equation}
\label{eq:anchor_flow}
    \widehat{\mathbf{R}}_b
    \sim
    p_{\vartheta}
    \left(
        \mathbf{R}_b
        \,\middle|\,
        \mathbf{Z}_b,
        \widehat{\mathbf{S}}_b,
        \widehat{\mathbf{Y}}^{\mathrm{det}}_b,
        m_b\,\Delta\mathbf{C}_{b-1},
        m_b
    \right),
\end{equation}

with the objective of Equation~\eqref{eq:fm_loss} applied to
$\mathbf{R}_b=\mathbf{Y}_b-\sg(\widehat{\mathbf{Y}}^{\mathrm{det}}_b)$. The
anchor block is given to the network as $3\ell$ additional full-resolution
input channels. The boundary context is expressed as a departure from the
anchor as well:

\begin{equation}
\label{eq:anchor_context}
    \Delta\mathbf{C}_{b-1}
    =
    \mathbf{C}_{b-1}
    -\widehat{\mathbf{Y}}^{\mathrm{det}}_{t+(b-1)\ell}
    \quad (b\geq 2),
    \qquad
    \Delta\mathbf{C}_{0}
    =
    \mathbf{C}_{0}
    -\widehat{\mathbf{Y}}^{\mathrm{det}}_{t+1}.
\end{equation}

For $b\geq 2$ this is the residual that the member generated for the last day
of the preceding block. For the first block the observed state is compared
with the first forecast day of the anchor, because D0 has no output at lead
zero. The residual context is dropped with probability
$p_{\mathrm{drop}}=0.20$ during training. D3-anchor uses the latent
modulation of Section~\ref{subsec:bf_cdrop} and the spherical prior, and the
terminal-state physics terms are evaluated on the reconstructed state,

\begin{equation}
\label{eq:anchor_state}
    \widehat{\mathbf{U}}_b
    =
    \left[
        \mu+\widehat{\mathbf{S}}_b+\widehat{\mathbf{A}}_b,\;
        \widehat{\mathbf{u}}_b,\;
        \widehat{\mathbf{v}}_b
    \right],
    \qquad
    \left(
        \frac{\widehat{\mathbf{A}}_b}{\sigma_A},\;
        \widehat{\mathbf{u}}'_b,\;
        \widehat{\mathbf{v}}'_b
    \right)
    =
    \sg
    \left(
        \widehat{\mathbf{Y}}^{\mathrm{det}}_b
    \right)
    +\widehat{\mathbf{R}}_b,
\end{equation}

and not on the residual alone.

Two considerations motivate this construction. The deterministic forecast,
which in the sandbox carried the long-range signal of the latent rollout,
enters the output directly and cannot be bypassed. The quantity that is
passed from block to block is a residual, which has approximately zero mean
when D0 approximates the conditional mean, so that an error of the chain does
not shift the mean state.

The construction does not guarantee that the variance of the residual is
preserved. The flow-matching term places no penalty on it, and the
terminal-state spatial term compares the derivatives of every sample with
those of the verifying analysis (Section~\ref{subsec:bf_physics}).

\paragraph{Outcome.}
In the production run the anchor adds nothing. Against D2-cdrop, the direct
decoder with the same prior and the same latent modulation, the CRPS of
D3-anchor differs by $-0.004$, $+0.004$ and $+0.004$~K in the three ranges of
lead time, and its spread--skill ratio ($0.76$ for both), the structure
of its members and its response to the latent forecast are the same
(Sections~\ref{subsubsec:prod_ablations} and~\ref{subsubsec:prod_swap}).
Against D2 it is worse by $0.029$ to $0.043$~K, which is mainly the effect
of the spherical prior that it uses: D2-corr, which differs from D2 in the
prior only, is worse than D2 by $0.027$ to $0.033$~K. Neither of the two
considerations turned into an advantage: D2 responds to the latent forecast
without an anchor, and its CRPS at days 16--30 is lower than that of the
anchored decoder. The anchor was not combined with independent noise, so the
result is a statement about the anchor together with the spherical prior.

% ==================================================
\subsection{Cross-Year Difference Supervision (Plan-B)}
\label{subsec:bf_planb}

The Block-Flow design considered an auxiliary loss for the case that a
decoder ignores the year-specific information of the latent forecast. For
pairs of training forecasts that start on the same calendar date in different
years and are sampled with the same noise, the difference between the two
generated temperature fields is regressed onto the difference between the two
verifying fields; the term is added to the objective of D2 with a weight of
$0.25$. The design admitted this loss only if it improved the prediction of
anomalies on held-out years without degrading the calibration of extreme
events. In the sandbox pre-screening it improved the scores of days 1--15 but
did not change the anomaly correlation of the mean over days 15--30
significantly ($+0.02$, 95\% interval $[-0.02,+0.06]$). It increased the
ensemble-mean RMSE of days 16--30 ($3.44$~K against $3.24$~K for D2) and
significantly worsened the CRPS of days 16--30 and the Brier scores of both
tails. It was therefore rejected under the stated criterion. In this version
the variant is neither trained nor evaluated by default and must be requested
explicitly (\texttt{-{}-run\_planb}).

% ==================================================
\subsection{Noise Prior}
\label{subsec:bf_prior}

D1, D2 and C-only draw $\boldsymbol{\xi}$ from independent standard normal
variables in every grid cell, day and variable. On a latitude--longitude
grid this prior has no spatial structure and assigns the same variance per
cell to regions of very different area. The second prior is a Gaussian field
that is correlated in space and across the days of a block. In space it is
obtained by smoothing white noise on the sphere with $m$ implicit diffusion
steps, in the manner of the stochastic-partial-differential-equation
representation of Mat\'ern fields \citep{lindgren2011explicit}:

\begin{equation}
\label{eq:sphere_prior}
    \boldsymbol{\xi}
    =
    \mathbf{N}
    \left(
        \mathbf{I}-\eta\Delta_{\mathbb{S}^2}
    \right)^{-m}
    \mathbf{W},
    \qquad
    \eta=L_{\xi}^{2},
\end{equation}

where $\mathbf{W}$ is white noise on the sphere, with a variance per cell
that is inversely proportional to the cell area, $\Delta_{\mathbb{S}^2}$ is
the discrete Laplace--Beltrami operator that the physics terms also use, and
$\mathbf{N}$ is a diagonal normalization. The operator is diagonal in the
zonal wavenumber and tridiagonal in latitude with zero flux at the poles. It
is therefore periodic in longitude, and it removes short zonal waves toward
the poles, where grid cells are physically small. The normalization divides
by the exact standard deviation of every latitude row, so that every grid
cell has unit variance.

With $L_{\xi}=700$~km and $m=2$ the correlation between neighboring cells at
the equator, which are 625~km apart, is $0.89$, and the correlation falls to
$0.5$ at a distance of about $1{,}800$~km both at the equator and in
mid-latitudes. Across the $\ell$ days of a block the noise follows a
first-order autoregressive process with a lag-one correlation of $\phi=0.7$;
the noise of different blocks and of the three variables is independent. We
refer to this prior as the \emph{spherical prior}. It is the default for
D2-cdrop and D3-anchor. \textbf{D2-corr} denotes D2 trained with this prior
and otherwise unchanged, which isolates the effect of the prior. Any flow
decoder can be trained with either prior (suffixes \texttt{\_iid} and
\texttt{\_corr}). Implementation~v1 contained a correlated prior that was
obtained by smoothing white noise with a kernel in index space (D2-cn in
Table~\ref{tab:decoders}); the spherical prior replaces it.

\paragraph{Outcome.}
In the production run the spherical prior is worse than independent noise by
every measure. D2-corr and D2 differ in the prior only, and the CRPS of
D2-corr is higher by $0.033$, $0.027$ and $0.032$~K at days 1--5, 6--15 and
16--30. The members are too smooth: their power at zonal wavenumbers of ten
and above is $0.57$--$0.71$ of that of the verifying analysis, against
$0.97$--$0.99$ with independent noise. The ensembles are also more
under-dispersed, with spread--skill ratios of $0.76$--$0.78$ against
$0.85$--$0.92$, and their ensemble means are less accurate with ten and with
50 members (Section~\ref{subsubsec:prod_ablations}). The excess of
small-scale power that motivated the prior did not recur with the models of
the production run at any Heun sampler of the sweep
(Section~\ref{subsec:bf_problems}). The length scale, the smoothing
order and the day-to-day correlation of the prior were fixed in advance and
have not been tuned, so the result holds for this setting; a prior with a
shorter length scale or without the day-to-day correlation was not tried.

% ==================================================
\subsection{ODE Samplers and Convergence Control}
\label{subsec:bf_sampler}

Equation~\eqref{eq:block_ode} is integrated with $J$ steps of size $h=1/J$,
either with the explicit Euler method,
$\mathbf{X}\leftarrow\mathbf{X}+h\,f_{\vartheta}(\mathbf{X},\rho)$, or with
Heun's second-order method, which is also used for sampling diffusion models
\citep{karras2022elucidating},

\begin{equation}
\label{eq:heun}
    \mathbf{k}_1=f_{\vartheta}(\mathbf{X},\rho),
    \qquad
    \mathbf{X}
    \leftarrow
    \mathbf{X}
    +\frac{h}{2}
    \left[
        \mathbf{k}_1
        +f_{\vartheta}
        \left(
            \mathbf{X}+h\,\mathbf{k}_1,\rho+h
        \right)
    \right],
\end{equation}

and requires two network evaluations per step. Implementation~v1 used the
Euler method with $J=2$ both for evaluation and for the samples that are
generated during training. Since implementation~v2 the samples that are
generated during training---the terminal-state samples of
Section~\ref{subsec:bf_physics} and the generated contexts of scheduled
sampling---use Heun with $J_{\mathrm{train}}=4$. The evaluation sampler of
the production run is Heun with $J=16$, i.e., 32 network evaluations per
block. Implementation~v2 evaluated with $J=8$, which the sweeps showed to be too
few for most decoders, the best one among them.

\paragraph{Discretization Error of Few-Step Samplers.}
The dispersion of a sampler with few steps can be computed in closed form for
a Gaussian mode. Let a mode of the target have the standard deviation $s$
relative to the prior, with $X_0\sim\mathcal{N}(0,1)$ and
$X_1\sim\mathcal{N}(0,s^2)$ independent. The velocity field that minimizes
Equation~\eqref{eq:fm_loss} is linear,

\begin{equation}
\label{eq:optimal_field}
    f^{*}(x,\rho)
    =
    \mathbb{E}
    \left[
        X_1-X_0\mid X_{\rho}=x
    \right]
    =
    \frac{\rho s^{2}-(1-\rho)}{(1-\rho)^{2}+\rho^{2}s^{2}}\,x,
\end{equation}

and the exact flow maps the standard deviation $1$ of the prior to $s$. A
solver with $J$ steps multiplies $x$ by a deterministic factor instead, and
the ratio of this factor to $s$ is the ratio of sampled to true spread in that
mode (Table~\ref{tab:sampler_analytic}). Two Euler steps give the ratio
$s/(1+s^2)$, which is at most one half. Heun's method is accurate when prior
and target have similar widths ($0.3\lesssim s\lesssim 2$) and under-disperses
modes that are much wider than the prior.

This calculation describes the discretization error of the optimal field
only. The sweep of the production run
(Section~\ref{subsubsec:prod_sampler}, Table~\ref{tab:v3_sweep} and
Figure~\ref{fig:sweep}) shows when
it is a useful guide. For the decoder that is trained without terminal-state
physics terms the spread grows monotonically with the number of Heun steps,
the CRPS at four steps is within 1\% of its converged value, and eight steps
are converged, as the calculation suggests for modes of moderate width. For
every decoder that is trained with the terminal-state terms the spread
collapses at two to four Heun steps, and sixteen steps are needed before
all of them pass the check described below, which the calculation does not
predict. The number of steps is therefore not assumed
but examined with a sweep on the trained model, and the sweep has to be
repeated whenever the training objective changes.

\begin{table}[htbp]
    \centering
    \caption{
    Ratio of sampled to true spread of a Gaussian mode of relative width $s$
    (standard deviation of the target divided by that of the prior) under the
    optimal linear-path velocity field of
    Equation~\eqref{eq:optimal_field}, for explicit Euler and Heun samplers
    with $J$ steps. A value of one means that the sampler reproduces the
    spread of the mode.
    }
    \label{tab:sampler_analytic}
    \small
    \begin{tabular}{rccccccccc}
        \toprule
        & \multicolumn{3}{c}{Euler} & \multicolumn{6}{c}{Heun} \\
        \cmidrule(lr){2-4}\cmidrule(lr){5-10}
        $s$ & $J=2$ & $4$ & $8$ & $J=2$ & $3$ & $4$ & $8$ & $16$ & $32$ \\
        \midrule
        0.1 & 0.10 & 0.28 & 0.54 & 2.60 & 1.85 & 1.51 & 1.13 & 1.04 & 1.01 \\
        0.3 & 0.28 & 0.59 & 0.78 & 1.13 & 1.05 & 1.03 & 1.01 & 1.00 & 1.00 \\
        1   & 0.50 & 0.72 & 0.85 & 0.94 & 0.98 & 0.99 & 1.00 & 1.00 & 1.00 \\
        2   & 0.40 & 0.68 & 0.83 & 0.77 & 0.91 & 0.95 & 0.99 & 1.00 & 1.00 \\
        5   & 0.19 & 0.48 & 0.72 & 0.38 & 0.60 & 0.74 & 0.94 & 0.99 & 1.00 \\
        10  & 0.10 & 0.28 & 0.54 & 0.20 & 0.34 & 0.46 & 0.77 & 0.94 & 0.99 \\
        \bottomrule
    \end{tabular}
\end{table}

\paragraph{Convergence Check.}
Every evaluation run samples the flow decoders with Euler steps
($J=1,2,4,8$; $J=2,8$ for D1) and Heun steps ($J=2,3,4,8,16,32$) on every
second evaluation forecast with identical noise. The evaluation sampler is
compared with the finest sampler of the sweep, Heun with $J=32$ and 64
network evaluations per block, for the lead days 16--30. A decoder is flagged
as \emph{not converged} (\texttt{NOT CONVERGED} in the run summary) if the
spread--skill ratios of the two samplers differ by more than $0.05$ or their
CRPS by more than $2\%$. Since implementation~v3 the sweep includes C-only
and the control without terminal-state terms. Any decoder can also be
re-evaluated with any sampler on the full evaluation set.

A flag means that the scores at the evaluation sampler depend on the sampler
and must not be read as properties of the decoder. In the production run no
decoder is flagged: with sixteen Heun steps all seven flow decoders pass the
check in all three seeds, on the validation years and on the test years. The
tolerance is not tight for the decoders with independent noise, whose
spread--skill ratio still rises by $0.02$ to $0.05$ between sixteen and
thirty-two steps (Section~\ref{subsubsec:prod_sampler}).

% ==================================================
\subsection{Mixed-Precision Policy}
\label{subsec:precision}

Training and sampling on the GPU use automatic mixed precision with the
16-bit \texttt{bfloat16} format for the parts of the networks that dominate
the cost, and 32-bit floating point for every quantity that enters a
recursion, an integration, a derivative or a score
(Table~\ref{tab:precision}). The latent rollout is kept in single precision
because its output feeds the seasonal branch, whose second time difference is
compared with a scale of the order of $10^{-3}$~K\,day$^{-2}$
(Section~\ref{subsec:physics_informed}). In the sandbox, the normalized
temporal loss of a trained upstream model was $0.734$ in single precision,
$0.737$ under this policy, and $4.98$ when the rollout was also run in
\texttt{bfloat16} (96 validation windows, autocast on a CPU). Reduced-precision
matrix multiplication (TF32) is disabled, so that the single-precision
regions are evaluated in true single precision. All ERA5 runs completed under
this policy with finite metrics. A comparison of single precision with
\texttt{bfloat16} has not been made on the GPU; the sandbox comparison on a
CPU is the only one, and the policy is therefore not verified for the GPU.

\begin{table}[htbp]
    \centering
    \caption{
    Numerical precision by component under automatic mixed precision.
    }
    \label{tab:precision}
    \small
    \begin{tabular}{@{}L{118mm}l@{}}
        \toprule
        Component & Precision \\
        \midrule
        Upstream frame encoder and EMA target encoder & \texttt{bfloat16} \\
        Trunk of every decoder network ($16\times 32$ and $8\times 16$ stages, including the latent modulation) & \texttt{bfloat16} \\
        \midrule
        Temporal context module (GRU) and recursive latent rollout & \texttt{float32} \\
        Lightweight decoder and seasonal branch & \texttt{float32} \\
        Full-resolution output stage of the decoders, ODE state (Euler and Heun), noise prior, flow-matching target, and D0 anchor output & \texttt{float32} \\
        Spherical gradient and Laplace--Beltrami operators, all physics losses, and all evaluation metrics & \texttt{float32} \\
        \midrule
        Calendar phases $\omega t$ & \texttt{float64} \\
        \bottomrule
    \end{tabular}
\end{table}

\section{Data}
\label{sec:data}

\subsection{Dataset Description}
\label{subsec:dataset}

To investigate the effectiveness of PINT-JEPA in
spatiotemporal scientific forecasting, we consider
the WeatherBench benchmark
\citep{rasp2020weatherbench,rasp2024weatherbench2},
which provides standardized atmospheric datasets
and evaluation protocols for data-driven weather
forecasting.

WeatherBench is constructed from the European Centre
for Medium-Range Weather Forecasts (ECMWF) ERA5
reanalysis dataset \citep{hersbach2020era5}, which provides globally distributed
atmospheric observations estimated through numerical
weather modeling and data assimilation.

The original PINT framework \citep{park2025pint}
investigated long-term temperature forecasting using
spatially aggregated time-series observations from
selected geographic regions.

In contrast, the present study extends the forecasting
domain from individual regional time series to
globally distributed spatiotemporal physical fields.

Rather than averaging neighboring grid cells into
a single scalar observation, PINT-JEPA retains
the spatial organization of atmospheric variables.

This representation enables the investigation of
spatial dependencies, geographic heterogeneity,
seasonal variability, and coupled spatiotemporal
physical processes.

For computational accessibility, we consider an
initial spatial resolution of $5.625^{\circ}$,
corresponding to a global latitude--longitude grid
of approximately $32\times64$ spatial locations.

Higher-resolution configurations may subsequently
be considered to investigate the scalability of
the proposed framework.

\paragraph{Implemented Data Source.}
The data are read from the WeatherBench~2 archive
\citep{rasp2024weatherbench2}: the six-hourly ERA5 fields on the
$64\times 32$ equiangular grid without poles (conservative regridding,
dataset \texttt{1959-2023\_01\_10-6h-64x32\_equiangular\_conservative}),
restricted to the years 1979--2022. The variables \texttt{2m\_temperature},
\texttt{10m\_u\_component\_of\_wind} and \texttt{10m\_v\_component\_of\_wind}
are converted to daily means and cached in a single file of 377~MB, which
holds $16{,}071$ consecutive days from January~1, 1979 to December~31, 2022.
In this record the daily-mean temperature ranges from $196.6$ to $316.1$~K
with an area-weighted mean of $287.4$~K, and the largest absolute daily-mean
wind components are $24.5$~m\,s$^{-1}$ (eastward) and $25.4$~m\,s$^{-1}$
(northward). The source, the grid, the variables and the chronological split
are those that the preprint proposed, and this is their first execution; the
only deviation is the daily mean (Section~\ref{subsec:temporal_aggregation}).

% ==================================================
\subsection{Physical Variables}
\label{subsec:physical_variables}

The primary forecasting variable is near-surface
air temperature, represented by the ERA5
2-meter temperature variable.

To investigate coupled spatiotemporal dynamics,
we additionally consider horizontal wind
components as auxiliary physical variables.

Specifically, the multivariate physical field
at time $t$ is represented as

\begin{equation}
    \mathbf{U}_t
    =
    \begin{bmatrix}
        T_t \\
        v_t^{(u)} \\
        v_t^{(v)}
    \end{bmatrix}
    \in
    \mathbb{R}^{3\times H\times W},
\end{equation}

where $T_t$ denotes the 2-meter temperature,
$v_t^{(u)}$ denotes the eastward wind component,
and $v_t^{(v)}$ denotes the northward wind component.

The horizontal velocity field is therefore

\begin{equation}
    \mathbf{v}_t
    =
    \begin{bmatrix}
        v_t^{(u)} \\
        v_t^{(v)}
    \end{bmatrix}.
\end{equation}

These variables provide the physical information
required to investigate the effective
advection--diffusion prior introduced in
Section~\ref{subsec:physics_informed}.

Table~\ref{tab:physical_variables} summarizes
the primary variables considered in this study.

\begin{table}[htbp]
    \centering
    \caption{
    Atmospheric variables considered in the
    proposed PINT-JEPA forecasting framework.
    }
    \label{tab:physical_variables}
    \begin{tabular}{llll}
        \toprule
        Variable & Symbol & Unit & Role \\
        \midrule
        2-m temperature
        & $T$
        & K
        & Primary target \\

        10-m U-wind
        & $v^{(u)}$
        & m/s
        & Eastward transport \\

        10-m V-wind
        & $v^{(v)}$
        & m/s
        & Northward transport \\
        \bottomrule
    \end{tabular}
\end{table}

Two complementary experimental configurations
are considered:

\begin{itemize}
    \item \textbf{Univariate forecasting:}
    PINT-JEPA predicts spatially distributed
    temperature fields using temporal and
    spatial regularization.

    \item \textbf{Multivariate forecasting:}
    PINT-JEPA jointly models temperature and
    horizontal wind fields, enabling the
    investigation of coupled spatiotemporal
    regularization.
\end{itemize}

The univariate configuration provides a direct
extension of the original PINT framework,
whereas the multivariate configuration
investigates the potential benefits of
incorporating additional physical information.

Because the wind components are measured at
10 meters above the surface while temperature
is measured at 2 meters, the horizontal wind
field is interpreted as an approximate proxy
for near-surface transport rather than an
exact velocity field governing temperature
evolution.

The pipeline that is implemented for this version uses the multivariate
configuration ($C=3$) throughout. The univariate configuration remains a
planned ablation.

% ==================================================
\subsection{Spatial Representation}
\label{subsec:spatial_representation}

Atmospheric observations are represented on a
regular latitude--longitude grid:

\begin{equation}
    \Omega
    =
    \left\{
        (\varphi_i,\ell_j)
        \mid
        i=1,\ldots,H,\;
        j=1,\ldots,W
    \right\},
\end{equation}

where $\varphi_i$ and $\ell_j$ denote latitude
and longitude, respectively.

For each time step, the atmospheric field is
represented as

\begin{equation}
    \mathbf{U}_t
    \in
    \mathbb{R}^{C\times H\times W}.
\end{equation}

Unlike conventional regional time-series
forecasting, this representation preserves
the geographical arrangement of physical
observations.

Consequently, the model can investigate
interactions among neighboring regions as
well as long-range spatial dependencies.

For the initial experimental configuration,

\begin{equation}
    H=32,
    \qquad
    W=64,
\end{equation}

resulting in

\begin{equation}
    N_{\mathrm{grid}}
    =
    H\times W
    =
    2048
\end{equation}

spatial grid locations per time step.

To account for the unequal geographical
areas represented by latitude--longitude
grid cells, latitude-dependent spatial
weights are employed:

\begin{equation}
    a_{i,j}
    =
    \frac{
        \cos(\varphi_i)
    }{
        \displaystyle
        \sum_{i'=1}^{H}
        \sum_{j'=1}^{W}
        \cos(\varphi_{i'})
    }.
\end{equation}

These weights are used in both the
physical-state prediction objective and
global forecasting evaluation.

Longitude is treated as a periodic
coordinate, while spatial derivative
calculations account for the geometry
of the spherical domain.

Grid cells near the poles require
appropriate numerical treatment to
avoid instability associated with
the spherical coordinate system.

In the implemented pipeline the grid has cell centers at the latitudes
$-87.1875^{\circ},\ldots,87.1875^{\circ}$, stored from south to north, and at
the longitudes $0^{\circ},\ldots,354.375^{\circ}$, so that no grid point lies
on a pole. The discretization of the differential operators and the treatment
of the polar rows are described in Section~\ref{subsec:physics_informed}.

% ==================================================
\subsection{Temporal Aggregation}
\label{subsec:temporal_aggregation}

Following the long-horizon forecasting
motivation of PINT \citep{park2025pint},
we consider daily atmospheric observations.

Given sub-daily atmospheric measurements,
daily fields are obtained through temporal
aggregation:

\begin{equation}
    \mathbf{U}_{d}
    =
    \frac{1}{M_d}
    \sum_{m=1}^{M_d}
    \mathbf{U}_{d,m},
\end{equation}

where $M_d$ denotes the number of
available observations within day $d$.

The implemented pipeline averages the four six-hourly
analyses of each day (00, 06, 12 and 18~UTC), i.e., $M_d=4$;
an hourly product would give $M_d=24$.

Daily aggregation reduces computational
requirements and emphasizes temporal
patterns relevant to seasonal and
long-horizon forecasting.

The resulting dataset is represented as

\begin{equation}
    \mathcal{D}
    =
    \left\{
        \mathbf{U}_1,
        \mathbf{U}_2,
        \ldots,
        \mathbf{U}_{N_t}
    \right\},
\end{equation}

where $N_t$ denotes the total number
of daily observations.

For the multivariate configuration,

\begin{equation}
    \mathcal{D}
    \in
    \mathbb{R}^{N_t\times3\times32\times64}.
\end{equation}

Daily aggregation necessarily removes
sub-daily atmospheric variability.

Therefore, the proposed experimental
setting focuses on daily-scale forecasting
and seasonal evolution rather than
high-frequency weather prediction.

Furthermore, daily averaging of temperature
and wind does not preserve all sub-daily
transport interactions.

The coupled physical residual is consequently
interpreted as an effective daily-scale
regularization objective.

% ==================================================
\subsection{Data Partitioning}
\label{subsec:data_partitioning}

To ensure temporally consistent evaluation,
the dataset is partitioned chronologically
into training, validation, and test sets.

Random partitioning of individual observations
is avoided because atmospheric fields exhibit
strong temporal autocorrelation.

Randomly assigning temporally adjacent
observations to different subsets could
introduce information leakage and produce
overly optimistic forecasting results.

The proposed chronological partitioning
is summarized in Table~\ref{tab:data_split}.

\begin{table}[htbp]
    \centering
    \caption{
    Chronological partitioning of the ERA5 record in the implemented
    pipeline. A valid initialization is a day whose 90-day context and 30-day
    target window lie entirely inside the partition.
    }
    \label{tab:data_split}
    \begin{tabular}{lcccc}
        \toprule
        Dataset & Period & Years & Days & Valid initializations \\
        \midrule
        Training   & 1979--2015 & 37 & 13,514 & 13,395 \\
        Validation & 2016--2018 & 3  & 1,096  & 977 \\
        Test       & 2019--2022 & 4  & 1,461  & 1,342 \\
        \midrule
        Total      & 1979--2022 & 44 & 16,071 & 15,714 \\
        \bottomrule
    \end{tabular}
\end{table}

The training set is used to estimate
model parameters, normalization statistics,
seasonal reference fields, and characteristic
physical residual scales.

In the implemented pipeline the validation set is used
to choose the number of upstream training steps, to
select the checkpoints of the upstream model and of the
decoders, and to confirm the evaluation sampler
(Section~\ref{subsubsec:prod_protocol}). No search over
physics-informed loss weights has been performed.

The test set is reserved for forecasting evaluation.
It was scored more than once in the course of this work,
which Section~\ref{subsubsec:prod_protocol} discloses.

All forecasting windows are constructed
within their corresponding temporal
partitions to prevent target observations
from crossing dataset boundaries.

No test observations are used to estimate
normalization statistics, seasonal
reference fields or physical coefficients,
and every setting of the reported configuration
was chosen on the validation years. Which settings
were re-examined was, however, influenced by an
earlier evaluation on the test years
(Section~\ref{subsubsec:prod_protocol}).

% ==================================================
\subsection{Data Normalization}
\label{subsec:data_normalization}

Atmospheric variables exhibit substantially
different numerical scales and physical units.

To facilitate stable neural optimization,
each physical variable is standardized
using statistics estimated exclusively
from the training set.

For physical variable $c$, the area-weighted training
mean and standard deviation are defined as

\begin{equation}
\label{eq:train_mean}
    \mu_c
    =
    \frac{1}{N_{\mathrm{train}}}
    \sum_{t\in\mathcal{T}_{\mathrm{train}}}
    \sum_{i=1}^{H}
    \sum_{j=1}^{W}
    a_{i,j}U_{t,c,i,j},
\end{equation}

and

\begin{equation}
\label{eq:train_std}
\begin{aligned}
    \sigma_c^2
    =
    \frac{1}{N_{\mathrm{train}}}
    \sum_{t\in\mathcal{T}_{\mathrm{train}}}
    \sum_{i=1}^{H}
    \sum_{j=1}^{W}
    a_{i,j}
    \left(
        U_{t,c,i,j}-\mu_c
    \right)^2.
\end{aligned}
\end{equation}

The preprint specified a standardization of every variable with these two
global statistics. The implementation keeps it for the temperature channel of
the encoder input and otherwise standardizes \emph{anomalies}, because the
decoders generate departures from the seasonal cycle, whereas the physics
terms require the absolute fields.

For temperature, the location-dependent mean $\mu(\mathbf{x})$ and the
seasonal reference $S^{\mathrm{ref}}(\mathbf{x},t)$ of
Section~\ref{subsec:seasonal_reference} define the non-seasonal anomaly
$A=T-\mu-S^{\mathrm{ref}}$, which is divided by its area-weighted
root-mean-square value over the training period,

\begin{equation}
\label{eq:sigma_a}
    \sigma_A^{2}
    =
    \frac{1}{N_{\mathrm{train}}}
    \sum_{t\in\mathcal{T}_{\mathrm{train}}}
    \sum_{i=1}^{H}
    \sum_{j=1}^{W}
    a_{i,j}A_{t,i,j}^{2}.
\end{equation}

For the wind components, a smooth daily climatology with three annual
harmonics (Equation~\eqref{eq:clim3}) is fitted at every location to the
training period, and the departures from it are divided by one global scale
per component:

\begin{equation}
\label{eq:wind_anomaly}
    u'
    =
    \frac{u-u^{\mathrm{clim}}}{\sigma_u},
    \qquad
    v'
    =
    \frac{v-v^{\mathrm{clim}}}{\sigma_v}.
\end{equation}

The prediction targets are $(A/\sigma_A,u',v')$. The encoder additionally
receives the globally standardized temperature $(T-\mu_T)/\sigma_T$, with
$\mu_T$ and $\sigma_T$ from Equations~\eqref{eq:train_mean}
and~\eqref{eq:train_std}, as a fourth input channel that carries the absolute
thermal state.

The same training-derived statistics
are applied to the validation and
test datasets.

Before evaluating physics-informed
residuals, predicted variables are
transformed back into their original
physical units with Equation~\eqref{eq:reconstruction}.

This inverse transformation is necessary
because physical differential equations
and transport coefficients are defined
with respect to physically meaningful
units.

In particular, temporal derivatives,
spatial gradients, and coupled physical
residuals are evaluated using consistent
physical units.

For transport-related residuals, temperature is expressed in kelvin,
velocity in meters per second, and distances in meters. Tendencies are
expressed in kelvin per day, i.e., the advective and diffusive terms are
multiplied by $86{,}400$~s\,day$^{-1}$.

% ==================================================
\subsection{Seasonal Reference Field Estimation}
\label{subsec:seasonal_reference}

The temporal physics-informed component
of PINT-JEPA is motivated by the
periodic structure of atmospheric
temperature variability.

To distinguish seasonal dynamics from
short-term atmospheric fluctuations,
we decompose temperature into

\begin{equation}
    T(\mathbf{x},t)
    =
    \mu(\mathbf{x})
    +
    S(\mathbf{x},t)
    +
    A(\mathbf{x},t),
\end{equation}

where $\mu(\mathbf{x})$ denotes the
location-dependent mean,
$S(\mathbf{x},t)$ denotes seasonal
variability, and $A(\mathbf{x},t)$
denotes non-seasonal variability.

Following the harmonic prior employed
in PINT \citep{park2025pint}, a reference
seasonal field is estimated using
harmonic regression:

\begin{equation}
\label{eq:harmonic_regression}
\begin{aligned}
    T^{\mathrm{ref}}(\mathbf{x},t)
    ={}&
    \alpha_0(\mathbf{x})
    \\
    &+
    \alpha_1(\mathbf{x})
    \sin(\omega t)
    \\
    &+
    \beta_1(\mathbf{x})
    \cos(\omega t),
\end{aligned}
\end{equation}

where

\begin{equation}
    \omega
    =
    \frac{2\pi}{365.25}
\end{equation}

denotes the annual angular frequency
when time is expressed in days.

The seasonal reference component is

\begin{equation}
\label{eq:seasonal_reference}
\begin{aligned}
    S^{\mathrm{ref}}(\mathbf{x},t)
    ={}&
    \alpha_1(\mathbf{x})
    \sin(\omega t)
    \\
    &+
    \beta_1(\mathbf{x})
    \cos(\omega t).
\end{aligned}
\end{equation}

The regression coefficients are estimated
independently at each spatial location
using training observations:

\begin{equation}
\begin{aligned}
    \boldsymbol{\gamma}^{*}(\mathbf{x})
    =
    \arg\min_{\boldsymbol{\gamma}}
    \sum_{t\in\mathcal{T}_{\mathrm{train}}}
    \left[
        T(\mathbf{x},t)
        -
        T^{\mathrm{ref}}(\mathbf{x},t)
    \right]^2,
\end{aligned}
\end{equation}

where

\begin{equation}
    \boldsymbol{\gamma}(\mathbf{x})
    =
    \begin{bmatrix}
        \alpha_0(\mathbf{x}) \\
        \alpha_1(\mathbf{x}) \\
        \beta_1(\mathbf{x})
    \end{bmatrix}.
\end{equation}

The estimated coefficients define
location-specific seasonal amplitude
and phase.

The seasonal amplitude is given by

\begin{equation}
    A_{\mathrm{season}}(\mathbf{x})
    =
    \sqrt{
        \alpha_1(\mathbf{x})^2
        +
        \beta_1(\mathbf{x})^2
    }.
\end{equation}

This spatially distributed seasonal
reference provides a generalization
of the harmonic prior from individual
time series to geographical fields.

The resulting reference is used for
seasonal supervision. Its use as an
independent statistical forecasting
baseline is planned.

Because the reference seasonal field
is estimated exclusively from training
observations, its evaluation at future
calendar dates does not require access
to future atmospheric measurements.

\paragraph{Climatological Reference for Anomalies.}
A second, smoother reference is used wherever anomalies with respect to the
climatological seasonal cycle are needed, namely for the anomaly correlation
coefficient, the climatology forecast, the event thresholds, and the wind
reference state of Section~\ref{subsec:data_normalization}. It is a daily
climatology with three annual harmonics,

\begin{equation}
\label{eq:clim3}
    U^{\mathrm{clim}}_{c}(\mathbf{x},t)
    =
    c_{0,c}(\mathbf{x})
    +\sum_{h=1}^{3}
    \left[
        a_{h,c}(\mathbf{x})\sin(h\omega t)
        +b_{h,c}(\mathbf{x})\cos(h\omega t)
    \right],
\end{equation}

fitted by least squares at every location to the training years 1979--2015.
Both references are stationary: they contain no trend. Anomalies of the test
years 2019--2022 with respect to them therefore include the change of the
mean state between the two periods, which matters for the interpretation of
the anomaly correlation (Section~\ref{subsubsec:prod_swap}).

% ==================================================
\subsection{Spatiotemporal Window Construction}
\label{subsec:window_construction}

To construct training samples for
PINT-JEPA, the chronological atmospheric
dataset is transformed into overlapping
spatiotemporal forecasting windows.

Given a historical context length $L$
and a forecasting horizon $K$, each
sample consists of an input sequence

\begin{equation}
    \mathcal{X}_t
    =
    \left\{
        \mathbf{U}_{t-L+1},
        \ldots,
        \mathbf{U}_{t}
    \right\},
\end{equation}

and a corresponding target sequence

\begin{equation}
    \mathcal{Y}_t
    =
    \left\{
        \mathbf{U}_{t+1},
        \ldots,
        \mathbf{U}_{t+K}
    \right\}.
\end{equation}

The resulting input and target tensors
are represented as

\begin{equation}
    \mathcal{X}_t
    \in
    \mathbb{R}^{L\times C\times H\times W},
\end{equation}

and

\begin{equation}
    \mathcal{Y}_t
    \in
    \mathbb{R}^{K\times C\times H\times W}.
\end{equation}

For a chronological dataset containing
$N_t$ observations and a sliding-window
stride $s$, the number of valid samples is

\begin{equation}
    N_{\mathrm{samples}}
    =
    \left\lfloor
        \frac{N_t-L-K}{s}
    \right\rfloor
    +1,
\end{equation}

assuming $N_t\geq L+K$.

Following the original PINT forecasting
configuration, we consider an initial
historical context of 90 days and
a prediction window of 30 days:

\begin{equation}
    L=90,
    \qquad
    K=30.
\end{equation}

For the multivariate forecasting setting,
each input sample has the shape

\begin{equation}
    \mathcal{X}_t
    \in
    \mathbb{R}^{90\times3\times32\times64},
\end{equation}

while the corresponding target sample is

\begin{equation}
    \mathcal{Y}_t
    \in
    \mathbb{R}^{30\times3\times32\times64}.
\end{equation}

Shorter historical contexts and training
horizons may be considered during
computational ablation studies.

For long-horizon forecasting, recursive
latent predictions are evaluated at

\begin{equation}
    \mathcal{K}_{\mathrm{eval}}
    =
    \{1,7,30,90,365\}
    \quad \text{days}.
\end{equation}

The training prediction window and
the evaluation horizon are treated
as independent experimental parameters.

Forecasting beyond the training horizon
is performed through recursive latent
rollouts without access to intermediate
ground-truth observations.

The implemented pipeline uses a stride of $s=1$~day, which gives the numbers
of valid initializations in Table~\ref{tab:data_split}. The default
evaluation horizons of the extended rollout are 1, 7, 30 and 90~days; the
365-day horizon is optional and has not yet been evaluated on ERA5.

% ==================================================
\subsection{Limited-Observation Settings}
\label{subsec:limited_observations}

\emph{Status: planned.} The masking experiments of this subsection are
specified as in the preprint and are not implemented in the current code;
the encoder of this version receives complete fields.

Scientific observations are frequently
incomplete due to sensor limitations,
measurement costs, and heterogeneous
geographical coverage.

To investigate the robustness of
PINT-JEPA under limited observations,
we consider controlled spatial masking
and reduced-data experiments.

Let

\begin{equation}
    \mathbf{M}_t
    \in
    \{0,1\}^{C\times H\times W}
\end{equation}

denote a binary observation mask,
where a value of one indicates
an available observation.

The masked input is represented as

\begin{equation}
    \mathbf{U}_t^{\mathrm{obs}}
    =
    \mathbf{M}_t
    \odot
    \widetilde{\mathbf{U}}_t,
\end{equation}

where $\odot$ denotes element-wise
multiplication.

To distinguish missing observations
from genuine zero-valued standardized
observations, the mask is provided
as an additional model input:

\begin{equation}
    \mathbf{U}_t^{\mathrm{input}}
    =
    \operatorname{Concat}
    \left(
        \mathbf{U}_t^{\mathrm{obs}},
        \mathbf{M}_t
    \right).
\end{equation}

The proposed observation availability
ratios are

\begin{equation}
    \rho
    \in
    \{0.25,0.50,0.75,1.00\},
\end{equation}

where $\rho=1.00$ corresponds to
complete spatial observations.

Two masking strategies are considered:

\begin{itemize}
    \item \textbf{Random spatial masking:}
    Individual grid locations are
    randomly withheld.

    \item \textbf{Structured spatial masking:}
    Contiguous geographical regions
    are withheld to simulate spatially
    heterogeneous observation coverage.
\end{itemize}

The complete future fields remain
available as evaluation targets.

This setting investigates whether
physics-informed latent predictive
learning improves forecasting robustness
when historical observations are
spatially incomplete.

The masking configurations represent
controlled synthetic observation
limitations rather than naturally
occurring missingness in ERA5.

% ==================================================
\subsection{Data Validation}
\label{subsec:data_validation}

Errors in the orientation or in the units of gridded data change the sign of
meridional derivatives, the area weights and the calendar without causing a
run-time failure. The cached record is therefore validated when it is built
and every time it is loaded. The checks comprise a checksum of all fields and
dates; the array shapes and the absence of missing values; plausible ranges
for temperature in kelvin and for wind in meters per second, with a specific
message for data in degrees Celsius; consecutive days that cover whole
calendar years; the grid coordinates; and three tests of the physical
orientation of the data themselves, which coordinate arrays alone would not
reveal: the first latitude row must be the Antarctic one, July must be warmer
than January at $59^{\circ}$\,N, and the grid cell on the Tibetan Plateau
must be colder than the cells over the Sahara at $31^{\circ}$\,N.

With the option \texttt{-{}-require\_era5}, which the production run used, the
pipeline stops before any training if the record is missing, if it fails
validation, or if preprocessed statistics from another data source are
present. Without this option the code falls back to a synthetic generator and
announces that it does so. The data source of every result is recorded
together with the metrics.

% ==================================================
\subsection{Dataset Configuration Summary}
\label{subsec:dataset_summary}

Table~\ref{tab:dataset_summary} summarizes
the proposed experimental dataset
configuration.

\begin{table}[htbp]
    \centering
    \caption{
    Summary of the dataset configuration of the implemented pipeline.
    }
    \label{tab:dataset_summary}
    \begin{tabular}{ll}
        \toprule
        Configuration & Description \\
        \midrule
        Data source & ERA5 via WeatherBench~2 (six-hourly, $64\times 32$ equiangular) \\
        Spatial coverage & Global \\
        Spatial resolution & $5.625^{\circ}$ \\
        Spatial grid & $32\times64$ \\
        Number of grid cells & 2,048 \\
        Temporal resolution & Daily mean of four six-hourly analyses \\
        Primary variable & 2-m temperature \\
        Auxiliary variables & 10-m U/V wind \\
        Number of variables & 3 (univariate configuration planned) \\
        Period & 1979--2022 (16,071 days) \\
        Training period & 1979--2015 (13,395 initializations) \\
        Validation period & 2016--2018 (977 initializations) \\
        Test period & 2019--2022 (1,342 initializations) \\
        Historical context & 90 days \\
        Training horizon & 30 days (six five-day blocks for the Block-Flow decoders) \\
        Evaluation horizons & 1, 7, 30, 90 days (365 days optional) \\
        Normalization & Training-set statistics; standardized anomalies \\
        Spatial weighting & Latitude-based area weighting; polar taper for derivative terms \\
        Seasonal prior & Annual harmonic regression \\
        Climatological reference & Three-harmonic daily climatology of the training years \\
        Ensemble evaluation & 195 test forecasts with 50 members, 142 validation forecasts with 10 \\ % [M50] [M10]
        Observation ratios & 25\%, 50\%, 75\%, 100\% (planned) \\
        \bottomrule
    \end{tabular}
\end{table}

The proposed dataset configuration provides
a unified experimental environment for
investigating temporal forecasting,
spatial representation learning,
physics-informed regularization,
long-horizon predictive stability,
and robustness under limited observations.

By retaining the original geographical
structure of atmospheric observations,
the dataset enables a direct investigation
of the transition from conventional
temporal PINT to spatiotemporal PINT-JEPA.

\section{Experimental Protocol and Results}
\label{sec:experiments}

The preprint stated an evaluation plan and research hypotheses. This section
describes the evaluation that has been implemented and reports its results.
The levels of evidence that were introduced in
Section~\ref{sec:introduction} are kept apart. \emph{Sandbox} results
(Section~\ref{subsec:sandbox}) were obtained on a small artificial data set
on a CPU and served to diagnose the decoders; they are not ERA5 results.
\emph{Production} results (Section~\ref{subsec:production}) are the results
of this paper: three training seeds on ERA5, with the upstream budget and
all checkpoints selected on the validation years and the test years scored
under the configuration that was frozen there. The \emph{L4-1k} run, one
training seed after 1{,}000 optimization steps per model at an unconverged
sampler, is superseded; it is kept as a record in
Appendix~\ref{app:l4record}, and none of its numbers enters the conclusions.
The components of the plan of the preprint that are not implemented are
listed in Section~\ref{subsec:planned_components}.

% ==================================================
\subsection{Implementation and Computational Setup}
\label{subsec:setup}

The pipeline is implemented in PyTorch and runs in the following stages per
training seed: upstream training with checkpoint selection on the validation
years; freezing of the upstream model and export of the latent rollouts and
seasonal fields; decoder training with checkpoint selection; evaluation of
the ensembles, the sampler sweeps and the latency, first on the validation
years and then on the test years; the extended rollout evaluation; and
aggregation. A cross-seed summary follows after all seeds. The upstream model
has $3.64$~million trainable parameters, and the decoders have between $3.73$
and $4.58$~million (Table~\ref{tab:decoders}). The decoders are trained with
AdamW (peak learning rate $5\times 10^{-4}$, no weight decay, 500 warm-up
steps, cosine decay, gradient-norm clipping at one) for $10{,}000$ steps,
with 64 blocks per step for the flow decoders and 32 blocks, i.e., 160
frames, per step for D0, and an exponential moving average of the weights is
evaluated. The widths, the learning rates and the number of decoder steps of
the ERA5 configuration were fixed by estimate before any GPU run and have
not been tuned. The number of upstream steps, all checkpoints and the number
of sampler steps were chosen on the validation years
(Section~\ref{subsubsec:prod_protocol}).

Before any long stage, every run executes a smoke test of all stages on small
dummy data on the target device and a shape and device-placement audit of the
full-size models. The ERA5 experiments of this version were run on one NVIDIA
L4 GPU with 23.5~GB of memory, with Python~3.10.12 and PyTorch~2.14.1 built
for CUDA~13.0, and with \texttt{bfloat16} autocast. On this server the smoke
test took $10.7$~s and the audit $81.3$~s with implementation~v2, and the
ERA5 record of Section~\ref{sec:data} was fetched in about $2.5$~minutes.

\paragraph{Measured Cost.}
Table~\ref{tab:timing} gives the measured cost of the production run. One
training seed takes about $5.5$~hours: $21.6$~minutes for the upstream model,
$3.4$~hours for the eight decoders, which are trained two at a time, and
$43$ and $59$~minutes for the evaluations on the validation and on the test
years, each of which includes all sampler sweeps. The evaluation on the
validation years is the cost of the selection protocol. D3-anchor and its
control without terminal-state physics terms were trained as a pair and took
$53.1$ and $27.6$~minutes: generating the terminal-state samples with
gradients about doubles the training time of this decoder. The cost of the
1{,}000-step run is given in Appendix~\ref{app:l4record}.

\begin{table}[htbp]
    \centering
    \caption{
    Measured cost of the production run on one NVIDIA L4 (23.5~GB,
    \texttt{bfloat16} autocast), per training seed (mean over the three
    seeds). The decoders were trained two at a time on the same GPU, and
    their times are wall-clock times in that setting; five of the eight
    decoders are listed, and Table~\ref{tab:cost_accuracy} lists all of
    them. Both evaluations comprise all experiments and all
    sampler sweeps. The total is the sum of the listed stages; the extended
    rollout evaluation and the aggregation add about two minutes. Latency is
    the median wall-clock time of one 30-day forecast for one initialization,
    with 10 members for the flow decoders (seed 0). % [M10]
    }
    \label{tab:timing}
    \small
    \begin{tabular}{@{}lr@{}}
        \toprule
        Stage & Time \\
        \midrule
        Upstream training, 4{,}000 steps & 21.6 min \\
        Export of the frozen latents & 1.9 min \\
        Decoder training, eight decoders with 10{,}000 steps each & 3.4 h \\
        \quad D0 & 28.0 min \\
        \quad D2 & 38.6 min \\
        \quad C-only & 42.6 min \\
        \quad D3-anchor & 53.1 min \\
        \quad D3-anchor, no physics & 27.6 min \\
        Evaluation, validation years (142 forecasts) & 43 min \\
        Evaluation, test years (195 forecasts) & 59 min \\
        \midrule
        Total, one seed & $\approx 5.5$ h \\
        \midrule
        \multicolumn{2}{@{}l}{Inference latency, one 30-day forecast} \\
        \quad Upstream rollout & 36 ms \\
        \quad D0 & 4.4 ms \\
        \quad D2, Heun 4 / 16 / 32 & 0.20 / 0.79 / 1.57 s \\
        \quad D3-anchor, Heun 4 / 16 / 32 & 0.24 / 0.93 / 1.86 s \\
        \bottomrule
    \end{tabular}
\end{table}

\paragraph{Inference Latency.}
The pipeline measures the median wall-clock time of one 30-day forecast for a
single initialization on the GPU. With the selected checkpoints and
\texttt{bfloat16} autocast, the upstream rollout takes $36$~ms and D0
$4.4$~ms. With the evaluation sampler of sixteen Heun steps an ensemble of
ten members takes $0.79$~s for D2 and $0.93$~s for D3-anchor, including its % [M10]
anchor; with four Heun steps the two times are $0.20$ and $0.24$~s. The
time of an ensemble of 50 members was not measured.
Table~\ref{tab:cost_accuracy} in Section~\ref{subsubsec:prod_cost} lists
the cost of every model next to its scores.

\paragraph{Code, Logs and Checkpoints.}
Everything that is needed to reproduce the reported numbers is public under
the GNU General Public License, version~3. The code is at
\url{https://github.com/ylee-sling/PINT-JEPA}. Implementation~v3 is the
revision \texttt{882229f} on the branch \texttt{v3-patch}. In its
directory \texttt{scripts}, the files \texttt{run\_validation.sh} and
\texttt{run\_production.sh} run the selection pass and the test pass of
Section~\ref{subsubsec:prod_protocol}, and \texttt{eval\_ensemble\_size.sh}
scores the frozen models again with a larger ensemble. The directory
\texttt{results\_v3} holds, for every seed and for both periods, the metric
files from which the tables of this paper are computed, together with the
multi-seed summaries and the recorded stage times. Its subdirectory
\texttt{m50} holds the files of the re-scoring with 50 members. It was
added in revision \texttt{23cb2d7} of the same branch, which changes no
code. The model checkpoints and
the training logs are at
\url{https://huggingface.co/ylee-sling/PINT-JEPA-checkpoints}. The folder
\texttt{v3\_production} of that repository contains the checkpoints of the
upstream model and of the eight decoders for each of the three seeds
together with the logs and the result files, and the folder
\texttt{step\_b\_tune} contains the runs of the budget sweep on the
validation years. The preprocessed ERA5 arrays and the stored latent
rollouts are not included because of their size. The code regenerates them
from the public ERA5 source (Section~\ref{sec:data}) and from the upstream
checkpoints.

% ==================================================
\subsection{Reference Forecasts and Evaluated Systems}
\label{subsec:systems}

The implemented evaluation contains the following references.
\textbf{Climatology} is the three-harmonic daily climatology of
Equation~\eqref{eq:clim3}. \textbf{Persistence} adds the anomaly of the
initialization day to the climatology of every lead day. The
\textbf{climatological ensemble} consists of the fields of the same calendar
days in the last ten training years (2006--2015). It is the reference for
probabilistic scores, because the mean absolute error of a deterministic
forecast is a much weaker bound for the CRPS than an ensemble that is
calibrated but contains no forecast information.

The upstream model is evaluated through its lightweight decoder and through
the matched decoder D0. The ensemble decoders are D1, D2, C-only, D2-corr,
D2-cdrop and D3-anchor (Table~\ref{tab:decoders}), together with the control
D3-anchor without terminal-state physics terms, the latent-only evaluation
of D1 (without $\mathbf{C}_0$, ``Z-only'') and the evaluations of D2-cdrop
and D3-anchor without any boundary context.

The neural baselines of the preprint (LSTM, ConvLSTM, Fourier Neural
Operator, grid-wise PINT and an unconstrained JEPA) and the
harmonic-regression forecast are not implemented in the current code
(Section~\ref{subsec:planned_components}).

% ==================================================
\subsection{Evaluation Metrics}
\label{subsec:evaluation_metrics}

\subsubsection{Forecasting Accuracy}

Forecasting accuracy is evaluated using
area-weighted root mean squared error (RMSE),
mean absolute error (MAE), and anomaly
correlation coefficient (ACC).

For a physical variable $c$ and forecasting
horizon $k$, the area-weighted RMSE is defined as

\begin{equation}
\label{eq:rmse}
    \mathrm{RMSE}_{c}(k)
    =
    \sqrt{
        \frac{1}{N_k}
        \sum_{n=1}^{N_k}
        \sum_{i=1}^{HW}
        a_i
        \left(
            \widehat{U}_{n,k,c,i}
            -
            U_{n,k,c,i}
        \right)^2
    },
\end{equation}

where $N_k$ denotes the number of valid test
forecast initializations for horizon $k$,
and $a_i$ denotes the normalized geographical
area weight associated with spatial grid cell $i$.

The corresponding MAE is

\begin{equation}
\label{eq:mae}
    \mathrm{MAE}_{c}(k)
    =
    \frac{1}{N_k}
    \sum_{n=1}^{N_k}
    \sum_{i=1}^{HW}
    a_i
    \left|
        \widehat{U}_{n,k,c,i}
        -
        U_{n,k,c,i}
    \right|.
\end{equation}

To evaluate predictive skill beyond the
climatological seasonal cycle, forecast and
observed anomalies are defined as

\begin{equation}
    \widehat{U}'_{n,k,c,i}
    =
    \widehat{U}_{n,k,c,i}
    -
    U^{\mathrm{clim}}_{n,k,c,i},
\end{equation}

and

\begin{equation}
    U'_{n,k,c,i}
    =
    U_{n,k,c,i}
    -
    U^{\mathrm{clim}}_{n,k,c,i},
\end{equation}

where $U^{\mathrm{clim}}$ denotes a
calendar-dependent climatological reference
estimated exclusively from training observations.

For each forecast initialization, the spatial
anomaly correlation coefficient is defined as

\begin{equation}
\label{eq:acc}
    \mathrm{ACC}_{n,c}(k)
    =
    \frac{
        \sum_i
        a_i
        \widehat{U}'_{n,k,c,i}
        U'_{n,k,c,i}
    }{
        \sqrt{
            \sum_i a_i
            (\widehat{U}'_{n,k,c,i})^2
        }
        \sqrt{
            \sum_i a_i
            (U'_{n,k,c,i})^2
        }
    }.
\end{equation}

The reported ACC is obtained by averaging
over valid forecast initializations with
nonzero anomaly norms.

Lower RMSE and MAE indicate improved
forecasting accuracy, whereas higher ACC
indicates improved agreement between
predicted and observed anomaly patterns.

These complementary metrics distinguish
absolute forecasting accuracy from the
ability to predict departures from
climatological conditions.

\paragraph{Implemented Conventions.}
The climatological reference $U^{\mathrm{clim}}$ is the three-harmonic
climatology of Equation~\eqref{eq:clim3}. For an ensemble, RMSE and ACC are
computed for the ensemble mean and therefore depend on the number of members
(Section~\ref{subsec:statistical_reliability}). Scores are reported for three
ranges of lead time---days 1--5 (the first block), days 6--15, and days
16--30---and the RMSE of a range is the square root of the mean squared error
over all forecasts and lead days in it. The \emph{long-window ACC} is the
anomaly correlation between the forecast averaged over days 15--30 and the
verifying analysis averaged over the same days. It measures skill for the
mean state of the second half of the forecast, as opposed to individual days.

\subsubsection{Forecasting Skill Relative to Climatology}

To determine whether a forecasting model
provides predictive information beyond
historical seasonal patterns, we additionally
evaluate a climatology-relative skill score:

\begin{equation}
\label{eq:skill_score}
    \mathrm{SS}_{c}(k)
    =
    1-
    \frac{
        \mathrm{MSE}_{\mathrm{model},c}(k)
    }{
        \mathrm{MSE}_{\mathrm{clim},c}(k)
    },
\end{equation}

where the denominator is assumed to be positive.

A positive skill score indicates improvement
over climatological forecasting, whereas a
negative score indicates inferior performance.

This metric is particularly important for
long-horizon temperature forecasting because
accurate reproduction of the annual seasonal
cycle does not necessarily imply predictive
skill for non-seasonal atmospheric variability.

\subsubsection{Probabilistic and Block-Boundary Diagnostics}
\label{subsubsec:prob_metrics}

\paragraph{CRPS.}
The continuous ranked probability score \citep{gneiting2007strictly} is
evaluated for temperature at every grid cell and lead day with the estimator
that is unbiased with respect to the ensemble size, i.e., the fair CRPS
\citep{ferro2014fair},

\begin{equation}
\label{eq:crps}
    \mathrm{CRPS}
    =
    \frac{1}{M}\sum_{m=1}^{M}
    \left|x_m-y\right|
    -\frac{1}{2M(M-1)}
    \sum_{m=1}^{M}\sum_{m'=1}^{M}
    \left|x_m-x_{m'}\right|,
\end{equation}

where $x_1,\ldots,x_M$ are the members and $y$ is the verifying value, and it
is then averaged with area weights. For a deterministic forecast it reduces
to the mean absolute error.

\paragraph{Spread--Skill Ratio.}
With $\overline{\sigma^2}$ the mean unbiased ensemble variance and
$\overline{\mathrm{MSE}}$ the mean squared error of the ensemble mean over a
range of lead times, the spread--skill ratio is

\begin{equation}
\label{eq:ssr}
    \mathrm{SSR}
    =
    \sqrt{
        \frac{\left(1+1/M\right)\overline{\sigma^2}}
             {\overline{\mathrm{MSE}}}
    },
\end{equation}

which equals one for a statistically consistent ensemble
\citep{fortin2014why}. Values below one indicate under-dispersion.

\paragraph{Seam Excess.}
Day-to-day changes of the members are compared with those of the verifying
analysis separately for the day pairs that straddle a block boundary and for
the other day pairs:

\begin{equation}
\label{eq:seam}
    \mathrm{SE}
    =
    \frac{r_{\mathcal{B}}}{r_{\mathcal{I}}},
    \qquad
    r_{\mathcal{S}}
    =
    \sqrt{
        \frac{
            \sum_{\tau\in\mathcal{S}}
            \overline{
                \left\|
                    \widehat{T}_{t+\tau+1}-\widehat{T}_{t+\tau}
                \right\|_A^2
            }
        }{
            \sum_{\tau\in\mathcal{S}}
            \overline{
                \left\|
                    T_{t+\tau+1}-T_{t+\tau}
                \right\|_A^2
            }
        }
    },
\end{equation}

where $\mathcal{B}=\{5,10,15,20,25\}$ contains the pairs
$(\tau,\tau+1)$ of lead days that straddle a block boundary, $\mathcal{I}$
contains the other pairs with $1\leq\tau\leq 29$, and the bar denotes the
average over forecasts and members. A value of one means that, relative to
the verifying analysis, members change as much from the last day of a block
to the first day of the next block as they change inside blocks. A value
above one can arise because the changes across block boundaries are too
large or because the changes inside blocks are too small; the two terms
$r_{\mathcal{B}}$ and $r_{\mathcal{I}}$ are therefore also considered
separately. A forecast whose day-to-day
variability decays with lead time, such as a deterministic forecast, can have
a value below one, because the earliest day pairs, where its variability is
largest, belong to $\mathcal{I}$ only.

\paragraph{Tails and Events.}
Probabilities of cold and warm extremes are evaluated with the Brier score
\citep{brier1950verification} and the corresponding skill score relative to
the observed frequency. An extreme is a standardized temperature anomaly
below the 5th or above the 95th percentile of the training period, where
anomalies are standardized with a local, seasonally varying standard
deviation. A further diagnostic concerns the onset of cold spells within the
first block, defined as a drop of the anomaly relative to the initialization
day below the 5th percentile of the five-day drops of the training period.

\paragraph{Chain Diagnostics.}
To detect patterns that the autoregressive chain of blocks may carry forward,
the pipeline records for every decoder the pattern correlation of the
ensemble-mean anomaly with itself one block earlier and the day-to-day change
of the members relative to that of the verifying analysis. Relative to the D0
forecast it further records the root-mean-square difference of the ensemble
mean, the part of that difference that the sampling noise of an $M$-member
mean explains, and the correlation of the difference with the error of D0.

\subsubsection{Temporal Physical Consistency}

To evaluate the preservation of seasonal
dynamics, we measure the normalized temporal
physical residual introduced in
Section~\ref{subsec:physics_informed}.

The temporal residual error is defined as

\begin{equation}
\label{eq:temporal_consistency}
    \mathrm{TRE}
    =
    \sqrt{
        \frac{1}{N_r}
        \sum_{n,k}
        \left\|
            \widetilde{\mathcal{R}}_{t}^{(n,k)}
        \right\|_A^2
    },
\end{equation}

where $N_r$ denotes the number of valid
forecast-time pairs and
$\widetilde{\mathcal{R}}_t$ denotes the
normalized harmonic residual.

For fair comparison across models, a common
seasonal-component extraction procedure
is applied to predicted temperature sequences.

The resulting residual is interpreted
as agreement with the prescribed seasonal
prior rather than direct verification of
complete atmospheric dynamics.

To complement the residual-based evaluation,
we additionally consider seasonal amplitude
error and seasonal phase error.

These metrics assess whether the predicted
temperature fields preserve the magnitude
and timing of annual variability.

In the current code the seasonal consistency of the upstream model is
reported as the RMSE of the output of the seasonal branch with respect to the
reference seasonal field $S^{\mathrm{ref}}$. The residual-based score TRE and
the amplitude and phase errors are not yet computed.

\subsubsection{Spatial Structural Consistency}

Spatial consistency is evaluated using
gradient and Laplacian errors.

The spatial gradient error is defined as

\begin{equation}
\label{eq:gradient_error}
    \mathrm{SGE}_{c}(k)
    =
    \sqrt{
        \frac{1}{N_k}
        \sum_{n=1}^{N_k}
        \left\|
            \nabla_h\widehat{U}_{n,k,c}
            -
            \nabla_h U_{n,k,c}
        \right\|_A^2
    }.
\end{equation}

Similarly, the spatial Laplacian error
is defined as

\begin{equation}
\label{eq:laplacian_error}
    \mathrm{SLE}_{c}(k)
    =
    \sqrt{
        \frac{1}{N_k}
        \sum_{n=1}^{N_k}
        \left\|
            \Delta_{\mathbb{S}^2}
            \widehat{U}_{n,k,c}
            -
            \Delta_{\mathbb{S}^2}
            U_{n,k,c}
        \right\|_A^2
    }.
\end{equation}

These metrics quantify the preservation
of spatial structures and local variations
within predicted physical fields.

Unlike global forecasting errors alone,
gradient-based evaluation can identify
excessive smoothing and degradation of
geographically localized structures.

Spatial power spectra and regional
temperature distributions are additionally
considered to evaluate whether improved
residual scores correspond to meaningful
preservation of physical-field variability.

In the current code SGE and SLE are computed for temperature with the
polar-tapered weights of Section~\ref{subsec:physics_informed}, separately for
a single ensemble member and for the ensemble mean, together with the ratio
of the gradient magnitude of a member to that of the verifying analysis and
the ratio of zonal power in three wavenumber bands at mid-latitudes.

\subsubsection{Coupled Spatiotemporal Consistency}

For multivariate forecasting, the coupled
physical residual is evaluated using the
effective advection--diffusion approximation
introduced in Equation~\eqref{eq:advection_diffusion}.

The coupled residual error is defined as

\begin{equation}
\label{eq:coupled_consistency}
    \mathrm{CRE}
    =
    \sqrt{
        \frac{1}{N_r}
        \sum_{n,k}
        \left\|
            \widetilde{\mathcal{R}}_{st}^{(n,k)}
        \right\|_A^2
    },
\end{equation}

where $\widetilde{\mathcal{R}}_{st}$ denotes
the normalized coupled residual.

All models are evaluated using identical
physical coefficients, numerical derivative
operators, and forcing specifications.

Because the effective transport equation
represents an approximation of near-surface
temperature dynamics, its residual is also
evaluated on the observed reference fields.

Accordingly, a smaller coupled residual
is interpreted as stronger agreement with
the selected physical approximation,
rather than definitive evidence of
greater atmospheric realism.

In the current code the normalized coupled residual is computed for every
ensemble member and for the verifying analysis over all consecutive day pairs
of a forecast, including the pair that is formed by the initialization day
and the first forecast day.

% ==================================================
\subsection{Statistical Protocol}
\label{subsec:statistical_reliability}

To assess the reliability of the
experimental findings, trainable
models are evaluated using multiple
independent random seeds.

For an evaluation metric $m$,
the sample mean and standard
deviation are computed as

\begin{equation}
    \overline{m}
    =
    \frac{1}{R}
    \sum_{r=1}^{R}m_r,
\end{equation}

and

\begin{equation}
    s_m
    =
    \sqrt{
        \frac{1}{R-1}
        \sum_{r=1}^{R}
        (m_r-\overline{m})^2
    },
\end{equation}

where $R$ denotes the number of
independent training runs.

The initial experimental protocol
considers at least three random
seeds for each principal model.

Because overlapping forecasting
windows exhibit substantial temporal
dependence, individual forecast
errors are not treated as
independent observations.

Paired temporal block bootstrap
procedures are considered to
estimate confidence intervals
for differences in forecasting
performance.

The block length is selected
to account for temporal dependence
and the overlap among forecasting
windows.

For extended forecasting horizons,
the limited number of effectively
independent evaluation periods
is explicitly acknowledged.

Statistical uncertainty is
reported alongside average
forecasting performance to avoid
overinterpreting small differences
between competing models.

\paragraph{Implemented Protocol.}
Ensemble forecasts are evaluated on date-aligned initializations: every
seventh calendar date, in every year of the evaluation period in which the
full context and target window are available, provided that at least two
years supply that date. This yields 195 forecasts from the $1{,}342$ valid
test initializations and 142 forecasts from the 977 valid validation
initializations, and it allows forecasts of different years that start on
the same calendar date to be paired. The ensembles of the test-year
forecasts have $M=50$ members; % [M50]
those of the validation years, of the sampler sweep and of the latent swap
have $M=10$. % [M10]
The ten members are the first ten of the 50. The
white noise that drives the samplers is drawn from seeds that are tied to
the initialization, so that all decoders, conditioning variants and samplers
receive the same noise for the same forecast (common random numbers).
Forecasts are generated on the GPU, and all scores are computed in single
precision on the CPU.

Intervals are 95\% percentile intervals of a moving-block bootstrap
\citep{kunsch1989jackknife} with $2{,}000$ resamples over the forecasts in
chronological order, with blocks of six consecutive initializations (six
weeks). Differences between two systems are bootstrapped in paired form, with
the same resampled forecasts for both. Across training seeds the pipeline
reports the mean and the standard deviation of every score and, for paired
differences, bootstrap intervals over forecasts of the difference averaged
over seeds. These two measures of uncertainty are different and are reported
separately: the first reflects the variability of training, the second the
finite number of forecasts. The intervals do not contain the variation
between seeds, and they rest on four test years (three validation years)
with six-week blocks; they are therefore lower bounds on the uncertainty
about other periods. The seed controls the upstream model, the frozen
latents and all decoders; the evaluation dates and the sampling noise are
identical for all seeds.

\paragraph{Ensemble Size.}
The scores differ in how they depend on the number of members. The fair CRPS
of Equation~\eqref{eq:crps} is corrected for the ensemble size, and the seam
excess and the structure diagnostics are averages over individual members;
the expected values of these scores do not depend on $M$. The RMSE and the
ACC of the ensemble mean do. For members that are drawn independently given
the conditioning, the mean squared error of an $M$-member mean exceeds that
of the mean of the predictive distribution by $\sigma^2/M$, where $\sigma^2$
is the variance of the members, so that Equation~\eqref{eq:ssr} gives

\begin{equation}
\label{eq:finite_ensemble}
    \mathrm{RMSE}_{\infty}
    =
    \mathrm{RMSE}_{M}
    \sqrt{1-\frac{\mathrm{SSR}^{2}}{M+1}}.
\end{equation}

With $M=10$ and a spread--skill ratio of $0.9$ the RMSE of the ensemble mean
is inflated by about 4\%, and its ACC is lowered accordingly; % [M10]
with $M=50$ the inflation is below 1\%. % [M50]
The spread--skill ratio of Equation~\eqref{eq:ssr} equals one for a
consistent ensemble of any size, but for an under-dispersed ensemble it
still decreases slightly as $M$ grows: by the same relation, a ratio of
$0.90$ with ten members corresponds to $0.89$ with 50 and a ratio of $0.78$
to $0.77$, which is the size of the changes between
Table~\ref{tab:production_val} and Table~\ref{tab:production}.

For this reason the test-year forecasts of the frozen models were scored a
second time with 50 members (Section~\ref{subsubsec:prod_protocol}).
Decoders are ranked by the CRPS. Comparisons of ensemble means, between flow
decoders and with the deterministic decoder D0, use the 50-member scores of
the test years. Scores of ten-member means remain on the validation years % [M10]
and in the latent swap; they are labeled as such, and no conclusion about
the ensemble mean rests on them. In the tables the scores of the ensemble
mean are set apart and labeled with the ensemble size.

% ==================================================
\subsection{Diagnostic Experiments}
\label{subsec:experiments_design}

The evaluation of the decoders is organized in three experiments, which share
the forecasts, the frozen inputs and the noise.

\emph{Experiment~1 (ensemble quality and block boundaries)} compares D0 and
the ensemble decoders with respect to the scores of
Section~\ref{subsec:evaluation_metrics}, the seam excess, spatial spectra,
tails, the sampler sweep and the chain diagnostics.

\emph{Experiment~2 (pathway attribution)} asks which pathway carries the
skill at which range: the latent forecast alone (D1 without $\mathbf{C}_0$,
and the context-dropout decoders sampled without context), the preceding
weather alone (C-only), or both (D2, D2-cdrop and D3-anchor). It evaluates
the onset of cold spells within the first block and the mean anomaly of days
15--30.

\emph{Experiment~3 (cross-year latent swap)} tests whether a decoder uses the
year-specific information of the latent forecast. For every forecast the
latent rollout---and, for D3-anchor, the anchor that is computed from it---is
replaced by that of the same calendar date in the year of the evaluation
period whose verifying 30-day mean anomaly differs most (year~B), while the
seasonal fields, the observed context, the date and the noise are kept. A
decoder that uses the latent forecast loses skill against its own year
(year~A) and moves toward year~B; a decoder that bypasses the latent
forecast does not change. The swap is evaluated for D0, D1, D2, D2-cdrop,
D3-anchor and the control without terminal-state physics terms. For the mean
over days 15--30 the ACC is reported for the own and for the swapped
forecast, each verified against the analysis of year~A and of year~B.

Two further quantities are derived from the same forecasts. The
\emph{cross-year difference skill} is computed for all pairs of forecasts
that start on the same calendar date in different years of the evaluation
period: it is the
area-weighted pattern correlation between the difference of the two
ensemble-mean forecasts and the difference of the two verifying fields,
averaged over pairs and lead days. Both forecasts of a pair refer to the same
climatology, so this score is not affected by the choice of a stationary
reference. The \emph{frequency bias} of a tail event is the frequency with
which the members exceed the threshold, divided by the observed frequency.

% ==================================================
\subsection{Synthetic Sandbox Diagnostics}
\label{subsec:sandbox}

Level of evidence: \emph{sandbox}. Implementations~v1 and~v2 were examined
in a sandbox on a two-core CPU before any GPU run. The data came from a synthetic
generator on the same grid (18 model years of 365 days: 12 for training, 2
for validation and 4 for testing) that combines a seasonal cycle, traveling
waves that advect temperature, regime changes and slow inter-annual
variability; it is not ERA5, and it is stationary. The models were small
(30-day context, latent dimension 96, decoder widths 64 and 128) and were
trained for 1{,}500 steps (upstream) and 1{,}200 steps (decoders) with a
batch of 16, which is less than one pass over the training blocks. The
evaluation used 203 date-aligned forecasts with 10 members and one seed. The
numbers of this subsection indicate directions and were used to decide what
to build; they are not evidence about ERA5.

\paragraph{Implementation v1.}
With the decoders of the design note and two Euler steps, the sampler that
v1 used for the training-time samples and for evaluation, the following was
observed. (i)~Independent blocks have seams, and conditioning removes them:
the seam excess was $1.73$ (95\% interval $[1.67,1.78]$) for D1 and $0.88$
$[0.87,0.89]$ for D2. (ii)~The conditioned decoder has short-range
probabilistic skill: at days 1--5 the CRPS of D2 was $1.00$~K, against a mean
absolute error of $1.19$~K for D0 and a CRPS of $1.40$~K for the
climatological ensemble, and its Brier skill score for cold extremes was
$0.164$ against $0.053$ for D0. (iii)~D2 lost the long-range signal: its
long-window ACC was $0.03$ against $0.27$ for D0, and in the cross-year swap
the ACC of D0 at days 16--30 dropped from $0.166$ to $-0.048$ (a drop of
$0.214$, $[0.145,0.275]$), whereas that of D2 only moved from $0.024$ to
$-0.002$. (iv)~The ensembles were far too narrow, with spread--skill ratios
of $0.10$--$0.21$ at days 16--30, and no flow decoder reached the CRPS of the
climatological ensemble at that range. (v)~Plan-B was rejected
(Section~\ref{subsec:bf_planb}). (vi)~The coupled residual did not rank
ensemble members (Section~\ref{subsec:bf_physics}). (vii)~The latent tokens
had a low effective rank: $9.3$ of 96 dimensions at the encoder, falling to
$5.9$ at a lead of 30~days.

\paragraph{First Check of D3-anchor (Implementation v2).}
The first D3-anchor model was trained with three Heun steps for its
training-time samples and evaluated with the same sampler. It recovered only
a small part of the long-range loss of D2 (long-window ACC $0.09$) and
remained under-dispersed (spread--skill ratio $0.28$ at days 16--30).
Sampling the same weights with the same noise and different samplers showed
a strong dependence on the sampler that is not monotone in the number of
steps (Table~\ref{tab:sandbox_sweep}): the spread--skill ratio at days 16--30
was $0.41$ with two Heun steps, $0.28$ with three, $0.71$ with four and
$0.89$ with eight, and the CRPS was $1.73$, $1.43$ and $1.38$~K with three,
four and eight steps. The last value was obtained on 26 forecasts and can
therefore not be compared directly with the $1.40$~K of the climatological
ensemble on all forecasts. Among the Heun samplers the spread thus dipped at
the one that had been used during training. At the time, this was read as the
discretization error of a three-step sampler, and it led to the defaults of
implementation~v2 (eight Heun steps for evaluation and
$J_{\mathrm{train}}=4$) and to the convergence check of
Section~\ref{subsec:bf_sampler}. In the 1{,}000-step run on ERA5 the dip
moved to four Heun steps together with the training-time sampler
(Appendix~\ref{app:l4record}), which showed that this reading was
incomplete, and the production run attributes the dip to the terminal-state
physics terms (Section~\ref{subsubsec:prod_sampler}).

\begin{table}[htbp]
    \centering
    \caption{
    Sandbox (synthetic data, not ERA5): the same D3-anchor weights sampled
    with the same noise and different samplers. The training-time samples of
    this model used three Heun steps. Scores for lead days 16--30 on 51
    forecasts (Heun with eight steps: 26 forecasts); the long-window ACC
    refers to the mean over days 15--30.
    }
    \label{tab:sandbox_sweep}
    \small
    \begin{tabular}{lccccc}
        \toprule
        Sampler & Network evaluations & Spread--skill & CRPS (K) & Long-window & Seam \\
                & per block           & ratio         &          & ACC         & excess \\
        \midrule
        Euler, $J=1$ & 1  & 0.82 & 1.67 & 0.045 & 0.89 \\
        Euler, $J=2$ & 2  & 0.25 & 1.84 & 0.056 & 1.17 \\
        Euler, $J=4$ & 4  & 0.50 & 1.56 & 0.094 & 1.16 \\
        Euler, $J=8$ & 8  & 0.74 & 1.42 & 0.149 & 1.22 \\
        \midrule
        Heun, $J=2$  & 4  & 0.41 & 1.64 & 0.075 & 1.24 \\
        Heun, $J=3$  & 6  & 0.28 & 1.73 & 0.089 & 1.08 \\
        Heun, $J=4$  & 8  & 0.71 & 1.43 & 0.128 & 1.26 \\
        Heun, $J=8$  & 16 & 0.89 & 1.38 & 0.270 & 1.23 \\
        \bottomrule
    \end{tabular}
\end{table}

With three Heun steps, the difference between the ensemble mean and the D0
forecast at days 16--30 ($0.96$~K root mean square, of which the sampling
noise of a ten-member mean explains $0.27$~K) was a pattern that all members
shared, that had no skill (correlation $-0.05$ with the error of D0), and that
persisted from block to block (pattern correlation $0.90$--$0.94$): each
under-dispersed block handed nearly the same residual to the next. Sampling
without any boundary context did not widen the spread ($0.27$), so the
context pathway alone was not the cause.

At matched samplers the sandbox showed no advantage of D3-anchor over a D2
with the correlated prior of v1, which was defined in index space (eight
Euler steps: CRPS $1.42$ against $1.42$~K, spread--skill ratio $0.74$ against
$0.73$, long-window ACC $0.149$ against $0.165$).

The sampler comparisons rest on subsets of 51 and 26 forecasts, and the
effect of the training-time sampler on the trained weights was not tested in
the sandbox.

% ==================================================
\subsection{Production Run: Three Seeds on ERA5}
\label{subsec:production}

Level of evidence: \emph{production}. This subsection reports the completed
experiment of implementation~v3. Unless stated otherwise, numbers are means
over the three training seeds 0, 1 and 2 on the test years 2019--2022, the
symbol $\pm$ denotes the standard deviation over seeds, and brackets are 95\%
moving-block bootstrap intervals over forecasts for a difference that is
averaged over seeds (Section~\ref{subsec:statistical_reliability}).
The test-year forecasts are scored with ensembles of 50 members. % [M50]
The validation years, the sampler sweep and the latent swap were scored with
ten members, and the places that use them say so % [M10]
(Section~\ref{subsec:statistical_reliability}).
Appendix~\ref{app:valtest} shows the validation years next to the test years,
and Figure~\ref{fig:leadtime} summarizes the main results.

\subsubsection{Protocol and Selection on the Validation Years}
\label{subsubsec:prod_protocol}

The run has two passes over the same trained models. In the \emph{selection
pass} the experiments of Section~\ref{subsec:experiments_design}, the sampler
sweep and the horizon evaluation are scored on the validation years
2016--2018 (142 date-aligned forecasts), and no forecast is scored against
the test years. In the \emph{test pass} the same checkpoints are scored on
the test years 2019--2022 (195 forecasts) with the same settings. Everything
that was chosen was chosen on the validation years, in the selection pass or
before it.

\begin{itemize}
    \item \textbf{Upstream budget.} With training seed~0, upstream models
    were trained for 2{,}000, 3{,}000, 4{,}000 and 6{,}000 steps. Their
    validation data losses at the final step were $0.916$, $0.906$, $0.904$
    and $0.910$. The optimum is flat, and 4{,}000 steps were adopted.

    \item \textbf{Upstream checkpoints.} Under the rule of
    Section~\ref{subsec:training_strategy} the selected steps are 3{,}600,
    3{,}300 and 3{,}900 for the three seeds, with validation data losses of
    $0.9022$, $0.9018$ and $0.9015$ (final step: $0.9040$, $0.9023$ and
    $0.9017$).

    \item \textbf{Decoder checkpoints.} Every 500 steps the exponential
    moving average of the weights of a decoder is scored on 2{,}048 fixed
    validation blocks, D0 by its data error and a flow decoder by the
    flow-matching loss with fixed noise and stratified flow times, and the
    checkpoint with the lowest value is kept. D0 was selected at step
    1{,}500 of 10{,}000 in all three seeds. Its validation error is $0.889$,
    $0.888$ and $0.886$ there and $0.961$, $0.967$ and $0.972$ at the final
    step, while its error on training blocks falls from $0.87$ to $0.71$
    (seed~0): the deterministic decoder over-fits the latents of the
    training years when it is trained for the full budget. The anchor of D3-anchor is the
    selected model. Every flow decoder was selected at its final step; its
    validation loss was still decreasing there, so the flow decoders are not
    trained to convergence.

    \item \textbf{Sampler.} Sixteen Heun steps, compared with thirty-two
    steps by the convergence check of Section~\ref{subsec:bf_sampler}. The
    check is passed by every decoder in all three seeds on the validation
    years, and likewise on the test years.

    \item \textbf{Decoders.} The eight decoders of the test pass are the
    eight decoders of the selection pass: D0, D1, D2, C-only, D2-corr,
    D2-cdrop, D3-anchor and D3-anchor without terminal-state physics terms.
\end{itemize}

With these choices the latent forecast has the same quality on years that
the upstream model has and has not been trained on. The ratio of the latent
prediction error on validation years to that on training years lies between
$1.00$ and $1.01$ in every range of lead time and for every seed, and the
ratio of test years to training years between $0.99$ and $1.01$ (256
initializations per period). For the temperature that the lightweight
decoder produces the two ratios are $1.00$--$1.02$ and $0.99$--$1.04$. The
decoders, which are trained on latents of the training years, therefore meet
latents of the same quality at inference.

The scores on the validation years are not unbiased, because the same years
chose the budget and every checkpoint. They are reported in
Appendix~\ref{app:valtest} to show what the selection saw and to provide a
second period for every contrast.

\paragraph{Use of the Test Years (Disclosure).}
The frozen configuration was scored on the test years with ten members, and % [M10]
no setting was changed afterwards. The same frozen models were then scored
again with 50 members. % [M50]
This re-scoring trains nothing and selects nothing. It changes the number of
members and nothing else, and the ten members of the first pass are the
first ten of the 50. It was made because the scores of an ensemble mean
depend on the ensemble size
(Section~\ref{subsec:statistical_reliability}), and Table~\ref{tab:v3_ensmean}
reports both ensemble sizes. The test pass was not the first time that the
test years were scored in this work. They had been scored twice before: in the 1{,}000-step
run of implementation~v2 (Appendix~\ref{app:l4record}), and in a three-seed
production run of implementation~v2 with $12{,}000$ upstream steps,
$10{,}000$ decoder steps, final-step checkpoints and eight Heun steps. In
that run every flow decoder that reads the latent forecast had a higher CRPS
than the context-only decoder in every range of lead time, and in the
sampler sweep of seed~0 only one decoder passed the convergence check with
eight Heun steps. The decision to revise the protocol was triggered by these test-year
scores. The diagnosis itself came from the validation losses that the run
had logged. For seed~0 the validation data loss of the upstream model was
lowest between steps 1{,}200 and 3{,}600 ($0.91$) and had risen to $1.01$ at
the final step, while the corresponding training loss had fallen to $0.74$,
so that the fixed budget over-fitted the training years. The settings of
implementation~v3 that respond to this, the upstream budget and the
selection of checkpoints, were then chosen on the validation years alone.
The sampler is the one setting whose motivation came from the test years:
sixteen Heun steps were proposed after the convergence check of that run had
failed on test-year forecasts, and they were confirmed on the validation
years before the test pass. The test years are therefore not untouched.
Three evaluations and the re-scoring with 50 members saw them, and the
second evaluation influenced which questions were asked. The scores of that earlier production run are not reported in
this paper, because they describe an over-trained configuration at an
unconverged sampler. They are public, together with the checkpoints and the
logs of that run, in the folder \texttt{v2\_production} of the checkpoint
repository (Section~\ref{subsec:setup}).

\subsubsection{Upstream Model}
\label{subsubsec:prod_upstream}

On the test years the mean squared error of the latent prediction is
$0.24$--$0.25$ at days 1--5 and $0.30$--$0.32$ at days 6--30, against a
variance of the target latents of $0.31$--$0.33$ (ranges over seeds). The
latent forecast is thus informative in the first days and approaches the
error of a constant prediction afterwards. The effective rank of the token
covariance is $15.1$--$16.3$ of 192 dimensions at the encoder and
$6.6$--$7.0$ at a lead of 30~days. At day~1 the rollout has an RMSE of
$1.30$~K when it is decoded with D0 and of $1.51$~K with the lightweight
decoder, against $1.43$~K for persistence. The seasonal branch stays within
about $0.2$~K of the harmonic reference $S^{\mathrm{ref}}$ inside the
training horizon (Section~\ref{subsubsec:prod_horizons}).

\subsubsection{Probabilistic Skill}
\label{subsubsec:prod_skill}

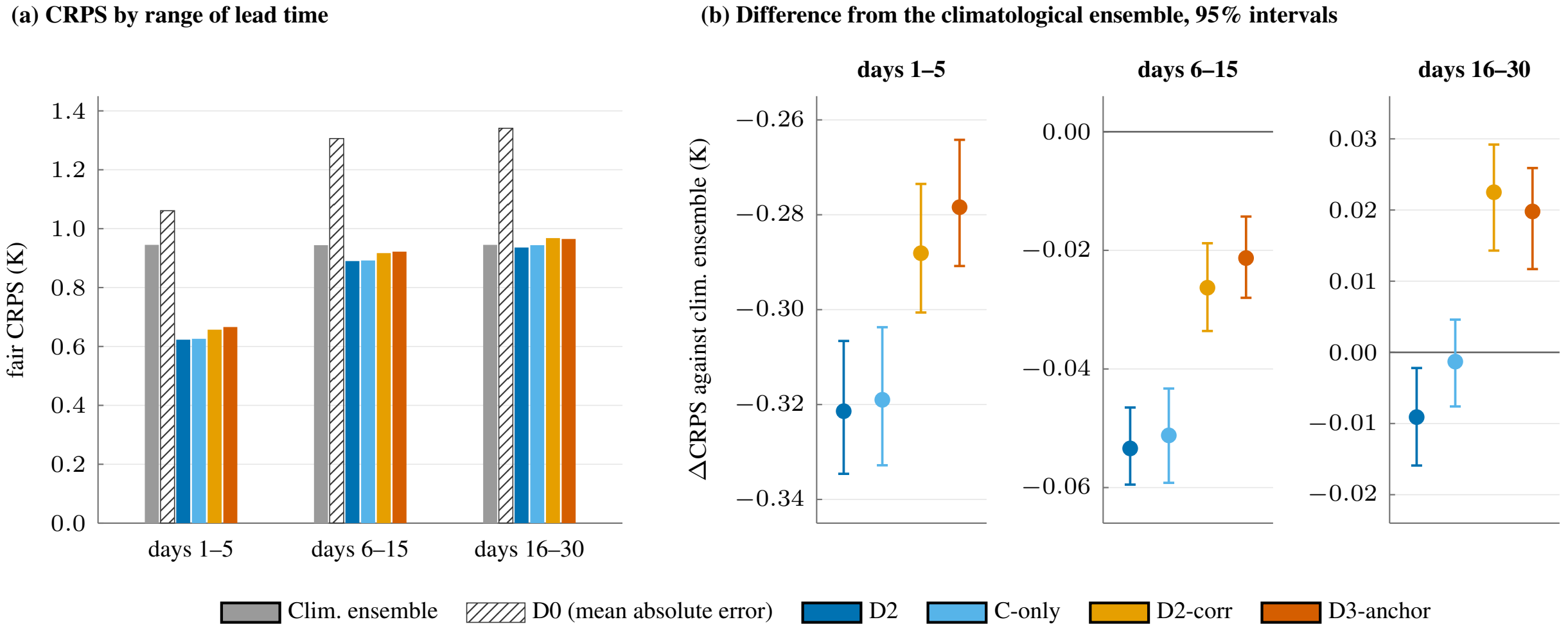
\begin{figure}[htbp]
    \centering
    \begin{tikzpicture}
    \pgfplotsset{
        dlt/.style={pjplot, width=17.5mm, height=44mm, xmin=0.3, xmax=4.7, xtick=\empty,
            yticklabel style={/pgf/number format/fixed, /pgf/number format/precision=2, /pgf/number format/fixed zerofill},
            scaled y ticks=false},
        dpt/.style={only marks, mark=*, mark size=1.9pt, error bars/.cd, y dir=both, y explicit,
            error bar style={line width=0.7pt}, error mark options={rotate=90, mark size=1.6pt, line width=0.7pt}},
    }
    % ---------------------------------------------------------------- (a) CRPS by range of lead time
    \begin{axis}[pjplot, name=A, width=54mm, height=44mm, ybar=0.5pt, bar width=4.1pt,
        xmin=0.45, xmax=3.55, xtick={1,2,3}, xticklabels={days 1--5, days 6--15, days 16--30},
        x tick style={draw=none},
        ymin=0, ymax=1.45, ytick={0,0.2,0.4,0.6,0.8,1.0,1.2,1.4},
        yticklabel style={/pgf/number format/fixed, /pgf/number format/precision=1, /pgf/number format/fixed zerofill},
        ylabel={fair CRPS (K)},
        legend to name=pjleadlegend, legend columns=6, area legend]
        \addplot[draw=none, fill=cClim] coordinates {(1,0.945) (2,0.944) (3,0.945)};
        \addlegendentry{Clim.\ ensemble}
        \addplot[draw=cDzero, line width=0.3pt, pattern=north east lines, pattern color=cDzero] coordinates {(1,1.061) (2,1.306) (3,1.341)};
        \addlegendentry{D0 (mean absolute error)}
        \addplot[draw=none, fill=cDii] coordinates {(1,0.623) (2,0.890) (3,0.936)};
        \addlegendentry{D2}
        \addplot[draw=none, fill=cConly] coordinates {(1,0.626) (2,0.892) (3,0.944)};
        \addlegendentry{C-only}
        \addplot[draw=none, fill=cCorr] coordinates {(1,0.657) (2,0.917) (3,0.968)};
        \addlegendentry{D2-corr}
        \addplot[draw=none, fill=cAnchor] coordinates {(1,0.666) (2,0.922) (3,0.965)};
        \addlegendentry{D3-anchor}
    \end{axis}
    \node[font=\scriptsize\bfseries, anchor=south west, inner sep=0pt] at ($(A.north west)+(-9mm,7mm)$) {(a) CRPS by range of lead time};
    % ---------------------------------------------------------------- (b) difference from the climatological ensemble
    \begin{axis}[dlt, name=B1, at={($(A.south east)+(20mm,0)$)}, anchor=south west,
        ymin=-0.345, ymax=-0.255, ytick={-0.34,-0.32,-0.30,-0.28,-0.26}, title={days 1--5},
        ylabel={$\Delta$CRPS against clim.\ ensemble (K)}]
        \addplot[cDii, dpt] coordinates {(1,-0.3214) += (0,0.0148) -= (0,0.0132)};
        \addplot[cConly, dpt] coordinates {(2,-0.3190) += (0,0.0153) -= (0,0.0138)};
        \addplot[cCorr, dpt] coordinates {(3,-0.2881) += (0,0.0146) -= (0,0.0125)};
        \addplot[cAnchor, dpt] coordinates {(4,-0.2784) += (0,0.0142) -= (0,0.0124)};
    \end{axis}
    \begin{axis}[dlt, name=B2, at={($(B1.south east)+(12mm,0)$)}, anchor=south west,
        ymin=-0.066, ymax=0.006, ytick={-0.06,-0.04,-0.02,0}, title={days 6--15}]
        \draw[black!60, line width=0.5pt] (axis cs:0.3,0) -- (axis cs:4.7,0);
        \addplot[cDii, dpt] coordinates {(1,-0.0534) += (0,0.0069) -= (0,0.0061)};
        \addplot[cConly, dpt] coordinates {(2,-0.0512) += (0,0.0079) -= (0,0.0080)};
        \addplot[cCorr, dpt] coordinates {(3,-0.0263) += (0,0.0075) -= (0,0.0073)};
        \addplot[cAnchor, dpt] coordinates {(4,-0.0213) += (0,0.0070) -= (0,0.0067)};
    \end{axis}
    \begin{axis}[dlt, name=B3, at={($(B2.south east)+(12mm,0)$)}, anchor=south west,
        ymin=-0.024, ymax=0.036, ytick={-0.02,-0.01,0,0.01,0.02,0.03}, title={days 16--30}]
        \draw[black!60, line width=0.5pt] (axis cs:0.3,0) -- (axis cs:4.7,0);
        \addplot[cDii, dpt] coordinates {(1,-0.0091) += (0,0.0069) -= (0,0.0068)};
        \addplot[cConly, dpt] coordinates {(2,-0.0013) += (0,0.0059) -= (0,0.0063)};
        \addplot[cCorr, dpt] coordinates {(3,0.0225) += (0,0.0067) -= (0,0.0082)};
        \addplot[cAnchor, dpt] coordinates {(4,0.0198) += (0,0.0061) -= (0,0.0081)};
    \end{axis}
    \node[font=\scriptsize\bfseries, anchor=south west, inner sep=0pt] at ($(B1.north west)+(-12mm,7mm)$) {(b) Difference from the climatological ensemble, 95\% intervals};
    \node[anchor=north, inner sep=0pt] at ($(A.south west)!0.5!(B3.south east)+(0,-7mm)$) {\pgfplotslegendfromname{pjleadlegend}};
    \end{tikzpicture}
    \caption{
    Probabilistic skill by range of lead time on the test years, with
    ensembles of 50 members. % [M50]
    (a) Fair CRPS, mean over the three seeds (Table~\ref{tab:production});
    for the deterministic decoder D0 the bar is the mean absolute error. The
    standard deviation over seeds is at most $0.01$~K and is not drawn.
    (b) Paired difference of the CRPS from that of the climatological
    ensemble, averaged over seeds, with 95\% moving-block bootstrap intervals
    over forecasts (colors as in (a); negative values are better than the
    climatological ensemble). The three panels have different scales. The
    advantage of the flow decoders is large at days 1--5, small at days
    6--15 and absent at days 16--30, where D2 and C-only are at parity with
    the climatological ensemble and the two decoders with the spherical
    prior are worse.
    }
    \label{fig:leadtime}
\end{figure}

Table~\ref{tab:production} lists the scores of all decoders on the test
years, Table~\ref{tab:v3_contrasts} gives the paired contrasts, and
Figure~\ref{fig:leadtime} shows the CRPS and its difference from the
climatological ensemble by range of lead time.

% ---------------------------------------------------------------------------
% Rows of Tables tab:production (test years, 50 members) and
% tab:production_val (validation years above test years, 10 members in both
% panels).
% Columns: CRPS at days 1-5, 6-15, 16-30 | SSR at days 16-30 | seam excess |
%          RMSE at days 16-30 and long-window ACC of the ENSEMBLE MEAN.
% [M50] \ProdRowsTest: test years, re-scoring of the frozen models with 50
%       members (results_v3/m50); \Mens in the preamble is its ensemble size.
% [M10] \ProdRowsTestTen (first test pass) and \ProdRowsVal (validation
%       years): 10 members; both are used by tab:production_val only.
% ---------------------------------------------------------------------------
\newcommand{\ProdHead}[1]{%
        \toprule
        & \multicolumn{3}{c}{CRPS (K)} & SSR & Seam & \multicolumn{2}{c}{Ensemble mean ($M=#1$)} \\
        \cmidrule(lr){2-4}\cmidrule(lr){7-8}
        System & 1--5 & 6--15 & 16--30 & 16--30 & excess & RMSE 16--30 (K) & LW-ACC \\
}
\newcommand{\ProdRowsTest}{% [M50] test years, 50 members
        Climatological ensemble  & \pmsd{0.94}{0.00} & \pmsd{0.94}{0.00} & \pmsd{0.95}{0.00} & \pmsd{1.01}{0.00} & \pmsd{1.00}{0.00} & \pmsd{2.32}{0.00} & \pmsd{0.32}{0.00} \\
        D0 (deterministic)       & \pmsd{1.06}{0.00} & \pmsd{1.31}{0.00} & \pmsd{1.34}{0.00} & -- & \pmsd{0.66}{0.00} & \pmsd{2.25}{0.02} & \pmsd{0.40}{0.02} \\
        \midrule
        \multicolumn{8}{@{}l}{\emph{Independent prior}} \\
        D1                       & \pmsd{0.67}{0.00} & \pmsd{0.91}{0.00} & \pmsd{0.94}{0.00} & \pmsd{0.85}{0.01} & \pmsd{2.00}{0.01} & \pmsd{2.25}{0.02} & \pmsd{0.42}{0.02} \\
        D2                       & \pmsd{0.62}{0.00} & \pmsd{0.89}{0.00} & \pmsd{0.94}{0.00} & \pmsd{0.89}{0.01} & \pmsd{1.11}{0.03} & \pmsd{2.25}{0.02} & \pmsd{0.42}{0.02} \\
        C-only                   & \pmsd{0.63}{0.00} & \pmsd{0.89}{0.00} & \pmsd{0.94}{0.01} & \pmsd{0.92}{0.01} & \pmsd{1.11}{0.01} & \pmsd{2.24}{0.02} & \pmsd{0.41}{0.04} \\
        \midrule
        \multicolumn{8}{@{}l}{\emph{Spherical prior}} \\
        D2-corr                  & \pmsd{0.66}{0.00} & \pmsd{0.92}{0.00} & \pmsd{0.97}{0.00} & \pmsd{0.77}{0.01} & \pmsd{1.15}{0.00} & \pmsd{2.31}{0.01} & \pmsd{0.30}{0.01} \\
        D2-cdrop                 & \pmsd{0.67}{0.00} & \pmsd{0.92}{0.00} & \pmsd{0.96}{0.00} & \pmsd{0.76}{0.00} & \pmsd{1.20}{0.02} & \pmsd{2.28}{0.02} & \pmsd{0.33}{0.02} \\
        D3-anchor                & \pmsd{0.67}{0.00} & \pmsd{0.92}{0.00} & \pmsd{0.96}{0.01} & \pmsd{0.76}{0.01} & \pmsd{1.17}{0.01} & \pmsd{2.29}{0.02} & \pmsd{0.32}{0.03} \\
        D3-anchor, no physics    & \pmsd{0.69}{0.00} & \pmsd{0.92}{0.00} & \pmsd{0.96}{0.00} & \pmsd{0.78}{0.01} & \pmsd{1.53}{0.01} & \pmsd{2.25}{0.01} & \pmsd{0.39}{0.02} \\
        \midrule
        \multicolumn{8}{@{}l}{\emph{Spherical prior, sampled without boundary context}} \\
        D2-cdrop, no context     & \pmsd{0.78}{0.00} & \pmsd{0.93}{0.00} & \pmsd{0.95}{0.00} & \pmsd{0.78}{0.01} & \pmsd{2.10}{0.03} & \pmsd{2.24}{0.02} & \pmsd{0.42}{0.02} \\
        D3-anchor, no context    & \pmsd{0.74}{0.00} & \pmsd{0.93}{0.00} & \pmsd{0.95}{0.00} & \pmsd{0.77}{0.01} & \pmsd{2.05}{0.00} & \pmsd{2.25}{0.02} & \pmsd{0.41}{0.02} \\
}
\newcommand{\ProdRowsTestTen}{% [M10] test years, 10 members (first test pass)
        Climatological ensemble  & \pmsd{0.94}{0.00} & \pmsd{0.94}{0.00} & \pmsd{0.95}{0.00} & \pmsd{1.01}{0.00} & \pmsd{1.00}{0.00} & \pmsd{2.32}{0.00} & \pmsd{0.32}{0.00} \\
        D0 (deterministic)       & \pmsd{1.06}{0.00} & \pmsd{1.31}{0.00} & \pmsd{1.34}{0.00} & -- & \pmsd{0.66}{0.00} & \pmsd{2.25}{0.02} & \pmsd{0.40}{0.02} \\
        \midrule
        \multicolumn{8}{@{}l}{\emph{Independent prior}} \\
        D1                       & \pmsd{0.67}{0.00} & \pmsd{0.91}{0.00} & \pmsd{0.94}{0.00} & \pmsd{0.86}{0.01} & \pmsd{2.00}{0.01} & \pmsd{2.31}{0.02} & \pmsd{0.40}{0.02} \\
        D2                       & \pmsd{0.62}{0.00} & \pmsd{0.89}{0.00} & \pmsd{0.94}{0.01} & \pmsd{0.90}{0.01} & \pmsd{1.11}{0.03} & \pmsd{2.31}{0.02} & \pmsd{0.39}{0.02} \\
        C-only                   & \pmsd{0.63}{0.00} & \pmsd{0.89}{0.00} & \pmsd{0.94}{0.01} & \pmsd{0.93}{0.00} & \pmsd{1.11}{0.01} & \pmsd{2.31}{0.02} & \pmsd{0.36}{0.04} \\
        \midrule
        \multicolumn{8}{@{}l}{\emph{Spherical prior}} \\
        D2-corr                  & \pmsd{0.66}{0.00} & \pmsd{0.92}{0.00} & \pmsd{0.97}{0.00} & \pmsd{0.78}{0.01} & \pmsd{1.15}{0.00} & \pmsd{2.36}{0.01} & \pmsd{0.29}{0.01} \\
        D2-cdrop                 & \pmsd{0.67}{0.00} & \pmsd{0.92}{0.00} & \pmsd{0.96}{0.00} & \pmsd{0.78}{0.00} & \pmsd{1.20}{0.02} & \pmsd{2.33}{0.02} & \pmsd{0.32}{0.02} \\
        D3-anchor                & \pmsd{0.67}{0.00} & \pmsd{0.92}{0.00} & \pmsd{0.96}{0.01} & \pmsd{0.77}{0.01} & \pmsd{1.17}{0.01} & \pmsd{2.34}{0.02} & \pmsd{0.31}{0.03} \\
        D3-anchor, no physics    & \pmsd{0.69}{0.00} & \pmsd{0.92}{0.00} & \pmsd{0.96}{0.00} & \pmsd{0.80}{0.01} & \pmsd{1.54}{0.01} & \pmsd{2.31}{0.01} & \pmsd{0.37}{0.02} \\
        \midrule
        \multicolumn{8}{@{}l}{\emph{Spherical prior, sampled without boundary context}} \\
        D2-cdrop, no context     & \pmsd{0.78}{0.00} & \pmsd{0.93}{0.00} & \pmsd{0.95}{0.00} & \pmsd{0.79}{0.01} & \pmsd{2.10}{0.03} & \pmsd{2.30}{0.02} & \pmsd{0.41}{0.02} \\
        D3-anchor, no context    & \pmsd{0.74}{0.00} & \pmsd{0.92}{0.00} & \pmsd{0.95}{0.00} & \pmsd{0.79}{0.01} & \pmsd{2.05}{0.00} & \pmsd{2.31}{0.02} & \pmsd{0.40}{0.02} \\
}
\newcommand{\ProdRowsVal}{% [M10] validation years, 10 members
        Climatological ensemble  & \pmsd{0.93}{0.00} & \pmsd{0.93}{0.00} & \pmsd{0.93}{0.00} & \pmsd{1.01}{0.00} & \pmsd{1.00}{0.00} & \pmsd{2.30}{0.00} & \pmsd{0.30}{0.00} \\
        D0 (deterministic)       & \pmsd{1.05}{0.00} & \pmsd{1.29}{0.00} & \pmsd{1.33}{0.00} & -- & \pmsd{0.67}{0.00} & \pmsd{2.23}{0.00} & \pmsd{0.36}{0.00} \\
        \midrule
        \multicolumn{8}{@{}l}{\emph{Independent prior}} \\
        D1                       & \pmsd{0.67}{0.00} & \pmsd{0.91}{0.00} & \pmsd{0.93}{0.00} & \pmsd{0.86}{0.00} & \pmsd{1.99}{0.01} & \pmsd{2.30}{0.01} & \pmsd{0.35}{0.00} \\
        D2                       & \pmsd{0.62}{0.00} & \pmsd{0.88}{0.00} & \pmsd{0.93}{0.01} & \pmsd{0.90}{0.01} & \pmsd{1.11}{0.03} & \pmsd{2.31}{0.02} & \pmsd{0.33}{0.04} \\
        C-only                   & \pmsd{0.62}{0.00} & \pmsd{0.89}{0.00} & \pmsd{0.94}{0.01} & \pmsd{0.92}{0.01} & \pmsd{1.11}{0.01} & \pmsd{2.32}{0.02} & \pmsd{0.27}{0.05} \\
        \midrule
        \multicolumn{8}{@{}l}{\emph{Spherical prior}} \\
        D2-corr                  & \pmsd{0.65}{0.00} & \pmsd{0.91}{0.00} & \pmsd{0.96}{0.00} & \pmsd{0.78}{0.00} & \pmsd{1.15}{0.00} & \pmsd{2.36}{0.00} & \pmsd{0.22}{0.00} \\
        D2-cdrop                 & \pmsd{0.67}{0.00} & \pmsd{0.91}{0.00} & \pmsd{0.96}{0.00} & \pmsd{0.77}{0.00} & \pmsd{1.20}{0.02} & \pmsd{2.34}{0.00} & \pmsd{0.24}{0.01} \\
        D3-anchor                & \pmsd{0.66}{0.00} & \pmsd{0.92}{0.00} & \pmsd{0.96}{0.00} & \pmsd{0.77}{0.01} & \pmsd{1.17}{0.01} & \pmsd{2.34}{0.00} & \pmsd{0.25}{0.01} \\
        D3-anchor, no physics    & \pmsd{0.68}{0.00} & \pmsd{0.92}{0.00} & \pmsd{0.95}{0.00} & \pmsd{0.80}{0.01} & \pmsd{1.53}{0.00} & \pmsd{2.31}{0.00} & \pmsd{0.31}{0.00} \\
        \midrule
        \multicolumn{8}{@{}l}{\emph{Spherical prior, sampled without boundary context}} \\
        D2-cdrop, no context     & \pmsd{0.78}{0.00} & \pmsd{0.92}{0.00} & \pmsd{0.95}{0.00} & \pmsd{0.79}{0.01} & \pmsd{2.10}{0.03} & \pmsd{2.30}{0.00} & \pmsd{0.34}{0.00} \\
        D3-anchor, no context    & \pmsd{0.74}{0.00} & \pmsd{0.92}{0.00} & \pmsd{0.95}{0.00} & \pmsd{0.79}{0.01} & \pmsd{2.05}{0.01} & \pmsd{2.30}{0.01} & \pmsd{0.34}{0.01} \\
}

\begin{table}[htbp]
    \centering
    \caption{
    Production run on ERA5, test years 2019--2022 (195 date-aligned
    forecasts): mean $\pm$ standard deviation over three training seeds;
    ensembles of \Mens\ members; % [M50]
    Heun sampler with sixteen steps. CRPS is the fair estimator
    (for the deterministic decoder D0 the mean absolute error), SSR the
    spread--skill ratio at days 16--30, and the seam excess the ratio of
    Equation~\eqref{eq:seam}. The last two columns are scores of the
    ensemble mean, the RMSE at days 16--30 and the anomaly correlation of
    the mean over days 15--30 (LW-ACC). They depend on the ensemble size
    $M$, which the expected values of the other columns do not
    (Section~\ref{subsec:statistical_reliability}); for D0 they are the
    scores of the deterministic forecast, and the climatological ensemble
    has ten members by construction. The convergence check of the sampler
    (Heun 16 against Heun 32) was passed by every decoder in 3/3 seeds on
    both periods, with ten members. % [M10]
    Table~\ref{tab:production_val} shows the validation years and the test
    years with ten members, % [M10]
    and Table~\ref{tab:v3_ensmean} compares the ensemble means for the two
    ensemble sizes.
    }
    \label{tab:production}
    \footnotesize
    \setlength{\tabcolsep}{4pt}
    \begin{tabular}{@{}lccccccc@{}}
        \ProdHead{\Mens}
        \midrule
        \ProdRowsTest
        \bottomrule
    \end{tabular}
\end{table}

\begin{table}[htbp]
    \centering
    \caption{
    Paired contrasts A $-$ B of the fair CRPS (K), averaged over the three
    seeds, with 95\% moving-block bootstrap intervals over forecasts (blocks
    of six weeks; the variation between seeds is not included). Negative
    values mean that A is better. Columns 2--4: test years, ensembles of 50
    members; % [M50]
    last column: validation years, days 16--30, ten members. % [M10]
    The fair CRPS is corrected for the ensemble size.
    ``Clim.\ ens.''\ is the climatological
    ensemble and ``no physics'' the control D3-anchor without terminal-state
    physics terms. The lower five pairs isolate, in this order, the latent
    input, the spherical prior, the residual anchor, context dropout with
    latent modulation, and the terminal-state physics terms.
    }
    \label{tab:v3_contrasts}
    \footnotesize
    \setlength{\tabcolsep}{3.2pt}
    \begin{tabular}{@{}lcccc@{}}
        \toprule
        & \multicolumn{3}{c}{Test years} & Validation years \\
        \cmidrule(lr){2-4}\cmidrule(lr){5-5}
        A $-$ B & Days 1--5 & Days 6--15 & Days 16--30 & Days 16--30 \\
        \midrule
        D2 $-$ clim.\ ens. & $-0.321$\,{\scriptsize$[-0.335,-0.307]$} & $-0.053$\,{\scriptsize$[-0.059,-0.046]$} & $-0.009$\,{\scriptsize$[-0.016,-0.002]$} & $+0.002$\,{\scriptsize$[-0.007,+0.011]$} \\
        C-only $-$ clim.\ ens. & $-0.319$\,{\scriptsize$[-0.333,-0.304]$} & $-0.051$\,{\scriptsize$[-0.059,-0.043]$} & $-0.001$\,{\scriptsize$[-0.008,+0.005]$} & $+0.017$\,{\scriptsize$[+0.009,+0.027]$} \\
        D3-anchor $-$ clim.\ ens. & $-0.278$\,{\scriptsize$[-0.291,-0.264]$} & $-0.021$\,{\scriptsize$[-0.028,-0.014]$} & $+0.020$\,{\scriptsize$[+0.012,+0.026]$} & $+0.033$\,{\scriptsize$[+0.024,+0.045]$} \\
        \midrule
        D2 $-$ C-only & $-0.002$\,{\scriptsize$[-0.003,-0.001]$} & $-0.002$\,{\scriptsize$[-0.006,+0.003]$} & $-0.008$\,{\scriptsize$[-0.014,-0.000]$} & $-0.016$\,{\scriptsize$[-0.019,-0.012]$} \\
        D2-corr $-$ D2 & $+0.033$\,{\scriptsize$[+0.031,+0.035]$} & $+0.027$\,{\scriptsize$[+0.023,+0.030]$} & $+0.032$\,{\scriptsize$[+0.027,+0.036]$} & $+0.035$\,{\scriptsize$[+0.028,+0.041]$} \\
        D3-anchor $-$ D2-cdrop & $-0.004$\,{\scriptsize$[-0.005,-0.003]$} & $+0.004$\,{\scriptsize$[+0.002,+0.007]$} & $+0.004$\,{\scriptsize$[+0.002,+0.006]$} & $+0.000$\,{\scriptsize$[-0.001,+0.002]$} \\
        D2-cdrop $-$ D2-corr & $+0.014$\,{\scriptsize$[+0.013,+0.015]$} & $+0.001$\,{\scriptsize$[-0.001,+0.002]$} & $-0.006$\,{\scriptsize$[-0.009,-0.004]$} & $-0.004$\,{\scriptsize$[-0.006,-0.001]$} \\
        D3-anchor $-$ no physics & $-0.020$\,{\scriptsize$[-0.021,-0.019]$} & $+0.001$\,{\scriptsize$[-0.001,+0.002]$} & $+0.009$\,{\scriptsize$[+0.007,+0.012]$} & $+0.009$\,{\scriptsize$[+0.006,+0.013]$} \\
        \bottomrule
    \end{tabular}
\end{table}

\begin{table}[htbp]
    \centering
    \caption{
    Ensemble size and the scores of the ensemble mean on the test years:
    paired contrasts A $-$ B of the RMSE at days 16--30 (negative values
    mean that A is better) and of the anomaly correlation of the mean over
    days 15--30 (LW-ACC; positive values mean that A is better), with ten % [M10]
    and with 50 members, % [M50]
    averaged over the three seeds, with 95\% moving-block bootstrap
    intervals over forecasts. The models, the forecasts and the first ten
    members are the same in the two evaluations. D0 is deterministic, and
    the climatological ensemble has ten members in both.
    }
    \label{tab:v3_ensmean}
    \footnotesize
    \setlength{\tabcolsep}{3.2pt}
    \begin{tabular}{@{}lcccc@{}}
        \toprule
        & \multicolumn{2}{c}{$\Delta$RMSE, days 16--30 (K)} & \multicolumn{2}{c}{$\Delta$LW-ACC} \\
        \cmidrule(lr){2-3}\cmidrule(lr){4-5}
        A $-$ B & $M=10$ & $M=50$ & $M=10$ & $M=50$ \\ % [M10] [M50]
        \midrule
        D2 $-$ D0 & $+0.067$\,{\scriptsize$[+0.057,+0.079]$} & $-0.002$\,{\scriptsize$[-0.009,+0.008]$} & $-0.006$\,{\scriptsize$[-0.023,+0.011]$} & $+0.026$\,{\scriptsize$[+0.012,+0.041]$} \\
        D2 $-$ C-only & $+0.009$\,{\scriptsize$[-0.016,+0.040]$} & $+0.011$\,{\scriptsize$[-0.015,+0.042]$} & $+0.029$\,{\scriptsize$[-0.005,+0.056]$} & $+0.012$\,{\scriptsize$[-0.024,+0.043]$} \\
        D2 $-$ clim.\ ens. & $-0.009$\,{\scriptsize$[-0.038,+0.020]$} & $-0.078$\,{\scriptsize$[-0.104,-0.051]$} & $+0.075$\,{\scriptsize$[+0.041,+0.116]$} & $+0.108$\,{\scriptsize$[+0.073,+0.147]$} \\
        \midrule
        D2-corr $-$ D2 & $+0.043$\,{\scriptsize$[+0.022,+0.062]$} & $+0.059$\,{\scriptsize$[+0.040,+0.078]$} & $-0.102$\,{\scriptsize$[-0.130,-0.076]$} & $-0.124$\,{\scriptsize$[-0.154,-0.095]$} \\
        D3-anchor $-$ D2 & $+0.025$\,{\scriptsize$[+0.002,+0.045]$} & $+0.044$\,{\scriptsize$[+0.022,+0.063]$} & $-0.078$\,{\scriptsize$[-0.103,-0.051]$} & $-0.100$\,{\scriptsize$[-0.127,-0.070]$} \\
        D3-anchor $-$ no physics & $+0.034$\,{\scriptsize$[+0.025,+0.045]$} & $+0.039$\,{\scriptsize$[+0.030,+0.048]$} & $-0.062$\,{\scriptsize$[-0.080,-0.045]$} & $-0.071$\,{\scriptsize$[-0.089,-0.054]$} \\
        \bottomrule
    \end{tabular}
\end{table}

\begin{figure}[htbp]
    \centering
    \begin{tikzpicture}[ensarr/.style={-{Stealth[length=1.3mm,width=1.1mm]}, line width=0.6pt, shorten >=1.8pt, shorten <=1.8pt}]
    \pgfplotsset{
        ens/.style={pjplot, width=62mm, height=42mm, xmin=0.4, xmax=7.6, xtick={1,...,7},
            xticklabels={D1, D2, C-only, D2-corr, D2-cdrop, D3-anchor, {D3-anchor,\\[-2pt]no physics}},
            x tick label style={font=\tiny, align=center, rotate=35, anchor=north east, inner sep=1pt},
            yticklabel style={/pgf/number format/fixed, /pgf/number format/precision=2, /pgf/number format/fixed zerofill},
            mark size=1.8pt},
    }
    % ---------------------------------------------------------------- (a) RMSE at days 16-30
    \begin{axis}[ens, name=A, ymin=2.215, ymax=2.385, ytick={2.25,2.30,2.35},
        ylabel={RMSE, days 16--30 (K)}]
        \draw[black!25, line width=0.4pt] (axis cs:3.5,2.215) -- (axis cs:3.5,2.385);
        \draw[cDzero, line width=0.8pt] (axis cs:0.4,2.248) -- (axis cs:7.6,2.248);
        \draw[cClim, line width=0.8pt, densely dashed] (axis cs:0.4,2.324) -- (axis cs:7.6,2.324);
        \draw[ensarr, cDi] (axis cs:1,2.307) -- (axis cs:1,2.245);
        \addplot[only marks, mark=o, cDi, mark options={fill=white}] coordinates {(1,2.307)};
        \addplot[only marks, mark=*, cDi] coordinates {(1,2.245)};
        \draw[ensarr, cDii] (axis cs:2,2.315) -- (axis cs:2,2.247);
        \addplot[only marks, mark=o, cDii, mark options={fill=white}] coordinates {(2,2.315)};
        \addplot[only marks, mark=*, cDii] coordinates {(2,2.247)};
        \draw[ensarr, cConly] (axis cs:3,2.306) -- (axis cs:3,2.235);
        \addplot[only marks, mark=o, cConly, mark options={fill=white}] coordinates {(3,2.306)};
        \addplot[only marks, mark=*, cConly] coordinates {(3,2.235)};
        \draw[ensarr, cCorr] (axis cs:4,2.358) -- (axis cs:4,2.306);
        \addplot[only marks, mark=o, cCorr, mark options={fill=white}] coordinates {(4,2.358)};
        \addplot[only marks, mark=*, cCorr] coordinates {(4,2.306)};
        \draw[ensarr, cCdrop] (axis cs:5,2.332) -- (axis cs:5,2.280);
        \addplot[only marks, mark=o, cCdrop, mark options={fill=white}] coordinates {(5,2.332)};
        \addplot[only marks, mark=*, cCdrop] coordinates {(5,2.280)};
        \draw[ensarr, cAnchor] (axis cs:6,2.340) -- (axis cs:6,2.291);
        \addplot[only marks, mark=o, cAnchor, mark options={fill=white}] coordinates {(6,2.340)};
        \addplot[only marks, mark=*, cAnchor] coordinates {(6,2.291)};
        \draw[ensarr, cNophys] (axis cs:7,2.305) -- (axis cs:7,2.252);
        \addplot[only marks, mark=o, cNophys, mark options={fill=white}] coordinates {(7,2.305)};
        \addplot[only marks, mark=*, cNophys] coordinates {(7,2.252)};
        \node[font=\tiny, text=black!70, anchor=south] at (axis cs:2,2.372) {independent noise};
        \node[font=\tiny, text=black!70, anchor=south] at (axis cs:5.5,2.372) {spherical prior};
    \end{axis}
    \node[font=\scriptsize\bfseries, anchor=south west, inner sep=0pt] at ($(A.north west)+(-9mm,2.5mm)$) {(a) RMSE of the ensemble mean (lower is better)};
    % ---------------------------------------------------------------- (b) long-window ACC
    \begin{axis}[ens, name=B, at={($(A.south east)+(22mm,0)$)}, anchor=south west, ymin=0.265, ymax=0.455, ytick={0.30,0.35,0.40,0.45},
        ylabel={ACC, mean over days 15--30}]
        \draw[black!25, line width=0.4pt] (axis cs:3.5,0.265) -- (axis cs:3.5,0.455);
        \draw[cDzero, line width=0.8pt] (axis cs:0.4,0.397) -- (axis cs:7.6,0.397);
        \draw[cClim, line width=0.8pt, densely dashed] (axis cs:0.4,0.315) -- (axis cs:7.6,0.315);
        \draw[ensarr, cDi] (axis cs:1,0.404) -- (axis cs:1,0.424);
        \addplot[only marks, mark=o, cDi, mark options={fill=white}] coordinates {(1,0.404)};
        \addplot[only marks, mark=*, cDi] coordinates {(1,0.424)};
        \draw[ensarr, cDii] (axis cs:2,0.390) -- (axis cs:2,0.423);
        \addplot[only marks, mark=o, cDii, mark options={fill=white}] coordinates {(2,0.390)};
        \addplot[only marks, mark=*, cDii] coordinates {(2,0.423)};
        \draw[ensarr, cConly] (axis cs:3,0.362) -- (axis cs:3,0.411);
        \addplot[only marks, mark=o, cConly, mark options={fill=white}] coordinates {(3,0.362)};
        \addplot[only marks, mark=*, cConly] coordinates {(3,0.411)};
        \draw[ensarr, cCorr] (axis cs:4,0.288) -- (axis cs:4,0.299);
        \addplot[only marks, mark=o, cCorr, mark options={fill=white}] coordinates {(4,0.288)};
        \addplot[only marks, mark=*, cCorr] coordinates {(4,0.299)};
        \draw[ensarr, cCdrop] (axis cs:5,0.320) -- (axis cs:5,0.335);
        \addplot[only marks, mark=o, cCdrop, mark options={fill=white}] coordinates {(5,0.320)};
        \addplot[only marks, mark=*, cCdrop] coordinates {(5,0.335)};
        \draw[ensarr, cAnchor] (axis cs:6,0.312) -- (axis cs:6,0.323);
        \addplot[only marks, mark=o, cAnchor, mark options={fill=white}] coordinates {(6,0.312)};
        \addplot[only marks, mark=*, cAnchor] coordinates {(6,0.323)};
        \draw[ensarr, cNophys] (axis cs:7,0.374) -- (axis cs:7,0.393);
        \addplot[only marks, mark=o, cNophys, mark options={fill=white}] coordinates {(7,0.374)};
        \addplot[only marks, mark=*, cNophys] coordinates {(7,0.393)};
        \node[font=\tiny, text=black!70, anchor=south] at (axis cs:2,0.4405) {independent noise};
        \node[font=\tiny, text=black!70, anchor=south] at (axis cs:5.5,0.4405) {spherical prior};
    \end{axis}
    \node[font=\scriptsize\bfseries, anchor=south west, inner sep=0pt] at ($(B.north west)+(-9mm,2.5mm)$) {(b) ACC of the long-window mean (higher is better)};
    % ---------------------------------------------------------------- legend
    \begin{scope}[shift={($(A.south west)!0.5!(B.south east)+(-58mm,-17mm)$)}, font=\scriptsize]
        \draw[black!70, line width=0.6pt, fill=white] (0,0) circle[radius=1.8pt];
        \node[anchor=west] at (1.5mm,0) {10 members};
        \fill[black!70] (24mm,0) circle[radius=1.8pt];
        \node[anchor=west] at (25.5mm,0) {50 members};
        \draw[cDzero, line width=0.8pt] (48mm,0) -- (55mm,0);
        \node[anchor=west] at (56mm,0) {D0 (deterministic)};
        \draw[cClim, line width=0.8pt, densely dashed] (86mm,0) -- (93mm,0);
        \node[anchor=west] at (94mm,0) {climatological ensemble};
    \end{scope}
    \end{tikzpicture}
    \caption{
    Ensemble size and the scores of the ensemble mean on the test years
    (means over the three seeds): (a) RMSE at days 16--30 and (b) anomaly
    correlation of the mean over days 15--30, with ten members (open % [M10]
    circles) and with 50 members (filled circles) of the same frozen models. % [M50]
    The horizontal lines are the deterministic decoder D0 and the
    climatological ensemble, which do not depend on the ensemble size.
    With 50 members the three decoders with independent noise reach the RMSE
    of D0 and exceed its long-window ACC, so the distance of D2 from D0 at
    ten members was sampling noise of the ensemble mean. The decoders with
    the spherical prior that were trained with the terminal-state physics
    terms (D2-corr, D2-cdrop and D3-anchor) gain less from the additional
    members and stay behind D0 in both scores, whereas their control without
    these terms reaches D0. Table~\ref{tab:v3_ensmean} gives the paired
    contrasts with their intervals.
    }
    \label{fig:enssize}
\end{figure}
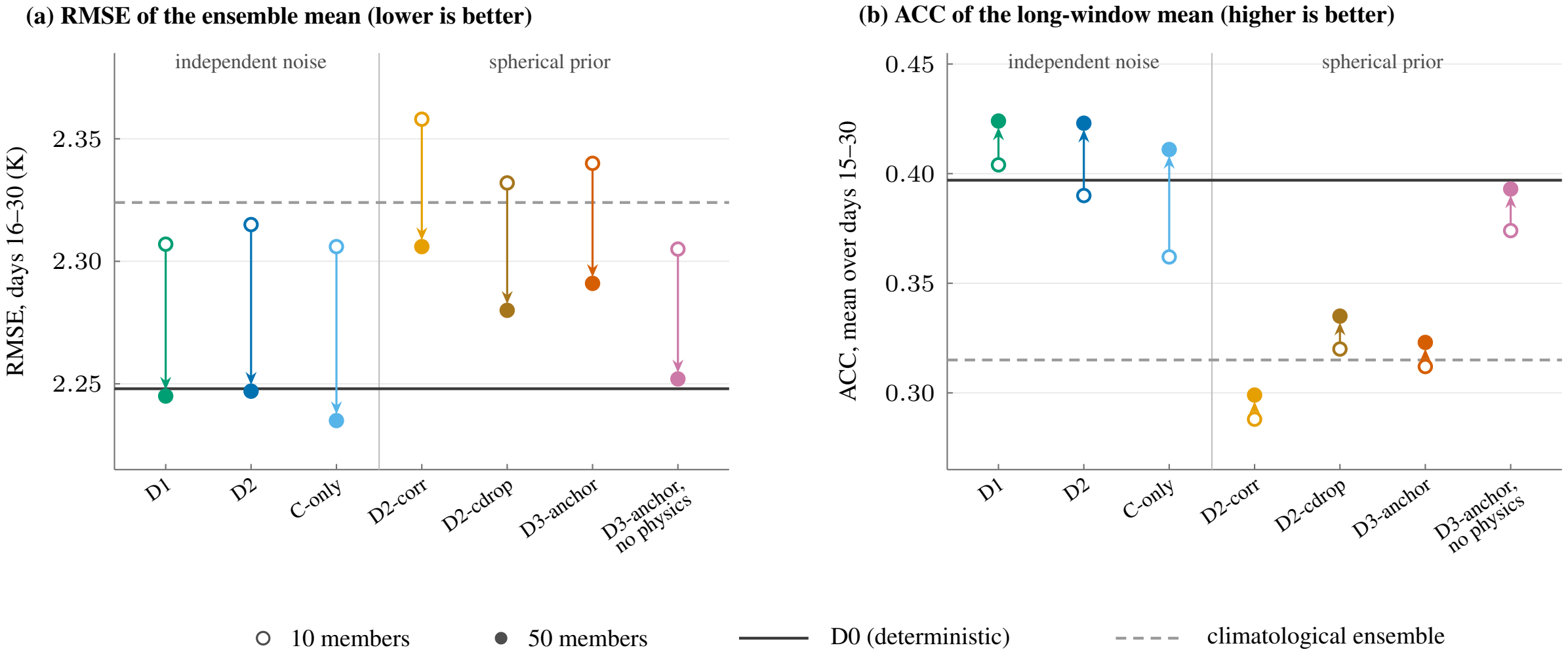

\emph{The best decoder is D2.} D2 is the direct block flow with independent
noise that is conditioned on the latent block and on the preceding state. It
has the lowest CRPS in every range of lead time, on the test years and on
the validation years. It is one of the two generative decoders of the
original design and the simplest conditioned decoder of
Table~\ref{tab:decoders}. D3-anchor, which was designed as the primary
decoder of implementation~v2, is worse than D2 by $0.043$, $0.032$ and
$0.029$~K in the three ranges, and every one of these intervals excludes
zero.

\emph{Skill against the climatological ensemble depends on the lead time.}
At days 1--5 the CRPS of D2 is 34\% lower than that of the climatological
ensemble ($0.62$ against $0.94$~K; difference $-0.321$~K
$[-0.335,-0.307]$). At days 6--15 it is 6\% lower ($-0.053$~K
$[-0.059,-0.046]$). At days 16--30 the two are at parity: the difference is
$-0.009$~K $[-0.016,-0.002]$ on the test years, about 1\%, and $+0.002$~K
$[-0.007,+0.011]$ on the validation years. We do not read the test-year
interval, which excludes zero narrowly, as a gain. Its sign is not
reproduced on the validation years, the interval leaves out the variation
between seeds, and the reference is an ensemble without any forecast
information. The mean absolute error of the deterministic decoder D0 is
$1.06$, $1.31$ and $1.34$~K and cannot be compared with the CRPS of the
ensembles on equal terms.

\emph{Calibration.} The ensembles of the decoders with independent noise
are slightly under-dispersed. At days 16--30 the spread--skill ratio is
$0.85$ for D1, $0.89$ for D2 and $0.92$ for C-only, and for D2 it is
$0.90$ and $0.89$ in the two earlier ranges. With the spherical prior the
ratio at days 16--30 is $0.76$--$0.78$.

\emph{Ensemble mean and ensemble size.} The scores of an ensemble mean
depend on the number of members
(Section~\ref{subsec:statistical_reliability}), and
Table~\ref{tab:v3_ensmean} and Figure~\ref{fig:enssize} compare the two
ensemble sizes. With ten members
the RMSE of the mean of D2 at days 16--30 was $2.31$~K against $2.25$~K for
D0, a difference of $+0.067$~K $[+0.057,+0.079]$, and its long-window ACC
was $0.39$ against $0.40$. % [M10]
With 50 members the RMSE is $2.25$~K, and the difference from D0 is
$-0.002$~K $[-0.009,+0.008]$; the long-window ACC is $0.42$ and exceeds
that of D0 by $+0.026$ $[+0.012,+0.041]$. % [M50]
The gap in RMSE at ten members was therefore the sampling noise of the
ensemble mean. Equation~\eqref{eq:finite_ensemble} predicts
$2.25$~K for 50 members from the ten-member scores % [M10]
and gives about $2.23$~K for the limit of an infinite ensemble. % [M50]
The mean of the 50 members differs from the D0 forecast by $0.50$~K (root
mean square), of which $0.28$~K is sampling noise, and the correlation of
the difference with the error of D0 is $0.11$ % [M50]
(with ten members: $0.75$~K, $0.63$~K and $0.07$). % [M10]
In RMSE the ensemble mean of D2 thus matches the deterministic decoder, and
in the ACC of the long-window mean it is better; the ACC of single days at
days 16--30 does not differ between the two ($+0.004$, with an interval
that contains zero). % [M50]
The other two decoders with independent noise behave in the same way (RMSE
$2.25$~K for D1 and $2.24$~K for C-only; long-window ACC $0.42$ and
$0.41$). % [M50]
The three decoders with the spherical prior that were trained with the
terminal-state physics terms stay behind D0 in both scores with 50 members
as well (RMSE $2.28$--$2.31$~K; long-window ACC $0.30$--$0.33$), % [M50]
whereas the control without these terms ($2.25$~K; $0.39$) is at the level
of D0, and the two variants that are sampled without boundary context
($2.24$ and $2.25$~K; $0.42$ and $0.41$) are at the level of D2. % [M50]
The validation years were not scored with 50 members, so the statements
about the ensemble mean rest on the test years alone.

\emph{Pathways.} The observed state of the initialization day is what makes
the first days accurate. At day~1 the decoders that receive it have an RMSE
of $0.88$~K (D2 and C-only) to $1.01$~K, % [M50]
whereas D0, which relies on the latent forecast alone, has $1.30$~K, and D1
sampled without its context has $1.29$~K with ten members. % [M10]
At days 1--5 the CRPS is $0.62$~K for D2, $0.63$~K for C-only, $0.67$~K for
D1 and $0.70$~K for the latent-only evaluation of D1, which was scored with
ten members. % [M10]
C-only, which has no access to the
latent forecast, is within $0.008$~K of D2 in CRPS in every range
(Section~\ref{subsubsec:prod_ablations}).

\emph{Block boundaries.} D1, which generates blocks independently after the
first one, has a seam excess of $2.00$: across a block boundary its members
change $1.85$ times as much from day to day as the analysis. Conditioning on
the preceding state reduces the seam excess to $1.11$ for D2 and C-only. For
D2 the day-to-day change is $1.05$ times that of the analysis across a
boundary and $0.94$ times inside a block, so a mild seam remains. The value
of $0.66$ for D0, which has no blocks, reflects a forecast whose day-to-day
variability decays with lead time (Section~\ref{subsubsec:prob_metrics}).

\subsubsection{Ablations}
\label{subsubsec:prod_ablations}

Five contrasts of Table~\ref{tab:v3_contrasts} isolate one component each,
and Table~\ref{tab:v3_structure} gives the structure of the ensemble
members.

\begin{table}[htbp]
    \centering
    \caption{
    Structure of individual ensemble members at days 16--30 on the test
    years, relative to the verifying analysis (analysis $=1$; mean $\pm$
    standard deviation over seeds): root-mean-square spatial gradient, zonal
    power in three bands of the zonal wavenumber $k$ at mid-latitudes, and
    root-mean-square change between consecutive days inside a block. For D0
    the values refer to the deterministic forecast. These are properties of
    single members and do not depend on the ensemble size.
    }
    \label{tab:v3_structure}
    \footnotesize
    \setlength{\tabcolsep}{5pt}
    \begin{tabular}{@{}lccccc@{}}
        \toprule
        & & \multicolumn{3}{c}{Zonal power} & Day-to-day \\
        \cmidrule(lr){3-5}
        System & Gradient & $k=1$--$3$ & $k=4$--$9$ & $k\geq 10$ & change \\
        \midrule
        Climatological ensemble  & \pmsd{1.01}{0.00} & \pmsd{1.12}{0.00} & \pmsd{1.00}{0.00} & \pmsd{1.01}{0.00} & -- \\
        D0                       & \pmsd{0.22}{0.01} & \pmsd{0.14}{0.02} & \pmsd{0.03}{0.00} & \pmsd{0.03}{0.00} & \pmsd{0.07}{0.00} \\
        \midrule
        D1                       & \pmsd{0.92}{0.00} & \pmsd{0.78}{0.02} & \pmsd{0.83}{0.01} & \pmsd{0.97}{0.01} & \pmsd{0.93}{0.00} \\
        D2                       & \pmsd{0.94}{0.01} & \pmsd{0.87}{0.02} & \pmsd{0.88}{0.02} & \pmsd{0.99}{0.00} & \pmsd{0.95}{0.01} \\
        C-only                   & \pmsd{0.94}{0.01} & \pmsd{0.88}{0.04} & \pmsd{0.87}{0.02} & \pmsd{0.99}{0.02} & \pmsd{0.95}{0.00} \\
        \midrule
        D2-corr                  & \pmsd{0.83}{0.00} & \pmsd{0.66}{0.02} & \pmsd{0.76}{0.01} & \pmsd{0.57}{0.01} & \pmsd{0.84}{0.00} \\
        D2-cdrop                 & \pmsd{0.83}{0.01} & \pmsd{0.62}{0.02} & \pmsd{0.75}{0.02} & \pmsd{0.63}{0.03} & \pmsd{0.84}{0.01} \\
        D3-anchor                & \pmsd{0.84}{0.00} & \pmsd{0.63}{0.00} & \pmsd{0.75}{0.01} & \pmsd{0.66}{0.01} & \pmsd{0.85}{0.01} \\
        D3-anchor, no physics    & \pmsd{0.86}{0.00} & \pmsd{0.64}{0.02} & \pmsd{0.76}{0.00} & \pmsd{0.71}{0.02} & \pmsd{0.89}{0.01} \\
        \bottomrule
    \end{tabular}
\end{table}

\emph{Spherical prior: negative.} D2-corr differs from D2 in the prior only.
Its CRPS is higher in every range, by $+0.033$~K $[+0.031,+0.035]$,
$+0.027$~K $[+0.023,+0.030]$ and $+0.032$~K $[+0.027,+0.036]$ on the test
years and by $+0.035$~K $[+0.028,+0.041]$ at days 16--30 on the validation
years. The members are too smooth. At zonal wavenumbers of ten and above
their power is $0.57$--$0.71$ of that of the verifying analysis for the four
decoders with the spherical prior, against $0.97$--$0.99$ for the three
decoders with independent noise, and they also have less power at the
largest scales ($0.62$--$0.66$ against $0.78$--$0.88$ at wavenumbers 1--3)
and smaller changes from day to day ($0.84$--$0.89$ against $0.93$--$0.95$).
The ensembles are more under-dispersed, with spread--skill ratios of
$0.76$--$0.78$ against $0.85$--$0.92$. The ensemble mean is less accurate
too, and more members do not close this gap: with 50 members the RMSE of
D2-corr at days 16--30 is higher than that of D2 by $+0.059$~K
$[+0.040,+0.078]$ and its long-window ACC lower by $-0.124$
$[-0.154,-0.095]$ % [M50]
(with ten members: $+0.043$~K and $-0.102$). % [M10]
The parameters of the prior were
fixed in advance and not tuned (Section~\ref{subsec:bf_prior}).

\emph{Residual anchor: no effect.} D3-anchor differs from D2-cdrop in the
anchor and in the dropout probability of the context. The differences in
CRPS are $-0.004$, $+0.004$ and $+0.004$~K, i.e., within $\pm 0.005$~K in
every range, and $+0.000$~K $[-0.001,+0.002]$ at days 16--30 on the
validation years. The spread, the structure of the members
(Table~\ref{tab:v3_structure}) and the response to the latent forecast
(Table~\ref{tab:v3_swap}) are the same as well. The anchor was tested with
the spherical prior only.

\emph{Context dropout: no material effect.} D2-cdrop adds context dropout
and latent modulation to D2-corr. The differences are $+0.014$~K at days
1--5, $+0.001$~K at days 6--15 and $-0.006$~K at days 16--30: about 2\% of
the CRPS at most, with opposite signs at short and long leads.

\emph{Boundary context: needed.} Sampling the two decoders that were trained
with context dropout without any boundary context raises the CRPS at days
1--5 from $0.67$ to $0.78$~K for D2-cdrop and from $0.67$ to $0.74$~K for
D3-anchor, i.e., by $0.11$ and $0.08$~K. The seam excess rises from about
$1.2$ ($1.20$ and $1.17$) to about $2.1$ ($2.10$ and $2.05$), the level of
D1. Beyond day 5 the CRPS changes by at most $0.01$~K.

\emph{Terminal-state physics terms: a trade.} D3-anchor and its control
without the two terminal-state terms differ by $-0.020$~K
$[-0.021,-0.019]$ at days 1--5, by $+0.001$~K $[-0.001,+0.002]$ at days
6--15 and by $+0.009$~K $[+0.007,+0.012]$ at days 16--30 ($+0.009$~K
$[+0.006,+0.013]$ on the validation years). The terms reduce the seam excess
from $1.53$ to $1.17$: without them the day-to-day change across a block
boundary is $1.36$ times that of the analysis, with them $1.00$ times. The
price is a slightly higher CRPS at days 16--30, a less accurate ensemble
mean at that range
(RMSE $+0.039$~K $[+0.030,+0.048]$; long-window ACC $-0.071$ $[-0.089,-0.054]$), % [M50]
and a sampler that needs four times as many network evaluations to converge
(Section~\ref{subsubsec:prod_sampler}). The
spatial term and the coupled term were removed together, so their effects
cannot be separated, and the control exists for D3-anchor only.

\emph{Latent input: a marginal effect.} D2 and C-only differ
in the latent input only. On the test years the differences D2 $-$ C-only in
CRPS are $-0.002$~K $[-0.003,-0.001]$ at days 1--5, $-0.002$~K
$[-0.006,+0.003]$ at days 6--15 and $-0.008$~K $[-0.014,-0.000]$ at days
16--30. The last interval ends at zero, the difference is below 1\% of the
CRPS, and the interval leaves out the variation between seeds. The scores of
the ensemble mean do not separate the two decoders: with 50 members the
difference in RMSE at days 16--30 is $+0.011$~K $[-0.015,+0.042]$ and that
in long-window ACC $+0.012$ $[-0.024,+0.043]$. % [M50]
On the validation years the
contrasts at days 16--30 are $-0.016$~K $[-0.019,-0.012]$ in CRPS and
$+0.068$ $[+0.049,+0.087]$ in long-window ACC, with ten members. % [M10]
The sign of the CRPS contrast is the same on both periods, and its size on
the test years is at most marginal: a decoder that never sees the latent
forecast is as good as D2 within $0.008$~K.
Section~\ref{subsubsec:prod_swap} examines what the latent forecast
contributes.

\subsubsection{Sampler Sweep}
\label{subsubsec:prod_sampler}

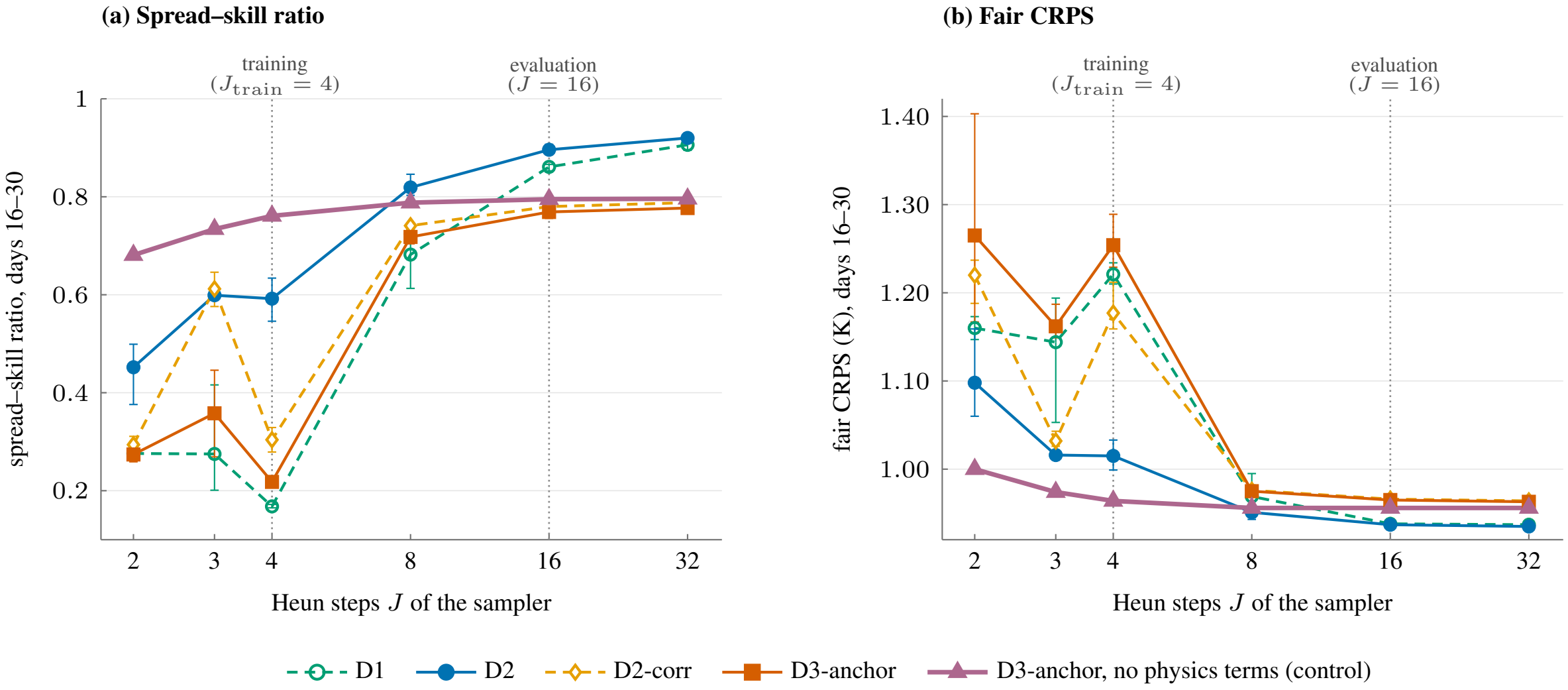
\begin{figure}[htbp]
    \centering
    \begin{tikzpicture}
    \pgfplotsset{
        swp/.style={pjplot, width=62mm, height=44mm,
            xmin=1.7, xmax=38, xtick={2,3,4,8,16,32}, xticklabels={2,3,4,8,16,32},
            xlabel={Heun steps $J$ of the sampler},
            minor tick length=0pt},
        swl/.style={error bars/.cd, y dir=both, y explicit, error bar style={solid, line width=0.4pt}, error mark options={rotate=90, mark size=1.2pt, line width=0.4pt}},
        sDi/.style={cDi, densely dashed, mark=o, mark options={solid, fill=white}},
        sDii/.style={cDii, mark=*},
        sCorr/.style={cCorr, densely dashed, mark=diamond*, mark options={solid, fill=white}, mark size=2pt},
        sAnchor/.style={cAnchor, mark=square*},
        sNophys/.style={cNophys!85!black, line width=1.3pt, mark=triangle*, mark size=2pt},
    }
    % ---------------------------------------------------------------- (a) spread--skill ratio
    \begin{axis}[swp, xmode=log, log basis x=2, name=A, ymin=0.1, ymax=1.0, ytick={0.2,0.4,0.6,0.8,1.0},
        ylabel={spread--skill ratio, days 16--30},
        legend to name=pjsweeplegend, legend columns=5]
        \draw[black!45, densely dotted, line width=0.5pt] (axis cs:4,0.1) -- (axis cs:4,1.0);
        \draw[black!45, densely dotted, line width=0.5pt] (axis cs:16,0.1) -- (axis cs:16,1.0);
        \addplot[sDi, swl] coordinates {(2,0.276) += (0,0.002) -= (0,0.004) (3,0.275) += (0,0.141) -= (0,0.074) (4,0.168) += (0,0.004) -= (0,0.003) (8,0.682) += (0,0.045) -= (0,0.069) (16,0.861) += (0,0.005) -= (0,0.008) (32,0.906) += (0,0.008) -= (0,0.011)};
        \addlegendentry{D1}
        \addplot[sDii, swl] coordinates {(2,0.452) += (0,0.047) -= (0,0.076) (3,0.599) += (0,0.004) -= (0,0.005) (4,0.592) += (0,0.042) -= (0,0.046) (8,0.819) += (0,0.027) -= (0,0.016) (16,0.896) += (0,0.011) -= (0,0.009) (32,0.920) += (0,0.008) -= (0,0.006)};
        \addlegendentry{D2}
        \addplot[sCorr, swl] coordinates {(2,0.294) += (0,0.017) -= (0,0.026) (3,0.612) += (0,0.034) -= (0,0.036) (4,0.304) += (0,0.025) -= (0,0.025) (8,0.741) += (0,0.005) -= (0,0.008) (16,0.780) += (0,0.006) -= (0,0.008) (32,0.788) += (0,0.005) -= (0,0.007)};
        \addlegendentry{D2-corr}
        \addplot[sAnchor, swl] coordinates {(2,0.274) += (0,0.019) -= (0,0.015) (3,0.358) += (0,0.088) -= (0,0.089) (4,0.218) += (0,0.008) -= (0,0.010) (8,0.718) += (0,0.016) -= (0,0.014) (16,0.769) += (0,0.010) -= (0,0.013) (32,0.777) += (0,0.010) -= (0,0.011)};
        \addlegendentry{D3-anchor}
        \addplot[sNophys, swl] coordinates {(2,0.681) += (0,0.003) -= (0,0.006) (3,0.734) += (0,0.005) -= (0,0.009) (4,0.761) += (0,0.006) -= (0,0.008) (8,0.788) += (0,0.006) -= (0,0.006) (16,0.795) += (0,0.007) -= (0,0.006) (32,0.796) += (0,0.007) -= (0,0.006)};
        \addlegendentry{D3-anchor, no physics terms (control)}
    \end{axis}
    \node[font=\scriptsize\bfseries, anchor=south west, inner sep=0pt] at ($(A.north west)+(0,7mm)$) {(a) Spread--skill ratio};
    \node[font=\tiny, text=black!70, anchor=south, inner sep=1pt, align=center] at ($(A.north west)!0.2804!(A.north east)$) {training\\[-1.5pt]($J_{\mathrm{train}}=4$)};
    \node[font=\tiny, text=black!70, anchor=south, inner sep=1pt, align=center] at ($(A.north west)!0.7289!(A.north east)$) {evaluation\\[-1.5pt]($J=16$)};
    % ---------------------------------------------------------------- (b) CRPS
    \begin{axis}[swp, xmode=log, log basis x=2, name=B, at={($(A.south east)+(22mm,0)$)}, anchor=south west, ymin=0.92, ymax=1.42, ytick={1.0,1.1,1.2,1.3,1.4},
        yticklabel style={/pgf/number format/fixed, /pgf/number format/precision=2, /pgf/number format/fixed zerofill},
        ylabel={fair CRPS (K), days 16--30}]
        \draw[black!45, densely dotted, line width=0.5pt] (axis cs:4,0.92) -- (axis cs:4,1.42);
        \draw[black!45, densely dotted, line width=0.5pt] (axis cs:16,0.92) -- (axis cs:16,1.42);
        \addplot[sDi, swl] coordinates {(2,1.160) += (0,0.013) -= (0,0.013) (3,1.144) += (0,0.050) -= (0,0.091) (4,1.221) += (0,0.013) -= (0,0.011) (8,0.969) += (0,0.026) -= (0,0.017) (16,0.938) += (0,0.004) -= (0,0.004) (32,0.937) += (0,0.004) -= (0,0.004)};
        \addplot[sDii, swl] coordinates {(2,1.098) += (0,0.061) -= (0,0.038) (3,1.016) += (0,0.003) -= (0,0.003) (4,1.015) += (0,0.018) -= (0,0.016) (8,0.951) += (0,0.006) -= (0,0.008) (16,0.937) += (0,0.006) -= (0,0.005) (32,0.935) += (0,0.003) -= (0,0.003)};
        \addplot[sCorr, swl] coordinates {(2,1.220) += (0,0.017) -= (0,0.032) (3,1.032) += (0,0.011) -= (0,0.006) (4,1.177) += (0,0.035) -= (0,0.018) (8,0.976) += (0,0.006) -= (0,0.008) (16,0.966) += (0,0.002) -= (0,0.004) (32,0.964) += (0,0.002) -= (0,0.004)};
        \addplot[sAnchor, swl] coordinates {(2,1.265) += (0,0.138) -= (0,0.098) (3,1.162) += (0,0.025) -= (0,0.013) (4,1.254) += (0,0.035) -= (0,0.025) (8,0.975) += (0,0.004) -= (0,0.003) (16,0.965) += (0,0.005) -= (0,0.006) (32,0.963) += (0,0.004) -= (0,0.006)};
        \addplot[sNophys, swl] coordinates {(2,1.000) += (0,0.001) -= (0,0.001) (3,0.974) += (0,0.002) -= (0,0.002) (4,0.964) += (0,0.003) -= (0,0.002) (8,0.956) += (0,0.004) -= (0,0.002) (16,0.956) += (0,0.004) -= (0,0.002) (32,0.956) += (0,0.004) -= (0,0.002)};
    \end{axis}
    \node[font=\scriptsize\bfseries, anchor=south west, inner sep=0pt] at ($(B.north west)+(0,7mm)$) {(b) Fair CRPS};
    \node[font=\tiny, text=black!70, anchor=south, inner sep=1pt, align=center] at ($(B.north west)!0.2804!(B.north east)$) {training\\[-1.5pt]($J_{\mathrm{train}}=4$)};
    \node[font=\tiny, text=black!70, anchor=south, inner sep=1pt, align=center] at ($(B.north west)!0.7289!(B.north east)$) {evaluation\\[-1.5pt]($J=16$)};
    \node[anchor=north, inner sep=0pt] at ($(A.south west)!0.5!(B.south east)+(0,-11mm)$) {\pgfplotslegendfromname{pjsweeplegend}};
    \end{tikzpicture}
    \caption{
    Sampler convergence in the production run (test years, days 16--30;
    the Heun samplers of Table~\ref{tab:v3_sweep}): (a) spread--skill ratio
    and (b) fair CRPS against the number of Heun steps, for the same weights
    and the same noise. Lines are means over the three seeds and bars the
    range over the seeds; ensembles of ten members on every second forecast. % [M10]
    The four decoders that were trained with the terminal-state physics
    terms (D1, D2, D2-corr and D3-anchor) lose their spread with two to four
    steps; for D1, D2-corr and D3-anchor the spread at the four steps of the
    training-time sampler is lower than at three steps. These decoders need
    sixteen steps to agree with thirty-two steps within the tolerance of the
    convergence check. The
    control without these terms gains spread monotonically, is within 1\% of
    its converged CRPS at four steps and is converged at eight.
    }
    \label{fig:sweep}
\end{figure}

Table~\ref{tab:v3_sweep} gives the spread--skill ratio and the CRPS at days
16--30 for the same weights and the same noise under different samplers, and
Figure~\ref{fig:sweep} shows the Heun samplers. The sweep was scored with
ten members on every second forecast, % [M10]
so its values at sixteen steps differ slightly from those of
Table~\ref{tab:production}.

\begin{table}[htbp]
    \centering
    \caption{
    Sampler sweep of the production run, test years, lead days 16--30:
    spread--skill ratio / fair CRPS (K) for the same weights and the same
    noise under different samplers, mean over three seeds, on every second
    evaluation forecast, with ensembles of ten members. % [M10]
    Every decoder was trained with four Heun steps for
    the samples of its terminal-state terms, except D3-anchor without
    physics terms, which has no loss that passes through the sampler.
    Sixteen Heun steps are the evaluation sampler and thirty-two the
    reference of the convergence check. For D1 the sweep contains two and
    eight Euler steps only.
    }
    \label{tab:v3_sweep}
    \footnotesize
    \setlength{\tabcolsep}{3pt}
    \begin{tabular}{@{}lccccccccc@{}}
        \toprule
        & \multicolumn{3}{c}{Euler} & \multicolumn{6}{c}{Heun} \\
        \cmidrule(lr){2-4}\cmidrule(lr){5-10}
        Decoder & $J=2$ & $4$ & $8$ & $J=2$ & $3$ & $4$ & $8$ & $16$ & $32$ \\
                &       &     &     &       &     & (training) & & (evaluation) & (reference) \\
        \midrule
        D2                     & 0.34/1.18 & 0.46/1.06 & 0.65/0.99 & 0.45/1.10 & 0.60/1.02 & 0.59/1.02 & 0.82/0.95 & 0.90/0.94 & 0.92/0.93 \\
        C-only                 & 0.36/1.23 & 0.47/1.08 & 0.69/0.99 & 0.50/1.07 & 0.61/1.06 & 0.64/1.02 & 0.85/0.95 & 0.93/0.94 & 0.95/0.94 \\
        D1                     & 0.29/1.25 & -- & 0.19/1.21 & 0.28/1.16 & 0.27/1.14 & 0.17/1.22 & 0.68/0.97 & 0.86/0.94 & 0.91/0.94 \\
        D2-corr                & 0.40/1.42 & 0.29/1.41 & 0.58/1.02 & 0.29/1.22 & 0.61/1.03 & 0.30/1.18 & 0.74/0.98 & 0.78/0.97 & 0.79/0.96 \\
        D3-anchor              & 0.40/1.29 & 0.21/1.28 & 0.41/1.10 & 0.27/1.26 & 0.36/1.16 & 0.22/1.25 & 0.72/0.98 & 0.77/0.96 & 0.78/0.96 \\
        D3-anchor, no physics  & 0.42/1.07 & 0.60/0.99 & 0.70/0.97 & 0.68/1.00 & 0.73/0.97 & 0.76/0.96 & 0.79/0.96 & 0.79/0.96 & 0.80/0.96 \\
        \bottomrule
    \end{tabular}
\end{table}

\emph{Without the terminal-state terms the sampler converges quickly.} For
the control decoder the spread--skill ratio is $0.68$, $0.73$, $0.76$,
$0.79$, $0.79$ and $0.80$ with 2, 3, 4, 8, 16 and 32 Heun steps. It grows
monotonically, the CRPS at four steps is within 1\% of that at thirty-two
steps ($0.964$ against $0.956$~K), and eight steps are converged. This is
what the discretization error of Section~\ref{subsec:bf_sampler} looks like.

\emph{With the terms, samplers with few steps collapse.} Every decoder that
was trained with the terminal-state terms has a spread--skill ratio of at
most $0.64$ with two to four Heun steps, and at four steps its CRPS is
between 8\% and 30\% above the value at thirty-two steps. For D1 and the
decoders with the spherical prior the spread at four steps, the sampler of
the training-time samples, is lower than at three steps ($0.17$ against
$0.27$ for D1, $0.30$ against $0.61$ for D2-corr and $0.22$ against $0.36$
for D3-anchor); for D2 and C-only it stalls between three and four steps
($0.60$ and $0.59$; $0.61$ and $0.64$). D2-cdrop, which the table does not
list, follows D3-anchor ($0.20$ at four and $0.78$ at sixteen steps). All of
these decoders recover at eight steps, but eight steps are too few for the
convergence check. In the individual seeds the spread--skill ratio at eight
steps is below that at thirty-two steps by $0.08$ to $0.11$ for D2 and
C-only and by $0.19$ to $0.28$ for D1, and by $0.04$ to $0.07$ for D2-cdrop
and D3-anchor, which straddles the tolerance of $0.05$. Only D2-corr stays
inside the tolerance in every seed ($0.046$ to $0.049$). With sixteen steps
every decoder passes.

\emph{The dip is caused by the terminal-state terms.} D3-anchor and its
control differ in these terms only, and the control shows neither the
collapse nor the dip ($0.76$ against $0.22$ at four Heun steps). The
observation of the sandbox and of the 1{,}000-step run
(Section~\ref{subsec:sandbox}, Appendix~\ref{app:l4record}) is thereby
confirmed and attributed. Back-propagating the terminal-state terms through
a sampler with four steps changes the vector field in such a way that
samplers with few steps under-disperse, and the training-time sampler does
so most strongly. The members are also smoothest there: with four Heun
steps the gradient magnitude of the members of D3-anchor is $0.30$ of that
of the analysis, against $0.78$ with eight and $0.84$ with sixteen steps,
whereas the control has $0.80$ with four steps. The gradients of the
terminal samples are what the spatial term penalizes. The pattern is the
same in the three seeds and on both periods. How the terms change the field
at individual flow times has not been analyzed.

\emph{Cost.} With the terms the ensembles are sampled with sixteen Heun
steps, i.e., 192 network evaluations per member, whereas the control passes
the convergence check at four steps, i.e., with 48 evaluations, where its
CRPS is within 1\% of the converged value. This factor of four at
inference is part of the price of the terms
(Section~\ref{subsubsec:prod_ablations}).

\emph{Convergence check.} With sixteen Heun steps every decoder agrees with
thirty-two steps within the tolerances of Section~\ref{subsec:bf_sampler},
in all three seeds and on both periods. Small changes remain for the
decoders with independent noise: between sixteen and thirty-two steps the
spread--skill ratio still rises by about $0.02$ for D2 and C-only and by
$0.04$ to $0.05$ for D1, just inside the tolerance of $0.05$, while the CRPS
changes by about 0.5\% at most.

\subsubsection{Latent Swap, Difference Skill and the Warming Offset}
\label{subsubsec:prod_swap}

\begin{figure}[htbp]
    \centering
    \begin{tikzpicture}[
        x=1mm, y=1mm, font=\scriptsize,
        >={Stealth[length=1.5mm,width=1.2mm]},
        every node/.style={inner sep=1.2pt},
        ptitle/.style={anchor=north west, font=\scriptsize\bfseries, inner sep=0pt},
        box/.style={draw, rounded corners=1.5pt, align=center, inner sep=1.5pt},
        dec/.style={box, fill=teal!10, draw=teal!55!black, minimum width=13mm, minimum height=9mm},
        keep/.style={box, fill=black!4, draw=black!50, font=\tiny},
        note/.style={font=\tiny, text=black!75, align=left, inner sep=0.5pt},
        arr/.style={->, draw=black!80},
    ]
    % ===================================================================================== (a) the experiment
    \node[ptitle] at (0,0) {(a) Cross-year latent swap};
    % rows: own latent (y = -13), latent of year B (y = -37)
    \pic at (6,-13) {pjtile={3}{violet}};
    \node[note, anchor=south, align=center] at (6,-9.4) {latent rollout\\of year A};
    \pic at (6,-37) {pjtile={3}{orange}};
    \node[note, anchor=north, align=center] at (6,-40.6) {latent rollout\\of year B};
    \node[keep] (K) at (19.5,-25) {kept from year A:\\initial state $\mathbf{C}_0$,\\seasonal fields $\widehat{\mathbf{S}}$,\\date, noise $\boldsymbol{\xi}$};
    \node[dec] (DA) at (36.5,-13) {decoder};
    \node[dec] (DB) at (36.5,-37) {decoder};
    \node[note, align=center] at (36.5,-25) {same\\weights};
    \draw[arr] (9.4,-13) -- (DA.west);
    \draw[arr] (9.4,-37) -- (DB.west);
    \draw[arr, rounded corners=1pt] (K.north) |- ($(DA.west)+(0,-2.6)$);
    \draw[arr, rounded corners=1pt] (K.south) |- ($(DB.west)+(0,2.6)$);
    \pic at (51,-13.6) {pjfields={2}{9}{5.5}};
    \pic at (51,-37.6) {pjfields={2}{9}{5.5}};
    \node[note, anchor=south, align=center] at (51.8,-8.5) {own forecast};
    \node[note, anchor=north, align=center] at (51.8,-41.6) {swapped forecast};
    \draw[arr] (DA.east) -- (45.8,-13);
    \draw[arr] (DB.east) -- (45.8,-37);
    % verification
    \node[box, draw=black!50, font=\tiny, minimum width=13mm] (VA) at (77,-13) {analysis\\of year A};
    \node[box, draw=black!50, font=\tiny, minimum width=13mm] (VB) at (77,-37) {analysis\\of year B};
    \draw[<->, draw=black!80] (57.6,-13) -- node[above, font=\tiny, inner sep=1pt] {own, vs.\ A} (VA.west);
    \draw[<->, draw=cDii, line width=0.7pt] (57.6,-35.6) -- node[sloped, above, font=\tiny, inner sep=1pt, text=cDii] {vs.\ A} ($(VA.south west)+(1,0)$);
    \draw[<->, draw=cAnchor, line width=0.7pt] (57.6,-38.2) -- node[below, font=\tiny, inner sep=1pt, text=cAnchor] {vs.\ B} (VB.west);
    \node[note, anchor=north west] at (0,-47.5) {%
        Year B: the test year on the same calendar date whose 30-day mean\\
        anomaly differs most. What the swapped forecast keeps against year A\\
        does not depend on the latent forecast; what it gains against year B\\
        follows the latent forecast.};
    % ===================================================================================== (b) decomposition
    \node[ptitle] at (88,0) {(b) ACC of the mean over days 15--30 (ten members)};
    \begin{axis}[pjplot, at={(97mm,-45.5mm)}, anchor=south west, width=62mm, height=36mm,
        ybar stacked, bar width=5.2mm, xmin=0.4, xmax=6.6, xtick={1,...,6},
        xticklabels={D0, D1, D2, D2-cdrop, D3-anchor, {D3-anchor,\\[-2pt]no physics}},
        x tick label style={font=\tiny, align=center, rotate=30, anchor=north east, inner sep=1pt},
        x tick style={draw=none},
        ymin=0, ymax=0.5, ytick={0,0.1,0.2,0.3,0.4,0.5},
        yticklabel style={/pgf/number format/fixed, /pgf/number format/precision=1, /pgf/number format/fixed zerofill},
        ylabel={ACC}]
        \addplot[draw=black!45, line width=0.3pt, fill=black!14] coordinates {(1,0.287) (2,0.304) (3,0.303) (4,0.236) (5,0.232) (6,0.283)};
        \addplot[draw=cDii!80!black, line width=0.3pt, fill=cDii!75,
            nodes near coords, nodes near coords style={font=\tiny, text=white, anchor=center, yshift=1.0mm, inner sep=0pt},
            point meta=rawy, nodes near coords={\pgfmathprintnumber[fixed, precision=2, fixed zerofill]{\pgfplotspointmeta}}] coordinates {(1,0.110) (2,0.100) (3,0.087) (4,0.083) (5,0.081) (6,0.092)};
        \draw[cClim!70!black, densely dashed, line width=0.7pt] (axis cs:0.4,0.315) -- (axis cs:6.6,0.315);
    \end{axis}
    \begin{axis}[at={(97mm,-45.5mm)}, anchor=south west, width=62mm, height=36mm, scale only axis, clip=false,
        xmin=0.4, xmax=6.6, ymin=0, ymax=0.5, axis lines=none]
        \addplot[only marks, mark=diamond*, mark size=2.3pt, draw=cAnchor!80!black, fill=cAnchor] coordinates {(1,0.433) (2,0.437) (3,0.415) (4,0.326) (5,0.321) (6,0.403)};
    \end{axis}
    % legend
    \begin{scope}[shift={(90,-60.5)}, font=\tiny]
        \draw[draw=black!45, line width=0.3pt, fill=black!14] (0,-1) rectangle (3,1);
        \node[anchor=west] at (3.6,0) {latent of B, vs.\ A (independent of the latent forecast)};
        \draw[draw=cDii!80!black, line width=0.3pt, fill=cDii!75] (0,-4.4) rectangle (3,-2.4);
        \node[anchor=west] at (3.6,-3.4) {drop caused by the swap (year-specific part)};
        \fill[cAnchor] (1.5,-5.6) -- (2.6,-6.8) -- (1.5,-8) -- (0.4,-6.8) -- cycle;
        \node[anchor=west] at (3.6,-6.8) {latent of B, vs.\ B};
        \draw[cClim!70!black, densely dashed, line width=0.7pt] (33,-6.8) -- (38,-6.8);
        \node[anchor=west] at (38.6,-6.8) {climatological ensemble};
    \end{scope}
    \end{tikzpicture}
    \caption{
    Cross-year latent swap (Experiment~3) on the test years. (a) The
    forecast of year A is repeated with the latent rollout of year B, while
    the initial state, the seasonal fields, the date and the noise of year A
    are kept; both forecasts are verified against the analyses of both
    years. (b) Anomaly correlation of the mean over days 15--30 with ten % [M10]
    members (Table~\ref{tab:v3_swap}; mean over the three seeds). The height
    of a bar is the ACC of the own forecast against its own year. Its gray
    part is what the swapped forecast keeps against year A, which does not
    depend on the latent forecast. For D0, D1 and D2 it is about $0.30$, % [M10]
    close to the ACC of the climatological ensemble (dashed), which contains
    no forecast information and reflects the warming offset that the test
    years share. The blue part, $0.08$--$0.11$, is lost by the swap and is % [M10]
    therefore year-specific, and the swapped forecast correlates with the
    analysis of year B (diamonds) at least as strongly as the own forecast
    with its own year: the decoders follow the latent forecast.
    }
    \label{fig:swap}
\end{figure}
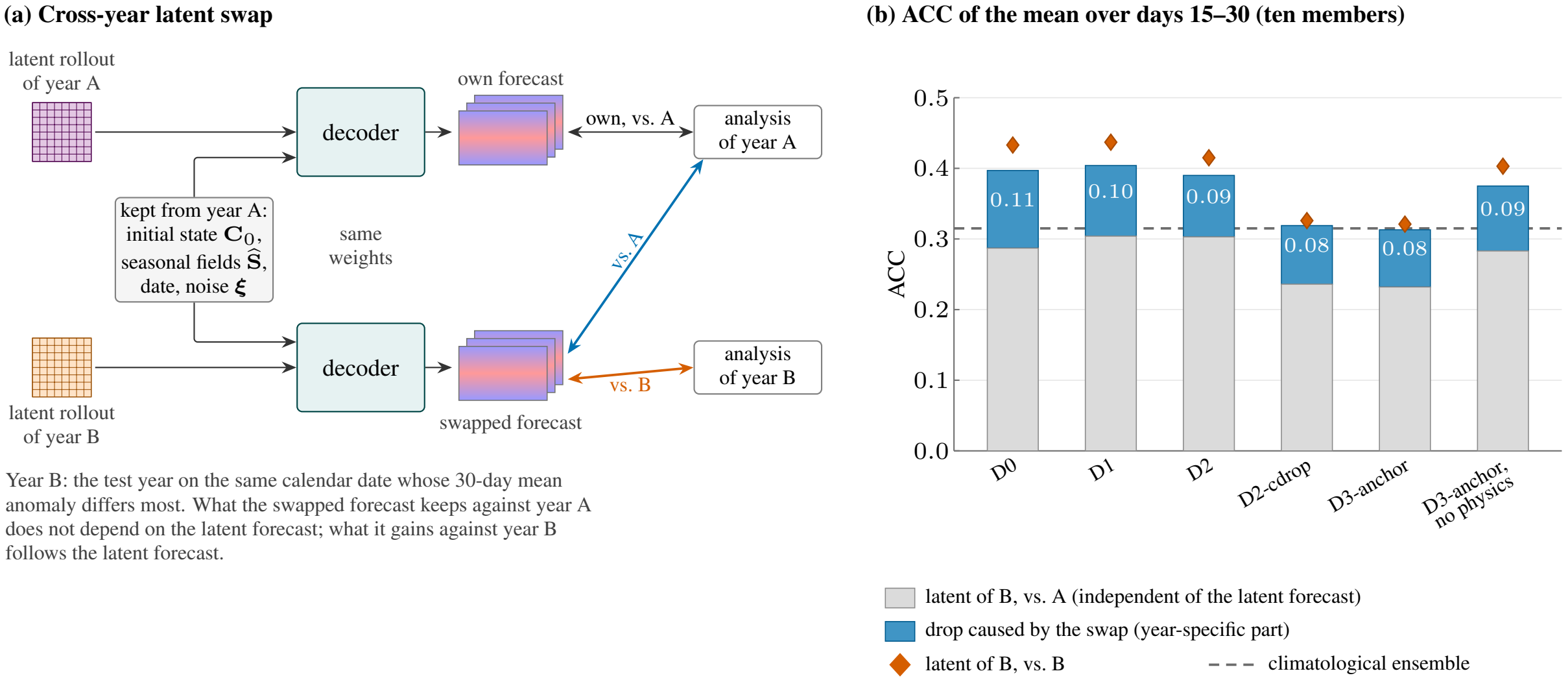

Table~\ref{tab:v3_swap} gives the result of Experiment~3 and the cross-year
difference skill, and Figure~\ref{fig:swap} illustrates the experiment and
its result. The swap was scored with ten members and was not repeated with
50. % [M10]
Its ACC values are those of ten-member means; they are to be compared with
one another and not with the 50-member values of
Table~\ref{tab:production}. The difference skill was computed for both
ensemble sizes.

\begin{table}[htbp]
    \centering
    \caption{
    Cross-year latent swap and cross-year difference skill of the production
    run, test years (mean $\pm$ standard deviation over seeds). Year A is the
    year of the forecast, and year B the test year on the same calendar date
    whose 30-day mean anomaly differs most. Columns 2--5: ACC of the mean
    anomaly over days 15--30 for the forecast with its own latent rollout or
    with that of year B, verified against the analysis of year A or of year
    B. The swap was scored with ten members only, so that for the flow % [M10]
    decoders these four columns are scores of ten-member means, and the % [M10]
    values with the own latent rollout differ from the LW-ACC of
    Table~\ref{tab:production}. Last two columns: pattern correlation
    between the difference of two forecasts that start on the same date in
    different years and the difference of the two analyses (267 pairs, days
    16--30), which removes whatever is common to the test years, such as the
    warming offset, with ten and with 50 members. % [M10] [M50]
    D0 is deterministic, and the climatological ensemble has one entry.
    }
    \label{tab:v3_swap}
    \footnotesize
    \setlength{\tabcolsep}{4pt}
    \begin{tabular}{@{}lcccccc@{}}
        \toprule
        & \multicolumn{4}{c}{ACC of the mean over days 15--30 ($M=10$)} & \multicolumn{2}{c}{Difference skill} \\ % [M10]
        \cmidrule(lr){2-5}\cmidrule(lr){6-7}
        & own latent, & latent of B, & latent of B, & own latent, & & \\
        System & vs.\ year A & vs.\ year A & vs.\ year B & vs.\ year B & $M=10$ & $M=50$ \\ % [M10] [M50]
        \midrule
        % [M10] columns 2-6; [M50] column 7
        D0                       & \pmsd{0.40}{0.02} & \pmsd{0.29}{0.01} & \pmsd{0.43}{0.02} & \pmsd{0.33}{0.00} & \pmsd{0.105}{0.007} & \pmsd{0.105}{0.007} \\
        D1                       & \pmsd{0.40}{0.02} & \pmsd{0.30}{0.02} & \pmsd{0.44}{0.02} & \pmsd{0.34}{0.01} & \pmsd{0.057}{0.004} & \pmsd{0.088}{0.005} \\
        D2                       & \pmsd{0.39}{0.02} & \pmsd{0.30}{0.04} & \pmsd{0.41}{0.02} & \pmsd{0.32}{0.03} & \pmsd{0.062}{0.003} & \pmsd{0.099}{0.004} \\
        D2-cdrop                 & \pmsd{0.32}{0.02} & \pmsd{0.24}{0.01} & \pmsd{0.33}{0.01} & \pmsd{0.24}{0.01} & \pmsd{0.058}{0.008} & \pmsd{0.096}{0.010} \\
        D3-anchor                & \pmsd{0.31}{0.03} & \pmsd{0.23}{0.02} & \pmsd{0.32}{0.02} & \pmsd{0.24}{0.01} & \pmsd{0.058}{0.007} & \pmsd{0.092}{0.011} \\
        D3-anchor, no physics    & \pmsd{0.37}{0.02} & \pmsd{0.28}{0.00} & \pmsd{0.40}{0.01} & \pmsd{0.31}{0.00} & \pmsd{0.056}{0.005} & \pmsd{0.091}{0.007} \\
        \midrule
        C-only                   & -- & -- & -- & -- & \pmsd{0.046}{0.003} & \pmsd{0.080}{0.004} \\
        Climatological ensemble  & 0.32 & -- & -- & -- & -- & -- \\
        \bottomrule
    \end{tabular}
\end{table}

\emph{The reference level of the ACC is not zero.} Anomalies are taken with
respect to the climatology of 1979--2015, and the test years are warmer. The
climatological ensemble, which consists of the years 2006--2015 and contains
no forecast information, has an ACC of $0.15$ for single days at days
16--30 and of $0.32$ for the mean over days 15--30. Every ACC of this paper
has to be read against these values, not against zero.

\emph{The swap separates a shared part from a year-specific part.} For the
mean over days 15--30, D0 has an ACC of $0.40$ with its own latent rollout.
With the latent rollout of another test year its ACC with respect to its own
year falls to $0.29$, which is about the level of the climatological
ensemble: roughly $0.3$ of the long-window ACC is common to the test years
and does not depend on which year the latent forecast belongs to. The
swapped forecast correlates with the analysis of the other year at $0.43$,
as strongly as the own forecast with its own year. The remaining part,
$0.11$ for D0 and
$0.08$--$0.10$ for the flow decoders, % [M10]
is year-specific and follows the latent forecast. For D2 the four values are
$0.39$, $0.30$, $0.41$ and $0.32$. % [M10]
For single days at days 16--30 the swap lowers the ACC by $0.071\pm 0.007$
for D0 and by
$0.050\pm 0.007$ for D2, % [M10]
and the interval of this drop excludes zero in every seed and on both
periods for every decoder of the table.

\emph{Difference skill.} The cross-year difference skill removes whatever is
common to the test years. It is a score of the ensemble mean and depends on
the ensemble size. At days 16--30 it is $0.105$ for D0. With ten members it
is between $0.056$ and $0.062$ for the flow decoders that read the latent
forecast and $0.046$ for C-only; % [M10]
with 50 members it is between $0.088$ and $0.099$ ($0.099$ for D2) and
$0.080$ for C-only. % [M50]
No interval over forecasts was computed for this score. With 50 members the
flow decoders thus come close to D0, and the latent forecast adds
$0.019$ % [M50]
to the difference skill of a decoder that only propagates the initial
state
($0.016$ with ten members), % [M10]
with the same sign in every seed.

\emph{What the swap shows and what it does not.} Every decoder uses the
year-specific information of the latent forecast, D2 included, so the latent
bypass of the sandbox (Section~\ref{subsec:bf_problems}) does not occur on
ERA5. The information is small, however. A decoder without latent input
retains a difference skill of
$0.080$ from the initial state alone, against $0.099$ for D2, % [M50]
and in CRPS the advantage of D2 over this decoder is at most marginal
(Section~\ref{subsubsec:prod_ablations}).

\emph{Tails.} The thresholds of the tail events are taken from the training
years. The climatological ensemble forecasts the cold tail $1.5$ times as
often as it occurs in the test years and the warm tail $0.6$ times as often.
At days 16--30 the cold-tail Brier skill scores of the flow decoders lie
between $-0.06$ and $+0.03$ with 50 members % [M50]
and between $-0.19$ and $-0.08$ with ten: % [M10]
they depend on the ensemble size and show no skill. Tail scores
are confounded by the shift of the climate and are not reported as results.

\subsubsection{Extended Rollout Horizons}
\label{subsubsec:prod_horizons}

The frozen upstream model was rolled out recursively to 90~days from every
seventh test day that leaves room for the rollout (184 forecasts; 131 on the
validation years), and every lead was decoded with the lightweight decoder,
which has no lead-time input and is therefore defined at any lead. D0 was
evaluated up to day 30, where its lead-time embedding ends. Leads beyond
30~days extrapolate the recursive predictor past the horizon on which it was
trained; the Block-Flow decoders are defined for 30~days and are not part of
this evaluation. Table~\ref{tab:v3_horizons} gives the scores at single lead
days.

\begin{table}[htbp]
    \centering
    \caption{
    Extended rollout of the frozen upstream model on ERA5, test years (mean
    over three seeds; 184 forecasts): area-weighted temperature RMSE and ACC
    at single lead days. Values in brackets at 90~days are for the validation
    years (131 forecasts). Leads beyond 30~days are extrapolations past the
    training horizon. The ACC of the climatology forecast is zero by
    definition. The seasonal branch deviates from the harmonic reference
    $S^{\mathrm{ref}}$ by $0.20$, $0.18$, $0.18$ and $0.34$~K at 1, 7, 30 and
    90~days.
    }
    \label{tab:v3_horizons}
    \small
    \setlength{\tabcolsep}{4pt}
    \begin{tabular}{@{}lcccccccc@{}}
        \toprule
        & \multicolumn{4}{c}{RMSE (K)} & \multicolumn{4}{c}{ACC} \\
        \cmidrule(lr){2-5}\cmidrule(lr){6-9}
        Forecast & 1 d & 7 d & 30 d & 90 d & 1 d & 7 d & 30 d & 90 d \\
        \midrule
        Climatology                      & 2.28 & 2.28 & 2.30 & 2.32 [2.29] & 0.000 & 0.000 & 0.000 & 0.000 [0.000] \\
        Persistence                      & 1.43 & 2.80 & 3.00 & 3.12 [3.08] & 0.798 & 0.243 & 0.140 & 0.087 [0.089] \\
        Rollout + lightweight decoder    & 1.52 & 2.14 & 2.25 & 2.35 [2.33] & 0.755 & 0.345 & 0.228 & 0.098 [0.063] \\
        Rollout + D0 (leads $\leq 30$ d) & 1.30 & 2.12 & 2.24 & -- & 0.816 & 0.367 & 0.244 & -- \\
        \bottomrule
    \end{tabular}
\end{table}

Inside the training horizon the rollout beats climatology. At 7 and 30~days
the RMSE is $2.14$ and $2.25$~K with the lightweight decoder and $2.12$ and
$2.24$~K with D0, against $2.28$ and $2.30$~K. At a lead of one day the
lightweight decoder ($1.52$~K) is worse than persistence ($1.43$~K), and D0
($1.30$~K) is better. At 90~days the extrapolated rollout stays bounded and
has no skill: its RMSE is $2.35$~K against $2.32$~K for climatology ($2.33$
against $2.29$~K on the validation years), and its ACC of $0.10$ is at the
level of persistence ($0.09$), with values between $0.05$ and $0.16$ for the
three seeds ($0.06$ on the validation years). The seasonal branch deviates
from the harmonic reference by about $0.2$~K up to 30~days and by $0.34$~K
at 90~days. The 365-day horizon of the preprint has not been evaluated on
ERA5.

% ==================================================
\subsubsection{Accuracy and Computational Cost}
\label{subsubsec:prod_cost}

Table~\ref{tab:cost_accuracy} places the scores of
Table~\ref{tab:production} next to the cost of every model. Every cost
figure is a record of the production run or of the public repositories
(Section~\ref{subsec:setup}): the number of trainable parameters, the
wall-clock training time on one NVIDIA~L4 and, for the models whose decoding
was timed, the number of network evaluations and the latency of a 30-day
forecast. Floating-point operation counts, peak memory and throughput were
not recorded and are therefore not given.

\begin{table}[htbp]
    \centering
    \caption{
    Forecast accuracy and computational cost of the implemented models in
    the production run. \emph{Accuracy}: test years 2019--2022, mean $\pm$
    standard deviation over the three seeds, as in
    Table~\ref{tab:production}; for D0 the CRPS is the mean absolute error,
    and the RMSE is that of the mean of 50 members. % [M50]
    \emph{Cost}, on one NVIDIA~L4 with \texttt{bfloat16} autocast: trainable
    parameters in millions (D2-corr and the control without physics terms
    use the networks of D2 and D3-anchor); wall-clock training time for
    4{,}000 upstream steps and 10{,}000 steps of every decoder, mean over the
    seeds, with two decoders trained at a time; and, for the four decoders
    whose decoding was timed, the evaluations of the decoder network per
    member and the median time of one 30-day forecast (seed~0; ten members % [M10]
    with sixteen Heun steps for the flow decoders), to which the upstream
    rollout is added. A dash: not applicable or not recorded.
    }
    \label{tab:cost_accuracy}
    \small
    \setlength{\tabcolsep}{3.4pt}
    \begin{tabular}{@{}lcccccccc@{}}
        \toprule
        & \multicolumn{4}{c}{Cost} & \multicolumn{3}{c}{CRPS (K)} & RMSE (K) \\ % [M50] accuracy columns; [M10] latency
        \cmidrule(lr){2-5}\cmidrule(lr){6-8}\cmidrule(l){9-9}
        Model & Params.\ (M) & Training & Evaluations & Latency & 1--5 & 6--15 & 16--30 & 16--30 \\
        \midrule
        Upstream model (latent rollout) & 3.64 & 21.6 min & -- & 36 ms & -- & -- & -- & -- \\
        D0 (deterministic) & 3.73 & 28.0 min & 30 & 4.4 ms & \pmsd{1.06}{0.00} & \pmsd{1.31}{0.00} & \pmsd{1.34}{0.00} & \pmsd{2.25}{0.02} \\
        D1 & 4.04 & 36.7 min & -- & -- & \pmsd{0.67}{0.00} & \pmsd{0.91}{0.00} & \pmsd{0.94}{0.00} & \pmsd{2.25}{0.02} \\
        D2 & 4.04 & 38.6 min & 192 & 0.79 s & \pmsd{0.62}{0.00} & \pmsd{0.89}{0.00} & \pmsd{0.94}{0.00} & \pmsd{2.25}{0.02} \\
        C-only & 4.04 & 42.6 min & -- & -- & \pmsd{0.63}{0.00} & \pmsd{0.89}{0.00} & \pmsd{0.94}{0.01} & \pmsd{2.24}{0.02} \\
        D2-corr & 4.04 & 42.5 min & -- & -- & \pmsd{0.66}{0.00} & \pmsd{0.92}{0.00} & \pmsd{0.97}{0.00} & \pmsd{2.31}{0.01} \\
        D2-cdrop & 4.51 & 39.4 min & 192 & 0.92 s & \pmsd{0.67}{0.00} & \pmsd{0.92}{0.00} & \pmsd{0.96}{0.00} & \pmsd{2.28}{0.02} \\
        D3-anchor & 4.58 & 53.1 min & 222 & 0.93 s & \pmsd{0.67}{0.00} & \pmsd{0.92}{0.00} & \pmsd{0.96}{0.01} & \pmsd{2.29}{0.02} \\
        D3-anchor, no physics & 4.58 & 27.6 min & -- & -- & \pmsd{0.69}{0.00} & \pmsd{0.92}{0.00} & \pmsd{0.96}{0.00} & \pmsd{2.25}{0.01} \\
        \midrule
        Climatological ensemble & -- & -- & -- & -- & \pmsd{0.94}{0.00} & \pmsd{0.94}{0.00} & \pmsd{0.95}{0.00} & \pmsd{2.32}{0.00} \\
        \bottomrule
    \end{tabular}
\end{table}

Three points follow from the table. First, the models are small and cheap
to train. The upstream model and D2 have $3.64$ and $4.04$ million
parameters, and their training takes $21.6$ and $38.6$~minutes, i.e., about
one hour of wall-clock time on a single GPU. Second, the cost of an
ensemble forecast lies in the sampler and not in the network. D2 needs 192
network evaluations per member where D0 needs 30, and a 30-day forecast
takes $0.79$~s against $4.4$~ms, about 180 times as long; the ten members
are sampled as one batch, so that a single member takes the same $0.79$~s. % [M10]
The time of an ensemble of 50 members was not measured.
Third, the components that implementation~v2 added increase the cost
without improving the scores. D2-cdrop and D3-anchor have more parameters
than D2 ($4.51$ and $4.58$ against $4.04$~million) and are slower at
inference ($0.92$ and $0.93$ against $0.79$~s), and their CRPS is higher
than that of D2 in every range of lead time. Training D3-anchor
takes about twice as long as training its control without the terminal-state
physics terms ($53.1$ against $27.6$~minutes), because the terminal-state
samples are generated with gradients.

\begin{table}[htbp]
    \centering
    \caption{
    Size and cost of four published global forecasting systems as reported
    in the cited papers, and of the best configuration of this work (last
    row: upstream model and D2, in this order; measured values of
    Table~\ref{tab:cost_accuracy}, ten members). % [M10]
    The four systems were not run in this work. Variables are counted per
    pressure level; none of the papers reports floating-point operation
    counts. GenCast: training schedule and network evaluations from the
    preprint version of the cited paper (arXiv:2312.15796v2, Appendix~D).
    }
    \label{tab:reported_cost}
    \footnotesize
    \setlength{\tabcolsep}{3pt}
    \begin{tabular}{@{}L{31mm}L{30mm}L{15mm}L{34mm}L{44mm}@{}}
        \toprule
        System and kind of forecast & Grid, time step, variables & Parameters & Training & Inference \\
        \midrule
        FourCastNet \citep{pathak2022fourcastnet}, deterministic
            & $0.25^{\circ}$; 6~h; 20 variables
            & not stated
            & about 16~h on 64 A100 GPUs
            & 100 members for 24~h in 7~s on four A100 GPUs; a 7-day forecast in less than 2~s \\
        \addlinespace[2pt]
        Pangu-Weather \citep{bi2023accurate}, deterministic
            & $0.25^{\circ}$; separate models for lead times of 1, 3, 6 and 24~h; 69 variables
            & about 64~M per model
            & about 16~days on 192 V100 GPUs per model
            & 24-h forecast in 1.4~s on one V100 GPU \\
        \addlinespace[2pt]
        GraphCast \citep{lam2023learning}, deterministic
            & $0.25^{\circ}$; 6~h; 227 variables
            & 36.7~M
            & about four weeks on 32 Cloud TPU~v4 devices
            & 10-day forecast in less than 1~min on one Cloud TPU~v4 device \\
        \addlinespace[2pt]
        GenCast \citep{price2025gencast}, ensemble by diffusion
            & $0.25^{\circ}$; 12~h; more than 80 variables
            & not stated
            & about 3.5~days at $1^{\circ}$ and 1.5~days at $0.25^{\circ}$ on 32 TPU~v5 instances
            & 15-day member in about 8~min on one Cloud TPU~v5 device; 39 network evaluations per 12-h step \\
        \midrule
        PINT-JEPA with D2 (this work), ensemble by flow matching
            & $5.625^{\circ}$; daily; 2-m temperature with 10-m wind
            & 3.64~M and 4.04~M
            & 21.6 and 38.6~min on one L4 GPU
            & 30-day forecast in 36~ms and 0.79~s on one L4 GPU; 192 network evaluations per member \\ % [M10]
        \bottomrule
    \end{tabular}
\end{table}

\paragraph{Reported Cost of Published Global Systems.}
For orientation, Table~\ref{tab:reported_cost} lists what the papers of four
widely used global forecasting systems report about their size and cost:
FourCastNet \citep{pathak2022fourcastnet}, Pangu-Weather
\citep{bi2023accurate}, GraphCast \citep{lam2023learning} and GenCast
\citep{price2025gencast}. None of these systems was trained, run or scored
in this work, and the table is not a comparison of skill. The four systems
predict many atmospheric variables on a $0.25^{\circ}$ grid of about one
million points at time steps of one to 24~hours, whereas the models of this paper
predict daily means on a $5.625^{\circ}$ grid of $32\times 64=2{,}048$
points and are scored for one variable, with other scores and on other
periods. The entries indicate the scale of the experiment and nothing more:
where the papers state a size, those systems have tens of millions of
parameters, and they are trained for hours to weeks on tens to hundreds of
accelerators. None of the four papers reports floating-point operation
counts, so that the comparison is restricted to parameters, hardware and
time. A comparison of accuracy would require baselines that are trained and
evaluated in the setting of this paper, which remains to be done
(Section~\ref{subsec:planned_components}).

% ==================================================
\subsection{Planned Evaluation Components Not Yet Implemented}
\label{subsec:planned_components}

The components of this subsection were specified in the preprint and remain
part of the plan. None of them is implemented in the current code, and the
statements below describe the intended protocol, not completed experiments.
The placeholder tables of the preprint have been removed; results will be
reported when the experiments exist. The ablation of the terminal-state
physics terms of the decoders (Section~\ref{subsubsec:prod_ablations}) is
not one of these components: the ablations that are planned here concern the
physics terms of the upstream model.

\subsubsection{Baseline Models}
\label{subsec:baseline_models}

To systematically evaluate the effectiveness of
PINT-JEPA, we consider statistical forecasting
methods, conventional neural forecasting models,
physics-informed temporal models, and latent
predictive architectures.

The baseline models include the following:

\begin{itemize}

    \item \textbf{Persistence:}
    A statistical baseline that assumes the most
    recent observed physical field remains
    unchanged throughout the forecasting horizon.

    \item \textbf{Climatology:}
    A calendar-dependent forecasting baseline
    constructed from historical training
    observations.

    \item \textbf{Harmonic Regression:}
    A location-specific statistical forecasting
    model that captures annual temperature
    periodicity using sinusoidal basis functions.

    \item \textbf{LSTM:}
    A conventional recurrent forecasting model
    that learns temporal dependencies at
    individual spatial locations.

    \item \textbf{ConvLSTM:}
    A spatiotemporal forecasting architecture
    that incorporates convolutional operations
    into recurrent temporal modeling.

    \item \textbf{Fourier Neural Operator (FNO):}
    A neural operator architecture
    \citep{li2021fourier} that models spatial
    interactions through Fourier-domain
    transformations.

    \item \textbf{Grid-wise PINT:}
    An extension of the original PINT framework
    \citep{park2025pint} in which temporal
    physics-informed forecasting is independently
    applied to spatial grid locations.

    \item \textbf{Vanilla JEPA:}
    A latent predictive architecture employing
    the same encoder, predictor, and decoder
    as PINT-JEPA, but without explicit temporal,
    spatial, or coupled physical regularization.

    \item \textbf{PINT-JEPA:}
    The proposed framework integrating latent
    predictive learning with temporal, spatial,
    and coupled spatiotemporal physical priors.

\end{itemize}

All trainable models are evaluated using identical
chronological data partitions, historical context
lengths, and forecasting horizons wherever applicable.

Model selection and hyperparameter optimization
are performed exclusively using the validation set.

For controlled architectural comparisons, particular
attention is given to matching model capacity,
training budgets, input variables, and available
conditioning information.

This experimental design is intended to distinguish
the contributions of physics-informed regularization
from improvements attributable to increased model
complexity or additional observations.

Of these systems, persistence, climatology and PINT-JEPA are part of the
implemented evaluation (Section~\ref{subsec:systems}); the others are
pending.

\subsubsection{Expected Forecasting Performance}
\label{subsec:expected_forecasting}

The first research hypothesis concerns the
predictive advantages of integrating
spatial representation learning with
temporal physical priors.

The original PINT framework primarily
models temporally evolving observations
without explicitly representing interactions
among neighboring spatial locations.

PINT-JEPA extends this formulation by
learning spatially structured latent
representations and modeling their
temporal evolution.

We hypothesize that this extension may
improve forecasting accuracy relative to
grid-wise PINT, particularly for physical
fields exhibiting substantial spatial
dependencies.

Furthermore, explicit physical regularization
may improve generalization relative to
unconstrained JEPA when the available
training observations are limited.

The expected benefits are not necessarily
uniform across all forecasting horizons.

At short horizons, persistence and
conventional neural forecasting models
may remain highly competitive because
recent observations provide substantial
predictive information.

At intermediate horizons, spatial
representation learning and physically
motivated regularization may become
increasingly beneficial.

At extended horizons, the potential
advantages of PINT-JEPA are expected
to arise primarily from improved
seasonal behavior and statistical
consistency rather than exact prediction
of individual daily atmospheric states.

Separate comparisons are conducted for
MAE, ACC, and climatology-relative
forecasting skill.

The central objective is to determine
whether PINT-JEPA provides predictive
improvements beyond both conventional
neural forecasting and seasonal
statistical baselines.
\subsubsection{Expected Long-Horizon Stability}
\label{subsec:expected_long_horizon}

Long-horizon forecasting represents a
central motivation of PINT-JEPA.

Observation-space autoregressive forecasting
may accumulate prediction errors through
repeated transformations of high-dimensional
physical fields.

PINT-JEPA instead performs recursive
prediction within a compact latent space
while incorporating physical constraints
during training.

We hypothesize that the combination of
latent predictive learning and temporal
regularization may reduce undesirable
long-horizon drift.

To investigate this hypothesis, forecasting
performance is evaluated at

\begin{equation}
    \mathcal{K}_{\mathrm{eval}}
    =
    \{1,7,30,90,365\}
    \quad \text{days}.
\end{equation}

In addition to conventional forecasting
errors, we evaluate the temporal evolution
of global and regional temperature
statistics.

The area-weighted global mean temperature
is defined as

\begin{equation}
    \overline{T}_t
    =
    \sum_{i=1}^{HW}
    a_i T_{t,i}.
\end{equation}

The corresponding spatial variance is

\begin{equation}
    V_t
    =
    \sum_{i=1}^{HW}
    a_i
    \left(
        T_{t,i}
        -
        \overline{T}_t
    \right)^2.
\end{equation}

The global mean drift error is measured as

\begin{equation}
    \mathrm{MDE}
    =
    \frac{1}{K}
    \sum_{k=1}^{K}
    \left|
        \widehat{\overline{T}}_{t+k}
        -
        \overline{T}_{t+k}
    \right|.
\end{equation}

The spatial variance error is defined as

\begin{equation}
    \mathrm{SVE}
    =
    \frac{1}{K}
    \sum_{k=1}^{K}
    \left|
        \widehat{V}_{t+k}
        -
        V_{t+k}
    \right|.
\end{equation}

These metrics provide complementary
information regarding long-term
temperature drift and the preservation
of spatial variability.

We expect that temporal regularization
may improve the preservation of annual
temperature patterns, while spatial
regularization may reduce degradation
of geographical structures during
extended latent rollouts.

Nevertheless, deterministic atmospheric
predictability is fundamentally limited
at extended horizons.

Therefore, improved annual-cycle
reconstruction should not be interpreted
as evidence of accurate deterministic
weather forecasting one year in advance.

Long-horizon evaluation instead emphasizes
seasonal consistency, climatological
skill, and statistical properties of
predicted physical fields.
\subsubsection{Expected Physical Consistency}
\label{subsec:expected_physical_consistency}

The second research hypothesis concerns
the relationship between predictive
accuracy and physical consistency.

Conventional forecasting objectives
primarily minimize discrepancies between
predicted and observed physical variables.

However, low forecasting error does not
necessarily imply that predictions preserve
the temporal and spatial relationships
characteristic of the underlying system.

PINT-JEPA introduces complementary
regularization terms associated with
seasonal dynamics, spatial structure,
and effective coupled transport.

We hypothesize that temporal regularization
will improve agreement with the harmonic
seasonal prior, while spatial regularization
will improve the preservation of
temperature gradients and spatial variability.

The coupled spatiotemporal objective
is expected to encourage consistency
between predicted temperature evolution
and horizontal transport information.

However, the effectiveness of the
coupled objective depends on the
validity of the selected physical
approximation.

An excessively restrictive or inaccurate
physical prior may introduce systematic
forecasting bias.

Consequently, physical consistency
and predictive accuracy are evaluated
jointly rather than assuming that
improvements in one necessarily imply
improvements in the other.

Because some evaluation metrics directly
correspond to training regularizers,
improvements in these metrics alone
are insufficient to establish the
scientific advantages of PINT-JEPA.

Independent diagnostics, including
regional bias, spatial power spectra,
seasonal phase, and anomaly forecasting
skill, are therefore used to assess
whether reduced physical residuals
translate into meaningful improvements.
\subsubsection{Ablation Study}
\label{subsec:ablation_study}

To identify the individual contributions
of the proposed physical regularization
components, we conduct controlled
ablation experiments.

All variants employ an identical
latent predictive architecture,
physical-state decoder, input variables,
and forecasting configuration.

The ablation study considers the
following model variants:

\begin{itemize}

    \item \textbf{JEPA-Base:}
    Latent predictive learning with
    physical-state supervision but
    without explicit physical regularization.

    \item \textbf{PINT-JEPA-T:}
    JEPA-Base augmented with temporal
    harmonic regularization.

    \item \textbf{PINT-JEPA-S:}
    JEPA-Base augmented with spatial
    structural regularization.

    \item \textbf{PINT-JEPA-TS:}
    JEPA-Base augmented with both
    temporal and spatial regularization.

    \item \textbf{PINT-JEPA-C:}
    JEPA-Base augmented exclusively
    with coupled spatiotemporal
    regularization.

    \item \textbf{PINT-JEPA-Full:}
    The complete proposed framework
    incorporating all three physical
    regularization components.

\end{itemize}

The corresponding experimental
configurations are summarized in
Table~\ref{tab:ablation_configuration}.

\begin{table}[htbp]
    \centering
    \caption{
    Ablation configurations for investigating
    the individual contributions of temporal,
    spatial, and coupled physical regularization.
    }
    \label{tab:ablation_configuration}
    \small
    \begin{tabular}{lccc}
        \toprule
        Model
        & Temporal
        & Spatial
        & Coupled \\
        \midrule
        JEPA-Base
        & -- & -- & -- \\

        PINT-JEPA-T
        & $\checkmark$ & -- & -- \\

        PINT-JEPA-S
        & -- & $\checkmark$ & -- \\

        PINT-JEPA-TS
        & $\checkmark$ & $\checkmark$ & -- \\

        PINT-JEPA-C
        & -- & -- & $\checkmark$ \\

        PINT-JEPA-Full
        & $\checkmark$
        & $\checkmark$
        & $\checkmark$ \\
        \bottomrule
    \end{tabular}
\end{table}

For controlled comparison, all variants
within the same ablation experiment
use identical seasonal decomposition,
calendar conditioning, and data
supervision.

The temporal ablation therefore
isolates the contribution of the
harmonic residual rather than the
availability of seasonal information.

Similarly, the coupled ablation
is conducted within the multivariate
configuration to avoid confounding
the effect of physical regularization
with additional wind observations.

We hypothesize that the temporal
component will primarily influence
seasonal behavior and long-horizon
stability, whereas the spatial
component will primarily influence
spatial reconstruction and structural
consistency.

The coupled component may provide
additional benefits by encouraging
relationships between spatial
transport and temporal evolution.

However, the complete framework
is not assumed to outperform every
individual variant under all
forecasting conditions.

The ablation study is intended
to identify complementary effects,
redundant constraints, and potential
conflicts among the proposed objectives.
\subsubsection{Sensitivity to Physical Loss Weights}
\label{subsec:sensitivity_analysis}

The relative importance of physical
regularization is controlled by the
coefficients

\begin{equation}
    \boldsymbol{\lambda}
    =
    \{
        \lambda_t,
        \lambda_s,
        \lambda_{st}
    \}.
\end{equation}

To investigate the trade-off between
data-driven predictive learning and
physical consistency, we consider
a logarithmically distributed set
of candidate regularization strengths:

\begin{equation}
    \lambda_j
    \in
    \{
        0,
        10^{-4},
        10^{-3},
        10^{-2},
        10^{-1},
        1
    \}.
\end{equation}

These candidate values are applied
to normalized physical residuals.

Rather than exhaustively evaluating
all possible combinations, an initial
one-factor-at-a-time sensitivity
analysis is conducted, followed
by a restricted joint search.

The optimal coefficients are
selected using validation forecasting
performance and physical consistency.

We expect that insufficient
regularization may provide limited
physical benefits, whereas excessively
strong regularization may restrict
the model's ability to capture
complex atmospheric variability.

Consequently, the relationship
between physical loss weights and
forecasting performance may exhibit
a non-monotonic pattern.

This analysis is intended to identify
effective regularization regimes
and determine whether the proposed
framework remains robust to
hyperparameter variation.
\subsubsection{Robustness under Limited Observations}
\label{subsec:expected_robustness}

Physics-informed learning is particularly
relevant when available scientific
observations are limited.

By incorporating prior knowledge
regarding temporal and spatial
relationships, physical regularization
may reduce the dependence of
predictive models on complete
observational information.

To investigate this hypothesis,
we consider two complementary
experimental settings.

\paragraph{Reduced Training Data.}

The first setting evaluates model
performance under reduced training
data availability.

The proposed training-data fractions are

\begin{equation}
    \rho_{\mathrm{train}}
    \in
    \{0.10,0.25,0.50,1.00\}.
\end{equation}

Training subsets are constructed
from chronological blocks while
preserving seasonal coverage
wherever possible.

Validation and test periods remain
unchanged across all experiments.

This setting evaluates whether
physical priors improve statistical
efficiency when fewer training
observations are available.

\paragraph{Incomplete Spatial Observations.}

The second setting evaluates
forecasting performance under
incomplete historical spatial fields,
as described in
Section~\ref{subsec:limited_observations}.

The observation availability ratios are

\begin{equation}
    \rho_{\mathrm{obs}}
    \in
    \{0.25,0.50,0.75,1.00\}.
\end{equation}

Random and structured spatial masks
are applied consistently across
compared models.

The relative degradation in forecasting
performance is measured as

\begin{equation}
\label{eq:relative_degradation}
    \mathrm{RD}(\rho)
    =
    \frac{
        \mathrm{RMSE}(\rho)
        -
        \mathrm{RMSE}(1)
    }{
        \mathrm{RMSE}(1)
    }
    \times 100.
\end{equation}

A smaller relative degradation
indicates stronger robustness to
reduced observation availability.

We hypothesize that PINT-JEPA may
exhibit slower performance degradation
than unconstrained JEPA because
physical regularization provides
additional structural information.

Nevertheless, the effectiveness
of this mechanism may depend on
the spatial distribution and
severity of missing observations.

Large contiguous missing regions
may remain difficult to reconstruct
even when physical priors are
incorporated.
\subsubsection{Spatial Generalization}
\label{subsec:spatial_generalization}

To investigate geographical variability
in forecasting performance, we evaluate
PINT-JEPA across regions exhibiting
different climatic characteristics.

The regional analysis considers
tropical, temperate, and high-latitude
regions, together with selected
geographical locations investigated
in the original PINT framework.

Regional forecasting errors are
computed as

\begin{equation}
    \mathrm{RMSE}_{\Omega_r}(k)
    =
    \sqrt{
        \frac{1}{N_k}
        \sum_{n=1}^{N_k}
        \sum_{i\in\Omega_r}
        a_i^{(r)}
        \left(
            \widehat{T}_{n,k,i}
            -
            T_{n,k,i}
        \right)^2
    },
\end{equation}

where $\Omega_r$ denotes a predefined
geographical region and $a_i^{(r)}$
denotes the area weights normalized
within that region.

The proposed analysis investigates
whether a globally trained latent
predictive model can accommodate
heterogeneous seasonal amplitudes,
regional temperature patterns,
and spatial dependencies.

Regional evaluation on locations
observed during training measures
geographical performance heterogeneity
rather than strict spatial
generalization.

To assess generalization to genuinely
unseen regions, an additional
spatial holdout experiment is
considered.

In this setting, selected geographical
regions are excluded from training
inputs, prediction targets, and
physics-informed supervision.

The corresponding normalization
statistics and seasonal reference
fields must also be estimated without
using observations from the held-out
regions.

This controlled experiment evaluates
whether learned spatial representations
and physical priors can transfer
to previously unobserved locations.
\subsubsection{Computational Efficiency}
\label{subsec:expected_efficiency}

A central motivation for adopting
the JEPA paradigm is the possibility
of performing predictive dynamics
within compact latent representations.

Unlike observation-space autoregressive
models, PINT-JEPA does not require
intermediate physical predictions
to be decoded and re-encoded before
subsequent latent transitions.

To investigate the computational
implications of this design, we
evaluate the following metrics:

\begin{itemize}

    \item Number of trainable parameters.

    \item Model storage requirements.

    \item Training time per epoch.

    \item Total training time.

    \item Inference latency.

    \item Peak memory consumption.

    \item Forecasting throughput.

\end{itemize}

Forecasting throughput is defined as

\begin{equation}
    \mathrm{Throughput}
    =
    \frac{N_{\mathrm{forecast}}}
    {T_{\mathrm{inference}}},
\end{equation}

where $N_{\mathrm{forecast}}$ denotes
the number of completed forecast
sequences and $T_{\mathrm{inference}}$
denotes the corresponding elapsed time.

The relative inference speedup
with respect to a baseline model
is defined as

\begin{equation}
    \mathrm{Speedup}
    =
    \frac{
        T_{\mathrm{baseline}}
    }{
        T_{\mathrm{PINT-JEPA}}
    }.
\end{equation}

All efficiency comparisons are
conducted on identical hardware
using the same numerical precision,
batch size, forecasting horizon,
and requested physical outputs.

For latency measurements, device
synchronization and warm-up runs
are employed to obtain reliable
execution-time estimates.

Because physical regularization is
primarily introduced during training,
PINT-JEPA may achieve inference
complexity comparable to that of
an architecturally matched JEPA
baseline.

However, the computation of physical
residuals and the use of an EMA
target encoder may increase training
time and memory requirements.

The expected computational advantage
therefore concerns the potential
trade-off between predictive
performance, physical consistency,
and inference efficiency rather
than an unconditional reduction
in total computational cost.

Of the quantities listed above, the production run records the number of
parameters, the training time of every stage and the decoding latency of
the timed models; Section~\ref{subsubsec:prod_cost} reports them next to the
scores. Storage requirements, peak memory and throughput were not recorded.
Comparisons with baseline models that are trained and evaluated in the same
setting are pending. The cost that four published systems report is listed
in Table~\ref{tab:reported_cost} for orientation only.
% ==================================================
\subsection{Research Hypotheses and Their Status}
\label{subsec:expected_summary}

The proposed experimental evaluation
is designed to investigate the
following research hypotheses:

\begin{itemize}

    \item \textbf{H1: Spatiotemporal predictive learning.}
    Spatially structured latent representations
    may improve forecasting performance relative
    to independently modeled temporal trajectories.

    \item \textbf{H2: Temporal physical consistency.}
    Harmonic regularization may improve the
    preservation of seasonal amplitude, phase,
    and long-horizon temperature behavior.

    \item \textbf{H3: Spatial structural consistency.}
    Geometry-aware spatial regularization may
    improve the preservation of geographical
    gradients and physical-field variability.

    \item \textbf{H4: Coupled physical learning.}
    Effective transport constraints may provide
    complementary predictive information when
    the underlying physical approximation
    is sufficiently informative.

    \item \textbf{H5: Data efficiency and robustness.}
    Physics-informed latent representations
    may reduce forecasting degradation under
    limited training data or incomplete
    spatial observations.

    \item \textbf{H6: Computational accessibility.}
    Latent predictive dynamics may provide
    a favorable trade-off between forecasting
    accuracy, physical consistency, and
    inference efficiency.

    \item \textbf{H7: Probabilistic decoding.}
    Block-Flow decoding of a deterministic latent rollout
    may provide calibrated ensembles with short-range
    probabilistic skill, and anchoring the flow on a
    deterministic decoder may preserve the long-range
    signal of the latent forecast (added after the preprint).

\end{itemize}

\paragraph{Status.}
H1--H6 have not been tested: the baselines, the ablations of the upstream
physics terms and the limited-data experiments that they require do not
exist yet (Section~\ref{subsec:planned_components}), and the cost
measurements of Section~\ref{subsec:setup} concern the implemented models
only. Three results of the production run nevertheless bear on them. For H2,
the seasonal branch stays within about $0.2$~K of the harmonic reference
inside the 30-day training horizon and deviates by $0.34$~K at 90~days
(Section~\ref{subsubsec:prod_horizons}). For H4, the coupled prior in its
present form does not describe the ERA5 tendencies (explained variance
$-0.91$, Section~\ref{subsubsec:coupled_fit}), so that a benefit of the
coupled term on ERA5 could not be attributed to physical consistency; at the
level of the decoders the coupled and the spatial term together improve the
first days and the block boundaries and slightly degrade days 16--30
(Section~\ref{subsubsec:prod_ablations}). For the long-horizon expectations,
the rollout that is extrapolated to 90~days stays bounded at the error of
climatology and has no skill (RMSE $2.35$~K against $2.32$~K for
climatology; ACC $0.10$ against $0.09$ for persistence).

H7 is answered in parts by the production run
(Section~\ref{subsec:production}).

\emph{Supported.} Block-Flow decoding of the deterministic latent rollout
yields ensembles with probabilistic skill relative to a climatological
ensemble up to day 15: the CRPS of the best decoder, D2, is 34\% lower at
days 1--5 and 6\% lower at days 6--15. With independent noise the ensembles
are close to calibrated (spread--skill ratio $0.85$--$0.92$) and their
members have realistic structure at small scales. With 50 members the
ensemble mean of D2 matches the deterministic decoder in RMSE at days 16--30
($-0.002$~K $[-0.009,+0.008]$) and exceeds it in the ACC of the long-window
mean ($+0.026$ $[+0.012,+0.041]$). % [M50]
The decoders use the
year-specific information of the latent forecast: of a long-window ACC of
about $0.40$ with ten members, about $0.30$ is a warming offset that all % [M10]
test years share, and $0.08$--$0.11$ is year-specific and follows the latent
forecast. % [M10]

\emph{Not supported.} (i)~A probabilistic gain over the climatological
ensemble beyond day 15: at days 16--30 D2 is at parity ($-0.009$~K
$[-0.016,-0.002]$ on the test years and $+0.002$~K $[-0.007,+0.011]$ on the
validation years). (ii)~A material advantage of D2 over the context-only
decoder: on the test years $\Delta\mathrm{CRPS}$ at days 16--30 is
$-0.008$~K $[-0.014,-0.000]$, below 1\% of the CRPS, and the ensemble means
do not differ ($\Delta\mathrm{RMSE}$ $+0.011$~K $[-0.015,+0.042]$;
$\Delta\mathrm{ACC}$ of the long-window mean $+0.012$ $[-0.024,+0.043]$). % [M50]
(iii)~The second half of the hypothesis: anchoring the flow on a
deterministic decoder brings no improvement over the matching direct
decoder, and neither the anchor nor the spherical prior improves on D2.
(iv)~Physical consistency from the coupled term, whose prior explains
$-0.91$ of the variance of the ERA5 tendency.

\emph{Ensemble size.} The test-year forecasts are scored with 50 members; % [M50]
the validation years, the sampler sweep and the latent swap with ten. % [M10]
The fair CRPS is corrected for the ensemble size, whereas the RMSE and the
ACC of the ensemble mean are not; the decoders are therefore ranked by the
CRPS, and the statements about the ensemble mean rest on the 50-member
scores of the test years
(Section~\ref{subsec:statistical_reliability}).

Collectively, these hypotheses investigate
whether the integration of physics-informed
learning and joint-embedding predictive
architectures provides a meaningful
extension of conventional temporal
scientific forecasting.

The proposed evaluation also acknowledges
that inaccurate physical priors,
insufficient latent capacity, and
conflicting optimization objectives
may limit the effectiveness of
PINT-JEPA.

Accordingly, both positive and negative
experimental outcomes are considered
informative for understanding the
conditions under which physics-informed
latent predictive learning is beneficial
for scientific forecasting.

\section{Discussion}
\label{sec:discussion}

\subsection{From Temporal Physics to Spatiotemporal Scientific Learning}

The proposed PINT-JEPA framework represents a
methodological extension of Physics-Informed Neural
Time Series Models (PINT) \citep{park2025pint}
from temporally evolving scalar observations to
spatially distributed physical fields.

While the original PINT framework incorporates
physical knowledge into temporal forecasting,
many scientific phenomena are inherently governed
by interactions across both space and time.
Atmospheric dynamics, fluid transport, thermal
diffusion, and environmental processes cannot
generally be characterized through independent
temporal trajectories alone.

PINT-JEPA addresses this limitation by preserving
the spatial organization of physical observations
and incorporating complementary temporal,
spatial, and coupled spatiotemporal regularization
objectives.

This extension provides a conceptual transition
from learning temporal physical trajectories to
learning the evolution of distributed physical
systems.

Importantly, the proposed framework distinguishes
between temporal physical priors, spatial
structural supervision, and governing-equation-inspired
regularization. Such a distinction enables systematic
investigation of their individual contributions
without assuming that all forms of structural
regularization constitute exact physical laws.

Although the present study focuses on atmospheric
temperature forecasting, the underlying formulation
is potentially applicable to other scientific
domains characterized by spatially distributed
and temporally evolving physical variables.

% ==================================================
\subsection{Bridging Physics-Informed Learning and JEPA}

A central motivation of PINT-JEPA is to bridge
physics-informed learning
\citep{raissi2019physics,karniadakis2021physics}
and joint-embedding predictive architectures
\citep{lecun2022path,assran2023ijepa,bardes2024vjepa}.

Conventional physics-informed neural models
typically impose physical constraints directly
on predictions defined in observation space.
In contrast, JEPA emphasizes predictive
representation learning within an abstract
latent space.

Although latent representations may provide
computationally efficient descriptions of
complex physical systems, their individual
dimensions do not necessarily possess explicit
physical interpretations.

Consequently, directly imposing governing
equations on arbitrary latent coordinates
may introduce physically unjustified assumptions.

PINT-JEPA addresses this challenge through
a physical-state decoder that connects latent
predictive representations with interpretable
physical quantities.

Physical regularization is evaluated in the
decoded physical space, while recursive
predictive dynamics remain in the latent space.

This separation allows physical constraints
to influence representation learning without
requiring explicit physical interpretations
for individual latent dimensions.

The proposed integration therefore provides
a potential pathway toward physically grounded
latent world models that combine predictive
abstraction with scientific interpretability.

Nevertheless, whether physically regularized
representations capture transferable physical
knowledge remains an empirical question
requiring systematic investigation.

% ==================================================
\subsection{Probabilistic Decoding of a Deterministic Latent Forecast}
\label{subsec:disc_blockflow}

The Block-Flow decoders change what the decoder is asked to do. A
deterministic decoder must summarize all futures that are compatible with a
latent state in one field. An ensemble decoder may instead draw individual
futures, which keeps their variance and makes probabilistic statements
possible. The uncertainty that these decoders represent is, however, limited
by construction: the latent rollout is deterministic, so the ensemble
describes the variability of physical fields given one latent trajectory and
not the uncertainty of the latent trajectory itself.

The completed experiment gives a differentiated answer to RQ5. The simplest
conditioned decoder, D2, turns the deterministic rollout into ensembles that
are close to calibrated, whose members have realistic spatial structure, and
whose CRPS is 34\% below that of a climatological ensemble at days 1--5 and
6\% below it at days 6--15. At days 16--30 it reaches parity with the
climatological ensemble and no more. This is the lead-time dependence that
one expects of an initialized forecast, and it sets the scope of the claim:
the decoder adds probabilistic skill for about two weeks.

A conditioned decoder contains two predictive pathways. The latent rollout
summarizes the history and is trained for long leads; the boundary context
carries the most recent physical state from block to block and lets the
decoder act as a local transition model in observation space. The sandbox
experiments with the decoders of implementation~v1 suggested that these
pathways are not automatically complementary: when the context is always
available, the decoder can ignore the latent forecast. On ERA5 this concern
was not borne out. The cross-year swap shows that every decoder, D2
included, uses the latent forecast: of a long-window ACC of about $0.40$
with ten members, % [M10]
about $0.30$ is a warming offset that all test years share, and % [M10]
$0.08$--$0.11$ is year-specific and moves with the latent forecast. % [M10]
At the same time the boundary context carries most of the skill. The
decoder that reads only the context is within $0.008$~K of D2 in CRPS in
every range of lead time, and its ensemble mean is as accurate as that of
D2. The advantage of D2 is clear on the validation years and at most
marginal on the test years. What the latent forecast adds to the initial
state at days 16--30 is real and small: it shows in the swap and in the
difference skill, and hardly in the scores.

The three components that were added to protect the latent pathway and to
shape the noise---context dropout, the residual anchor and the spherical
prior---did not help. The first two have no measurable effect, and the third
makes the ensembles smoother, narrower and less skillful. All three were
designed on evidence from a synthetic sandbox with small models and
unconverged samplers, and the problems that they address did not appear on
ERA5 with validation-selected models and a converged sampler. We report them
as negative results. The lesson for the design process is that diagnostics
that are obtained with briefly trained models and unconverged samplers
should not drive changes of the architecture.

The role of the sampler deserves equal attention. The spread of an ensemble
that is produced by an ODE solver with few steps is partly a property of the
solver and, when a loss is back-propagated through the solver during
training, also of the solver that was used during training. The production
run isolates this effect. The terminal-state physics terms, which are the
only loss that passes through the sampler, cause the collapse of the spread
at few steps, and without them a quarter of the network evaluations
suffices. Statements about calibration are meaningful only for a sampler
that has been shown to be converged for the trained model; in the production
run this condition is met with sixteen Heun steps for every decoder.

The comparison of the ensemble means with the deterministic decoder could
not be decided with ten members, because the RMSE and the ACC of a
ten-member mean carry sampling noise of the size of the differences in
question (Section~\ref{subsec:statistical_reliability}). % [M10]
The re-scoring with 50 members decides it for the test years. The gap of
$0.067$~K in RMSE between the ten-member mean of D2 and D0 was sampling
noise. With 50 members the mean of D2 has the RMSE of D0 and a higher ACC of
the long-window mean ($+0.026$ $[+0.012,+0.041]$), % [M50]
and the other decoders with independent noise, the one without latent input
among them, reach the same level. An ensemble decoder therefore loses
nothing of the accuracy of the deterministic decoder at long leads, and the
result for the context-only decoder shows again that this accuracy does not
depend on the latent input. The decoders with the spherical prior that were
trained with the terminal-state terms remain behind in both scores, so the
difference between the two families is not an artifact of the ensemble
size. These statements rest on the test years; the validation years were
not scored with 50 members.

% ==================================================
\subsection{Physical Consistency and Long-Horizon Forecasting}

Long-horizon forecasting remains challenging
because small prediction errors may accumulate
during recursive inference.

In atmospheric systems, this challenge is
further complicated by nonlinear interactions,
external forcing, and limited deterministic
predictability.

The temporal component of PINT-JEPA incorporates
a harmonic prior to encourage the preservation
of seasonal temperature dynamics.

The spatial component promotes consistency
with observed geographical gradients and
second-order spatial structures, while the
coupled component introduces an approximate
relationship between temporal evolution
and horizontal transport.

These complementary objectives are intended
to reduce undesirable predictive drift and
structural degradation during extended
latent rollouts.

However, physical consistency should not
be interpreted as equivalent to forecasting
accuracy.

A prediction may satisfy a prescribed physical
constraint while exhibiting substantial
disagreement with observed atmospheric states.
Similarly, an accurate short-term forecast
may not preserve meaningful long-term
statistical properties.

For this reason, PINT-JEPA is designed to
evaluate predictive accuracy, physical
residuals, spatial variability, and
climatological skill jointly.

In particular, forecasting horizons of
several months or one year should primarily
be interpreted in terms of seasonal behavior
and statistical consistency rather than
precise deterministic prediction of daily
weather conditions.

This distinction is essential for assessing
the scientific relevance of long-horizon
physics-informed forecasting.

The ERA5 results illustrate three of these points. First, beyond the 30-day
training horizon the extrapolated rollout stays bounded but has no skill: at
90~days its error is that of climatology
(Section~\ref{subsubsec:prod_horizons}). Second, anomaly correlations with
respect to a stationary climatology of the training period contain a
contribution from the warming between the training and test periods, which a
climatological ensemble of recent years attains without any forecast
information (Section~\ref{subsubsec:prod_swap}). Third, the coupled prior in
its present form does not describe the ERA5 tendencies
(Section~\ref{subsubsec:coupled_fit}), so that a small coupled residual
cannot be read as physical consistency on ERA5. The physics terms of the
decoders act as regularizers, and their measured effect is a trade: better
first days and smoother block boundaries against slightly worse days 16--30
and a higher sampling cost (Section~\ref{subsubsec:prod_ablations}).

% ==================================================
\subsection{Computational Efficiency and Scientific Accessibility}

The increasing spatial resolution and
dimensionality of scientific datasets
present substantial computational challenges
for data-driven forecasting.

Many observation-space forecasting architectures
repeatedly process high-dimensional physical
fields during autoregressive prediction.

PINT-JEPA instead performs recursive
predictive transitions within compact
spatial latent representations.

Physical decoding can therefore be restricted
to selected forecasting horizons without
requiring intermediate observation-space
reconstruction and re-encoding.

Furthermore, the EMA target encoder and
physics-informed residual calculations are
primarily required during training and
do not introduce mandatory computational
operations during standard inference.

These architectural properties may provide
a favorable balance between predictive
performance and inference efficiency,
particularly in resource-constrained
scientific computing environments.

Nevertheless, physics-informed training
introduces additional computational costs
associated with physical-state decoding,
numerical differentiation, and the evaluation
of multiple regularization objectives.

The attention-based latent predictor may
also become computationally expensive as
the number of spatial tokens increases.

Accordingly, the computational advantages
of PINT-JEPA must be established through
controlled comparisons of model complexity,
training cost, inference latency, and
memory consumption.

Rather than assuming that latent predictive
learning is inherently more efficient,
the proposed framework treats computational
accessibility as an explicit evaluation
criterion.

For the implemented models the measured cost is modest: the upstream model
and the eight decoders of one seed are trained and evaluated on the
validation and test years in about $5.5$~hours on a single NVIDIA L4 GPU
(Section~\ref{subsec:setup}; Table~\ref{tab:cost_accuracy} lists the cost
of every model). This number characterizes the present configuration at
$5.625^{\circ}$ and is not a comparison with other forecasting
architectures; Table~\ref{tab:reported_cost} quotes the reported cost of
four published global systems only to indicate the difference in scale. The ensemble decoders are considerably more
expensive at inference than a deterministic decoder: every member requires
192 network evaluations with the evaluation sampler, and a 30-day forecast
with ten members takes $0.79$~s for D2 against $4.4$~ms for D0. % [M10]
For the
anchored decoder three quarters of this cost can be attributed to the
terminal-state physics terms, because its control without them is within 1\%
in CRPS at a quarter of the sampler steps.

% ==================================================
\subsection{Implications for AI for Science}

The broader significance of PINT-JEPA
lies in its potential contribution to
scientifically grounded predictive
representation learning.

Scientific machine learning increasingly
requires models that not only reproduce
observed data but also preserve meaningful
relationships derived from domain knowledge.

The integration of physical priors into
latent predictive architectures provides
an opportunity to investigate whether
scientific representations can become
more informative, transferable, and
robust under limited observational
conditions.

The modular formulation of PINT-JEPA
allows domain-specific physical operators
to be incorporated without fundamentally
changing the underlying predictive
architecture.

For example, the general physical
regularization objective may be adapted
to diffusion equations, conservation laws,
reaction--diffusion systems, or other
domain-specific differential equations.

Potential application domains include
fluid dynamics, oceanographic forecasting,
environmental monitoring, heat transfer,
and materials science.

Such extensions may contribute to the
development of scientific world models
that represent the evolution of physical
systems through compact predictive
representations.

However, cross-domain applicability
cannot be established solely through
architectural generality.

Each application requires appropriate
physical assumptions, numerical operators,
and empirical validation against
domain-specific scientific benchmarks.

% ==================================================
\subsection{Limitations}
\label{subsec:limitations}

Several limitations of the proposed
framework should be acknowledged.

First, the physical priors considered
in the atmospheric forecasting application
represent simplified approximations of
complex atmospheric processes.

The harmonic oscillator captures annual
seasonal variability but does not describe
the complete dynamics of atmospheric
temperature.

Similarly, the effective advection--diffusion
formulation neglects several important
processes, including vertical transport,
radiative forcing, and surface energy
exchange.

Inaccurate physical assumptions may
introduce systematic bias rather than
improve forecasting performance.

Second, the initial experimental configuration
considers relatively coarse spatial resolution
and daily temporal aggregation.

Although this configuration improves
computational accessibility, it limits
the representation of localized atmospheric
phenomena, extreme events, and sub-daily
physical interactions.

Third, the effectiveness of PINT-JEPA
may depend on the relative weighting
of its multiple learning objectives.

Excessively strong physical regularization
may suppress meaningful variability,
whereas insufficient regularization may
provide limited physical benefits.

Fourth, the latent forecast is deterministic.
The Block-Flow decoders of this version represent the
variability of physical fields given one latent trajectory,
but not the uncertainty of the latent trajectory itself.

This limitation becomes particularly
important at extended forecasting horizons,
where multiple physically plausible
trajectories may exist.

Finally, the proposed framework does
not provide formal guarantees of physical
conservation, numerical stability, or
out-of-distribution generalization.

The physical objectives are implemented
as soft regularization terms rather than
strictly enforced constraints.

The anticipated advantages of PINT-JEPA
therefore remain hypotheses until
validated through comprehensive
experimental comparisons.

% ==================================================
\subsection{Limitations of the Present Evidence and Open Issues}
\label{subsec:open_issues}

The production run settles several questions of the earlier runs, and it
leaves the following limitations and open issues.

\emph{Statements that the evidence does not support.} (i)~A probabilistic
gain over a climatological ensemble beyond day 15: at days 16--30 the best
decoder is at parity. (ii)~A material advantage of D2 over the context-only
decoder on the test years: $\Delta\mathrm{CRPS}$ at days 16--30 is $-0.008$~K
$[-0.014,-0.000]$, and $\Delta\mathrm{ACC}$ of the long-window mean is
$+0.012$ $[-0.024,+0.043]$. % [M50]
(iii)~That the residual anchor or the spherical prior is an improvement.
(iv)~Physical consistency from the coupled term: the coupled prior explains
$-0.91$ of the variance of the ERA5 tendency. (v)~Any comparison with
operational or machine-learning weather models: no such baseline has been
run.

\emph{Use of the test years.} The test years were scored three times in the
course of this work, and the protocol was revised after the second time.
Only the last evaluation follows a configuration that was frozen on the
validation years. Its forecasts were then scored again with 50 members,
which changed the number of members and nothing else
(Section~\ref{subsubsec:prod_protocol}).

\emph{Ensemble size.} The test-year forecasts were scored with 50 members; % [M50]
the validation years, the sampler sweep and the latent swap have ten. % [M10]
The scores of the ensemble mean on the validation years and all ACC values
of the swap therefore carry the sampling noise of a ten-member mean
(Section~\ref{subsec:statistical_reliability}), and the statements about the
ensemble mean---parity with the deterministic decoder in RMSE, a higher ACC
of the long-window mean, and the gap between the two priors---rest on the
test years alone. The latency was measured for ten members.

\emph{Uncertainty.} The intervals are moving-block bootstrap intervals over
forecasts for differences that are averaged over seeds. They leave out the
variation between seeds and rest on four test years with six-week blocks,
and three seeds give only a rough estimate of the variation of training.

\emph{Reference for anomalies and tails.} Anomalies and tail thresholds are
defined with respect to a stationary climatology of the training period, and
the test period is warmer. Every ACC therefore contains the warming offset
($0.32$ for the long-window mean of the climatological ensemble), and tail
scores are confounded and not reported. The cross-year difference skill
removes the offset, but no interval was computed for it.

\emph{Scope of the ablations.} The anchor and context dropout were tested
with the spherical prior only; the terminal-state terms were removed for
D3-anchor only, and both terms together; and the parameters of the spherical
prior were not tuned. Interactions between the components were not examined.

\emph{Training budget of the decoders.} The validation loss of every flow
decoder was still decreasing at $10{,}000$ steps, so the flow decoders are
not trained to convergence. The deterministic decoder over-fits the latents
of the training years after 1{,}500 steps.

\emph{Variable and resolution.} The results concern the daily mean of the
2-m temperature at $5.625^{\circ}$. The winds are generated and enter the
physics terms, but their scores are not reported. Daily means are formed
from four analyses per day rather than from 24 hourly fields, and the 10-m
wind is only a proxy for the transport of 2-m temperature.

\emph{Coupled prior.} On ERA5 the fitted advection--diffusion--relaxation
prior has a negative explained variance ($-0.91$). Whether to fit an
advection coefficient, to remove the term on ERA5, or to keep it as a
regularizer is open, and the decoder-level ablation does not isolate the
coupled term.

\emph{Block boundaries.} With the best decoder a mild seam remains (seam
excess $1.11$). The dependence of the seam on the day-to-day correlation of
the spherical prior was not tested, because that prior was not pursued.

\emph{Extrapolation.} The predictor is trained on 30-day rollouts. At
90~days the extrapolated rollout has the error of climatology and no skill;
the 365-day horizon of the preprint has not been evaluated on ERA5; and the
Block-Flow decoders are not defined beyond 30~days.

\emph{Representation.} The latent tokens have a low effective rank
($15.1$--$16.3$ of 192 dimensions at the encoder and $6.6$--$7.0$ at a lead
of 30~days), and no explicit regularization against dimensional collapse is
used. At days 6--30 the error of the latent prediction is close to the
variance of the target latents.

\emph{Precision.} The mixed-precision policy has been compared with single
precision on a CPU only.

\emph{Comparisons.} No neural baseline has been run, so nothing can be said
about the performance of PINT-JEPA relative to existing forecasting
architectures, and the physics terms of the upstream model have not been
ablated.

% ==================================================
\subsection{Future Research Directions}

Several directions remain open for
future investigation.

First, PINT-JEPA may be extended to
higher-resolution and multiscale physical
fields through hierarchical spatial
representations and efficient attention
mechanisms.

Second, adaptive physics-informed
regularization could dynamically adjust
the relative contributions of different
physical objectives according to
forecasting horizons, geographical
regions, and physical regimes.

Third, the Block-Flow decoders represent only the
variability of physical fields given one deterministic
latent trajectory; probabilistic latent predictive
architectures could be incorporated so that the latent
rollout itself represents multiple plausible futures.

Fourth, more comprehensive physical
constraints could be investigated,
including conservation of mass, momentum,
and energy, where appropriate physical
variables and boundary conditions
are available.

Finally, evaluating PINT-JEPA across
multiple scientific domains and controlled
partial differential equation benchmarks
would provide stronger evidence regarding
the generality of the proposed framework.

Such investigations may establish
whether physics-informed joint-embedding
predictive learning can serve as a
general methodological foundation for
scientific world modeling.

Overall, PINT-JEPA provides a conceptual
framework for integrating physical
knowledge, spatiotemporal representation
learning, and efficient latent prediction.

Its ultimate scientific value depends
on identifying the conditions under
which physical regularization improves
predictive accuracy, physical consistency,
generalization, and computational
efficiency.

\bibliographystyle{unsrtnat}
\bibliography{references}

\appendix

\section{Lineage and Summary of Changes}
\label{app:changes}

Table~\ref{tab:lineage} compares the preprint and the first two
implementations, and Table~\ref{tab:v2_changes} lists the changes of
implementation~v2 relative to v1 together with the evidence for each of them
and its outcome in the production run. The changes of implementation~v3,
which concern the protocol only, are listed after the tables.

\begin{table}[htbp]
    \centering
    \caption{
    Lineage of the work: the preprint (first version of this paper),
    implementation~v1 (code package \texttt{pint\_jepa\_l4\_ready}: upstream
    model and the decoders of the Block-Flow design note; examined in the
    sandbox only) and implementation~v2 (code package
    \texttt{pint\_jepa\_l4\_v2}). A dash means that the item does not exist
    at that stage. Implementation~v3, with which the production run was
    made, keeps all model components of v2 and changes the protocol
    (see the list in this appendix).
    }
    \label{tab:lineage}
    \footnotesize
    \renewcommand{\arraystretch}{1.25}
    \begin{tabular}{@{}L{25mm}L{39mm}L{40mm}L{46mm}@{}}
        \toprule
        Aspect & Preprint & Implementation v1 & Implementation v2 \\
        \midrule
        Evidence & proposed model and protocol; no completed experiment & CPU sandbox, synthetic data, 1{,}200 decoder steps & sandbox check of D3-anchor; one ERA5 run with 1{,}000 steps per model (L4-1k, Appendix~\ref{app:l4record}) \\
        Decoders & one lightweight physical decoder & D0, D1, D2, C-only, Plan-B, D2-cn & adds D2-corr, D2-cdrop, D3-anchor; Plan-B only on request \\
        Data & ERA5 (WeatherBench), $5.625^{\circ}$, $32\times 64$, 2-m temperature and 10-m wind (proposed) & synthetic generator; ERA5 ingestion present but never run & ERA5 fetched, validated and used \\
        Split & 1979--2015 / 2016--2018 / 2019--2022 & same, in the full-size configuration & same \\
        Daily mean & 24 hourly fields & -- & four six-hourly analyses \\
        Context / training horizon & 90 d / 30 d & 30 d / 30 d in the sandbox & 90 d / 30 d \\
        Evaluation horizons & 1, 7, 30, 90, 365 d & the 30-day window only & adds a rollout evaluation at 1, 7, 30, 90 d (365 d optional) \\
        Terminal-state physics & -- & at $\rho=1$, in K and m\,s$^{-1}$, including the day pairs across block boundaries & unchanged; for D3-anchor the state is anchor plus residual \\
        Mixed precision & -- & \texttt{bfloat16} trunks; \texttt{float32} rollout, ODE state, physics and metrics & unchanged; extended to the Heun state, the latent modulation and the anchor \\
        Sampler & -- & Euler, $J=2$ & Euler or Heun; evaluation Heun $J=8$, training-time samples Heun $J=4$ \\
        Noise prior & -- & independent; D2-cn with an index-space kernel & spherical for D2-corr, D2-cdrop and D3-anchor; independent for the others \\
        Seeds and scripts & -- & one seed & several seeds, cross-seed summary, scripts for data, timing and production \\
        \bottomrule
    \end{tabular}
\end{table}

\begin{table}[htbp]
    \centering
    \caption{
    Changes of implementation~v2 relative to v1, the evidence for each, and
    its outcome in the production run. ``Code'' means that the component is
    implemented and was exercised by the smoke test and the audit; it says
    nothing about skill. CRPS differences are test-year values of
    Table~\ref{tab:v3_contrasts}.
    }
    \label{tab:v2_changes}
    \footnotesize
    \renewcommand{\arraystretch}{1.25}
    \begin{tabular}{@{}L{27mm}L{66mm}L{63mm}@{}}
        \toprule
        Change & What it does & Evidence and outcome \\
        \midrule
        D3-anchor & the frozen D0 supplies the anchor; the flow generates the residual, conditioned on the latents, the seasonal fields, the anchor and the residual context; context dropout $0.20$ & code; sandbox; L4-1k; production: no gain over the matching direct decoder D2-cdrop (within $\pm 0.005$~K in CRPS) and worse than D2 \\
        D2-cdrop & direct flow; with probability $0.30$ a training block receives no context & code; L4-1k; production: no material effect (at most $0.014$~K against D2-corr) \\
        Latent modulation & D2-cdrop and D3-anchor modulate every residual block with the projected latent tokens; the decoders of v1 add them once, at the bottleneck & code; production: not separated from context dropout \\
        D2-corr & D2 with the spherical prior and nothing else, so that the effect of the prior can be isolated & code; L4-1k; production \\
        Spherical prior & smoothed white noise on the sphere ($700$~km, $m=2$) with exact unit variance at every grid cell and a day-to-day correlation of $0.7$ inside a block & code (variance checked numerically to $10^{-9}$); L4-1k; production: CRPS higher by $0.027$ to $0.033$~K than with independent noise, members too smooth, spread--skill ratio $0.76$--$0.78$ \\
        Heun sampler & Euler or Heun; four steps for the training-time samples & code; production: sixteen steps are needed with the terminal-state terms, four to eight without them \\
        Convergence check & sweep over Euler and Heun samplers on every second forecast; a flag is raised when the evaluation sampler differs from the finest one by more than $0.05$ in spread--skill ratio or 2\% in CRPS at days 16--30 & code; raised for every decoder of the sweep in L4-1k at eight steps; passed by every decoder in production at sixteen steps (3/3 seeds, both periods) \\
        Chain diagnostics & distance of each ensemble mean from D0 and its skill; day-to-day change of the members & code; sandbox; L4-1k; production \\
        Variants without terminal-state physics & any flow decoder can be trained without the terminal-state terms & code; production, for D3-anchor: the terms give $-0.020$~K at days 1--5 and a seam excess of $1.17$ instead of $1.53$, at $+0.009$~K at days 16--30 and four times the sampling cost \\
        ERA5 ingestion & fetch, checksum, checks of missing values, units and orientation, cached record, option that makes ERA5 mandatory & code; executed for every ERA5 run \\
        Extended rollout & frozen upstream model rolled out to 90 (or 365) days and scored against climatology and persistence & code; L4-1k; production: bounded and without skill at 90~days \\
        Multi-seed tooling & several seeds, scripts for data, timing and production, guards against stale checkpoints and insufficient disk space & code; production: three seeds \\
        Plan-B off by default & in the sandbox: no significant long-range gain, worse CRPS at days 16--30 and worse tail Brier scores & sandbox \\
        \bottomrule
    \end{tabular}
\end{table}

\paragraph{Changes of Implementation v3 Relative to v2.}
No model component was changed. The changes concern how models are selected
and where they are scored.
\begin{itemize}
    \item \textbf{Best-validation checkpoints.} Every training run validates
    on a fixed set and keeps the checkpoint with the lowest validation loss.
    For the upstream model this is the data loss over all 30 lead days on all
    977 validation windows, checked every 300 steps from Stage~III on; for
    D0 the data error and for the flow decoders the flow-matching loss with
    fixed noise and stratified flow times, both on 2{,}048 fixed validation
    blocks, checked every 500 steps. \emph{Outcome:} upstream steps 3{,}600,
    3{,}300 and 3{,}900 of 4{,}000; D0 at step 1{,}500 of 10{,}000; flow
    decoders at the final step.

    \item \textbf{Upstream budget.} Chosen by the validation data loss among
    runs of 2{,}000, 3{,}000, 4{,}000 and 6{,}000 steps with one seed.
    \emph{Outcome:} 4{,}000 steps; the latent error on validation and test
    years is within about 1\% of that on training years.

    \item \textbf{Evaluation on the validation years.} Every experiment, the
    sampler sweep and the horizon evaluation can be scored on 2016--2018,
    with no forecast scored against the test years. \emph{Outcome:} a
    selection pass with 142 forecasts (Appendix~\ref{app:valtest}).

    \item \textbf{Latent error by period.} The latent and the decoded error
    are reported by lead day for 256 initializations of the training,
    validation and test years, and the gap between training and validation
    is logged at every check. \emph{Outcome:} ratios of $0.99$--$1.01$ for
    the latent error.

    \item \textbf{Sampler sweep.} Extended to thirty-two Heun steps, to
    C-only and to every decoder without terminal-state terms.
    \emph{Outcome:} evaluation with sixteen Heun steps, at which every
    decoder passes the convergence check.

    \item \textbf{Ensemble size.} A script scores frozen models again with a
    larger ensemble; it trains nothing and selects nothing, and the members
    of the smaller ensemble are the first members of the larger one.
    \emph{Outcome:} the test-year scores of this paper have 50 members % [M50]
    (Table~\ref{tab:production}), and Table~\ref{tab:v3_ensmean} compares
    them with the ten-member scores.

    \item \textbf{Summaries.} Paired contrasts against the climatological
    ensemble and against C-only, the verdict of the sampler check, and the
    selected step per seed (Tables~\ref{tab:production}
    and~\ref{tab:v3_contrasts}).

    \item \textbf{Guard.} A checkpoint that was saved under another
    selection rule stops the run.
\end{itemize}

\paragraph{Statements That the Evidence Does Not Support.}
The following statements, which the design or the tables might suggest, are
not made in this paper.
\begin{enumerate}
    \item \emph{That D2 has a material advantage over the context-only
    decoder.} On the test years $\Delta\mathrm{CRPS}$ at days 16--30 is
    $-0.008$~K $[-0.014,-0.000]$, and the ensemble means do not differ
    ($\Delta\mathrm{RMSE}$ $+0.011$~K $[-0.015,+0.042]$;
    $\Delta\mathrm{ACC}$ of the long-window mean $+0.012$ $[-0.024,+0.043]$). % [M50]
    The contrasts are clear on the validation years only.

    \item \emph{That the flow decoders have a probabilistic gain over
    climatology beyond day 15.} At days 16--30 D2 is at parity with the
    climatological ensemble ($-0.009$~K $[-0.016,-0.002]$ on the test years
    and $+0.002$~K $[-0.007,+0.011]$ on the validation years).

    \item \emph{That the residual anchor or the spherical prior is an
    improvement.} The anchor changes nothing measurable, and the prior raises
    the CRPS by $0.027$ to $0.033$~K.

    \item \emph{That the coupled term yields physical consistency.} The
    coupled prior explains $-0.91$ of the variance of the ERA5 tendency
    (Section~\ref{subsubsec:coupled_fit}).

    \item \emph{That the ensemble mean of D2 has a lower RMSE than the
    deterministic decoder.} With 50 members the two are equal at days 16--30
    ($-0.002$~K $[-0.009,+0.008]$). Only the ACC of the long-window mean is
    higher ($+0.026$ $[+0.012,+0.041]$), % [M50]
    and this is shown on the test years only, because the validation years
    were not scored with 50 members
    (Section~\ref{subsec:statistical_reliability}).

    \item \emph{That the second-order Heun sampler removes under-dispersion
    by itself.} With the terminal-state terms sixteen steps are needed before
    every decoder passes the convergence check, and a
    residual under-dispersion remains (spread--skill ratio $0.85$--$0.92$
    with independent noise).

    \item \emph{That the mixed-precision policy is verified.} All runs
    completed with finite metrics, but single precision and
    \texttt{bfloat16} have been compared on a CPU only
    (Section~\ref{subsec:precision}).

    \item \emph{That the model is competitive with operational or
    machine-learning weather models.} No such comparison has been made.
\end{enumerate}

\paragraph{Changes of the Text Relative to the Preprint.}
\begin{itemize}
    \item \textbf{Methodology.} The upstream model is documented as
    implemented in paragraphs headed ``Implemented Configuration'' (encoder
    inputs and patches, temporal context, predictor depth, schedule of the
    target encoder, lightweight decoder with a seasonal branch, forcing
    parameterization of the coupled prior, loss weights and step-based
    training schedule). The selection of the training budget and of the
    checkpoint on the validation years and the fit of the coupled prior on
    ERA5 are reported. The figure of the preprint was replaced by
    Figure~\ref{fig:overview}, an overview of the two stages, and
    Figure~\ref{fig:pint_jepa}, which shows the upstream model with the
    implemented objective, the weights of the physics terms, the training
    schedule and the selection of the checkpoint.

    \item \textbf{Block-Flow decoding.} Section~\ref{sec:blockflow} is new.
    It covers the decoders of all implementations, the noise priors, the
    samplers with the convergence check, the mixed-precision policy, and the
    outcome of every component in the production run
    (Figures~\ref{fig:blockflow} and~\ref{fig:variants}).

    \item \textbf{Data.} The implemented data source, the daily mean of four
    six-hourly analyses, the anomaly-based standardization, the
    three-harmonic climatology, the data validation and the numbers of valid
    initializations were added. Only the multivariate configuration is
    implemented. The statements on the use of the validation and test sets
    were replaced by what was done.

    \item \textbf{Evaluation.} The section on expected results was replaced
    by the implemented protocol, probabilistic, block-boundary and structure
    diagnostics, the sandbox diagnostics, and the results of the three-seed
    production run with its selection protocol and the disclosure of the use
    of the test years. The test-year forecasts are scored with 50 members, % [M50]
    and the main results are shown in
    Figures~\ref{fig:leadtime}--\ref{fig:swap}. The measured cost of every model is reported next to
    its scores, with the cost that four published global systems report for
    orientation (Section~\ref{subsubsec:prod_cost}). The parts of the plan of
    the preprint that are not implemented are retained under a separate
    heading, and three placeholder tables without entries were removed.

    \item \textbf{Discussion.} A subsection on probabilistic decoding and a
    subsection on the limitations of the present evidence were added, and
    statements about uncertainty quantification were updated.

    \item \textbf{Appendices.} The lineage and the changes
    (Appendix~\ref{app:changes}), the configuration
    (Appendix~\ref{app:implementation}), the validation years next to the
    test years (Appendix~\ref{app:valtest}) and the record of the
    1{,}000-step run (Appendix~\ref{app:l4record}) were added.

    \item \textbf{Availability.} The abstract, Section~\ref{sec:introduction}
    and Section~\ref{subsec:setup} state where the code, the training logs
    and the checkpoints are public.

    \item \textbf{Corrections.} The running title and the PDF metadata, which
    contained template placeholders, were corrected.
\end{itemize}

\section{Implementation Summary}
\label{app:implementation}

Table~\ref{tab:implementation} collects the settings of the configuration
that was used for the production run. The number of upstream steps, the
checkpoints and the number of sampler steps were chosen on the validation
years (Section~\ref{subsubsec:prod_protocol}); no other setting has been
tuned.

\begin{table}[htbp]
    \centering
    \caption{
    Configuration of the implemented pipeline for the production run on
    ERA5.
    }
    \label{tab:implementation}
    \small
    \begin{tabular}{@{}L{43mm}L{116mm}@{}}
        \toprule
        Component & Setting \\
        \midrule
        \multicolumn{2}{@{}l}{\emph{Upstream model}} \\
        Encoder & four input channels; patches of $4\times 8$ cells; $N=64$ tokens; $D=192$ \\
        Temporal context & GRU over the 90 context days per token; one Transformer block \\
        Latent predictor & four pre-norm Transformer blocks; six heads; expansion factor two \\
        Target encoder & EMA of the encoder; momentum $0.99\rightarrow 0.999$ \\
        Lightweight decoder & linear per token with overlap-add window; separate seasonal branch \\
        Parameters & 3.64 million \\
        Optimization & $4{,}000$ steps; batch 32; AdamW; learning rate $5\times 10^{-4}$; weight decay $0.01$; 500 warm-up steps; cosine decay; gradient clipping at one \\
        Checkpoint selection & lowest validation data loss over all 30 lead days on all 977 validation windows; checks every 300 steps; candidates from Stage~III on; selected steps 3{,}600, 3{,}300 and 3{,}900 (seeds 0, 1, 2) \\
        Loss weights & $\lambda_d=\lambda_{\mathrm{season}}=1$; $\lambda_t^{\max}=0.01$; $\lambda_s^{\max}=0.1$; $\lambda_{st}^{\max}=0.05$; $\lambda_{\mathrm{MH}}=0.5$; $\beta_{\mathrm{lap}}=0.5$ \\
        Stages & I: first 30\% of the steps, $K=15$; II: to 65\%, $K=30$; III: remainder; warm-up of the physics weights over 15\% of the steps \\
        Coupled prior (ERA5 fit) & $\kappa=3.8\times 10^{4}$~m$^{2}$\,s$^{-1}$; $\tau_r=2.8$~days; explained variance $-0.91$ \\
        \midrule
        \multicolumn{2}{@{}l}{\emph{Frozen inputs of the decoders}} \\
        Latents and seasonal fields & standardized rollout and seasonal branch output for every valid initialization; stored in 16-bit floating point and converted to single precision when read \\
        \midrule
        \multicolumn{2}{@{}l}{\emph{Decoders}} \\
        Backbone & working resolutions $16\times 32$ (128 channels) and $8\times 16$ (256 channels); embedding dimension 256 \\
        Blocks & $K=30$; $\ell=5$; $B=6$ \\
        Optimization & $10{,}000$ steps; 64 blocks per step (D0: 32 blocks); AdamW; learning rate $5\times 10^{-4}$; no weight decay; 500 warm-up steps; EMA of the weights \\
        Checkpoint selection & EMA weights scored every 500 steps on 2{,}048 fixed validation blocks (D0: data error; flow decoders: flow-matching loss with fixed noise and stratified flow times); selected: D0 at step 1{,}500, flow decoders at the final step \\
        Context handling & noise of standard deviation $0.05$; scheduled sampling with probability up to $0.5$, increased between 30\% and 70\% of the steps; context dropout $0.30$ (D2-cdrop) and $0.20$ (D3-anchor) \\
        Terminal-state physics & 16 blocks per step; weights $0.02$ (spatial) and $0.02$ (coupled); D0: $0.1$ and $0.05$ \\
        Plan-B (on request) & weight $0.25$ \\
        \midrule
        \multicolumn{2}{@{}l}{\emph{Prior and sampler}} \\
        Spherical prior & $L_{\xi}=700$~km; $m=2$; $\phi=0.7$; unit variance per cell \\
        Sampler & evaluation: Heun, $J=16$ (run option; the default of the code is $J=8$); training-time samples: Heun, $J_{\mathrm{train}}=4$ \\
        Sweep & Euler $J=1,2,4,8$; Heun $J=2,3,4,8,16,32$; every second evaluation forecast \\
        \midrule
        \multicolumn{2}{@{}l}{\emph{Evaluation}} \\
        Ensemble forecasts & 195 date-aligned test forecasts with $M=50$; 142 validation forecasts, the sampler sweep and the latent swap with $M=10$; common random numbers \\ % [M50] [M10]
        Extended rollout & every seventh day of the evaluation years; horizons 1, 7, 30, 90 days \\
        Uncertainty & moving-block bootstrap, $2{,}000$ resamples, blocks of six forecasts; three training seeds \\
        \midrule
        \multicolumn{2}{@{}l}{\emph{Hardware and software}} \\
        Device & one NVIDIA L4 (23.5~GB); \texttt{bfloat16} autocast with the policy of Table~\ref{tab:precision} \\
        Software & Python~3.10.12; PyTorch~2.14.1 (CUDA~13.0) \\
        \midrule
        \multicolumn{2}{@{}l}{\emph{Run options of the code}} \\
        Protocol & configuration fields \texttt{select} (\texttt{best} or \texttt{last}) and \texttt{eval\_split} (\texttt{test} or \texttt{val}) \\
        Sampler & \texttt{-{}-ode\_solver \{euler,heun\}}; \texttt{-{}-j\_steps}; configuration field \texttt{j\_train} \\
        Prior & \texttt{-{}-prior \{iid,corr\}} (decoder training); configuration field \texttt{prior\_phi} \\
        Pipeline & \texttt{-{}-require\_era5}; \texttt{-{}-run\_planb}; \texttt{-{}-prior\_ablation}; \texttt{-{}-horizons\_365} \\
        Scripts & \texttt{fetch\_era5.sh} (data); \texttt{timing\_check.sh} (the 1{,}000-step run); \texttt{run\_validation.sh} (selection pass on the validation years); \texttt{run\_production.sh} (test pass); \texttt{eval\_ensemble\_size.sh} (re-scoring with more members) \\
        \bottomrule
    \end{tabular}
\end{table}

\clearpage
\section{Validation and Test Years Side by Side}
\label{app:valtest}

Table~\ref{tab:production_val} shows the scores of the production run on the
validation years above those on the test years. Both panels have ten
members, % [M10]
so that the two periods are compared at the same ensemble size; the lower
panel is the first test pass, and Table~\ref{tab:production} gives the test
years with 50 members. The models, the checkpoints,
the sampler and the noise seeds are identical in the two panels; only the
evaluation years differ. The validation years were used to choose the
upstream budget and every checkpoint, so their scores are not unbiased. They
are shown because they are what the selection saw and because they provide a
second period for every contrast.

\begin{table}[htbp]
    \centering
    \caption{
    Production run on ERA5: validation years 2016--2018 (142 date-aligned
    forecasts, upper panel) next to the test years 2019--2022 (195
    forecasts, lower panel). Mean
    $\pm$ standard deviation over three training seeds; 10 members in both % [M10]
    panels; Heun
    sampler with sixteen steps; columns as in Table~\ref{tab:production},
    which gives the test years with 50 members.
    The scores of the ensemble mean in the last two columns depend on the
    ensemble size. Sampler check: Heun 16 agrees with Heun 32 in 3/3 seeds
    for every decoder on both splits. The validation years selected the
    upstream budget and all checkpoints.
    }
    \label{tab:production_val}
    \footnotesize
    \setlength{\tabcolsep}{4pt}
    \begin{tabular}{@{}lccccccc@{}}
        \ProdHead{10} % [M10]
        \midrule
        \multicolumn{8}{@{}l}{\textbf{Validation years 2016--2018}} \\
        \midrule
        \ProdRowsVal
        \midrule
        \multicolumn{8}{@{}l}{\textbf{Test years 2019--2022, ten members}} \\ % [M10]
        \midrule
        \ProdRowsTestTen
        \bottomrule
    \end{tabular}
\end{table}

The two periods agree at equal ensemble size. For every flow decoder the CRPS agrees within
$0.01$~K in every range of lead time, and the mean absolute error of D0
within $0.02$~K. The spread--skill ratios and the seam excesses agree within
$0.01$. Every paired contrast of the cross-seed summaries that is
significant on both periods has the same sign on both. Two statements are
not supported by both periods and are therefore not made in this paper: a
material advantage of D2 over the context-only decoder beyond day 5, which
is clear on the validation years and at most marginal on the test years,
and a difference of D2 or C-only from the climatological ensemble at days
16--30, whose sign differs between the periods
(Table~\ref{tab:v3_contrasts}).

The long-window ACC is the score that differs most between the periods. It
is lower on the validation years for every system, including the
climatological ensemble ($0.30$ against $0.32$), and for the flow decoders
it differs by up to $0.10$. % [M10]
With ten members this difference cannot be separated from the sampling
noise of the ensemble mean, and the validation years were not scored with
50 members. % [M10]

The other experiments show the same patterns on the validation years. In
the sampler sweep the control without terminal-state terms has
spread--skill ratios of $0.68$, $0.74$, $0.76$, $0.79$, $0.79$ and $0.80$
with 2, 3, 4, 8, 16 and 32 Heun steps, and D3-anchor has $0.28$, $0.36$,
$0.22$, $0.72$, $0.77$ and $0.78$. In the latent swap the long-window ACC of
D0 falls from $0.36$ to $0.26$ with the latent rollout of another validation
year, and the swapped forecast correlates with the analysis of that year at
$0.37$; for D2 the three values are $0.33$, $0.27$ and $0.32$. % [M10]
The cross-year difference skill at days 16--30 is $0.100$ for D0,
$0.066$ for D2 and $0.039$ for C-only (125 pairs). % [M10]
At 90~days the extrapolated rollout has an RMSE of $2.33$~K against
$2.29$~K for climatology and an ACC of $0.06$ against $0.09$ for
persistence.

\section{Record of the 1{,}000-Step Run (L4-1k)}
\label{app:l4record}

This appendix keeps the results of the first run on ERA5 as they were
obtained with implementation~v2. Level of evidence: \emph{L4-1k}. The run
used one training seed, 1{,}000 optimization steps per model, final-step
checkpoints and eight Heun steps, a sampler that did not pass the convergence
check. It verified the pipeline on ERA5 and on the GPU and measured its cost.
Its numbers are superseded by the production run of
Section~\ref{subsec:production} and do not enter the conclusions of this
paper. Three of its observations stand and were examined further in the
production run: the dip of the ensemble spread at the training-time sampler,
the contribution of the warming trend to anomaly correlations, and the
negative explained variance of the coupled prior. Two of its indications were not confirmed at
the selected budget and with a converged sampler: the small advantage of the
anchored decoder, and the excess of small-scale power in the members of the
decoders with independent noise. The run scored the test years
(Section~\ref{subsubsec:prod_protocol}). ``Default sampler'' in this appendix
means eight Heun steps, and the reference of the convergence check was
sixteen steps.

\subsection{The Run and Its Limits}
\label{app:l4_run}

The complete pipeline of implementation~v2 was run once on ERA5 with training
seed~0 and 1{,}000 optimization steps for the upstream model and for each of
the seven default decoders, and otherwise with the full configuration: a
90-day context, a 30-day horizon, 195 date-aligned test forecasts with 10
members, the Heun sampler with $J=8$, and all sweeps, which use every second
forecast. The purpose of this run was to verify the pipeline on ERA5 and on
the GPU and to measure its cost (Table~\ref{tab:l4_cost}). Because the
schedules of Sections~\ref{subsec:training_strategy} and~\ref{subsec:bf_cfm}
scale with the number of steps, all training stages and the
scheduled-sampling ramp were traversed in compressed form. The learning-rate
warm-up of 500 steps does not scale: it occupied half of this run, and
because the cosine decay had already begun, the learning rate reached only
slightly more than half of its nominal peak.

Three properties of the run limit the meaning of its numbers.

\emph{The upstream model is not yet a forecaster.} On test forecasts the mean
squared error of its latent prediction ($0.26$--$0.34$, depending on the
lead) is larger than the variance of the target latents ($0.21$), so that
predicting the mean latent would score better. D0, which decodes this
rollout, has an RMSE of $1.49$~K at day~1, against $1.43$~K for persistence.
The latents have a low effective rank: $9.2$ of 192 dimensions at the encoder
and $6.0$ at a lead of 30~days.

\emph{The sampler is not converged.} Every flow decoder of the sweep is
flagged as not converged at the default sampler
(Section~\ref{app:l4_sampler}).

\emph{There is one seed.} Brackets in this appendix are 95\% moving-block
bootstrap intervals over the forecasts of this one seed. They describe the
finite number of test forecasts and say nothing about the variation between
training seeds.

The run therefore shows that the pipeline works on ERA5 and on the GPU, and
it gives directions. None of its numbers is a result.

\subsection{Skill}
\label{app:l4_skill}

Table~\ref{tab:l4_timing} lists the scores of all systems.

\begin{table}[htbp]
    \centering
    \caption{
    L4-1k run on ERA5: training seed 0, 1{,}000 optimization steps per model,
    195 date-aligned test forecasts (2019--2022), 10 members, Heun sampler
    with $J=8$, which did not pass the convergence check. Temperature scores
    for the lead-day ranges 1--5, 6--15 and 16--30: RMSE (of the ensemble
    mean for ensembles); CRPS (mean absolute error for deterministic
    forecasts); spread--skill ratio (SSR); anomaly correlation of the mean
    over days 15--30 (LW-ACC); and seam excess. For the climatological
    ensemble one spread--skill ratio is available, which is listed under
    days 16--30. None of these numbers is a converged result.
    }
    \label{tab:l4_timing}
    \footnotesize
    \setlength{\tabcolsep}{3.4pt}
    \begin{tabular}{@{}lccccccccccc@{}}
        \toprule
        & \multicolumn{3}{c}{RMSE (K)} & \multicolumn{3}{c}{CRPS (K)} & \multicolumn{3}{c}{SSR} & LW- & Seam \\
        \cmidrule(lr){2-4}\cmidrule(lr){5-7}\cmidrule(lr){8-10}
        System & 1--5 & 6--15 & 16--30 & 1--5 & 6--15 & 16--30 & 1--5 & 6--15 & 16--30 & ACC & excess \\
        \midrule
        Climatology             & 2.30 & 2.30 & 2.31 & 1.44 & 1.44 & 1.44 & --   & --   & --   & 0.00 & --   \\
        Climatological ensemble & 2.32 & 2.32 & 2.32 & 0.94 & 0.94 & 0.95 & --   & --   & 1.01 & 0.32 & 1.00 \\
        Persistence             & 2.29 & 2.90 & 3.01 & 1.31 & 1.68 & 1.75 & --   & --   & --   & 0.23 & 1.00 \\
        D0 (deterministic)      & 1.84 & 2.17 & 2.22 & 1.14 & 1.32 & 1.35 & --   & --   & --   & 0.42 & 0.70 \\
        \midrule
        \multicolumn{12}{@{}l}{\emph{Independent prior}} \\
        D1                      & 1.90 & 2.28 & 2.32 & 0.85 & 1.00 & 1.02 & 0.80 & 0.80 & 0.78 & 0.35 & 1.68 \\
        D2                      & 1.87 & 2.28 & 2.34 & 0.83 & 1.00 & 1.02 & 0.84 & 0.84 & 0.84 & 0.36 & 1.19 \\
        C-only                  & 1.87 & 2.30 & 2.37 & 0.83 & 1.01 & 1.04 & 0.85 & 0.84 & 0.83 & 0.29 & 1.20 \\
        \midrule
        \multicolumn{12}{@{}l}{\emph{Spherical prior}} \\
        D2-corr                 & 1.81 & 2.24 & 2.30 & 0.81 & 0.99 & 1.02 & 0.70 & 0.70 & 0.70 & 0.32 & 1.52 \\
        D2-cdrop                & 1.83 & 2.24 & 2.30 & 0.82 & 0.99 & 1.02 & 0.71 & 0.67 & 0.67 & 0.32 & 1.55 \\
        D3-anchor               & 1.78 & 2.21 & 2.27 & 0.80 & 0.98 & 1.00 & 0.65 & 0.66 & 0.67 & 0.38 & 1.53 \\
        D3-anchor, no context   & 1.86 & 2.21 & 2.25 & 0.85 & 0.99 & 1.00 & 0.63 & 0.62 & 0.62 & 0.41 & 2.12 \\
        \bottomrule
    \end{tabular}
\end{table}

\emph{Probabilistic skill is confined to the first block.} At days 1--5 every
flow decoder has a lower CRPS ($0.80$--$0.85$~K) than the climatological
ensemble ($0.94$~K) and than the mean absolute error of D0 ($1.14$~K). Beyond
day 5 no flow decoder beats the climatological ensemble in CRPS. For
D3-anchor the difference to the climatological ensemble is $-0.147$~K
$[-0.158,-0.134]$ at days 1--5, $+0.033$~K $[+0.024,+0.041]$ at days 6--15 and
$+0.051$~K $[+0.043,+0.059]$ at days 16--30.

\emph{D3-anchor is the best flow decoder of this run, by about 2\%.} Against
D2-corr, which has the same prior, the differences at days 16--30 are
$-0.018$~K $[-0.023,-0.014]$ in CRPS, $-0.033$~K $[-0.043,-0.023]$ in RMSE and
$+0.039$ $[+0.028,+0.048]$ in ACC. Against D2 the difference in CRPS is
$-0.027$~K $[-0.033,-0.021]$. These intervals refer to the forecasts of one
under-trained seed at an unconverged sampler. The production run did not
confirm the difference (Section~\ref{subsubsec:prod_ablations}).

\emph{The gap between D3-anchor and D0 is what ten members cost.} At days
16--30 the differences of D3-anchor to D0 are $+0.052$~K $[+0.044,+0.061]$ in
RMSE and $-0.049$ $[-0.059,-0.039]$ in ACC. The ensemble mean differs from
the D0 forecast by $0.51$~K (root mean square), of which $0.46$~K is the
sampling noise of a ten-member mean, and the difference has no skill: its
correlation with the error of D0 is $0.009$. This agrees with the size of the
finite-ensemble effect. With the rounded values of
Table~\ref{tab:l4_timing}, Equation~\eqref{eq:finite_ensemble} gives about
$2.22$~K for D3-anchor, the RMSE of D0.

\emph{D2-cdrop adds nothing measurable to D2-corr.} D2-cdrop, which adds
context dropout and latent modulation to D2-corr, differs from it by
$+0.007$~K $[+0.005,+0.008]$ in CRPS at days 16--30. Sampling D2-cdrop
without its boundary context matters at days 1--5 (RMSE $2.10$ against
$1.83$~K) and no longer at days 16--30. For D3-anchor the corresponding
evaluation is the last row of Table~\ref{tab:l4_timing}.

\emph{The spherical prior trades small-scale noise for spread.} Relative to
the verifying analysis, the power of the members at zonal wavenumbers of ten
and above is $1.5$--$1.7$ for the decoders with the independent prior and
$0.27$--$0.32$ for those with the spherical prior, and the spread--skill
ratio falls from $0.78$--$0.85$ to $0.65$--$0.71$. In the production run the
excess of small-scale power with the independent prior does not recur at any
Heun sampler (Section~\ref{subsec:bf_problems}).

\emph{Day 1.} The decoders that see the observed state reach an RMSE of
$1.27$--$1.35$~K at day~1; persistence has $1.43$~K.

\emph{Cold-spell onsets at days 1--5.} On the grid cells with an onset, the
RMSE is $2.42$~K for D0 and $2.45$~K for D3-anchor, against $2.55$~K for
climatology; D2 ($2.65$~K) and C-only ($2.62$~K) are worse than climatology.
In CRPS no decoder beats the climatological ensemble on these cells
($1.21$~K; D3-anchor $1.23$~K).

\emph{Pathways.} C-only, which has no access to the latent forecast, has the
same CRPS as D2 at days 1--5 ($0.83$~K), is slightly worse afterwards, and
has the lowest long-window ACC ($0.29$).

\subsection{Block Boundaries}
\label{app:l4_seams}

The seam excess is $1.68$ for D1, which has no boundary context after the
first block, $1.19$ and $1.20$ for D2 and C-only, and $1.52$--$1.55$ for the
three decoders with the spherical prior. D2 and D2-corr differ only in the
prior, so the larger value comes with the prior and not with the anchor or
the context dropout. The sandbox showed the same ordering with eight Euler
steps ($1.07$ for D2 with the independent prior, $1.16$ for D2 with the
correlated prior of v1, and $1.22$ for D3-anchor).

The two terms of Equation~\eqref{eq:seam} show what the ratio measures here.
For D3-anchor the day-to-day change of the members is $0.94$ of that of the
analysis across a block boundary and $0.61$ inside a block: the boundary is
not too rough, the interior is too smooth. The decoder does use the boundary
context. Sampled without it, the change across a boundary rises to $1.25$ of
that of the analysis and the seam excess to $2.12$. Whether the smooth
interior is caused by the correlation of the prior across the days of a
block ($\phi=0.7$) can be tested with $\phi=0$. This test requires
retraining, because the prior is used during training and during sampling,
and it has not been made. The value of $0.70$ for D0, which has no blocks,
is consistent with the remark after Equation~\eqref{eq:seam} on forecasts
whose day-to-day variability decays with lead time.

\subsection{Sampler Sweep}
\label{app:l4_sampler}

Table~\ref{tab:l4_sweep} gives the spread--skill ratio at days 16--30 for the
same weights and the same noise under different samplers.

\begin{table}[htbp]
    \centering
    \caption{
    L4-1k sampler sweep on ERA5: spread--skill ratio at lead days 16--30 for
    the same weights and the same noise under different samplers, on every
    second evaluation forecast. The samples that are generated during
    training use four Heun steps; eight Heun steps are the evaluation
    default, and sixteen are the reference of the convergence check. For D1
    the sweep contains two and eight Euler steps only.
    }
    \label{tab:l4_sweep}
    \small
    \begin{tabular}{@{}lcccccccc@{}}
        \toprule
        & \multicolumn{3}{c}{Euler} & \multicolumn{5}{c}{Heun} \\
        \cmidrule(lr){2-4}\cmidrule(lr){5-9}
        Decoder & $J=2$ & $4$ & $8$ & $J=2$ & $3$ & $4$ & $8$ & $16$ \\
                &       &     &     &       &     & (training) & (default) & (reference) \\
        \midrule
        D1        & 0.44 & --   & 0.60 & 0.51 & 0.72 & 0.49 & 0.79 & 0.93 \\
        D2        & 0.49 & 0.51 & 0.69 & 0.55 & 0.79 & 0.54 & 0.84 & 0.95 \\
        D2-corr   & 0.45 & 0.50 & 0.64 & 0.58 & 0.82 & 0.58 & 0.70 & 0.78 \\
        D2-cdrop  & 0.45 & 0.49 & 0.62 & 0.53 & 0.78 & 0.54 & 0.67 & 0.77 \\
        D3-anchor & 0.36 & 0.40 & 0.59 & 0.47 & 0.80 & 0.45 & 0.67 & 0.79 \\
        \bottomrule
    \end{tabular}
\end{table}

\emph{The default sampler is not converged.} Between eight and sixteen Heun
steps the spread--skill ratio still changes by $0.08$--$0.14$ for every
decoder, which exceeds the tolerance of $0.05$ of the convergence check; the
CRPS changes by 2\% or less. Every decoder of the sweep is therefore flagged.

\emph{The spread dips at the training-time sampler.} Among the Heun
samplers every decoder has its lowest spread with four steps, the sampler of
the training-time samples, and with two steps, whose flow times are a subset
of those of four steps. Three steps, with only six network evaluations per
block, reach the level of sixteen steps for the decoders with the spherical
prior and nearly that of eight steps for those with the independent prior. In
the sandbox the training-time sampler had three Heun steps, and the dip
was at three steps (Table~\ref{tab:sandbox_sweep}). A second-order method is
therefore not by itself a remedy for under-dispersion: with eight network
evaluations per block, eight Euler steps and four Heun steps gave
spread--skill ratios of $0.59$ and $0.45$ for D3-anchor in this run, and of
$0.74$ and $0.71$ in the sandbox.

\emph{At the dip the members are smoothest.} For D3-anchor with four Heun
steps, the gradient magnitude and the coupled residual of the members are
$0.48$ and $0.62$ of those of the analysis; with three steps they are $0.73$
and $0.91$. These are the two quantities that the terminal-state physics
terms penalize.

\emph{Hypothesis.} The terminal-state physics terms are the only part of the
decoder objective that is back-propagated through the sampler. They appear to
flatten the vector field at the flow times that the training-time sampler
visits. If this is the case, the failed convergence check at eight Heun steps
is partly this effect and not only discretization error, and a larger number
of steps dilutes the effect without removing it. The advice that the pipeline
attaches to a failed check, namely to increase the number of steps, assumes
discretization error alone. Two runs, the sandbox and this one, supported the
hypothesis without proving it. The production run tested it with a control
decoder and confirmed it (Section~\ref{subsubsec:prod_sampler}).

\emph{More spread lowers the ensemble-mean ACC.} For D3-anchor the
long-window ACC is $0.43$ with four, $0.38$ with eight and $0.35$ with sixteen
Heun steps. With ten members this is expected.

\subsection{Cross-Year Latent Swap}
\label{app:l4_swap}

Experiment~3 had not been completed in the sandbox for the decoders of
implementation~v2. Table~\ref{tab:l4_swap} gives its result on ERA5.

\begin{table}[htbp]
    \centering
    \caption{
    L4-1k cross-year latent swap on ERA5: ACC of the forecast with respect to
    the verifying analysis of its own year, with its own latent rollout
    (``own'') and with the latent rollout of another test year on the same
    calendar date (``swapped''); drop of the ACC at days 16--30 with its 95\%
    block-bootstrap interval; and root-mean-square change of the ensemble
    mean at days 16--30.
    }
    \label{tab:l4_swap}
    \small
    \begin{tabular}{@{}lccccccc@{}}
        \toprule
        & \multicolumn{4}{c}{Days 16--30} & & \multicolumn{2}{c}{Days 1--5} \\
        \cmidrule(lr){2-5}\cmidrule(lr){7-8}
        Decoder & ACC, own & ACC, swapped & Drop & Change (K) & & ACC, own & ACC, swapped \\
        \midrule
        D0        & 0.269 & 0.228 & 0.041 $[0.028,0.055]$ & 0.34 & & 0.575 & 0.155 \\
        D1        & 0.191 & 0.173 & 0.018 $[0.011,0.026]$ & 0.27 & & 0.552 & 0.458 \\
        D2        & 0.203 & 0.194 & 0.009 $[0.006,0.013]$ & 0.21 & & 0.573 & 0.566 \\
        D2-cdrop  & 0.185 & 0.163 & 0.023 $[0.014,0.032]$ & 0.27 & & 0.581 & 0.553 \\
        D3-anchor & 0.220 & 0.189 & 0.031 $[0.022,0.044]$ & 0.32 & & 0.610 & 0.540 \\
        \bottomrule
    \end{tabular}
\end{table}

At days 16--30 D3-anchor reacts to the latent forecast almost as strongly as
D0, and D2 reacts least. In this respect the anchor does what it was built
for. The signal that the latent forecast carries at this range is small,
however: with the latent rollout of another year, D0 keeps an ACC of $0.228$
of its $0.269$. At days 1--5 D0, which depends on the latent rollout alone,
falls from $0.575$ to $0.155$, whereas D2 is nearly unchanged.

\subsection{Warming Trend in the Scores}
\label{app:l4_trend}

Anomalies are taken with respect to the climatology of 1979--2015, and the
test years 2019--2022 are warmer. The climatological ensemble, which is built
from the years 2006--2015 and contains no forecast information, has an ACC of
$0.15$ at days 16--30 and of $0.32$ for the mean over days 15--30. In the
stationary sandbox both values were zero to within $0.01$. Persistence has
$0.15$ and $0.23$. On ERA5 the reference level for these two scores is
therefore $0.15$ and $0.32$, not zero. The corresponding values are $0.27$
and $0.42$ for D0, $0.22$ and $0.38$ for D3-anchor, $0.20$ and $0.36$ for D2,
and $0.18$ and $0.32$ for D2-corr.

The cross-year difference skill of
Section~\ref{subsec:experiments_design} removes the offset that is common to
the test years and is therefore a measure without the trend. At days
16--30 it is $0.093$ for D0, $0.051$ for D3-anchor, $0.039$ for D2-cdrop,
$0.034$ for D2-corr, $0.029$ for D1, $0.025$ for D2 and $0.016$ for C-only.

The thresholds of the tail events are taken from the training years. The
climatological ensemble forecasts the cold tail $1.5$ times as often as it
occurs in the test years and the warm tail $0.6$ times as often. Every tail
score is confounded by this shift, and all cold-tail Brier skill scores of
this run are negative. Tail scores are therefore not reported here.

The fit of the coupled prior on ERA5, which does not depend on the training
budget, is reported in Section~\ref{subsubsec:coupled_fit}: the prior has
an explained variance of $-0.91$ on the training years.

\subsection{Extended Rollout Horizons}
\label{app:l4_horizons}

The frozen upstream model of the L4-1k run was rolled out recursively to
90~days from every seventh test day that leaves room for the rollout (184
forecasts), and every lead was decoded with the lightweight decoder, which
has no lead-time input and is therefore defined at any lead. D0 was
evaluated up to day 30, where its lead-time embedding ends. Leads beyond
30~days extrapolate the recursive predictor past the horizon on which it was
trained; the Block-Flow decoders are defined for 30~days and are not part of
this evaluation. Table~\ref{tab:horizons} gives the scores at single lead
days.

\begin{table}[htbp]
    \centering
    \caption{
    L4-1k extended rollout of the upstream model on ERA5 (seed 0, 1{,}000
    optimization steps, 184 test forecasts): area-weighted temperature RMSE
    and ACC at single lead days. Leads beyond 30~days are extrapolations past
    the training horizon. The ACC of the climatology forecast is zero by
    definition.
    }
    \label{tab:horizons}
    \small
    \begin{tabular}{@{}lcccccccc@{}}
        \toprule
        & \multicolumn{4}{c}{RMSE (K)} & \multicolumn{4}{c}{ACC} \\
        \cmidrule(lr){2-5}\cmidrule(lr){6-9}
        Forecast & 1 d & 7 d & 30 d & 90 d & 1 d & 7 d & 30 d & 90 d \\
        \midrule
        Climatology                      & 2.28 & 2.28 & 2.30 & 2.32 & 0.000 & 0.000 & 0.000 & 0.000 \\
        Persistence                      & 1.43 & 2.80 & 3.00 & 3.12 & 0.798 & 0.243 & 0.140 & 0.087 \\
        Rollout + lightweight decoder    & 2.01 & 2.23 & 2.29 & 2.39 & 0.463 & 0.236 & 0.159 & 0.102 \\
        Rollout + D0 (leads $\leq 30$ d) & 1.50 & 2.12 & 2.21 & --   & 0.747 & 0.354 & 0.260 & --    \\
        \bottomrule
    \end{tabular}
\end{table}

At a lead of one day both decoders are worse than persistence ($2.01$ and
$1.50$~K against $1.43$~K). At 7 and 30~days the rollout decoded with D0
beats climatology ($2.12$ against $2.28$~K and $2.21$ against $2.30$~K); the
lightweight decoder ties with climatology at 30~days ($2.29$ against
$2.30$~K). At 90~days the extrapolated rollout with the lightweight decoder
is worse than climatology ($2.39$ against $2.32$~K), and its ACC of $0.102$ is
at the level of persistence ($0.087$), which is the trend of
Section~\ref{app:l4_trend}. The seasonal branch deviates from the
harmonic reference $S^{\mathrm{ref}}$ by $0.61$, $0.57$ and $0.53$~K at leads
of 1, 7 and 30~days and by $0.75$~K at 90~days, so the seasonal component
also degrades beyond the training horizon.

In the synthetic sandbox, where the 365-day horizon was also evaluated, the
extrapolated rollout was likewise worse than climatology at 90 and 365~days
($3.12$ against $3.06$~K and $3.63$ against $2.98$~K), and the error of the
seasonal branch grew to $1.93$~K at 365~days. The one-year horizon has not
yet been evaluated on ERA5.

\subsection{Measured Cost}
\label{app:l4_cost}

The complete run with 1{,}000 steps per model took 55~minutes, of which the
evaluation stage, whose cost does not depend on the number of training
steps, took 28~minutes (Table~\ref{tab:l4_cost}). With the checkpoints of
this run and \texttt{bfloat16} autocast, the upstream rollout took 36~ms and
D0 4~ms for one 30-day forecast. An ensemble of ten members took $0.38$~s for
D2 with eight Heun steps, and $0.46$~s with eight and $0.90$~s with sixteen
Heun steps for D3-anchor, including its anchor.

\begin{table}[htbp]
    \centering
    \caption{
    Cost of the 1{,}000-step run (one NVIDIA L4, seed 0, 1{,}000 optimization
    steps per model, \texttt{bfloat16} autocast). Left: training throughput.
    With two concurrent decoder jobs, the decoders other than D3-anchor were
    trained two at a time on the same GPU, whereas D3-anchor, which needs the
    finished D0, was trained last and alone; its throughput is therefore not
    directly comparable with theirs. Right: wall-clock time per stage. The
    total includes the preflight tests. The cost of the production run is
    given in Table~\ref{tab:timing}.
    }
    \label{tab:l4_cost}
    \small
    \begin{tabular}{@{}lc@{\hspace{10mm}}lc@{}}
        \toprule
        Model & Steps\,s$^{-1}$ & Stage & Measured \\
        \midrule
        Upstream  & 3.18 & Upstream training                 & 5.0 min  \\
        D0        & 6.22 & Export of the frozen latents      & 1.7 min  \\
        D1        & 4.63 & Decoder training (seven decoders) & 17.7 min \\
        D2        & 3.91 & Evaluation                        & 28.1 min \\
        C-only    & 3.88 & Extended rollout evaluation       & 0.2 min  \\
        D2-corr   & 3.87 & Aggregation and figures           & 0.9 min  \\
        D2-cdrop  & 3.97 & Total                             & 55 min   \\
        D3-anchor & 3.12 &                                   &          \\
        \bottomrule
    \end{tabular}
\end{table}

\subsection{What Became of the Open Questions of This Run}
\label{app:l4_closure}

After this run ten questions were open. The production run answers them as
follows.
% One extra line on this last page keeps the final item of the list with the others.
\enlargethispage{\baselineskip}

\begin{enumerate}
    \item \emph{Sampler and terminal-state physics.} Answered. A control
    decoder without the terminal-state terms shows no dip, so the terms
    cause it, and with them sixteen Heun steps are needed before every
    decoder passes the convergence check
    (Section~\ref{subsubsec:prod_sampler}).

    \item \emph{Anchor across seeds.} Answered. With three seeds and a
    converged sampler D3-anchor is not better than the matching direct
    decoder, and it is worse than D2
    (Section~\ref{subsubsec:prod_ablations}).

    \item \emph{CRPS against the climatological ensemble beyond day 5.}
    Answered. D2 is 6\% better at days 6--15 and at parity at days 16--30
    (Section~\ref{subsubsec:prod_skill}).

    \item \emph{Block boundaries.} Not pursued for the spherical prior; the
    test with $\phi=0$ was not made. With independent noise the seam excess
    is $1.11$.

    \item \emph{Ensemble size.} Answered for the test years: the frozen
    models were re-scored with 50 members, closing the RMSE gap between D2
    and D0 and raising the long-window ACC of D2 above D0
    (Section~\ref{subsubsec:prod_skill}). The validation years and the latent
    swap remain at ten members (Section~\ref{subsec:open_issues}). % [M50] [M10]

    \item \emph{Reference for anomalies and tails.} Answered in part. The
    climatological ensemble, the latent swap and the cross-year difference
    skill are reported next to every ACC
    (Section~\ref{subsubsec:prod_swap}); tail scores are not reported.

    \item \emph{Coupled prior.} Open
    (Section~\ref{subsubsec:coupled_fit}).

    \item \emph{Upstream model at the full budget.} Answered. The budget and
    the checkpoint are selected on the validation years, the latent error is
    the same on training, validation and test years, and the rollout decoded
    with D0 beats persistence at day~1
    (Sections~\ref{subsubsec:prod_protocol}
    and~\ref{subsubsec:prod_upstream}).

    \item \emph{Horizons beyond 30~days.} Answered for 90~days: the rollout
    is bounded at the error of climatology and has no skill. The 365-day
    horizon was not evaluated (Section~\ref{subsubsec:prod_horizons}).

    \item \emph{Precision.} Open (Section~\ref{subsec:precision}).
\end{enumerate}

\end{document}